\documentclass[10pt,letterpaper]{technicalreport}
\usepackage{latexsym}
\usepackage[T1]{fontenc}
\usepackage[utf8]{inputenc}
\usepackage{microtype}
\usepackage{inconsolata}
\usepackage{graphicx}
\usepackage{amsmath}
\usepackage{amssymb}
\usepackage{booktabs}
\usepackage{multirow}
\usepackage{makecell}
\usepackage{colortbl}
\usepackage{wrapfig}
\usepackage{algorithm}
\usepackage{algpseudocode}

\graphicspath{{figure/}}
\extrafloats{50}

\newcommand{\PaperRunCount}{30}
\newcommand{\PaperMethodCount}{10}
\newcommand{\PaperDomainCount}{6}
\newcommand{\PaperBenchmarkCount}{14}
\newcommand{\PaperCheckpointCount}{15}
\newcommand{\PaperTotalCheckpointEvals}{450}
\newcommand{\PaperGlobalSteps}{300}
\newcommand{\PaperUpdatesPerDomain}{50}

\newcommand{\PaperTrainTPUHours}{5,171.5}
\newcommand{\PaperEvalTPUHours}{7,743.9}
\newcommand{\PaperProgressEvalTPUHours}{6,685.3}
\newcommand{\PaperFinalEvalTPUHours}{1,058.6}
\newcommand{\PaperFinalTrainedEvalTPUHours}{858.0}
\newcommand{\PaperFinalRefEvalTPUHours}{200.6}
\newcommand{\PaperTotalTPUHours}{12,915.4}

\newcommand{\PaperThreeScaleTeacher}{64.68}
\newcommand{\PaperThreeScaleStudentTopK}{64.52}
\newcommand{\PaperThreeScaleSampled}{64.45}

\newcommand{\PaperSTElevenSpread}{0.26}
\newcommand{\PaperAgentThreeSpread}{16.10}
\newcommand{\PaperAOPDThreeScaleAUC}{62.60}
\newcommand{\PaperSampledThreeScaleAUC}{61.63}

\newcommand{\SurveyDayCount}{90}
\newcommand{\SurveySearchPoolCount}{1,663}
\newcommand{\SurveyCandidateCount}{377}
\newcommand{\SurveyTotalCount}{203}
\newcommand{\SurveyDailyRate}{2.26}

\newcommand{\SurveySingleCount}{170}
\newcommand{\SurveySinglePct}{83.7}
\newcommand{\SurveyMultiCount}{33}
\newcommand{\SurveyMultiPct}{16.3}

\title{Benchmarking Multi-Teacher On-Policy Distillation for Practical Capability Consolidation}

\author{%
Linhao~Zhong\textsuperscript{1,2,*},
Huanyi~Zheng\textsuperscript{1,*},
Liyang~Li\textsuperscript{1},
Xuehao~Wang\textsuperscript{1},
Duochao~Shi\textsuperscript{1},
Haokai~Zhang\textsuperscript{1},
Jiuhe~Shu\textsuperscript{1},
Xiaoman~Li\textsuperscript{1},
Hao~Chen\textsuperscript{1},
Jingdong~Chen\textsuperscript{2},
Chunhua~Shen\textsuperscript{1,2}}
\affiliations{%
\textsuperscript{1}Zhejiang University, State Lab of CAD \& CG\quad
\textsuperscript{2}Ant Group}
\contributions{\textsuperscript{*}Equal contribution.}
\date{December 2026}
\projectpage{https://aim-uofa.github.io/MOPD-Bench}
\githubrepo{https://github.com/aim-uofa/MOPD-Bench}
\hypersetup{pdftitle={Benchmarking Multi-Teacher On-Policy Distillation for Practical Capability Consolidation},pdfauthor={Linhao Zhong; Huanyi Zheng; Liyang Li; Xuehao Wang; Duochao Shi; Haokai Zhang; Jiuhe Shu; Xiaoman Li; Hao Chen; Jingdong Chen; Chunhua Shen}}

\begin{document}
\begin{reportfrontmatter}
\maketitle

\begin{abstract}
On-policy distillation (OPD) has attracted wide attention in large language model post-training, particularly in industry, where multi-teacher on-policy distillation (MOPD) consolidates domain-specialized teachers into one student.
However, academic research lags behind industrial practice.
Most OPD studies consider only single-teacher settings, and even the few MOPD studies use differing teachers, data mixtures, and protocols.
Costly specialist-teacher training and multi-domain rollouts further motivate a shared basis for comparison.
To bridge this gap, we benchmark \PaperMethodCount{} representative methods across six domains and three model sizes, covering standard OPD baselines, single-teacher OPD methods applied to MOPD, and dedicated MOPD methods.
Our study spans \PaperBenchmarkCount{} benchmarks and \PaperTotalCheckpointEvals{} checkpoint evaluations, totaling \PaperTotalTPUHours{} recorded TPU-hours.
Our evaluation yields three main findings.
First, basic MOPD with standard OPD objectives already approaches the teacher composite reference, leaving limited room to improve final accuracy.
Second, similar final scores mask substantial differences in convergence speed, training stability, and multi-teacher compute cost.
Third, near-identical single-turn performance contrasts with sharp divergence and severe degradation on multi-turn agentic tasks.
We will release all code, specialist teacher models, and evaluation pipelines, and hope this unified platform helps researchers focus more on practical MOPD beyond single-teacher settings.
\end{abstract}

\reportlinks
\end{reportfrontmatter}
\section{Introduction}
\label{sec:introduction}

\begin{figure*}[!t]
\centering
\includegraphics[width=\textwidth]{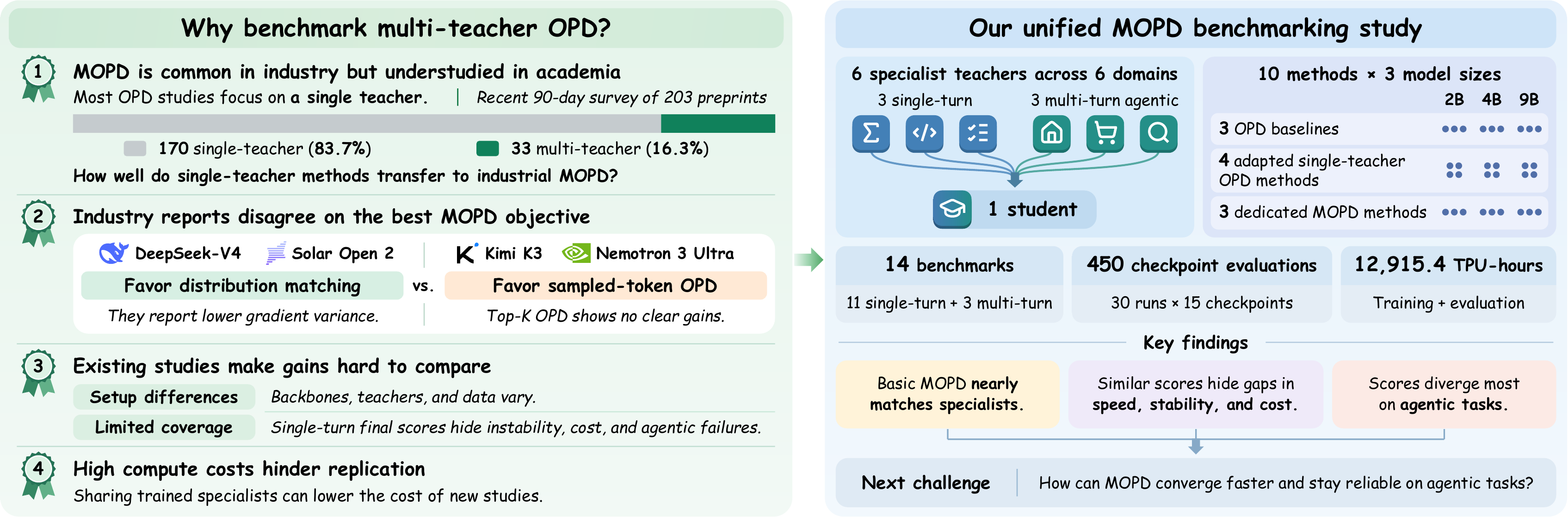}
\caption{Motivation and overview of our controlled study of multi-teacher on-policy distillation (MOPD). Single-teacher dominance in academic OPD research, conflicting industrial reports, inconsistent experimental setups, and high specialist-training costs motivate a unified comparison. Consolidating six specialist teachers across single-turn and multi-turn agentic domains into one student, we benchmark \PaperMethodCount{} representative methods, covering standard OPD baselines, single-teacher OPD methods applied to MOPD, and dedicated MOPD methods, across three model sizes, \PaperBenchmarkCount{} benchmarks, and \PaperTotalCheckpointEvals{} checkpoint evaluations, totaling \PaperTotalTPUHours{} recorded TPU-hours.}
\label{fig:overview}
\end{figure*}

Post-training is an important stage in large language model (LLM) development, adapting pretrained backbones to diverse downstream tasks~\citep{ouyang2022instructgpt,grattafiori2024llama3,guo2025deepseekr1}.
Within post-training, on-policy distillation (OPD) has attracted considerable interest as an effective approach for transferring capabilities from teacher models to a student along its own rollouts~\citep{zhong2026realitycheck,agarwal2024gkd,gu2024minillm}.
In industry, frontier models such as MiMo-V2-Flash~\citep{mimo2026v2flash}, GLM-5~\citep{glm5team2026glm5}, Nemotron 3 Ultra~\citep{nvidia2026nemotron3ultra}, DeepSeek-V4~\citep{deepseek2026v4}, and Kimi K3~\citep{kimiteam2026kimik3} widely deploy \emph{multi-teacher on-policy distillation} (MOPD) to consolidate domain-specialized reinforcement learning (RL) teachers into one student at much lower compute cost than joint RL~\citep{ma2026mopd,liu2026opdefficiency}.

However, academic OPD research lags behind industrial practice, leaving key practical questions open as summarized in Figure~\ref{fig:overview}.
In our 90-day survey of \SurveyTotalCount{} LLM OPD preprints, \SurveySinglePct{}\% focus on a single teacher, leaving it unclear how well isolated gains~\citep{fu2026lsm,li2026rethinkingopd,yang2026gopd,jin2026eopd,jia2026aopd,oh2026vopd} transfer to multi-teacher consolidation.\footnote{Survey criteria, statistics, and the full inventory appear in Appendix~\ref{app:survey-method} and Appendix~\ref{app:survey-statistics}.}
Frontier industrial reports also disagree on the best MOPD objective, as DeepSeek-V4~\citep{deepseek2026v4} and Solar Open 2~\citep{park2026solaropen2} favor distribution matching for lower gradient variance, whereas Kimi K3~\citep{kimiteam2026kimik3} and Nemotron 3 Ultra~\citep{nvidia2026nemotron3ultra} favor sampled-token OPD after observing either no clear gain or performance drops on agentic tasks from top-$K$ variants.
Meanwhile, reported gains across existing MOPD studies~\citep{fang2026latentmopd,xu2026mopdrouter,sun2026trustmopd} are hard to compare because they use different backbones, teacher pools, and data mixtures.
Many prior studies also report only final scores on single-turn tasks, hiding training instability, compute cost, and multi-turn agentic failures.
Finally, high teacher-training and multi-domain rollout costs hinder controlled replication without shared specialist models.

To bridge this gap, we conduct a controlled study of MOPD consolidating six frozen GRPO teachers~\citep{shao2024deepseekmath} into one student across the 2B, 4B, and 9B Qwen3.5 models~\citep{qwen2026qwen35}.
The six domains span single-turn mathematics, coding, and instruction following, alongside multi-turn agentic tasks on ALFWorld~\citep{shridhar2021alfworld}, WebShop~\citep{yao2022webshop}, and Search-QA~\citep{jin2025searchr1}.
We compare \PaperMethodCount{} representative methods covering three standard OPD baselines, four single-teacher OPD methods applied to MOPD, and three dedicated MOPD methods.
All methods share identical task sequences, decoding settings, and optimization hyperparameters at each scale while generating their own on-policy rollouts.
Across \PaperBenchmarkCount{} benchmarks and \PaperTotalCheckpointEvals{} checkpoint evaluations, we track final accuracy, convergence, and stability over \emph{\PaperTotalTPUHours{} recorded TPU-hours} on Google TPU v7x.
Our analysis yields three main findings:

\textbf{(i)} Basic MOPD with standard OPD objectives already approaches the teacher composite reference, with no more complex method consistently outperforming it.

\textbf{(ii)} Similar final scores mask substantial differences in convergence speed, multi-domain stability, and multi-teacher compute cost.

\textbf{(iii)} Near-identical single-turn accuracy contrasts with sharp divergence and severe degradation on multi-turn agentic tasks.

\section{Related Work}
\label{sec:related-work}

\noindent \textbf{Single-teacher on-policy distillation.}
Classical knowledge distillation on static corpora or fixed offline teacher trajectories~\citep{hinton2015distilling,rusu2016policy,kim2016seqkd,hsieh2023stepbystep} induces exposure bias during autoregressive decoding~\citep{ross2011dagger,lin2020imitkd}.
On-policy distillation mitigates this distribution mismatch by querying a frozen teacher along student-generated rollouts under reverse-KL or generalized $f$-divergence objectives~\citep{wen2023fdistill,agarwal2024gkd,gu2024minillm}, while hybrid frameworks incorporate replay buffers, contrastive losses, or interleaved speculative sampling for rollout efficiency~\citep{ko2024distillm,ko2025distillm2,xu2025speculativekd,zhu2026hybridpd,song2026opdsurvey}.
Recent single-teacher OPD variants refine token-level supervision via student or teacher top-$K$ truncation~\citep{fu2026lsm,li2026rethinkingopd}, reference-anchored reward extrapolation~\citep{yang2026gopd}, entropy-gated or advantage-gated forward-KL imitation~\citep{jin2026eopd,jia2026aopd}, and detached control-variate baselines~\citep{oh2026vopd}.
Despite rapid progress, single-teacher OPD is rarely deployed alone in frontier post-training pipelines~\citep{liu2026opdefficiency} and is usually validated on one domain at a time, leaving open whether isolated gains hold under multi-teacher consolidation.

\noindent \textbf{Multi-teacher distillation and consolidation.}
Earlier multi-domain pipelines consolidated specialist models through offline logit or probability fusion~\citep{you2017multiteacher,wan2024fusellm}, training-free parameter merging~\citep{wortsman2022modelsoups,ilharco2023taskarithmetic,yadav2023ties,yu2024dare}, or rejection-sampled SFT followed by mixed-domain RL as in Llama 3, DeepSeek-V3, Kimi k1.5, and DeepSeek-R1~\citep{grattafiori2024llama3,liu2024deepseekv3,kimiteam2025kimik15,guo2025deepseekr1}, balancing cross-task interference against substantial online RL compute.
Recent frontier systems including MiMo-V2-Flash~\citep{mimo2026v2flash}, GLM-5~\citep{glm5team2026glm5}, Nemotron-Cascade 2~\citep{yang2026nemotroncascade2}, Nemotron 3 Ultra~\citep{nvidia2026nemotron3ultra}, Nemotron 3.5~\citep{nvidia2026nemotron35}, DeepSeek-V4~\citep{deepseek2026v4}, KAT-Coder-V2.5~\citep{huang2026katcoderv25}, Solar Open 2~\citep{park2026solaropen2}, and Kimi K3~\citep{kimiteam2026kimik3} instead adopt MOPD~\citep{ma2026mopd} to consolidate domain-specialized RL teachers into a single student.
By supervising student rollouts densely across domains without environment rewards~\citep{zhu2026mopdgradients,liu2026opdefficiency}, these pipelines avoid joint multi-domain RL yet still disagree on sampled-token versus top-$K$ objectives.
Dedicated academic MOPD studies have concurrently explored hidden-state crossfading~\citep{fang2026latentmopd}, label-free token-level teacher routing~\citep{xu2026mopdrouter,sun2026trustmopd}, reference-shift composition~\citep{xu2026deltamopd}, and adaptive domain scheduling~\citep{gan2026nashmopd}, yet differing backbones, teacher pools, and endpoint-only single-turn evaluations motivate our controlled study on a unified testbed.

\section{Unified MOPD Formulation and Setup}
\label{sec:setup}

\begin{table*}[!t]
\centering
\begingroup
\definecolor{MainTableInk}{HTML}{2A2444}
\definecolor{MainTableAccent}{HTML}{43389B}
\definecolor{MainTableMuted}{HTML}{726C84}
\definecolor{MainTableTopFill}{HTML}{ECEAF6}
\definecolor{MainTableBand}{HTML}{E3DFF2}
\definecolor{MainTableHeader}{HTML}{F5F4F0}
\definecolor{MainTableFocus}{HTML}{F3F1FA}
\definecolor{MainTableBestFill}{HTML}{DDD7F5}

\newcommand{\MainTableValue}[2]{$#1_{\textcolor{MainTableMuted}{\pm #2}}$}
\newcommand{\MainTableBest}[1]{\textcolor{MainTableAccent}{\mathbf{#1}}}
\newcommand{\MainTableModel}[1]{\textcolor{MainTableInk}{\textbf{#1}}}

\footnotesize
\setlength{\tabcolsep}{1.4pt}
\setlength{\aboverulesep}{0pt}\setlength{\belowrulesep}{0pt}
\setlength{\extrarowheight}{1.1pt}
\renewcommand{\arraystretch}{1.14}
\resizebox{\textwidth}{!}{%
\arrayrulecolor{MainTableInk}
\begin{tabular}{lccccc cccc cc ccc >{\columncolor{MainTableFocus}}c}
\toprule
\rowcolor{MainTableTopFill}
 & \multicolumn{5}{c}{\color{MainTableInk}\bfseries Mathematics} & \multicolumn{4}{c}{\color{MainTableInk}\bfseries Code Generation} & \multicolumn{2}{c}{\color{MainTableInk}\bfseries Instruction Following} & \multicolumn{3}{c}{\color{MainTableInk}\bfseries Interactive Agents} & {\color{MainTableInk}\bfseries Overall} \\
\cmidrule(lr){2-6}\cmidrule(lr){7-10}\cmidrule(lr){11-12}\cmidrule(lr){13-15}\cmidrule(lr){16-16}
{\color{MainTableInk}\bfseries Method} & {\color{MainTableInk}GSM8K} & {\color{MainTableInk}MATH500} & {\color{MainTableInk}AIME24} & {\color{MainTableInk}AIME25} & {\color{MainTableInk}HMMT25} & {\color{MainTableInk}HumanEval+} & {\color{MainTableInk}MBPP+} & {\color{MainTableInk}LCB-v5} & {\color{MainTableInk}LCB-v6} & {\color{MainTableInk}IFEval} & {\color{MainTableInk}IFBench} & {\color{MainTableInk}ALFWorld} & {\color{MainTableInk}WebShop} & {\color{MainTableInk}Search-QA} & {\color{MainTableInk}\bfseries Avg.} \\[1.1pt]
\midrule
\rowcolor{MainTableBand}
\multicolumn{16}{l}{\MainTableModel{Qwen3.5-2B}} \\
\rowcolor{MainTableHeader}
\textit{Pretrained} & \MainTableValue{79.55}{0.45} & \MainTableValue{75.35}{1.69} & \MainTableValue{15.62}{6.80} & \MainTableValue{15.10}{3.28} & \MainTableValue{7.08}{3.36} & \MainTableValue{50.00}{2.34} & \MainTableValue{40.67}{0.45} & \MainTableValue{17.73}{0.21} & \MainTableValue{18.34}{0.25} & \MainTableValue{67.33}{0.90} & \MainTableValue{25.25}{1.95} & \MainTableValue{10.00}{0.58} & \MainTableValue{5.40}{1.25} & \MainTableValue{13.74}{0.31} & \MainTableValue{31.51}{0.17} \\
\rowcolor{MainTableHeader}
\textit{Domain Teachers} & \MainTableValue{87.93}{0.95} & \MainTableValue{90.75}{1.00} & \MainTableValue{46.35}{5.58} & \MainTableValue{35.62}{4.82} & \MainTableValue{22.60}{3.95} & \MainTableValue{63.87}{3.93} & \MainTableValue{57.41}{2.60} & \MainTableValue{28.24}{0.78} & \MainTableValue{27.49}{1.49} & \MainTableValue{79.21}{0.44} & \MainTableValue{47.08}{2.22} & \MainTableValue{34.11}{1.88} & \MainTableValue{81.46}{0.92} & \MainTableValue{32.10}{0.11} & \MainTableValue{52.44}{0.24} \\
OPD (Sampled) & \MainTableValue{87.68}{0.51} & \MainTableValue{91.05}{1.46} & \MainTableValue{\underline{47.19}}{5.29} & \MainTableValue{35.94}{4.84} & \MainTableValue{20.62}{3.73} & \MainTableValue{61.43}{0.58} & \MainTableValue{\MainTableBest{54.83}}{1.27} & \MainTableValue{29.89}{0.50} & \MainTableValue{28.44}{1.09} & \MainTableValue{76.06}{0.57} & \MainTableValue{42.67}{1.12} & \MainTableValue{34.82}{0.90} & \MainTableValue{71.76}{1.22} & \MainTableValue{31.78}{0.10} & \MainTableValue{51.01}{0.15} \\
OPD (Student Top-K) & \MainTableValue{87.30}{0.65} & \MainTableValue{90.75}{0.44} & \MainTableValue{46.88}{4.86} & \MainTableValue{36.15}{5.16} & \MainTableValue{\MainTableBest{23.85}}{6.11} & \MainTableValue{62.35}{1.60} & \MainTableValue{53.70}{1.26} & \MainTableValue{29.83}{1.15} & \MainTableValue{29.08}{0.83} & \MainTableValue{\underline{78.83}}{0.49} & \MainTableValue{46.92}{1.37} & \MainTableValue{31.96}{1.58} & \MainTableValue{\MainTableBest{81.69}}{1.21} & \MainTableValue{32.54}{0.08} & \MainTableValue{\underline{52.27}}{0.17} \\
OPD (Teacher Top-K) & \MainTableValue{87.45}{0.55} & \MainTableValue{90.60}{1.03} & \MainTableValue{44.90}{6.28} & \MainTableValue{36.67}{6.67} & \MainTableValue{22.71}{5.11} & \MainTableValue{63.26}{1.52} & \MainTableValue{53.97}{1.26} & \MainTableValue{29.72}{0.72} & \MainTableValue{28.39}{1.65} & \MainTableValue{\MainTableBest{78.88}}{0.63} & \MainTableValue{\underline{47.08}}{1.26} & \MainTableValue{\underline{35.71}}{1.54} & \MainTableValue{79.40}{0.74} & \MainTableValue{12.25}{0.16} & \MainTableValue{50.78}{0.19} \\
ExOPD & \MainTableValue{\MainTableBest{88.76}}{0.74} & \MainTableValue{91.05}{1.00} & \MainTableValue{\MainTableBest{48.85}}{6.20} & \MainTableValue{\MainTableBest{39.06}}{4.66} & \MainTableValue{22.92}{4.21} & \MainTableValue{61.43}{3.24} & \MainTableValue{54.03}{0.90} & \MainTableValue{\MainTableBest{31.16}}{0.87} & \MainTableValue{\MainTableBest{30.09}}{0.41} & \MainTableValue{75.65}{0.73} & \MainTableValue{44.58}{1.73} & \MainTableValue{\MainTableBest{35.89}}{1.58} & \MainTableValue{\underline{80.27}}{0.43} & \MainTableValue{31.98}{0.17} & \cellcolor{MainTableBestFill}\MainTableValue{\MainTableBest{52.55}}{0.19} \\
EOPD & \MainTableValue{87.30}{0.45} & \MainTableValue{\underline{91.15}}{1.02} & \MainTableValue{46.04}{5.38} & \MainTableValue{\underline{37.19}}{5.43} & \MainTableValue{\underline{23.23}}{4.36} & \MainTableValue{63.87}{1.44} & \MainTableValue{54.17}{0.76} & \MainTableValue{30.62}{0.70} & \MainTableValue{29.00}{0.34} & \MainTableValue{76.02}{0.97} & \MainTableValue{43.58}{0.74} & \MainTableValue{33.39}{1.88} & \MainTableValue{0.00}{0.00} & \MainTableValue{\MainTableBest{33.36}}{0.29} & \MainTableValue{46.35}{0.16} \\
AOPD & \MainTableValue{87.49}{0.66} & \MainTableValue{\MainTableBest{91.40}}{1.67} & \MainTableValue{45.94}{4.99} & \MainTableValue{35.62}{4.01} & \MainTableValue{21.77}{3.59} & \MainTableValue{60.37}{2.49} & \MainTableValue{53.11}{0.82} & \MainTableValue{30.09}{0.79} & \MainTableValue{27.94}{0.52} & \MainTableValue{\MainTableBest{78.88}}{0.63} & \MainTableValue{\MainTableBest{47.33}}{0.86} & \MainTableValue{30.89}{1.58} & \MainTableValue{58.72}{1.82} & \MainTableValue{32.27}{0.14} & \MainTableValue{50.13}{0.18} \\
vOPD & \MainTableValue{\underline{88.00}}{0.54} & \MainTableValue{90.80}{0.91} & \MainTableValue{45.00}{7.53} & \MainTableValue{36.88}{4.14} & \MainTableValue{22.40}{4.34} & \MainTableValue{\MainTableBest{66.16}}{2.70} & \MainTableValue{53.84}{0.76} & \MainTableValue{\underline{31.05}}{0.38} & \MainTableValue{28.53}{1.01} & \MainTableValue{75.14}{0.44} & \MainTableValue{42.08}{0.74} & \MainTableValue{34.29}{0.00} & \MainTableValue{0.00}{0.00} & \MainTableValue{32.26}{0.12} & \MainTableValue{46.17}{0.17} \\
Latent-MOPD & \MainTableValue{87.85}{0.76} & \MainTableValue{90.55}{0.19} & \MainTableValue{45.73}{6.79} & \MainTableValue{36.98}{4.00} & \MainTableValue{22.71}{4.90} & \MainTableValue{\underline{64.48}}{0.92} & \MainTableValue{\underline{54.76}}{1.57} & \MainTableValue{29.60}{0.73} & \MainTableValue{\underline{29.50}}{0.64} & \MainTableValue{77.40}{1.26} & \MainTableValue{40.50}{2.01} & \MainTableValue{\underline{35.71}}{1.93} & \MainTableValue{28.54}{3.09} & \MainTableValue{\underline{33.34}}{0.20} & \MainTableValue{48.40}{0.21} \\
MOPD-Router & \MainTableValue{83.98}{0.74} & \MainTableValue{87.15}{1.33} & \MainTableValue{35.21}{6.66} & \MainTableValue{27.50}{4.23} & \MainTableValue{16.77}{4.19} & \MainTableValue{60.37}{2.86} & \MainTableValue{51.92}{1.76} & \MainTableValue{26.96}{0.78} & \MainTableValue{26.11}{0.68} & \MainTableValue{72.41}{1.15} & \MainTableValue{32.83}{1.99} & \MainTableValue{13.93}{0.92} & \MainTableValue{79.60}{0.88} & \MainTableValue{32.18}{0.42} & \MainTableValue{46.21}{0.20} \\
TrustMOPD & \MainTableValue{87.47}{0.52} & \MainTableValue{91.00}{1.26} & \MainTableValue{43.85}{6.78} & \MainTableValue{34.79}{5.74} & \MainTableValue{21.25}{5.06} & \MainTableValue{63.26}{1.44} & \MainTableValue{53.77}{1.07} & \MainTableValue{29.72}{1.00} & \MainTableValue{28.77}{0.41} & \MainTableValue{77.45}{1.15} & \MainTableValue{46.42}{0.63} & \MainTableValue{21.61}{2.05} & \MainTableValue{62.34}{1.24} & \MainTableValue{32.17}{0.10} & \MainTableValue{49.56}{0.18} \\[1.4pt]
\midrule
\rowcolor{MainTableBand}
\multicolumn{16}{l}{\MainTableModel{Qwen3.5-4B}} \\
\rowcolor{MainTableHeader}
\textit{Pretrained} & \MainTableValue{93.52}{0.59} & \MainTableValue{93.05}{0.30} & \MainTableValue{57.29}{6.85} & \MainTableValue{43.02}{6.01} & \MainTableValue{35.00}{5.22} & \MainTableValue{78.05}{1.11} & \MainTableValue{65.74}{0.46} & \MainTableValue{55.51}{0.75} & \MainTableValue{52.32}{0.78} & \MainTableValue{80.45}{1.02} & \MainTableValue{29.08}{1.07} & \MainTableValue{35.54}{1.58} & \MainTableValue{7.99}{1.61} & \MainTableValue{23.55}{0.54} & \MainTableValue{53.58}{0.18} \\
\rowcolor{MainTableHeader}
\textit{Domain Teachers} & \MainTableValue{95.19}{0.35} & \MainTableValue{97.10}{0.48} & \MainTableValue{76.98}{4.43} & \MainTableValue{60.52}{4.65} & \MainTableValue{49.38}{6.01} & \MainTableValue{87.50}{2.14} & \MainTableValue{71.49}{1.37} & \MainTableValue{64.38}{0.98} & \MainTableValue{60.78}{0.59} & \MainTableValue{85.07}{0.76} & \MainTableValue{50.25}{1.34} & \MainTableValue{72.68}{1.07} & \MainTableValue{60.19}{2.22} & \MainTableValue{41.47}{0.30} & \MainTableValue{69.50}{0.18} \\
OPD (Sampled) & \MainTableValue{95.07}{0.37} & \MainTableValue{97.40}{0.63} & \MainTableValue{77.19}{4.41} & \MainTableValue{62.81}{5.49} & \MainTableValue{\underline{49.69}}{4.82} & \MainTableValue{\underline{88.26}}{1.15} & \MainTableValue{71.63}{0.40} & \MainTableValue{\underline{64.55}}{1.07} & \MainTableValue{59.31}{1.10} & \MainTableValue{\underline{85.91}}{0.51} & \MainTableValue{49.67}{0.47} & \MainTableValue{\underline{75.00}}{1.84} & \MainTableValue{62.65}{2.71} & \MainTableValue{41.34}{0.26} & \MainTableValue{70.03}{0.18} \\
OPD (Student Top-K) & \MainTableValue{95.22}{0.41} & \MainTableValue{\underline{97.50}}{0.20} & \MainTableValue{76.98}{5.38} & \MainTableValue{\MainTableBest{63.85}}{6.51} & \MainTableValue{49.48}{6.73} & \MainTableValue{87.19}{1.49} & \MainTableValue{70.70}{1.89} & \MainTableValue{\MainTableBest{64.57}}{1.14} & \MainTableValue{\MainTableBest{61.59}}{0.75} & \MainTableValue{83.55}{0.26} & \MainTableValue{\underline{50.67}}{1.66} & \MainTableValue{73.57}{2.61} & \MainTableValue{63.45}{1.15} & \MainTableValue{41.54}{0.30} & \MainTableValue{69.99}{0.21} \\
OPD (Teacher Top-K) & \MainTableValue{95.17}{0.47} & \MainTableValue{97.35}{0.50} & \MainTableValue{75.94}{5.20} & \MainTableValue{61.98}{5.28} & \MainTableValue{\MainTableBest{50.83}}{5.80} & \MainTableValue{87.35}{3.53} & \MainTableValue{71.76}{0.40} & \MainTableValue{62.44}{1.37} & \MainTableValue{59.50}{2.27} & \MainTableValue{84.57}{0.53} & \MainTableValue{49.00}{1.80} & \MainTableValue{73.21}{1.24} & \MainTableValue{61.83}{1.31} & \MainTableValue{41.58}{0.50} & \MainTableValue{69.46}{0.22} \\
ExOPD & \MainTableValue{\MainTableBest{95.36}}{0.23} & \MainTableValue{97.25}{0.41} & \MainTableValue{76.77}{5.77} & \MainTableValue{62.40}{4.25} & \MainTableValue{49.48}{4.33} & \MainTableValue{\MainTableBest{88.42}}{2.59} & \MainTableValue{\MainTableBest{72.35}}{1.30} & \MainTableValue{63.81}{0.83} & \MainTableValue{\underline{60.55}}{0.44} & \MainTableValue{83.46}{0.92} & \MainTableValue{\MainTableBest{51.17}}{1.23} & \MainTableValue{\MainTableBest{76.43}}{1.01} & \MainTableValue{\underline{65.37}}{0.89} & \MainTableValue{41.60}{0.39} & \MainTableValue{\underline{70.31}}{0.17} \\
EOPD & \MainTableValue{\underline{95.24}}{0.40} & \MainTableValue{97.40}{0.33} & \MainTableValue{\MainTableBest{78.85}}{5.46} & \MainTableValue{\underline{63.75}}{4.77} & \MainTableValue{48.23}{5.93} & \MainTableValue{87.35}{1.15} & \MainTableValue{71.96}{0.94} & \MainTableValue{63.24}{0.83} & \MainTableValue{60.02}{0.56} & \MainTableValue{84.89}{0.80} & \MainTableValue{49.17}{0.69} & \MainTableValue{73.21}{1.24} & \MainTableValue{63.19}{1.02} & \MainTableValue{\underline{41.69}}{0.36} & \MainTableValue{69.87}{0.15} \\
AOPD & \MainTableValue{94.73}{0.18} & \MainTableValue{97.20}{0.43} & \MainTableValue{\underline{77.50}}{5.22} & \MainTableValue{63.02}{5.58} & \MainTableValue{47.71}{7.69} & \MainTableValue{86.89}{0.35} & \MainTableValue{70.90}{1.69} & \MainTableValue{61.90}{0.70} & \MainTableValue{58.06}{0.74} & \MainTableValue{84.80}{1.24} & \MainTableValue{50.58}{0.88} & \MainTableValue{74.46}{2.50} & \MainTableValue{60.36}{1.35} & \MainTableValue{41.53}{0.43} & \MainTableValue{69.26}{0.19} \\
vOPD & \MainTableValue{94.67}{0.13} & \MainTableValue{97.30}{0.62} & \MainTableValue{76.88}{5.48} & \MainTableValue{62.60}{5.27} & \MainTableValue{48.75}{5.97} & \MainTableValue{87.19}{1.32} & \MainTableValue{71.83}{0.67} & \MainTableValue{61.65}{0.48} & \MainTableValue{57.75}{0.54} & \MainTableValue{\MainTableBest{86.04}}{0.61} & \MainTableValue{49.33}{1.56} & \MainTableValue{72.68}{1.79} & \MainTableValue{61.36}{1.32} & \MainTableValue{\MainTableBest{41.71}}{0.61} & \MainTableValue{69.27}{0.17} \\
Latent-MOPD & \MainTableValue{95.02}{0.24} & \MainTableValue{\MainTableBest{97.70}}{0.26} & \MainTableValue{76.88}{5.28} & \MainTableValue{62.19}{5.46} & \MainTableValue{48.44}{5.68} & \MainTableValue{87.04}{1.44} & \MainTableValue{\underline{72.02}}{1.11} & \MainTableValue{62.13}{0.77} & \MainTableValue{59.27}{1.35} & \MainTableValue{\MainTableBest{86.04}}{0.78} & \MainTableValue{48.83}{0.64} & \MainTableValue{73.75}{2.13} & \MainTableValue{61.63}{1.75} & \MainTableValue{41.67}{0.48} & \MainTableValue{69.47}{0.18} \\
MOPD-Router & \MainTableValue{94.05}{0.16} & \MainTableValue{95.55}{0.50} & \MainTableValue{69.17}{5.42} & \MainTableValue{53.54}{6.39} & \MainTableValue{43.23}{6.47} & \MainTableValue{84.15}{0.50} & \MainTableValue{69.44}{1.38} & \MainTableValue{60.74}{1.08} & \MainTableValue{57.94}{1.18} & \MainTableValue{84.38}{0.44} & \MainTableValue{38.17}{0.19} & \MainTableValue{43.57}{1.17} & \MainTableValue{51.02}{2.59} & \MainTableValue{29.90}{0.65} & \MainTableValue{62.49}{0.19} \\
TrustMOPD & \MainTableValue{95.03}{0.26} & \MainTableValue{97.35}{0.19} & \MainTableValue{76.77}{4.27} & \MainTableValue{\MainTableBest{63.85}}{4.87} & \MainTableValue{49.06}{5.57} & \MainTableValue{87.65}{1.35} & \MainTableValue{71.83}{1.38} & \MainTableValue{63.10}{0.67} & \MainTableValue{59.88}{0.33} & \MainTableValue{83.46}{0.82} & \MainTableValue{50.00}{1.36} & \MainTableValue{68.75}{1.35} & \MainTableValue{\MainTableBest{76.87}}{1.22} & \MainTableValue{41.50}{0.11} & \cellcolor{MainTableBestFill}\MainTableValue{\MainTableBest{70.36}}{0.16} \\[1.4pt]
\midrule
\rowcolor{MainTableBand}
\multicolumn{16}{l}{\MainTableModel{Qwen3.5-9B}} \\
\rowcolor{MainTableHeader}
\textit{Pretrained} & \MainTableValue{95.38}{0.06} & \MainTableValue{95.40}{0.16} & \MainTableValue{68.65}{6.16} & \MainTableValue{53.75}{7.17} & \MainTableValue{40.00}{7.13} & \MainTableValue{85.37}{1.11} & \MainTableValue{68.78}{0.75} & \MainTableValue{67.59}{1.23} & \MainTableValue{63.74}{1.45} & \MainTableValue{84.10}{0.89} & \MainTableValue{35.58}{1.52} & \MainTableValue{35.18}{3.80} & \MainTableValue{9.57}{2.87} & \MainTableValue{26.79}{0.15} & \MainTableValue{59.28}{0.25} \\
\rowcolor{MainTableHeader}
\textit{Domain Teachers} & \MainTableValue{96.13}{0.43} & \MainTableValue{97.55}{0.34} & \MainTableValue{74.27}{6.41} & \MainTableValue{54.79}{4.31} & \MainTableValue{42.81}{7.34} & \MainTableValue{89.79}{1.04} & \MainTableValue{76.85}{0.98} & \MainTableValue{74.23}{0.64} & \MainTableValue{70.73}{1.43} & \MainTableValue{90.43}{0.93} & \MainTableValue{51.33}{2.13} & \MainTableValue{62.68}{2.50} & \MainTableValue{80.43}{0.92} & \MainTableValue{47.46}{0.05} & \MainTableValue{72.11}{0.20} \\
OPD (Sampled) & \MainTableValue{95.92}{0.35} & \MainTableValue{97.35}{0.64} & \MainTableValue{\underline{75.73}}{5.88} & \MainTableValue{55.42}{5.97} & \MainTableValue{\MainTableBest{45.42}}{5.79} & \MainTableValue{88.11}{1.53} & \MainTableValue{\underline{76.32}}{1.50} & \MainTableValue{\underline{74.26}}{0.85} & \MainTableValue{69.72}{0.23} & \MainTableValue{90.34}{0.97} & \MainTableValue{52.25}{0.99} & \MainTableValue{60.71}{1.54} & \MainTableValue{\MainTableBest{83.31}}{1.83} & \MainTableValue{47.35}{0.37} & \cellcolor{MainTableBestFill}\MainTableValue{\MainTableBest{72.30}}{0.18} \\
OPD (Student Top-K) & \MainTableValue{95.77}{0.42} & \MainTableValue{97.35}{0.38} & \MainTableValue{\MainTableBest{75.94}}{4.99} & \MainTableValue{54.90}{5.55} & \MainTableValue{41.67}{7.03} & \MainTableValue{87.96}{1.89} & \MainTableValue{74.80}{1.02} & \MainTableValue{73.44}{0.48} & \MainTableValue{69.69}{0.46} & \MainTableValue{89.05}{0.95} & \MainTableValue{52.42}{1.73} & \MainTableValue{60.18}{3.88} & \MainTableValue{77.92}{0.58} & \MainTableValue{47.05}{0.25} & \MainTableValue{71.29}{0.22} \\
OPD (Teacher Top-K) & \MainTableValue{\underline{96.04}}{0.25} & \MainTableValue{\MainTableBest{97.55}}{0.25} & \MainTableValue{75.10}{4.71} & \MainTableValue{55.62}{5.58} & \MainTableValue{42.29}{7.00} & \MainTableValue{87.35}{1.35} & \MainTableValue{75.27}{0.76} & \MainTableValue{74.09}{1.75} & \MainTableValue{\underline{70.31}}{0.96} & \MainTableValue{89.00}{0.49} & \MainTableValue{53.33}{2.02} & \MainTableValue{60.89}{1.07} & \MainTableValue{77.95}{0.99} & \MainTableValue{\underline{47.45}}{0.28} & \MainTableValue{71.59}{0.18} \\
ExOPD & \MainTableValue{\MainTableBest{96.23}}{0.36} & \MainTableValue{96.90}{0.35} & \MainTableValue{72.40}{4.50} & \MainTableValue{52.60}{4.12} & \MainTableValue{39.79}{5.74} & \MainTableValue{86.58}{0.86} & \MainTableValue{75.73}{1.68} & \MainTableValue{\MainTableBest{74.89}}{0.61} & \MainTableValue{\MainTableBest{70.50}}{0.61} & \MainTableValue{89.46}{0.30} & \MainTableValue{50.50}{0.96} & \MainTableValue{44.64}{1.70} & \MainTableValue{77.72}{0.65} & \MainTableValue{46.78}{0.40} & \MainTableValue{69.62}{0.15} \\
EOPD & \MainTableValue{\underline{96.04}}{0.25} & \MainTableValue{97.25}{0.50} & \MainTableValue{73.12}{5.15} & \MainTableValue{55.94}{5.60} & \MainTableValue{42.29}{6.07} & \MainTableValue{87.19}{1.32} & \MainTableValue{75.86}{0.55} & \MainTableValue{73.04}{1.56} & \MainTableValue{69.41}{1.59} & \MainTableValue{89.23}{0.46} & \MainTableValue{53.08}{2.23} & \MainTableValue{61.43}{1.17} & \MainTableValue{\underline{80.01}}{1.78} & \MainTableValue{46.13}{0.24} & \MainTableValue{71.43}{0.19} \\
AOPD & \MainTableValue{96.02}{0.04} & \MainTableValue{97.35}{0.55} & \MainTableValue{74.58}{5.97} & \MainTableValue{54.90}{5.49} & \MainTableValue{42.50}{6.50} & \MainTableValue{\underline{88.42}}{0.70} & \MainTableValue{75.59}{0.93} & \MainTableValue{73.67}{0.62} & \MainTableValue{\underline{70.31}}{0.45} & \MainTableValue{89.88}{0.41} & \MainTableValue{\underline{55.42}}{2.91} & \MainTableValue{\underline{62.68}}{0.68} & \MainTableValue{79.99}{0.78} & \MainTableValue{46.58}{0.33} & \MainTableValue{\underline{71.99}}{0.18} \\
vOPD & \MainTableValue{95.77}{0.29} & \MainTableValue{\underline{97.45}}{0.57} & \MainTableValue{74.06}{7.42} & \MainTableValue{55.42}{4.77} & \MainTableValue{43.12}{5.74} & \MainTableValue{\MainTableBest{89.33}}{1.17} & \MainTableValue{75.66}{0.37} & \MainTableValue{73.55}{0.76} & \MainTableValue{69.24}{0.90} & \MainTableValue{\MainTableBest{90.76}}{0.26} & \MainTableValue{53.17}{1.11} & \MainTableValue{60.18}{3.56} & \MainTableValue{74.38}{1.67} & \MainTableValue{46.58}{0.42} & \MainTableValue{71.33}{0.21} \\
Latent-MOPD & \MainTableValue{96.00}{0.21} & \MainTableValue{97.10}{0.62} & \MainTableValue{74.17}{5.68} & \MainTableValue{\underline{56.25}}{5.27} & \MainTableValue{42.40}{5.57} & \MainTableValue{86.28}{0.35} & \MainTableValue{75.00}{1.19} & \MainTableValue{72.42}{0.38} & \MainTableValue{69.36}{0.62} & \MainTableValue{\underline{90.39}}{0.69} & \MainTableValue{\MainTableBest{56.25}}{1.87} & \MainTableValue{\MainTableBest{63.39}}{2.13} & \MainTableValue{79.57}{1.00} & \MainTableValue{\MainTableBest{47.51}}{0.39} & \MainTableValue{71.86}{0.17} \\
MOPD-Router & \MainTableValue{95.26}{0.27} & \MainTableValue{97.10}{0.35} & \MainTableValue{75.31}{5.48} & \MainTableValue{\MainTableBest{56.56}}{7.16} & \MainTableValue{\underline{44.06}}{6.09} & \MainTableValue{87.19}{0.50} & \MainTableValue{74.87}{0.99} & \MainTableValue{71.45}{1.19} & \MainTableValue{68.08}{0.54} & \MainTableValue{86.88}{0.69} & \MainTableValue{40.67}{0.27} & \MainTableValue{37.50}{0.92} & \MainTableValue{33.88}{1.41} & \MainTableValue{43.33}{0.25} & \MainTableValue{65.15}{0.17} \\
TrustMOPD & \MainTableValue{96.02}{0.20} & \MainTableValue{96.90}{0.26} & \MainTableValue{75.00}{4.71} & \MainTableValue{54.58}{5.60} & \MainTableValue{41.88}{6.93} & \MainTableValue{88.26}{1.44} & \MainTableValue{\MainTableBest{76.72}}{0.57} & \MainTableValue{73.15}{0.57} & \MainTableValue{70.00}{0.75} & \MainTableValue{90.06}{0.79} & \MainTableValue{54.50}{1.37} & \MainTableValue{26.25}{1.35} & \MainTableValue{77.25}{0.88} & \MainTableValue{46.44}{0.18} & \MainTableValue{69.07}{0.16} \\[1.4pt]
\bottomrule
\end{tabular}%
}
\arrayrulecolor{black}
\par\endgroup
\caption{Step-300 capability-consolidation results across 14 benchmarks and three Qwen3.5 model sizes. Benchmark columns report mean$_{\pm\mathrm{SD}}$ at $T=0.4$ over 32 rollout seeds on AIME24, AIME25, and HMMT25 and 4 seeds elsewhere, while \textbf{Avg.} reports the 14-benchmark equal-weight mean$_{\pm\mathrm{SE}}$. \textit{Domain Teachers} combines the six frozen specialist GRPO teachers evaluated on their respective in-domain benchmarks. Indigo bold and underlining mark the highest and second-highest means among the 10 methods within each model size and column.}
\label{tab:main_step300}
\end{table*}

\noindent \textbf{Formulation and method taxonomy.}
We consider consolidating $D=\PaperDomainCount{}$ capability domains into a single student policy $\pi_\theta$ initialized from a pretrained backbone $\pi_{\mathrm{ref}}$, given $D$ frozen specialist teachers $\{q_d\}_{d=1}^{D}$ trained independently from $\pi_{\mathrm{ref}}$ via domain-specific RL.
At each step, the training loop selects an active domain $d$, samples tasks from that domain, and generates on-policy student rollouts without environment rewards.
Prompts, padding, and environment observations are masked so that distillation losses supervise only valid student response tokens.
Within this shared loop, we benchmark \PaperMethodCount{} representative methods across three families.
First, three \emph{standard OPD baselines} instantiate basic MOPD with standard OPD objectives~\citep{ma2026mopd} by querying the matched domain teacher $q_d$ at each step.
OPD (Sampled) applies reverse-KL policy gradients on sampled tokens~\citep{gu2024minillm,ma2026mopd}, whereas OPD (Student Top-K)~\citep{li2026rethinkingopd} and OPD (Teacher Top-K)~\citep{fu2026lsm} match locally normalized distributions over student or teacher top-$K$ candidates.
Second, four \emph{single-teacher OPD methods applied to MOPD} likewise query the matched teacher $q_d$ while modifying the token-level distillation signal.
Specifically, ExOPD applies reference-anchored reward extrapolation~\citep{yang2026gopd}, EOPD~\citep{jin2026eopd} and AOPD~\citep{jia2026aopd} incorporate entropy-gated forward KL or advantage-gated teacher imitation, and vOPD introduces a control-variate baseline~\citep{oh2026vopd}.
Third, three \emph{dedicated MOPD methods} introduce consolidation mechanisms tailored to multi-teacher settings.
Latent-MOPD uses domain labels to transition from hidden-state alignment to standardized token distillation~\citep{fang2026latentmopd}, whereas MOPD-Router~\citep{xu2026mopdrouter} and TrustMOPD~\citep{sun2026trustmopd} operate without domain labels by dynamically weighting all six teachers per token via cosine alignment or calibrated displacement magnitudes.
Appendix~\ref{app:method-formulations} and Appendix~\ref{app:exp-settings} provide detailed formulations, pseudocode, and hyperparameters for all \PaperMethodCount{} methods.

\noindent \textbf{Training domains, teachers, and protocol.}
For the three single-turn domains, we sample training prompts from DAPO-Math-17k for mathematics~\citep{yu2025dapo,li2026rethinkingopd}, the AceCode corpus for code generation~\citep{zeng-etal-2025-acecoder}, and the IFBench multi-constraint training set for instruction following~\citep{pyatkin2025ifbench}.
For the three multi-turn agentic domains, policies interact with the training splits of the ALFWorld household simulator~\citep{shridhar2021alfworld}, the WebShop shopping environment~\citep{yao2022webshop}, and the Search-R1 Wikipedia retrieval environment for Search-QA~\citep{wang2022e5,jin2025searchr1,zhong2026realitycheck}.
For each Qwen3.5 model size at 2B, 4B, and 9B~\citep{qwen2026qwen35}, we obtain six frozen specialist teachers by independently fine-tuning $\pi_{\mathrm{ref}}$ with domain-specific GRPO on these domain pools.
Every MOPD run trains for \PaperGlobalSteps{} steps across a balanced six-domain cycle with \PaperUpdatesPerDomain{} updates per domain, sampling 32 tasks per step at temperature $T=1.0$ with candidate support size $K=32$, AdamW learning rate $10^{-6}$, and identical task streams across methods.
Detailed domain settings, hyperparameters, and batch statistics appear in Appendix~\ref{app:exp-settings} and Appendix~\ref{app:batch-precision}.

\noindent \textbf{Evaluation benchmarks and compute accounting.}
We evaluate exported student checkpoints at $T=0.4$ across \PaperBenchmarkCount{} benchmarks.
Single-turn evaluation covers GSM8K~\citep{cobbe2021gsm8k}, MATH500~\citep{hendrycks2021math,lightman2024verify}, AIME24, AIME25, and HMMT25 for mathematics, HumanEval+~\citep{chen2021codex,liu2023evalplus}, MBPP+~\citep{austin2021mbpp,liu2023evalplus}, and LiveCodeBench v5 and v6~\citep{jain2025livecodebench} for coding, and IFEval~\citep{zhou2023ifeval} and IFBench~\citep{pyatkin2025ifbench} for instruction following, while multi-turn evaluation covers ALFWorld, WebShop, and seven QA subsets on Search-QA~\citep{zhong2026realitycheck}.
Our primary metric is the equal-weight average across all \PaperBenchmarkCount{} benchmarks.
Final step-300 models, pretrained backbones, and specialist teachers are evaluated with 32 rollout seeds on competition math and 4 seeds elsewhere, whereas all \PaperCheckpointCount{} checkpoints saved every 20 steps are evaluated across \PaperTotalCheckpointEvals{} sweeps using 8 seeds on competition math and a single seed elsewhere.
All training and evaluation jobs run on 8 Google TPU v7x chips, and we report compute in TPU-hours, where one TPU-hour equals one chip-hour.
Detailed benchmark settings, six-domain equal averages, and prompt templates appear in Appendix~\ref{app:exp-settings}, Appendix~\ref{app:domain-equal}, and Appendix~\ref{app:prompts}.

\section{Final Consolidation Near the Teacher Composite Reference}
\label{sec:final-consolidation}

\begin{table*}[!t]
\centering
\begingroup
\definecolor{MainTableInk}{HTML}{2A2444}
\definecolor{MainTableAccent}{HTML}{43389B}
\definecolor{MainTableMuted}{HTML}{726C84}
\definecolor{MainTableTopFill}{HTML}{ECEAF6}
\definecolor{MainTableBand}{HTML}{E3DFF2}
\definecolor{MainTableHeader}{HTML}{F5F4F0}
\definecolor{MainTableFocus}{HTML}{F3F1FA}
\definecolor{MainTableBestFill}{HTML}{DDD7F5}

\newcommand{\MainTableValue}[2]{$#1_{\textcolor{MainTableMuted}{\pm #2}}$}
\newcommand{\MainTableBest}[1]{\textcolor{MainTableAccent}{\mathbf{#1}}}
\newcommand{\MainTableModel}[1]{\textcolor{MainTableInk}{\textbf{#1}}}

\footnotesize
\setlength{\tabcolsep}{2.2pt}
\setlength{\aboverulesep}{0pt}\setlength{\belowrulesep}{0pt}
\setlength{\extrarowheight}{0.9pt}
\renewcommand{\arraystretch}{1.10}
\resizebox{\textwidth}{!}{%
\arrayrulecolor{MainTableInk}
\begin{tabular}{lccccccccccccccc>{\columncolor{MainTableFocus}}c}
\toprule
\rowcolor{MainTableTopFill}
{\color{MainTableInk}\bfseries Method} & {\color{MainTableInk}\bfseries 20} & {\color{MainTableInk}\bfseries 40} & {\color{MainTableInk}\bfseries 60} & {\color{MainTableInk}\bfseries 80} & {\color{MainTableInk}\bfseries 100} & {\color{MainTableInk}\bfseries 120} & {\color{MainTableInk}\bfseries 140} & {\color{MainTableInk}\bfseries 160} & {\color{MainTableInk}\bfseries 180} & {\color{MainTableInk}\bfseries 200} & {\color{MainTableInk}\bfseries 220} & {\color{MainTableInk}\bfseries 240} & {\color{MainTableInk}\bfseries 260} & {\color{MainTableInk}\bfseries 280} & {\color{MainTableInk}\bfseries 300} & {\color{MainTableInk}\bfseries AUC} \\[1.1pt]
\midrule
\rowcolor{MainTableBand}
\multicolumn{17}{l}{\MainTableModel{Qwen3.5-2B} \quad {\scriptsize\color{MainTableInk}Pretrained reference 31.51\%, Domain Teachers 52.44\%}} \\
OPD (Sampled) & $\MainTableBest{41.01}$ & $43.09$ & $42.58$ & $42.75$ & $50.75$ & $49.26$ & $50.13$ & $\MainTableBest{51.53}$ & $48.91$ & $48.76$ & $49.13$ & $49.76$ & $\MainTableBest{51.94}$ & $46.32$ & $50.85$ & $47.78$ \\
OPD (Student Top-K) & $40.69$ & $43.83$ & $44.17$ & $50.39$ & $45.45$ & $\MainTableBest{50.99}$ & $48.24$ & $45.25$ & $47.17$ & $\underline{50.97}$ & $49.48$ & $\MainTableBest{52.40}$ & $49.50$ & $50.21$ & $\underline{51.58}$ & $48.02$ \\
OPD (Teacher Top-K) & $40.23$ & $44.48$ & $45.74$ & $48.31$ & $49.51$ & $47.84$ & $\underline{51.04}$ & $48.97$ & $\underline{51.38}$ & $49.72$ & $48.83$ & $49.34$ & $49.89$ & $51.16$ & $50.88$ & $48.49$ \\
ExOPD & $39.15$ & $43.91$ & $43.93$ & $45.27$ & $\underline{51.00}$ & $\underline{50.32}$ & $\MainTableBest{51.99}$ & $\underline{51.02}$ & $50.04$ & $50.01$ & $48.02$ & $\underline{52.14}$ & $50.52$ & $\underline{51.91}$ & $\MainTableBest{52.73}$ & $48.80$ \\
EOPD & $38.97$ & $42.25$ & $43.79$ & $\MainTableBest{50.55}$ & $50.49$ & $47.19$ & $47.87$ & $45.83$ & $49.24$ & $\MainTableBest{51.98}$ & $\MainTableBest{51.86}$ & $49.55$ & $50.19$ & $49.90$ & $46.37$ & $47.74$ \\
AOPD & $40.87$ & $\MainTableBest{46.93}$ & $\MainTableBest{49.40}$ & $\underline{50.51}$ & $\MainTableBest{51.09}$ & $49.73$ & $47.86$ & $50.91$ & $50.92$ & $50.81$ & $51.47$ & $50.96$ & $\underline{51.86}$ & $51.65$ & $50.29$ & \cellcolor{MainTableBestFill}$\MainTableBest{49.68}$ \\
vOPD & $39.95$ & $44.04$ & $43.75$ & $46.36$ & $45.21$ & $44.72$ & $45.58$ & $45.16$ & $45.83$ & $46.39$ & $45.92$ & $46.60$ & $46.88$ & $46.41$ & $45.24$ & $45.20$ \\
Latent-MOPD & $39.14$ & $42.11$ & $43.18$ & $46.75$ & $47.62$ & $49.34$ & $47.87$ & $49.22$ & $51.11$ & $50.81$ & $\underline{51.66}$ & $49.57$ & $48.82$ & $\MainTableBest{52.38}$ & $47.51$ & $47.81$ \\
MOPD-Router & $36.46$ & $39.61$ & $41.02$ & $44.85$ & $42.27$ & $44.96$ & $44.89$ & $45.59$ & $45.35$ & $46.40$ & $45.84$ & $43.60$ & $44.19$ & $43.81$ & $46.95$ & $43.72$ \\
TrustMOPD & $\underline{40.88}$ & $\underline{46.91}$ & $\underline{46.59}$ & $46.87$ & $50.95$ & $48.84$ & $50.58$ & $49.01$ & $\MainTableBest{51.42}$ & $50.75$ & $50.25$ & $50.26$ & $50.37$ & $51.58$ & $48.97$ & $\underline{48.95}$ \\[1.4pt]
\midrule
\rowcolor{MainTableBand}
\multicolumn{17}{l}{\MainTableModel{Qwen3.5-4B} \quad {\scriptsize\color{MainTableInk}Pretrained reference 53.58\%, Domain Teachers 69.50\%}} \\
OPD (Sampled) & $61.49$ & $63.83$ & $67.92$ & $67.04$ & $68.12$ & $69.30$ & $69.31$ & $\underline{70.11}$ & $68.85$ & $68.96$ & $68.88$ & $\underline{69.66}$ & $69.63$ & $69.61$ & $69.64$ & $68.16$ \\
OPD (Student Top-K) & $62.22$ & $64.31$ & $67.34$ & $66.77$ & $67.35$ & $68.80$ & $68.98$ & $69.73$ & $68.93$ & $69.15$ & $68.87$ & $69.50$ & $\MainTableBest{70.90}$ & $69.86$ & $69.82$ & $68.17$ \\
OPD (Teacher Top-K) & $\underline{62.48}$ & $\underline{65.64}$ & $\underline{68.41}$ & $\underline{68.81}$ & $68.35$ & $68.75$ & $\MainTableBest{69.64}$ & $68.98$ & $70.19$ & $68.79$ & $69.47$ & $69.46$ & $69.87$ & $69.69$ & $69.45$ & $\underline{68.53}$ \\
ExOPD & $60.28$ & $59.68$ & $65.97$ & $\underline{68.81}$ & $\underline{69.44}$ & $69.68$ & $\underline{69.57}$ & $69.97$ & $69.21$ & $\underline{69.61}$ & $\underline{69.77}$ & $69.31$ & $\underline{70.34}$ & $69.76$ & $\underline{70.28}$ & $68.11$ \\
EOPD & $62.20$ & $64.57$ & $67.37$ & $67.84$ & $68.61$ & $67.96$ & $68.59$ & $69.34$ & $68.59$ & $68.74$ & $69.24$ & $69.62$ & $68.90$ & $69.29$ & $69.77$ & $68.04$ \\
AOPD & $60.52$ & $65.49$ & $65.94$ & $67.62$ & $68.05$ & $68.56$ & $67.95$ & $68.69$ & $69.29$ & $68.74$ & $69.16$ & $69.06$ & $69.29$ & $69.20$ & $69.91$ & $67.83$ \\
vOPD & $61.72$ & $63.40$ & $67.10$ & $68.23$ & $68.72$ & $\underline{69.69}$ & $68.80$ & $68.97$ & $\MainTableBest{70.45}$ & $69.48$ & $68.34$ & $69.32$ & $68.81$ & $69.72$ & $69.28$ & $68.14$ \\
Latent-MOPD & $61.56$ & $63.58$ & $66.44$ & $68.29$ & $67.68$ & $68.77$ & $68.28$ & $69.14$ & $68.97$ & $69.26$ & $69.37$ & $69.62$ & $69.92$ & $\underline{70.19}$ & $70.00$ & $68.07$ \\
MOPD-Router & $61.35$ & $61.82$ & $61.72$ & $62.08$ & $62.46$ & $62.84$ & $62.86$ & $62.96$ & $62.68$ & $62.34$ & $62.43$ & $63.57$ & $62.58$ & $62.02$ & $62.90$ & $62.44$ \\
TrustMOPD & $\MainTableBest{64.37}$ & $\MainTableBest{67.06}$ & $\MainTableBest{68.91}$ & $\MainTableBest{69.70}$ & $\MainTableBest{69.46}$ & $\MainTableBest{70.06}$ & $69.53$ & $\MainTableBest{70.93}$ & $\underline{70.39}$ & $\MainTableBest{69.90}$ & $\MainTableBest{70.20}$ & $\MainTableBest{70.88}$ & $70.19$ & $\MainTableBest{70.21}$ & $\MainTableBest{70.31}$ & \cellcolor{MainTableBestFill}$\MainTableBest{69.47}$ \\[1.4pt]
\midrule
\rowcolor{MainTableBand}
\multicolumn{17}{l}{\MainTableModel{Qwen3.5-9B} \quad {\scriptsize\color{MainTableInk}Pretrained reference 59.28\%, Domain Teachers 72.11\%}} \\
OPD (Sampled) & $60.73$ & $64.92$ & $62.98$ & $62.52$ & $69.92$ & $\underline{71.00}$ & $\underline{71.28}$ & $70.15$ & $70.83$ & $70.19$ & $71.37$ & $71.91$ & $\underline{71.97}$ & $\MainTableBest{72.46}$ & $\underline{71.98}$ & $68.95$ \\
OPD (Student Top-K) & $60.81$ & $65.15$ & $\underline{69.24}$ & $70.05$ & $69.73$ & $70.53$ & $71.09$ & $70.15$ & $71.04$ & $70.80$ & $\MainTableBest{71.91}$ & $71.99$ & $71.58$ & $71.33$ & $71.27$ & $69.78$ \\
OPD (Teacher Top-K) & $61.27$ & $65.47$ & $68.47$ & $\MainTableBest{70.50}$ & $\underline{70.48}$ & $70.61$ & $70.66$ & $\underline{71.55}$ & $71.35$ & $71.20$ & $\underline{71.78}$ & $\MainTableBest{72.33}$ & $71.87$ & $72.05$ & $71.49$ & $\underline{70.07}$ \\
ExOPD & $58.57$ & $63.76$ & $67.98$ & $69.39$ & $69.24$ & $69.49$ & $69.82$ & $69.72$ & $69.97$ & $68.61$ & $69.59$ & $70.02$ & $69.50$ & $71.17$ & $70.05$ & $68.46$ \\
EOPD & $57.04$ & $64.59$ & $67.28$ & $68.29$ & $69.31$ & $69.27$ & $68.90$ & $69.39$ & $69.57$ & $69.73$ & $69.74$ & $68.69$ & $69.23$ & $70.87$ & $71.12$ & $68.20$ \\
AOPD & $\underline{61.83}$ & $\underline{66.60}$ & $68.90$ & $\underline{70.38}$ & $\MainTableBest{70.56}$ & $\MainTableBest{71.28}$ & $70.92$ & $\MainTableBest{71.87}$ & $\MainTableBest{71.86}$ & $\MainTableBest{71.53}$ & $70.96$ & $71.94$ & $71.55$ & $71.86$ & $\MainTableBest{72.37}$ & \cellcolor{MainTableBestFill}$\MainTableBest{70.29}$ \\
vOPD & $60.69$ & $64.39$ & $63.44$ & $67.53$ & $69.34$ & $67.85$ & $66.96$ & $68.79$ & $67.49$ & $67.13$ & $67.14$ & $67.76$ & $68.32$ & $70.50$ & $71.31$ & $67.24$ \\
Latent-MOPD & $59.55$ & $64.88$ & $\MainTableBest{69.42}$ & $69.56$ & $66.22$ & $70.31$ & $\MainTableBest{71.38}$ & $70.83$ & $\underline{71.68}$ & $\underline{71.28}$ & $71.70$ & $\underline{72.03}$ & $\MainTableBest{72.47}$ & $\underline{72.10}$ & $71.67$ & $69.67$ \\
MOPD-Router & $61.51$ & $63.22$ & $63.44$ & $64.36$ & $64.11$ & $65.15$ & $66.22$ & $66.34$ & $65.84$ & $65.99$ & $67.27$ & $65.78$ & $66.42$ & $66.03$ & $66.09$ & $65.18$ \\
TrustMOPD & $\MainTableBest{62.33}$ & $\MainTableBest{66.86}$ & $67.51$ & $68.93$ & $68.40$ & $69.44$ & $68.70$ & $68.91$ & $69.30$ & $68.69$ & $69.61$ & $68.82$ & $69.08$ & $69.38$ & $68.81$ & $68.32$ \\[1.4pt]
\bottomrule
\end{tabular}%
}
\arrayrulecolor{black}
\endgroup
\caption{Trajectory of the 14-benchmark equal-weight average across all 15 checkpoints from step 20 to step 300, spanning 450 full-suite evaluations with 8 rollout seeds on competition math and a single seed elsewhere. \textbf{AUC} reports the mean score across all 15 checkpoints, and model headers list multi-seed \textit{Pretrained} and \textit{Domain Teachers} references from Table~\ref{tab:main_step300}. Indigo bold and underlining mark the highest and second-highest scores within each model size and column.}
\label{tab:main_15ckpts}
\end{table*}

We first examine whether recent single-teacher and multi-teacher objectives improve final multi-domain consolidation over basic MOPD with standard OPD objectives.
Table~\ref{tab:main_step300} reports step-300 performance across all 14 benchmarks and three model sizes.
Appendix~\ref{app:final-breakdowns} provides results with equal weight per domain and breakdowns by subtask.

\noindent \textbf{MOPD effectively consolidates specialist teachers.}
Distilling from the six frozen GRPO teachers yields substantial gains over the pretrained Qwen3.5 backbones at every scale.
The best consolidated student improves the 14-benchmark average from 31.51\% to 52.55\% at 2B, from 53.58\% to 70.36\% at 4B, and from 59.28\% to 72.30\% at 9B.
At each size, this single student matches or slightly exceeds the teacher composite reference of 52.44\%, 69.50\%, and 72.11\%, obtained by evaluating each domain's specialist teacher on its in-domain benchmarks.
MOPD thus reliably merges reasoning, coding, instruction-following, and multi-turn agentic skills into one model.

\begin{figure*}[!t]
\centering
\includegraphics[width=\textwidth]{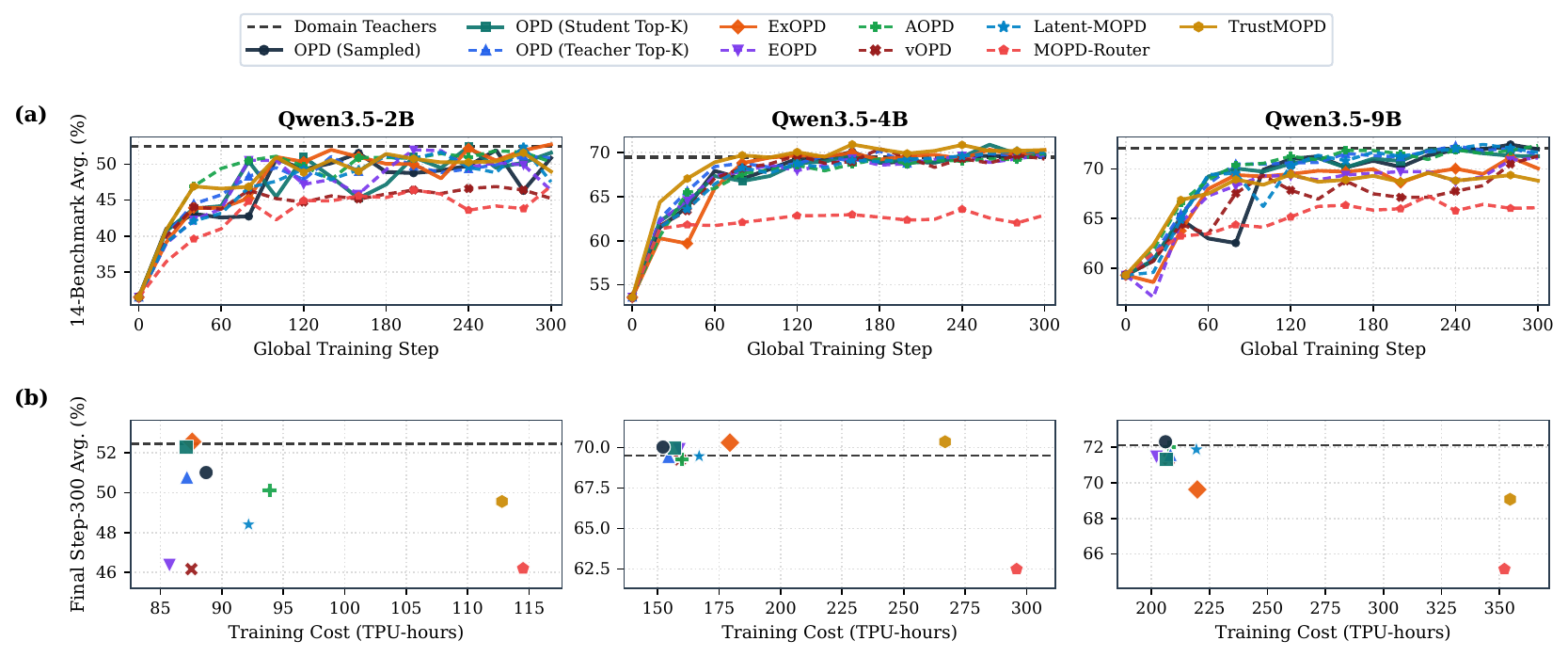}
\caption{Training trajectories and compute cost across Qwen3.5-2B, 4B, and 9B. \textbf{(a)} Evolution of the 14-benchmark equal-weight average across all 15 checkpoints, where step 0 marks the pretrained backbone and dashed horizontal lines mark the specialist teacher composite. \textbf{(b)} Final step-300 accuracy versus measured training cost in TPU-hours, with dashed lines marking the specialist teacher composite.}
\label{fig:convergence_cost}
\end{figure*}
\noindent \textbf{Standard OPD baselines leave limited headroom in final accuracy.}
Under an aligned training protocol, basic MOPD with standard OPD objectives already approaches the teacher composite reference.
Averaged equally across the three model sizes, OPD (Student Top-K) and OPD (Sampled) rank first and second overall at \PaperThreeScaleStudentTopK{}\% and \PaperThreeScaleSampled{}\%, finishing within 0.23 points of the \PaperThreeScaleTeacher{}\% teacher composite.
The same two baselines also lead under six-domain equal weighting at 61.59\% and 61.43\%, compared with 61.84\% for the specialist teachers.
Neither single-teacher OPD methods applied to MOPD nor methods designed specifically for MOPD surpass standard OPD in cross-scale performance.
Even at individual model sizes, margins over the strongest of the three standard OPD baselines remain minimal, reaching at most 0.28 points for ExOPD at 2B, 0.33 points for TrustMOPD at 4B, and zero at 9B where OPD (Sampled) leads overall.
Within the standard baselines themselves, OPD (Student Top-K) edges out OPD (Sampled) by only 0.07 points across scales while trailing it at both 4B and 9B, consistent with Kimi K3 reporting little aggregate gain from top-$K$ variants over sampled-token MOPD~\citep{kimiteam2026kimik3}.
Appendix~\ref{app:domain-equal} details these three-scale and six-domain equal-weight averages.

\noindent \textbf{Method rankings shift across model sizes.}
Mechanisms that appear advantageous at one model scale often regress at another.
ExOPD ranks first at 2B and second at 4B, yet falls to eighth at 9B with 69.62\%.
Similarly, TrustMOPD leads all methods at 4B with 70.36\% but drops to ninth at 9B with 69.07\%, whereas EOPD and vOPD remain competitive at 4B and 9B but trail OPD (Sampled) by 4.66 and 4.84 points at 2B.
Isolated wins at a single scale therefore do not establish a uniformly superior consolidation objective, and small differences in final averages fail to reflect the main practical trade-offs among methods.

\section{Convergence Speed, Stability, and Compute Cost}
\label{sec:convergence-cost}

Because many methods finish near the teacher composite reference, practical consolidation depends on convergence speed, multi-domain stability, and compute cost.
Table~\ref{tab:main_15ckpts} and Figure~\ref{fig:convergence_cost} track 14-benchmark trajectories across all \PaperCheckpointCount{} checkpoints alongside measured training TPU-hours.
Appendix~\ref{app:per-ckpt-tables} provides complete per-benchmark scores across all \PaperCheckpointCount{} checkpoints.

\noindent \textbf{Early convergence differs from final rankings.}
Methods with similar step-300 accuracy differ substantially in learning speed across Table~\ref{tab:main_15ckpts} and Figure~\ref{fig:convergence_cost}a.
AOPD achieves the highest three-scale trajectory AUC at \PaperAOPDThreeScaleAUC{}\% despite ranking fifth at step 300, outperforming OPD (Sampled) at step 60 by 6.82 points at 2B and 5.92 points at 9B.
Conversely, OPD (Teacher Top-K) ranks second in AUC at 62.36\%, whereas OPD (Sampled) ranks seventh at \PaperSampledThreeScaleAUC{}\% before rising to second at step 300.
Moreover, most competitive methods come within one point of their final accuracy by steps 120--160, underscoring step-efficiency differences that endpoint scores miss.
Appendix~\ref{app:traj-summary} provides complete AUC rankings and stage-wise comparisons.

\begin{figure*}[!t]
\centering
\includegraphics[width=0.98\textwidth]{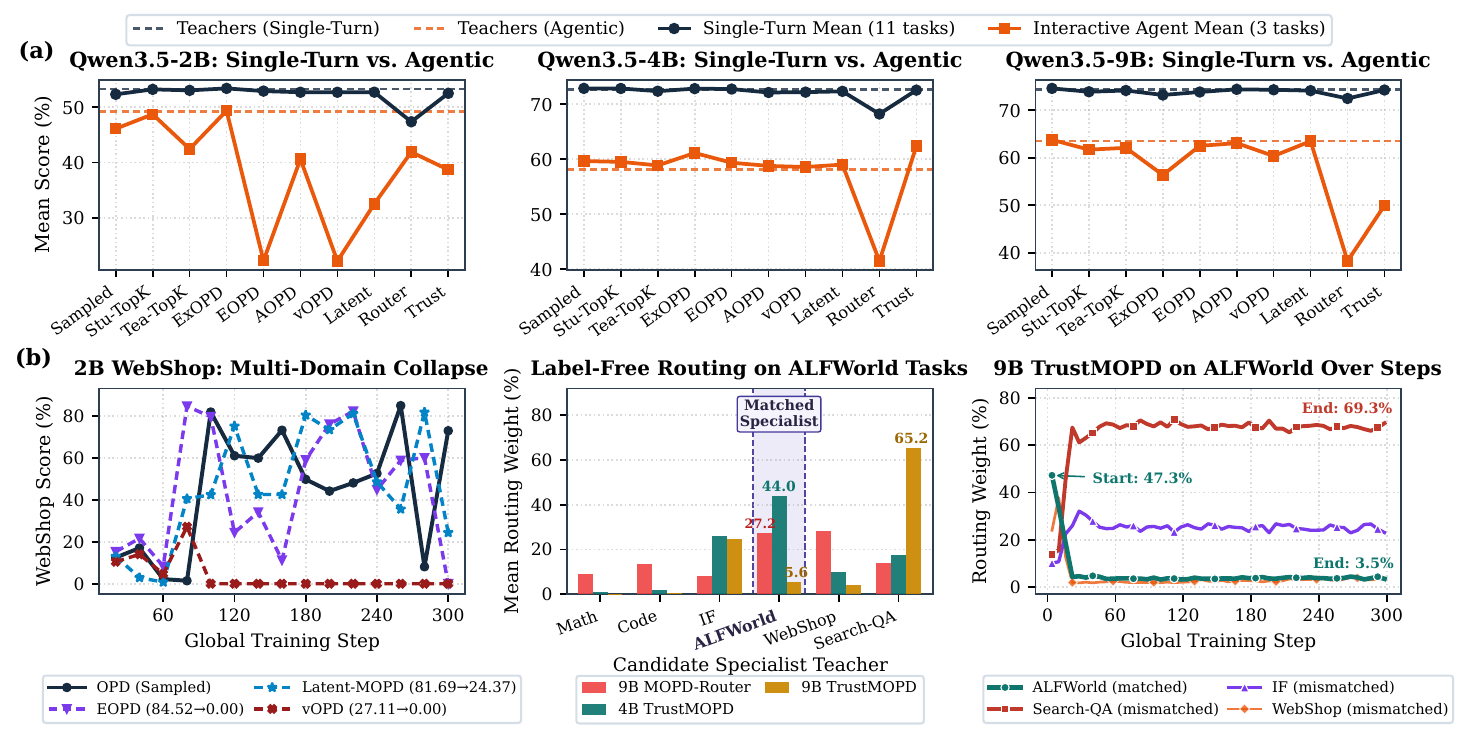}
\caption{Single-turn consistency versus multi-turn agentic divergence and failure diagnostics. \textbf{(a)} Step-300 mean scores across the 11 single-turn benchmarks and three multi-turn agentic benchmarks at 2B, 4B, and 9B, where dashed horizontal lines mark the corresponding specialist teacher references. \textbf{(b)} Representative agentic diagnostics showing 2B WebShop trajectory collapse on the left, run-average token-level teacher routing weights on ALFWorld in the middle, and step-wise routing drift for 9B TrustMOPD on ALFWorld on the right.}
\label{fig:domain_divergence}
\end{figure*}
\noindent \textbf{Multi-domain updates induce intermediate drops and late regression.}
Cyclic updates across six domains expose shared parameters to cross-domain interference.
At 2B in Table~\ref{tab:main_15ckpts}, Latent-MOPD leads all methods at step 280 with 52.38\% yet drops 4.87 points over the final 20 steps to 47.51\%, while EOPD declines 5.61 points from its step-200 peak to 46.37\%.
Strong final scores can likewise conceal mid-training drops, as 2B OPD (Sampled) dips from 51.94\% at step 260 to 46.32\% at step 280 before recovering, and 4B ExOPD briefly plunges to 0.71\% on ALFWorld at step 40 before rebounding.
Endpoint evaluation alone thus neither ensures stable training nor captures peak consolidation.
Detailed stability statistics and per-domain learning curves appear in Appendix~\ref{app:traj-summary} and Appendix~\ref{app:domain-curves}.

\noindent \textbf{Multi-teacher routing overhead outweighs accuracy gains.}
Our study totals \PaperTotalTPUHours{} recorded TPU-hours, spanning \PaperTrainTPUHours{} for training and \PaperEvalTPUHours{} for evaluation.
At matched step counts in Figure~\ref{fig:convergence_cost}b, methods querying only the matched teacher without reference scoring stay within $0.97\times$--$1.10\times$ of OPD (Sampled), which requires 88.7, 152.2, and 206.1 TPU-hours across scales, while reference scoring in ExOPD adds up to 18\% overhead.
In contrast, scoring all six teachers per token in MOPD-Router and TrustMOPD expands teacher forward passes from 5\%--12\% to 23\%--39\% of training time, raising total cost to $1.27\times$--$1.94\times$.
Under an equal training TPU-hour budget matched to OPD (Sampled), 4B and 9B routing runs complete only 140--160 steps, leaving all MOPD-Router runs and 2B and 9B TrustMOPD behind standard OPD despite competitive early gains on 4B TrustMOPD.
Appendix~\ref{app:train-compute}, Appendix~\ref{app:budget-compute}, and Appendix~\ref{app:eval-timing} detail training-stage compute, equal-budget comparisons, and evaluation timing.

\section{Single-Turn Consistency vs.\ Multi-Turn Agentic Divergence}
\label{sec:domain-divergence}

Decomposing step-300 accuracy into the 11 single-turn and three multi-turn agentic benchmarks in Table~\ref{tab:main_step300} and Figure~\ref{fig:domain_divergence} reveals why single-turn evaluations miss major consolidation failures.

\noindent \textbf{Near-identical accuracy across single-turn benchmarks.}
Across the 11 mathematics, coding, and instruction-following benchmarks, all methods except MOPD-Router achieve nearly indistinguishable accuracy at every scale in Figure~\ref{fig:domain_divergence}a.
Their three-scale single-turn means span only \PaperSTElevenSpread{} percentage points, from 66.40\% for Latent-MOPD to 66.66\% for OPD (Student Top-K) near the 66.79\% teacher reference.
Evaluations restricted to single-turn tasks would thus conclude that objective choice barely affects multi-teacher consolidation.

\noindent \textbf{Sharp divergence and failure modes on multi-turn agentic tasks.}
In contrast, three-scale averages across ALFWorld, WebShop, and Search-QA span \PaperAgentThreeSpread{} percentage points, from 40.55\% for MOPD-Router and 47.05\% for vOPD to 56.52\% for OPD (Sampled) and 56.65\% for OPD (Student Top-K).
Even among methods querying the matched specialist teacher, trajectory inspection exposes three failure modes.
First, cross-domain updates can trigger \emph{action-format collapse} on strict action syntax, as 2B EOPD and 2B vOPD omit required brackets in WebShop commands and drop to 0.00\% at step 300 despite 2B EOPD reaching 84.52\% at step 80 in Figure~\ref{fig:domain_divergence}b.
Second, teacher-only truncation leads to \emph{candidate-support mismatch}, with 2B OPD (Teacher Top-K) falling to 12.25\% on Search-QA, below the 13.74\% pretrained backbone, while OPD (Student Top-K) reaches 32.54\% by retaining corrective gradients on student-visited tokens.
This contrast helps reconcile why Nemotron 3 Ultra observes top-$K$ MOPD lagging sampled-token updates on agentic tasks~\citep{nvidia2026nemotron3ultra}, whereas DeepSeek-V4 and Solar Open 2 report reliable distributional matching when student support is preserved~\citep{deepseek2026v4,park2026solaropen2}.
Third, aggressive reward scaling triggers \emph{extrapolation drift} over long horizons, as ExOPD leads 4B ALFWorld at 76.43\% yet drops to 44.64\% at 9B, trailing OPD (Sampled) by 16.07 points.
Appendix~\ref{app:alfworld-sub}, Appendix~\ref{app:searchqa-sub}, Appendix~\ref{app:multi-criteria}, and Appendix~\ref{app:failure-diagnostics} provide sub-task breakdowns and detailed diagnostics for these agentic failure modes.

\noindent \textbf{Why label-free multi-teacher routing degrades on agentic tasks.}
Unlike the eight methods that query the domain-matched teacher, MOPD-Router and TrustMOPD infer token-level mixtures across all six teachers without domain labels in Figure~\ref{fig:domain_divergence}b.
MOPD-Router suffers from \emph{out-of-domain dilution}, as linear normalization over correlated cosine similarities of teacher log-probability shifts assigns only 16.6\%--27.2\% mean weight to the matched teacher on ALFWorld, degrading instruction-following and agentic accuracy across scales.
Meanwhile, 9B TrustMOPD exhibits \emph{offline-calibration drift}, retaining strong single-turn accuracy while falling to 26.25\% on ALFWorld, 8.93 points below the pretrained backbone.
Because teacher displacement scales are frozen on verbose initial rollouts, matched ALFWorld weight starts at 47.3\%, yet as 9B rollouts rapidly contract from 308.0 to 12.8 tokens per turn, live ALFWorld displacement drops sharply relative to its frozen scale and high-exponent normalization drives its weight down to 3.5\% while Search-QA absorbs 69.3\%.
Detailed calibration constants and token-level routing trajectories appear in Appendix~\ref{app:batch-precision} and Appendix~\ref{app:failure-diagnostics}.

\begin{wrapfigure}[19]{R}{0.50\textwidth}
\vspace{-10pt}
\centering
\includegraphics[width=\linewidth]{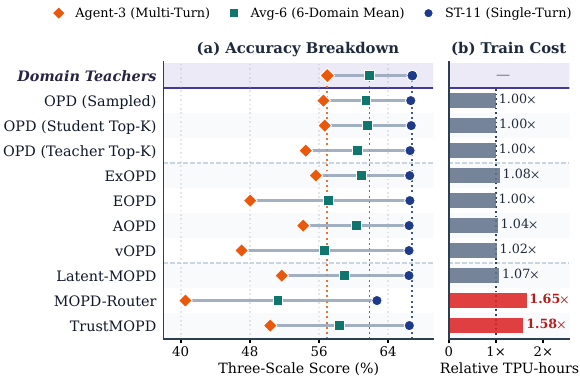}
\caption{Three-scale summary averaged equally across Qwen3.5-2B, 4B, and 9B. \textbf{(a)} Step-300 scores on the three-benchmark agentic mean \textbf{Agent-3}, six-domain equal-weight mean \textbf{Avg-6}, and 11-benchmark single-turn mean \textbf{ST-11}, with vertical dotted lines marking the specialist teacher references. \textbf{(b)} Mean per-scale training cost ratio relative to OPD (Sampled).}
\label{fig:cross_scale_summary}
\vspace{-8pt}
\end{wrapfigure}

\noindent \textbf{Cross-scale summary.}
To provide an aggregate view across all three model sizes, Figure~\ref{fig:cross_scale_summary} summarizes step-300 accuracy across task regimes alongside the six-domain equal-weight mean and relative training cost.
Detailed six-domain equal-weight breakdowns appear in Appendix~\ref{app:domain-equal}.

\section{Discussion}
\label{sec:discussion}

Rapid publication growth makes a shared, realistic basis for judging progress increasingly important.
Our survey shows that LLM OPD preprints appear at a high pace yet remain heavily concentrated in single-teacher settings, whereas practical post-training relies on MOPD to consolidate diverse capabilities.
Without direct comparison under multi-teacher consolidation, accumulating isolated gains does not clarify which ideas transfer in practice.

This gap is why we invested in a controlled MOPD study and unified testbed rather than proposing another distillation objective.
Training multi-domain teacher pools and tracking consolidation across scales are costly, often confining academic work to single-teacher tasks.
By releasing our specialist teachers, code, and evaluation suite, we aim to lower this barrier and expose both strengths and failure modes alongside basic MOPD.

Looking ahead, our findings suggest clearer priorities for future MOPD research.
Since basic MOPD already approaches the teacher composite reference on final averages, new methods should instead target faster convergence without heavy multi-teacher overhead, stability under cross-domain updates, and reliability on multi-turn agentic tasks.
Pairing algorithmic innovation with realistic multi-teacher evaluation will better support cumulative progress in LLM post-training.

\section{Conclusion}
\label{sec:conclusion}

We benchmark \PaperMethodCount{} representative methods for multi-teacher on-policy distillation across six domains, three model sizes, and \PaperBenchmarkCount{} evaluation benchmarks.
Basic MOPD with standard OPD objectives already approaches the teacher composite reference, with no more complex variant consistently outperforming it in final accuracy.
Meaningful differences instead lie in convergence speed, multi-domain stability, multi-teacher compute cost, and multi-turn agentic reliability.
Notably, methods achieve near-identical accuracy on single-turn benchmarks yet diverge sharply and can degrade severely on multi-turn agentic tasks.
We hope this study helps researchers select strong baselines and develop more reliable, cost-effective MOPD methods.

\section*{Limitations}

Our controlled study is bounded by academic computational resources, even after investing \PaperTotalTPUHours{} recorded TPU-hours across \PaperRunCount{} training runs and \PaperTotalCheckpointEvals{} checkpoint evaluations.
Whereas frontier industrial MOPD pipelines train models exceeding 100B parameters and serve multiple specialist teachers concurrently across disaggregated clusters with large mixed-domain batches, co-hosting on-policy rollout generation, student updates, and teacher scoring on 8 Google TPU v7x chips confines our experiments to 2B--9B models under a cyclic single-domain schedule.
Nevertheless, comparing all \PaperMethodCount{} methods at matched training steps under identical domain and task sequences strictly isolates objective-level differences, and our 2B--9B results already reproduce and reconcile key empirical trade-offs reported across 100B-scale industrial systems.
Extending our unified testbed to larger model scales and mixed-domain batching schedules remains a natural direction as compute permits.


\section*{Ethical Considerations}

This study evaluates existing on-policy distillation algorithms using publicly available pretrained language models, open-source training datasets, and established academic benchmarks.
All multi-turn agentic evaluations on ALFWorld, WebShop, and Wikipedia-based Search-QA run strictly inside sandboxed simulators or offline retrieval environments, involving no human subjects, personal data, or live external web interactions.
By reporting measured compute costs across \PaperTotalTPUHours{} TPU-hours and clarifying where basic MOPD with standard OPD objectives is sufficient compared with compute-intensive full-pool teacher routing, our study also helps reduce unnecessary computational expenditure in future post-training research.
We identify no novel ethical risks arising from this work.

\FloatBarrier
\bibliography{main}

\clearpage
\appendix
\raggedbottom
\renewcommand{\topfraction}{0.95}
\renewcommand{\bottomfraction}{0.90}
\renewcommand{\textfraction}{0.05}
\renewcommand{\floatpagefraction}{0.75}
\setcounter{topnumber}{6}
\setcounter{bottomnumber}{5}
\setcounter{totalnumber}{10}
\setcounter{figure}{0}
\setcounter{table}{0}
\setcounter{equation}{0}
\renewcommand{\thefigure}{S\arabic{figure}}
\renewcommand{\thetable}{S\arabic{table}}
\renewcommand{\theequation}{S\arabic{equation}}
\renewcommand{\theHfigure}{appendix.\arabic{figure}}
\renewcommand{\theHtable}{appendix.\arabic{table}}
\renewcommand{\theHequation}{appendix.\arabic{equation}}
\makeatletter
\@ifundefined{c@algorithm}{}{%
  \setcounter{algorithm}{0}%
  \renewcommand{\thealgorithm}{S\arabic{algorithm}}%
  \providecommand{\theHalgorithm}{}%
  \renewcommand{\theHalgorithm}{appendix.\arabic{algorithm}}%
}
\makeatother
\section*{Appendix Overview}

{\raggedright
\begin{itemize}
    \item \textbf{Appendix~\ref{app:methods-settings} Method Formulations and Experimental Settings}
    \begin{itemize}
        \item Appendix~\ref{app:method-formulations} Method Objectives and Algorithmic Specifications
        \item Appendix~\ref{app:exp-settings} Training and Evaluation Settings
        \item Appendix~\ref{app:batch-precision} Batch Statistics, Numerical Precision, and Calibration Constants
    \end{itemize}
    \item \textbf{Appendix~\ref{app:final-breakdowns} Additional Final Evaluation Breakdowns at Step 300}
    \begin{itemize}
        \item Appendix~\ref{app:domain-equal} Six-Domain Equal-Weight and Grouped Averages
        \item Appendix~\ref{app:alfworld-sub} ALFWorld Task-Category Breakdown
        \item Appendix~\ref{app:searchqa-sub} Search-QA Source-Dataset Breakdown
        \item Appendix~\ref{app:multi-criteria} WebShop, IFEval, and IFBench Multi-Criterion Results
    \end{itemize}
    \item \textbf{Appendix~\ref{app:compute} Computational Cost and Evaluation Timing Ledger}
    \begin{itemize}
        \item Appendix~\ref{app:train-compute} Stage-Level and Per-Domain Training Compute
        \item Appendix~\ref{app:budget-compute} Equal Training-Compute Budget Analysis
        \item Appendix~\ref{app:eval-timing} Evaluation Timing Ledger
    \end{itemize}
    \item \textbf{Appendix~\ref{app:dynamics} Training Dynamics, Failure Diagnostics, and Per-Checkpoint Results}
    \begin{itemize}
        \item Appendix~\ref{app:traj-summary} Trajectory AUC, Early Consolidation, and Late Regressions
        \item Appendix~\ref{app:domain-curves} Per-Domain 15-Checkpoint Learning Trajectories
        \item Appendix~\ref{app:failure-diagnostics} Agentic Failure Cases and Multi-Teacher Routing Diagnostics
        \item Appendix~\ref{app:per-ckpt-tables} Complete Per-Checkpoint Evaluation Tables from Step 20 to Step 300
    \end{itemize}
    \item \textbf{Appendix~\ref{app:prompts} Prompt Templates}
    \item \textbf{Appendix~\ref{app:literature-survey} Literature Survey}
    \begin{itemize}
        \item Appendix~\ref{app:survey-method} Search Strategy and Selection Criteria
        \item Appendix~\ref{app:survey-statistics} Publication Statistics
    \end{itemize}
\end{itemize}
\par}

\begin{table*}[!t]
\centering\scriptsize
\setlength{\tabcolsep}{3.2pt}
\begin{tabular*}{\textwidth}{@{\extracolsep{\fill}}lll>{\raggedright\arraybackslash}p{0.18\textwidth}>{\raggedright\arraybackslash}p{0.36\textwidth}@{}}
\toprule
\textbf{Family} & \textbf{Method} & \textbf{Algorithm} & \textbf{Primary Source} & \textbf{Core Distillation Mechanism} \\
\midrule
Standard OPD & OPD (Sampled) & Alg.~\ref{alg:m1_sampled} & \citet{gu2024minillm,ma2026mopd} & Sampled-token reverse-KL policy gradient against the active domain specialist \\
Standard OPD & OPD (Student Top-K) & Alg.~\ref{alg:m2_stutopk} & \citet{li2026rethinkingopd} & Doubly renormalized local reverse KL over rollout-student top-$K$ candidates \\
Standard OPD & OPD (Teacher Top-K) & Alg.~\ref{alg:m3_teatopk} & \citet{fu2026lsm} & Doubly renormalized local reverse KL over specialist top-$K$ candidates \\
\midrule
Single-Teacher OPD & ExOPD & Alg.~\ref{alg:m5_exopd} & \citet{yang2026gopd} & Reward-extrapolated policy gradient amplifying specialist shift over pretrained base $\pi_{\mathrm{ref}}$ \\
Single-Teacher OPD & EOPD & Alg.~\ref{alg:m6_eopd} & \citet{jin2026eopd} & Sampled policy gradient plus entropy-gated specialist top-$K$ forward KL \\
Single-Teacher OPD & AOPD & Alg.~\ref{alg:m7_aopd} & \citet{jia2026aopd} & Advantage-sign switching between positive-advantage PG and teacher top-$K$ imitation \\
Single-Teacher OPD & vOPD & Alg.~\ref{alg:m8_vopd} & \citet{oh2026vopd} & Sampled policy gradient with detached local negative-RKL control-variate baseline \\
\midrule
Dedicated MOPD & Latent-MOPD & Alg.~\ref{alg:m9_latent} & \citet{fang2026latentmopd} & Normalized hidden-state MSE crossfading into batch-standardized top-$K$ token distillation \\
Dedicated MOPD & MOPD-Router & Alg.~\ref{alg:m10_router} & \citet{xu2026mopdrouter} & Label-free parameter-free cosine routing across all specialist teachers \\
Dedicated MOPD & TrustMOPD & Alg.~\ref{alg:m11_trust} & \citet{sun2026trustmopd} & Label-free offline-calibrated displacement-power geometric mixture across all teachers \\
\bottomrule
\end{tabular*}
\caption{Overview of the 10 evaluated methods across standard OPD baselines, single-teacher OPD methods applied to MOPD, and dedicated MOPD methods, listing their formal specifications in Algorithms~\ref{alg:m1_sampled}--\ref{alg:m11_trust}, primary sources, and core distillation mechanisms.}
\label{tab:app_protocol_adaptations}
\end{table*}

\section{Method Formulations and Experimental Settings}
\label{app:methods-settings}

\subsection{Method Objectives and Algorithmic Specifications}
\label{app:method-formulations}

Algorithms~\ref{alg:mopd_shared}--\ref{alg:m11_trust} formalize the shared multi-domain MOPD training loop and the 10 evaluated objectives summarized in Table~\ref{tab:app_protocol_adaptations}.
Concrete hyperparameter instantiations appear in Tables~\ref{tab:app_common_settings}--\ref{tab:app_method_hparams}.
\begin{algorithm}[!t]
\caption{Shared multi-domain MOPD training procedure}
\label{alg:mopd_shared}
\small
\begin{algorithmic}[1]
\Require $\pi_{\mathrm{ref}}$, $\{q_d\}_{d=1}^{D}$, $\{\mathcal{P}_d\}_{d=1}^{D}$, $\mathcal{M}$; $S$, $B$, $K$, $\tau_{\mathrm{gen}}$, $\eta$, $c_{\mathrm{grad}}$, $N_{\mathrm{cal}}$
\Ensure $\pi_\theta$
\State $\theta \gets \theta_{\mathrm{ref}}; \quad u_d \gets 0 \;\; (1 \le d \le D)$
\If{$\mathcal{M} = \mathrm{TrustMOPD}$}
  \State $\mathcal{X}_n^{\mathrm{cal}} \gets \{x_{n,b} \sim \mathcal{P}_{((n-1)\bmod D)+1}\}_{b=1}^{B} \;\; (n \le N_{\mathrm{cal}})$
  \State $\mathcal{T}_{\mathrm{cal}} \gets \{\tau_{n,b} \sim \pi_{\theta_{\mathrm{ref}}}(\cdot \mid x_{n,b}; \tau_{\mathrm{gen}})\}_{n=1,b=1}^{N_{\mathrm{cal}},B}$
  \State $(\mathcal{C}_{\mathrm{cal}}, M_{\mathrm{cal}}) \gets \operatorname{TurnMask}(\mathcal{T}_{\mathrm{cal}})$
  \State $\mu_i \gets \big\langle \|d_{i,t}\|_2 \big\rangle_{M_{\mathrm{cal}}} \;\; (1 \le i \le D)$
\EndIf
\For{$s = 1, \dots, S$}
  \State $d_s \gets ((s - 1) \bmod D) + 1; \quad p_{\mathrm{old}} \gets \pi_\theta$
  \State $\mathcal{X}_s \gets \{x_b \sim \mathcal{P}_{d_s}\}_{b=1}^{B}$
  \State $\mathcal{T}_s \gets \{\tau_b \sim p_{\mathrm{old}}(\cdot \mid x_b; \tau_{\mathrm{gen}})\}_{b=1}^{B}$
  \State $(\mathcal{C}_s, M_s) \gets \operatorname{TurnMask}(\mathcal{T}_s)$
  \State $\mathcal{L}_{\mathcal{M}}(\theta) \gets \operatorname{MethodLoss}_{\mathcal{M}}(\theta;\, \mathcal{C}_s, M_s, d_s)$
  \State $g_s \gets \nabla_\theta \mathcal{L}_{\mathcal{M}}(\theta); \quad \tilde{g}_s \gets \min\!\left(1,\, \frac{c_{\mathrm{grad}}}{\|g_s\|_2}\right) g_s$
  \State $\theta \gets \operatorname{AdamW}(\theta, \tilde{g}_s; \eta); \quad u_{d_s} \gets u_{d_s} + 1$
\EndFor
\State \Return $\pi_\theta$
\end{algorithmic}
\end{algorithm}

\paragraph{Shared training loop and notation in Algorithm~\ref{alg:mopd_shared}.}
Let $\pi_{\mathrm{ref}}$ with parameters $\theta_{\mathrm{ref}}$ denote the frozen pretrained backbone over vocabulary $\mathcal{V}$, and let $D$ denote the number of capability domains with task distributions $\{\mathcal{P}_d\}_{d=1}^{D}$ and frozen specialist teachers $\{q_d\}_{d=1}^{D}$.
Given objective $\mathcal{M}$, total steps $S$, batch size $B$, candidate support size $K$, rollout temperature $\tau_{\mathrm{gen}}$, learning rate $\eta$, gradient-clipping threshold $c_{\mathrm{grad}}$, and calibration batch count $N_{\mathrm{cal}}$, the student $\pi_\theta$ initializes $\theta \gets \theta_{\mathrm{ref}}$ and per-domain update counters $u_d \gets 0$.
When $\mathcal{M} = \mathrm{TrustMOPD}$, $N_{\mathrm{cal}}$ pre-training batches $\mathcal{X}_n^{\mathrm{cal}} = \{x_{n,b}\}$ are sampled from $\pi_{\theta_{\mathrm{ref}}}$ into trajectories $\mathcal{T}_{\mathrm{cal}} = \{\tau_{n,b}\}$ and expanded via $\operatorname{TurnMask}$ into causal prefixes $\mathcal{C}_{\mathrm{cal}}$ and valid-token index set $M_{\mathrm{cal}}$.
This offline pass freezes per-teacher displacement scales $\mu_i$ as the token mean of $\|d_{i,t}\|_2$ defined in Algorithm~\ref{alg:m11_trust}.
At each training step $s \in \{1,\dots,S\}$, active domain $d_s$ is selected, $p_{\mathrm{old}} \gets \pi_\theta$ records the rollout policy, and $B$ tasks $\mathcal{X}_s = \{x_b\}$ generate on-policy trajectories $\mathcal{T}_s = \{\tau_b\}$.
The operator $(\mathcal{C}_s, M_s) \gets \operatorname{TurnMask}(\mathcal{T}_s)$ extracts causal prefixes $c_t = (x, y_{<t})$ paired with valid response tokens $y_t$ for $t \in M_s$, masking prompts, padding, and environment observations while retaining generated end-of-sequence tokens.
Evaluating $\operatorname{MethodLoss}_{\mathcal{M}}(\theta;\, \mathcal{C}_s, M_s, d_s)$ at $d = d_s$ yields the batch loss $\mathcal{L}_{\mathcal{M}}(\theta)$, after which the loop $\ell_2$-clips the gradient $g_s$ at $c_{\mathrm{grad}}$ into $\tilde{g}_s$, applies one full-batch $\operatorname{AdamW}$ update, and increments $u_{d_s}$.

\paragraph{Shared operators.}
All token distributions $p_\theta(\cdot \mid c_t)$, $p_{\mathrm{old}}(\cdot \mid c_t)$, $q_i(\cdot \mid c_t)$, and $\pi_{\mathrm{ref}}(\cdot \mid c_t)$ are normalized over $\mathcal{V}$.
We write $\mathrm{sg}[\cdot]$ for the stop-gradient operator, $\mathbb{I}[\cdot] \in \{0,1\}$ for the indicator function, $\operatorname{TopK}_K(\pi(\cdot \mid c_t)) \subset \mathcal{V}$ for the $K$ highest-probability tokens under $\pi(\cdot \mid c_t)$, $\operatorname{clip}(u, a, b) = \min(\max(u, a), b)$, and $\rho_t(\theta) = p_\theta(y_t \mid c_t)/p_{\mathrm{old}}(y_t \mid c_t)$ for the sampled-token importance ratio.
Given clipping margin $\epsilon_{\mathrm{clip}} > 0$ and any support $S_t \subset \mathcal{V}$ of size $|S_t| = K$, we define the masked token mean, locally renormalized distributions, and clipped policy-gradient surrogate as
{\small
\begin{equation}\label{eq:shared_ops}
\begin{aligned}
\langle z_t \rangle_{M_s} &= \frac{1}{|M_s|}\sum_{t \in M_s} z_t, \\
\bar{\pi}(v \,|\, S_t) &= \frac{\pi(v \mid c_t)}{\sum_{u \in S_t} \pi(u \mid c_t)}, \quad \pi \in \{p_\theta, p_{\mathrm{old}}, q_d\}, \\
\ell_{\mathrm{PG}}(\theta;\, A_t) &= -\min\!\Big(\rho_t(\theta)\,\mathrm{sg}[A_t], \\[-2pt]
&\qquad \operatorname{clip}\!\big(\rho_t(\theta), 1-\epsilon_{\mathrm{clip}}, 1+\epsilon_{\mathrm{clip}}\big)\mathrm{sg}[A_t]\Big).
\end{aligned}
\end{equation}}%
Under one full-batch update per step where $\rho_t(\theta_{\mathrm{old}}) = 1$, this surrogate satisfies $\nabla_\theta \ell_{\mathrm{PG}}(\theta; A_t) = -\mathrm{sg}[A_t]\nabla_\theta \log p_\theta(y_t \mid c_t)$.
Each method computes token losses $\ell_t(\theta)$ and returns $\langle \ell_t(\theta) \rangle_{M_s}$.

\paragraph{Standard OPD baselines in Algorithms~\ref{alg:m1_sampled}--\ref{alg:m3_teatopk}.}
Each standard baseline instantiates basic MOPD with standard OPD objectives~\citep{ma2026mopd} by querying only the active domain teacher $q_d$.
OPD (Sampled)~\citep{gu2024minillm,ma2026mopd} applies $\ell_{\mathrm{PG}}$ to the sampled-token log-ratio advantage $A_t^{\mathrm{samp}}$, whereas OPD (Student Top-K)~\citep{li2026rethinkingopd} and OPD (Teacher Top-K)~\citep{fu2026lsm} minimize doubly renormalized local reverse KL over rollout-student support $S_t^{\mathrm{stu}}$ or specialist support $S_t^{\mathrm{tea}}$.
\begin{algorithm}[!htbp]
\caption{OPD (Sampled): sampled-token reverse-KL PG}
\label{alg:m1_sampled}
\small
\begin{algorithmic}[1]
\Require $\mathcal{C}_s$, $M_s$, $d$; $p_\theta$, $p_{\mathrm{old}}$, $q_d$; $\epsilon_{\mathrm{clip}}$
\State $A_t^{\mathrm{samp}} \gets \log \frac{q_d(y_t \mid c_t)}{p_{\mathrm{old}}(y_t \mid c_t)} \;\; (t \in M_s)$
\State $\ell_t(\theta) \gets \ell_{\mathrm{PG}}(\theta;\, A_t^{\mathrm{samp}}) \;\; (t \in M_s)$
\State \Return $\langle \ell_t(\theta) \rangle_{M_s}$
\end{algorithmic}
\end{algorithm}

\begin{algorithm}[!htbp]
\caption{OPD (Student Top-K): student-support local RKL}
\label{alg:m2_stutopk}
\small
\begin{algorithmic}[1]
\Require $\mathcal{C}_s$, $M_s$, $d$; $p_\theta$, $p_{\mathrm{old}}$, $q_d$; $K$
\State $S_t^{\mathrm{stu}} \gets \operatorname{TopK}_K\!\big(p_{\mathrm{old}}(\cdot \mid c_t)\big) \;\; (t \in M_s)$
\State $\ell_t(\theta) \gets \sum_{v \in S_t^{\mathrm{stu}}}\! \bar{p}_\theta(v \,|\, S_t^{\mathrm{stu}}) \log \frac{\bar{p}_\theta(v \,|\, S_t^{\mathrm{stu}})}{\mathrm{sg}[\bar{q}_d(v \,|\, S_t^{\mathrm{stu}})]}$
\State \Return $\langle \ell_t(\theta) \rangle_{M_s}$
\end{algorithmic}
\end{algorithm}

\begin{algorithm}[!htbp]
\caption{OPD (Teacher Top-K): teacher-support local RKL}
\label{alg:m3_teatopk}
\small
\begin{algorithmic}[1]
\Require $\mathcal{C}_s$, $M_s$, $d$; $p_\theta$, $q_d$; $K$
\State $S_t^{\mathrm{tea}} \gets \operatorname{TopK}_K\!\big(q_d(\cdot \mid c_t)\big) \;\; (t \in M_s)$
\State $\ell_t(\theta) \gets \sum_{v \in S_t^{\mathrm{tea}}}\! \bar{p}_\theta(v \,|\, S_t^{\mathrm{tea}}) \log \frac{\bar{p}_\theta(v \,|\, S_t^{\mathrm{tea}})}{\mathrm{sg}[\bar{q}_d(v \,|\, S_t^{\mathrm{tea}})]}$
\State \Return $\langle \ell_t(\theta) \rangle_{M_s}$
\end{algorithmic}
\end{algorithm}

\paragraph{Single-teacher OPD methods applied to MOPD in Algorithms~\ref{alg:m5_exopd}--\ref{alg:m8_vopd}.}
These four methods route domain rollouts to the active specialist teacher $q_d$ under recent single-teacher OPD losses.
ExOPD~\citep{yang2026gopd} forms the extrapolated advantage $A_t^{\mathrm{Ex}}$ under scaling factor $\lambda_{\mathrm{Ex}} > 1$ by subtracting the rollout-student reference log-ratio $\Delta_{p,t}$ from the scaled teacher reference log-ratio $\lambda_{\mathrm{Ex}}\Delta_{q,t}$ relative to $\pi_{\mathrm{ref}}$.
EOPD~\citep{jin2026eopd} augments sampled policy gradients with a $\beta$-weighted teacher-renormalized top-$K$ forward-KL loss $\ell_t^{\mathrm{FKL}}(\theta)$ on tokens whose full-vocabulary teacher entropy $\mathcal{H}_{q_d,t}$ exceeds $\tau > 0$.
AOPD~\citep{jia2026aopd} switches according to the sign of $A_t^{\mathrm{samp}}$ between $\ell_{\mathrm{PG}}$ on positive-advantage tokens and $\beta$-weighted unrenormalized raw-mass teacher top-$K$ imitation $\ell_t^{\mathrm{imit}}(\theta)$ on non-positive tokens.
Finally, vOPD~\citep{oh2026vopd} subtracts a detached local negative-RKL control-variate baseline $b_t$ computed over $S_t^{\mathrm{stu}}$.
\begin{algorithm}[!htbp]
\caption{ExOPD: extrapolated reference-anchored PG}
\label{alg:m5_exopd}
\small
\begin{algorithmic}[1]
\Require $\mathcal{C}_s$, $M_s$, $d$; $p_\theta$, $p_{\mathrm{old}}$, $q_d$, $\pi_{\mathrm{ref}}$; $\lambda_{\mathrm{Ex}} > 1$, $\epsilon_{\mathrm{clip}}$
\State $\Delta_{q,t} \gets \log \frac{q_d(y_t \mid c_t)}{\pi_{\mathrm{ref}}(y_t \mid c_t)} \;\; (t \in M_s)$
\State $\Delta_{p,t} \gets \log \frac{p_{\mathrm{old}}(y_t \mid c_t)}{\pi_{\mathrm{ref}}(y_t \mid c_t)} \;\; (t \in M_s)$
\State $A_t^{\mathrm{Ex}} \gets \lambda_{\mathrm{Ex}}\Delta_{q,t} - \Delta_{p,t}; \quad \ell_t(\theta) \gets \ell_{\mathrm{PG}}(\theta;\, A_t^{\mathrm{Ex}})$
\State \Return $\langle \ell_t(\theta) \rangle_{M_s}$
\end{algorithmic}
\end{algorithm}

\begin{algorithm}[!htbp]
\caption{EOPD: entropy-gated hybrid PG and forward KL}
\label{alg:m6_eopd}
\small
\begin{algorithmic}[1]
\Require $\mathcal{C}_s$, $M_s$, $d$; $p_\theta$, $p_{\mathrm{old}}$, $q_d$; $K$, $\beta$, $\tau$, $\epsilon_{\mathrm{clip}}$
\State $A_t^{\mathrm{samp}} \gets \log \frac{q_d(y_t \mid c_t)}{p_{\mathrm{old}}(y_t \mid c_t)} \;\; (t \in M_s)$
\State $\mathcal{H}_{q_d,t} \gets -\sum_{v \in \mathcal{V}} q_d(v \mid c_t)\log q_d(v \mid c_t) \;\; (t \in M_s)$
\State $S_t^{\mathrm{tea}} \gets \operatorname{TopK}_K\!\big(q_d(\cdot \mid c_t)\big) \;\; (t \in M_s)$
\State $\ell_t^{\mathrm{FKL}}(\theta) \gets \sum_{v \in S_t^{\mathrm{tea}}}\! \mathrm{sg}[\bar{q}_d(v \,|\, S_t^{\mathrm{tea}})] \log \frac{\mathrm{sg}[\bar{q}_d(v \,|\, S_t^{\mathrm{tea}})]}{p_\theta(v \mid c_t)}$
\State $\ell_t(\theta) \gets \ell_{\mathrm{PG}}(\theta;\, A_t^{\mathrm{samp}}) + \beta\,\mathbb{I}[\mathcal{H}_{q_d,t} > \tau]\,\ell_t^{\mathrm{FKL}}(\theta)$
\State \Return $\langle \ell_t(\theta) \rangle_{M_s}$
\end{algorithmic}
\end{algorithm}

\begin{algorithm}[!htbp]
\caption{AOPD: advantage-sign asymmetric distillation}
\label{alg:m7_aopd}
\small
\begin{algorithmic}[1]
\Require $\mathcal{C}_s$, $M_s$, $d$; $p_\theta$, $p_{\mathrm{old}}$, $q_d$; $K$, $\beta$, $\epsilon_{\mathrm{clip}}$
\State $A_t^{\mathrm{samp}} \gets \log \frac{q_d(y_t \mid c_t)}{p_{\mathrm{old}}(y_t \mid c_t)} \;\; (t \in M_s)$
\State $S_t^{\mathrm{tea}} \gets \operatorname{TopK}_K\!\big(q_d(\cdot \mid c_t)\big) \;\; (t \in M_s)$
\State $\ell_t^{\mathrm{imit}}(\theta) \gets \sum_{v \in S_t^{\mathrm{tea}}}\! \mathrm{sg}[q_d(v \mid c_t)] \log \frac{\mathrm{sg}[q_d(v \mid c_t)]}{p_\theta(v \mid c_t)}$
\State $\ell_t(\theta) \gets \begin{cases} \ell_{\mathrm{PG}}(\theta;\, A_t^{\mathrm{samp}}), & A_t^{\mathrm{samp}} > 0, \\ \beta\,\ell_t^{\mathrm{imit}}(\theta), & A_t^{\mathrm{samp}} \le 0 \end{cases}$
\State \Return $\langle \ell_t(\theta) \rangle_{M_s}$
\end{algorithmic}
\end{algorithm}

\begin{algorithm}[!htbp]
\caption{vOPD: local negative-RKL control-variate PG}
\label{alg:m8_vopd}
\small
\begin{algorithmic}[1]
\Require $\mathcal{C}_s$, $M_s$, $d$; $p_\theta$, $p_{\mathrm{old}}$, $q_d$; $K$, $\epsilon_{\mathrm{clip}}$
\State $A_t^{\mathrm{samp}} \gets \log \frac{q_d(y_t \mid c_t)}{p_{\mathrm{old}}(y_t \mid c_t)} \;\; (t \in M_s)$
\State $S_t^{\mathrm{stu}} \gets \operatorname{TopK}_K\!\big(p_{\mathrm{old}}(\cdot \mid c_t)\big) \;\; (t \in M_s)$
\State $b_t \gets -\sum_{v \in S_t^{\mathrm{stu}}}\! \bar{p}_{\mathrm{old}}(v \,|\, S_t^{\mathrm{stu}}) \log \frac{\bar{p}_{\mathrm{old}}(v \,|\, S_t^{\mathrm{stu}})}{\bar{q}_d(v \,|\, S_t^{\mathrm{stu}})}$
\State $\ell_t(\theta) \gets \ell_{\mathrm{PG}}\!\big(\theta;\, A_t^{\mathrm{samp}} - \mathrm{sg}[b_t]\big) \;\; (t \in M_s)$
\State \Return $\langle \ell_t(\theta) \rangle_{M_s}$
\end{algorithmic}
\end{algorithm}

\begin{algorithm}[!htbp]
\caption{Latent-MOPD: hidden-to-token crossfade distillation}
\label{alg:m9_latent}
\small
\begin{algorithmic}[1]
\Require $\mathcal{C}_s$, $M_s$, $d$, $u_d$; $p_\theta$, $p_{\mathrm{old}}$, $q_d$; $K$, $d_{\mathrm{hid}}$, $\mathcal{J}$, $c_{\mathrm{rep}}$, $U_{\mathrm{cf}}$, $\epsilon_\sigma$
\State $\alpha \gets \min(1, u_d / U_{\mathrm{cf}}); \quad S_t^{\mathrm{stu}} \gets \operatorname{TopK}_K\!\big(p_{\mathrm{old}}(\cdot \mid c_t)\big)$
\State $r_{t,v} \gets \bar{p}_{\mathrm{old}}(v \,|\, S_t^{\mathrm{stu}})\log \frac{q_d(v \mid c_t)}{p_{\mathrm{old}}(v \mid c_t)} \;\; (v \in S_t^{\mathrm{stu}})$
\State $\sigma_B \gets \operatorname{SD}_{(t',v') \in M_s \times S_{t'}^{\mathrm{stu}}}(r_{t',v'})$
\State $\hat{h}_{\theta,t}^{(j)} \gets \frac{h_{\theta,t}^{(j)}}{\|h_{\theta,t}^{(j)}\|_2}; \quad \hat{h}_{q_d,t}^{(j)} \gets \frac{h_{q_d,t}^{(j)}}{\|h_{q_d,t}^{(j)}\|_2} \;\; (j \in \mathcal{J})$
\State $\ell_t^{\mathrm{tok}}(\theta) \gets -\sum_{v \in S_t^{\mathrm{stu}}} \mathrm{sg}\!\left[\frac{r_{t,v}}{\max(\sigma_B, \epsilon_\sigma)}\right] \log p_\theta(v \mid c_t)$
\State $\ell_t^{\mathrm{rep}}(\theta) \gets \frac{1}{|\mathcal{J}|\,d_{\mathrm{hid}}}\sum_{j \in \mathcal{J}} \big\|\hat{h}_{\theta,t}^{(j)} - \mathrm{sg}[\hat{h}_{q_d,t}^{(j)}]\big\|_2^2$
\State $\ell_t(\theta) \gets \alpha\,\ell_t^{\mathrm{tok}}(\theta) + c_{\mathrm{rep}}(1 - \alpha)\,\ell_t^{\mathrm{rep}}(\theta) \;\; (t \in M_s)$
\State \Return $\langle \ell_t(\theta) \rangle_{M_s}$
\end{algorithmic}
\end{algorithm}

\begin{algorithm}[!htbp]
\caption{MOPD-Router: label-free cosine-aligned routing}
\label{alg:m10_router}
\small
\begin{algorithmic}[1]
\Require $\mathcal{C}_s$, $M_s$; $p_\theta$, $p_{\mathrm{old}}$, $\{q_i\}_{i=1}^{D}$, $\pi_{\mathrm{ref}}$; $K$, $\epsilon_{\mathrm{align}}$, $\epsilon_{\mathrm{clip}}$
\State $S_t^{\mathrm{stu}} \gets \operatorname{TopK}_K\!\big(p_{\mathrm{old}}(\cdot \mid c_t)\big) \;\; (t \in M_s)$
\For{$i = 1, \dots, D$}
  \State $e_{i,t}(v) \gets \log \frac{q_i(v \mid c_t)}{\pi_{\mathrm{ref}}(v \mid c_t)} \;\; (v \in S_t^{\mathrm{stu}})$
  \State $g_{i,t}(v) \gets \log \frac{q_i(v \mid c_t)}{p_{\mathrm{old}}(v \mid c_t)} \;\; (v \in S_t^{\mathrm{stu}})$
  \State $\tilde{w}_{i,t} \gets \mathbb{I}\!\left[\langle e_{i,t}, g_{i,t} \rangle > \epsilon_{\mathrm{align}}\right] \frac{\langle e_{i,t}, g_{i,t} \rangle}{\|e_{i,t}\|_2\,\|g_{i,t}\|_2}$
\EndFor
\State $z_t \gets \sum_{j=1}^{D} \tilde{w}_{j,t}; \quad w_{i,t} \gets \mathbb{I}[z_t > 0]\,\frac{\tilde{w}_{i,t}}{z_t} \;\; (i \le D)$
\State $A_t^{\mathrm{route}} \gets \sum_{i=1}^{D} \mathrm{sg}[w_{i,t}] \log \frac{q_i(y_t \mid c_t)}{p_{\mathrm{old}}(y_t \mid c_t)}$
\State $\ell_t(\theta) \gets \ell_{\mathrm{PG}}(\theta;\, A_t^{\mathrm{route}}) \;\; (t \in M_s)$
\State \Return $\langle \ell_t(\theta) \rangle_{M_s}$
\end{algorithmic}
\end{algorithm}

\begin{algorithm}[!htbp]
\caption{TrustMOPD: label-free calibrated mixture RKL}
\label{alg:m11_trust}
\small
\begin{algorithmic}[1]
\Require $\mathcal{C}_s$, $M_s$; $p_\theta$, $p_{\mathrm{old}}$, $\{q_i\}_{i=1}^{D}$, $\pi_{\mathrm{ref}}$, $\{\mu_i\}_{i=1}^{D}$; $K$, $\gamma$
\State $S_t^{\mathrm{stu}} \gets \operatorname{TopK}_K\!\big(p_{\mathrm{old}}(\cdot \mid c_t)\big) \;\; (t \in M_s)$
\For{$i = 1, \dots, D$}
  \State $\delta_{i,t}(v) \gets \log \frac{q_i(v \mid c_t)}{\pi_{\mathrm{ref}}(v \mid c_t)} \;\; (v \in S_t^{\mathrm{stu}})$
  \State $d_{i,t}(v) \gets \delta_{i,t}(v) - \frac{1}{K}\sum_{u \in S_t^{\mathrm{stu}}} \delta_{i,t}(u) \;\; (v \in S_t^{\mathrm{stu}})$
  \State $\rho_{i,t} \gets \|d_{i,t}\|_2$
\EndFor
\State $w_{i,t} \gets \frac{(\rho_{i,t}/\mu_i)^\gamma}{\sum_{j=1}^{D}(\rho_{j,t}/\mu_j)^\gamma} \;\; (1 \le i \le D)$
\State $m_t(v) \gets \sum_{i=1}^{D} w_{i,t}\log q_i(v \mid c_t) \;\; (v \in S_t^{\mathrm{stu}})$
\State $\bar{q}_{\mathrm{mix}}(v \,|\, S_t^{\mathrm{stu}}) \gets \frac{\exp(m_t(v))}{\sum_{u \in S_t^{\mathrm{stu}}} \exp(m_t(u))} \;\; (v \in S_t^{\mathrm{stu}})$
\State $\ell_t(\theta) \gets \sum_{v \in S_t^{\mathrm{stu}}}\! \bar{p}_\theta(v \,|\, S_t^{\mathrm{stu}}) \log \frac{\bar{p}_\theta(v \,|\, S_t^{\mathrm{stu}})}{\mathrm{sg}[\bar{q}_{\mathrm{mix}}(v \,|\, S_t^{\mathrm{stu}})]}$
\State \Return $\langle \ell_t(\theta) \rangle_{M_s}$
\end{algorithmic}
\end{algorithm}

\paragraph{Dedicated MOPD methods in Algorithms~\ref{alg:m9_latent}--\ref{alg:m11_trust}.}
Latent-MOPD~\citep{fang2026latentmopd} uses active domain $d$ and update counter $u_d$ to linearly crossfade schedule weight $\alpha \in [0,1]$ over window $U_{\mathrm{cf}} > 0$ from representation alignment $\ell_t^{\mathrm{rep}}(\theta)$ to token distillation $\ell_t^{\mathrm{tok}}(\theta)$.
The representation term averages the dimension-normalized MSE across layer set $\mathcal{J}$ between $\ell_2$-normalized student and specialist hidden states $\hat{h}_{\theta,t}^{(j)}, \hat{h}_{q_d,t}^{(j)} \in \mathbb{R}^{d_{\mathrm{hid}}}$ and scales it by $c_{\mathrm{rep}} > 0$, whereas the token term divides uncentered probability-weighted candidate rewards $r_{t,v}$ on $S_t^{\mathrm{stu}}$ by their global-batch standard deviation $\sigma_B$ floored at $\epsilon_\sigma > 0$.
In contrast, MOPD-Router~\citep{xu2026mopdrouter} and TrustMOPD~\citep{sun2026trustmopd} operate without domain index $d$, querying all $D$ teachers $\{q_i\}_{i=1}^{D}$ and $\pi_{\mathrm{ref}}$ at every valid token.
Using Euclidean inner product $\langle \cdot,\cdot \rangle$ and norm $\|\cdot\|_2$ on $\mathbb{R}^K$, MOPD-Router measures alignment between specialist reference shift $e_{i,t}$ and student-correction vector $g_{i,t}$, thresholding at $\epsilon_{\mathrm{align}} > 0$ to obtain cosine scores $\tilde{w}_{i,t}$, normalizer $z_t$, detached weights $w_{i,t}$, and routed advantage $A_t^{\mathrm{route}}$.
TrustMOPD centers specialist reference shifts $\delta_{i,t}$ on $S_t^{\mathrm{stu}}$ into $d_{i,t}$, raises calibrated displacement ratios $\rho_{i,t}/\mu_i$ to exponent $\gamma > 0$ to form weights $w_{i,t}$, and constructs the locally normalized geometric mixture $\bar{q}_{\mathrm{mix}}(\cdot \,|\, S_t^{\mathrm{stu}})$ from log-linear scores $m_t(v)$.

\subsection{Training and Evaluation Settings}
\label{app:exp-settings}

\begin{table*}[!t]
\centering\scriptsize
\setlength{\tabcolsep}{5pt}
\begin{tabular*}{\textwidth}{@{\extracolsep{\fill}}ll>{\raggedright\arraybackslash}p{0.56\textwidth}@{}}
\toprule
\textbf{Category} & \textbf{Parameter} & \textbf{Configuration} \\
\midrule
Optimization & Trainable parameters $\theta$ & Full-parameter training updating all weights from $\theta_{\mathrm{ref}}$ \\
 & Optimizer & AdamW with $\beta_1=0.9$, $\beta_2=0.999$, $\epsilon=10^{-8}$, and weight decay $0.0$ \\
 & Learning rate $\eta$ & $\eta = 1.0\times 10^{-6}$, constant schedule, no warmup \\
 & Global steps $S$ & $S = 300$ across $D = 6$ domains with $50$ updates each under a balanced schedule \\
 & Batch per step $B$ & $B = 32$ prompts or tasks from active domain with $1$ rollout per task \\
 & Updates per step & $1$ full-batch on-policy update with $\epsilon_{\mathrm{clip}} = 0.2$ \\
 & Loss reduction & Global mean over all valid response tokens $M_s$ \\
 & Gradient clipping $c_{\mathrm{grad}}$ & Global $\ell_2$ norm clipped at $c_{\mathrm{grad}} = 1.0$ \\
 & Regularization & No reference-KL penalty and no entropy bonus \\
 & Candidate support $K$ & $K = 32$ tokens \\
\midrule
Training Rollout & Sampling policy & Temperature $\tau_{\mathrm{gen}} = 1.0$, top-$p=1.0$, no top-$k$ truncation \\
 & Thinking mode & Disabled \\
 & Single-turn capacity & Prompt up to 98{,}304 tokens without truncation \\
 & Environment reward & Logged for diagnostics only and unused in losses \\
\midrule
Evaluation & Decoding & Sampling at $T=0.4$, top-$p=1.0$, thinking mode disabled \\
 & Output budget & 16{,}384 tokens for single-turn tasks and 512 tokens per turn for multi-turn agentic tasks \\
 & Final evaluation & At step 300 with 32 seeds on competition math and 4 seeds on the other 11 benchmarks \\
 & Trajectory evaluation & Every 20 steps across 15 checkpoints with 8 seeds on competition math and 1 seed elsewhere \\
\midrule
Precision \& Hardware & Master weights & FP32 master weights and AdamW states \\
 & Forward / backward & BF16 weights with FP32 accumulation and FP32 log-softmax \\
 & Hardware per run & 8 Google TPU v7x chips across 2 hosts with 4 chips each \\
\bottomrule
\end{tabular*}
\caption{Common training, evaluation, numerical-precision, and hardware settings shared identically across all 30 runs.}
\label{tab:app_common_settings}
\end{table*}

\begin{table*}[!t]
\centering\scriptsize
\setlength{\tabcolsep}{4pt}
\resizebox{\textwidth}{!}{%
\begin{tabular}{lcccccc}
\toprule
\textbf{Setting} & \textbf{Math} & \textbf{Code} & \textbf{Instruction Following} & \textbf{ALFWorld} & \textbf{WebShop} & \textbf{Search-QA} \\
\midrule
Training corpus & DAPO-Math-17k & AceCode-hard & IFBench multi-constraint & ALFWorld train & WebShop small & Search-R1 NQ+HotpotQA \\
Training pool size & 17{,}917 & 20{,}822 & 95{,}373 & 3{,}553 games & 6{,}410 goals & 169{,}615 questions \\
Updates in 300 steps & 50 & 50 & 50 & 50 & 50 & 50 \\
Prompts/tasks per step & 32 $\times$ 1 & 32 $\times$ 1 & 32 $\times$ 1 & 32 $\times$ 1 & 32 $\times$ 1 & 32 $\times$ 1 \\
Train output limit & 4{,}096 tokens & 16{,}384 tokens & 4{,}096 tokens & 512 / turn & 512 / turn & 512 / turn \\
Max interaction turns $H$ & 1 & 1 & 1 & 50 & 15 & 4 \\
Retained history turns & -- & -- & -- & 2 & 2 & 4 \\
Prompt limit per turn & 98{,}304 & 98{,}304 & 98{,}304 & 2{,}048 & 4{,}096 & 4{,}096 \\
External retrieval & -- & -- & -- & -- & -- & Top-3 Wikipedia via E5+FAISS \\
Evaluation benchmarks & \makecell{GSM8K, MATH500,\\AIME24/25, HMMT25} & \makecell{HumanEval+, MBPP+,\\LiveCodeBench v5, v6} & \makecell{IFEval,\\IFBench} & \makecell{140 seen\\validation games} & \makecell{128 fixed\\test goals} & \makecell{3{,}125 stratified\\QA items} \\
\bottomrule
\end{tabular}%
}
\caption{Domain-specific training pools, rollout horizons, and paired evaluation benchmarks across the six MOPD domains.}
\label{tab:app_domain_settings}
\end{table*}

\begin{table*}[!tp]
\centering\scriptsize
\setlength{\tabcolsep}{3pt}
\begin{tabular*}{\textwidth}{@{\extracolsep{\fill}}lllll>{\raggedright\arraybackslash}p{0.28\textwidth}@{}}
\toprule
\textbf{Method} & \textbf{Algorithm} & \textbf{Teachers Queried} & \textbf{Reference} & \textbf{Support} & \textbf{Method-Specific Hyperparameters} \\
\midrule
OPD (Sampled) & Alg.~\ref{alg:m1_sampled} & Active specialist $q_d$ (1) & None & Sampled $y_t$ & $\epsilon_{\mathrm{clip}} = 0.2$ \\
OPD (Student Top-K) & Alg.~\ref{alg:m2_stutopk} & Active specialist $q_d$ (1) & None & $S_t^{\mathrm{stu}}$ ($K=32$) & Doubly renormalized local reverse KL, $K = 32$ \\
OPD (Teacher Top-K) & Alg.~\ref{alg:m3_teatopk} & Active specialist $q_d$ (1) & None & $S_t^{\mathrm{tea}}$ ($K=32$) & Doubly renormalized local reverse KL, $K = 32$ \\
ExOPD & Alg.~\ref{alg:m5_exopd} & Active specialist $q_d$ (1) & Pretrained $\pi_{\mathrm{ref}}$ & Sampled $y_t$ & $\lambda_{\mathrm{Ex}} = 1.2$, $\epsilon_{\mathrm{clip}} = 0.2$ \\
EOPD & Alg.~\ref{alg:m6_eopd} & Active specialist $q_d$ (1) & None & $y_t$ + $S_t^{\mathrm{tea}}$ & $\beta = 1.0$, $\tau = 0.8$, $K = 32$, $\epsilon_{\mathrm{clip}} = 0.2$ \\
AOPD & Alg.~\ref{alg:m7_aopd} & Active specialist $q_d$ (1) & None & $y_t$ / $S_t^{\mathrm{tea}}$ & $\beta = 1.0$ (sum scaling), $K = 32$, $\epsilon_{\mathrm{clip}} = 0.2$ \\
vOPD & Alg.~\ref{alg:m8_vopd} & Active specialist $q_d$ (1) & None & $y_t$ + $S_t^{\mathrm{stu}}$ & Detached negative-RKL baseline $b_t$, $K = 32$, $\epsilon_{\mathrm{clip}} = 0.2$ \\
Latent-MOPD & Alg.~\ref{alg:m9_latent} & Active specialist $q_d$ (1) & None & $S_t^{\mathrm{stu}}$ + hidden & $\mathcal{J} = \{-3,-2,-1\}$, $c_{\mathrm{rep}} = 1.0$, $U_{\mathrm{cf}} = 10$, $\epsilon_\sigma = 10^{-6}$, $K = 32$ \\
MOPD-Router & Alg.~\ref{alg:m10_router} & Full pool $\{q_i\}_{i=1}^{D}$ (6) & Pretrained $\pi_{\mathrm{ref}}$ & $y_t$ + $S_t^{\mathrm{stu}}$ & $\epsilon_{\mathrm{align}} = 10^{-6}$, $K = 32$, $D = 6$, $\epsilon_{\mathrm{clip}} = 0.2$ \\
TrustMOPD & Alg.~\ref{alg:m11_trust} & Full pool $\{q_i\}_{i=1}^{D}$ (6) & Pretrained $\pi_{\mathrm{ref}}$ & $S_t^{\mathrm{stu}}$ ($K=32$) & $\gamma = 7.0$, $N_{\mathrm{cal}} = 8$ batches, $K = 32$, $D = 6$ \\
\bottomrule
\end{tabular*}
\caption{Summary of formal algorithms, teacher queries, reference-model usage, token supports, and hyperparameter instantiations across all 10 evaluated methods.}
\label{tab:app_method_hparams}
\end{table*}

\begin{table*}[!tp]
\centering\scriptsize
\setlength{\tabcolsep}{3.5pt}
\resizebox{\textwidth}{!}{%
\begin{tabular}{llrl>{\raggedright\arraybackslash}p{0.28\textwidth}l>{\raggedright\arraybackslash}p{0.15\textwidth}}
\toprule
\textbf{Domain} & \textbf{Benchmark} & \textbf{Items} & \textbf{Primary Metric} & \textbf{Reported Sub-Metrics / Breakdowns} & \textbf{Seeds (Trajectory / Final)} & \textbf{Grader} \\
\midrule
Math & GSM8K & 1{,}319 & Accuracy (\%) & -- & 1 / 4 & Math-Verify 0.9.0 \\
Math & MATH500 & 500 & Accuracy (\%) & -- & 1 / 4 & Math-Verify 0.9.0 \\
Math & AIME24 & 30 & Accuracy (\%) & -- & 8 / 32 & Math-Verify 0.9.0 \\
Math & AIME25 & 30 & Accuracy (\%) & -- & 8 / 32 & Math-Verify 0.9.0 \\
Math & HMMT25 & 30 & Accuracy (\%) & -- & 8 / 32 & Math-Verify 0.9.0 \\
\midrule
Code & HumanEval+ & 164 & pass@1 (plus, \%) & -- & 1 / 4 & EvalPlus 0.3.1 \\
Code & MBPP+ & 378 & pass@1 (plus, \%) & -- & 1 / 4 & EvalPlus 0.3.1 \\
Code & LiveCodeBench v5 & 880 & pass@1 (\%) & -- & 1 / 4 & Official LCB grader \\
Code & LiveCodeBench v6 & 1{,}055 & pass@1 (\%) & -- & 1 / 4 & Official LCB grader \\
\midrule
Instruction Following & IFEval & 541 & Prompt-strict (\%) & Instruction-strict; Prompt/Instruction-loose (Table~\ref{tab:app_webshop_if_criteria}) & 1 / 4 & IFBench verifier \\
Instruction Following & IFBench & 300 & Prompt-strict (\%) & Instruction-strict; Prompt/Instruction-loose (Table~\ref{tab:app_webshop_if_criteria}) & 1 / 4 & IFBench verifier \\
\midrule
Agentic Tasks & ALFWorld & 140 & Overall success (\%) & Pick, Look, Clean, Heat, Cool, Pick2 (Table~\ref{tab:app_alfworld_subsets}) & 1 / 4 & Environment outcome \\
Agentic Tasks & WebShop & 128 & Task score ($\times 100$) & Strict completion accuracy (\%) (Table~\ref{tab:app_webshop_if_criteria}) & 1 / 4 & Environment reward \\
Agentic Tasks & Search-QA & 3{,}125 & Exact match (\%) & NQ, TriviaQA, PopQA, HotpotQA, 2WikiMultiHopQA, MuSiQue, Bamboogle (Table~\ref{tab:app_searchqa_subsets}) & 1 / 4 & Normalized exact match \\
\bottomrule
\end{tabular}%
}
\caption{Inventory of the 14 fixed evaluation benchmarks spanning mathematics, code generation, verifiable instruction following, and multi-turn agentic tasks, listing evaluation set sizes, primary metrics, sub-metrics and breakdowns reported in Appendix~\ref{app:final-breakdowns}, seed counts for trajectory versus final step-300 evaluation, and automated verifiers.}
\label{tab:app_benchmarks_inventory}
\end{table*}

Tables~\ref{tab:app_common_settings}--\ref{tab:app_benchmarks_inventory} document our shared training hyperparameters, domain configurations, method-specific hyperparameters, and the 14 evaluation benchmarks.
To isolate objective-level differences under a fair comparison, we standardize all shared training and supervision factors across the 10 methods in Table~\ref{tab:app_common_settings}, including rollout decoding, single full-batch updates, global token-mean loss reduction, AdamW optimization, and a unified candidate support size $K=32$, while instantiating each method's core distillation mechanism with the method-specific hyperparameters listed in Table~\ref{tab:app_method_hparams}.
On single-turn benchmarks, generations truncated at the 16,384-token evaluation limit are graded directly without exclusion from denominators.
On ALFWorld and Search-QA, overall scores report instance-weighted micro-averages across all 140 seen validation games and all 3,125 stratified questions, respectively.

\paragraph{Specialist teacher checkpoints.}
At each Qwen3.5 scale of 2B, 4B, and 9B, we prepare six frozen specialist teachers $\{q_d\}_{d=1}^{6}$ by independently fine-tuning the pretrained backbone $\pi_{\mathrm{ref}}$ with domain-specific GRPO~\citep{shao2024deepseekmath} using verifiable task rewards across the domain corpora and interactive environments in Table~\ref{tab:app_domain_settings}.
All specialist checkpoints remain frozen throughout MOPD consolidation, share identical model architecture and tokenizer vocabulary with the initialized student, and have their in-domain performance reported in the \textit{Domain Teachers} rows of Table~\ref{tab:main_step300}.

\subsection{Batch Statistics, Numerical Precision, and Calibration Constants}
\label{app:batch-precision}

\begin{table*}[!tp]
\centering\scriptsize
\setlength{\tabcolsep}{3.0pt}\renewcommand{\arraystretch}{0.98}
\begin{tabular*}{\textwidth}{@{\extracolsep{\fill}}llrrrrrr@{}}
\toprule
\textbf{Scale} & \textbf{Domain} & \textbf{Turn rows/step} & \textbf{Mean turns} & \textbf{Rollout success} & \textbf{Valid tokens/step} & \textbf{Pre-clip $\|g\|_2$} & \textbf{Step wall-clock (s)} \\
\midrule
Qwen3.5-2B & Math & -- & 1.0 & -- & 125,214 & 11.3 & 101.5 \\
Qwen3.5-2B & Code & -- & 1.0 & -- & 141,667 & 13.0 & 243.2 \\
Qwen3.5-2B & Instruction Following & -- & 1.0 & -- & 9,641 & 27.0 & 99.9 \\
Qwen3.5-2B & ALFWorld & 1,343.4 & 42.0 & 24.1\% & 48,905 & 207.1 & 218.2 \\
Qwen3.5-2B & WebShop & 331.6 & 10.4 & 34.8\% & 11,199 & 95.7 & 99.5 \\
Qwen3.5-2B & Search-QA & 60.7 & 1.9 & 31.3\% & 1,329 & 111.0 & 65.8 \\
\midrule
Qwen3.5-4B & Math & -- & 1.0 & -- & 113,041 & 7.5 & 175.7 \\
Qwen3.5-4B & Code & -- & 1.0 & -- & 48,946 & 11.7 & 367.8 \\
Qwen3.5-4B & Instruction Following & -- & 1.0 & -- & 6,018 & 25.5 & 170.7 \\
Qwen3.5-4B & ALFWorld & 913.2 & 28.5 & 63.7\% & 100,938 & 28.1 & 462.0 \\
Qwen3.5-4B & WebShop & 316.2 & 9.9 & 38.9\% & 120,264 & 16.7 & 316.0 \\
Qwen3.5-4B & Search-QA & 82.0 & 2.6 & 46.0\% & 11,658 & 17.0 & 153.9 \\
\midrule
Qwen3.5-9B & Math & -- & 1.0 & -- & 76,948 & 12.8 & 262.4 \\
Qwen3.5-9B & Code & -- & 1.0 & -- & 25,100 & 15.5 & 431.8 \\
Qwen3.5-9B & Instruction Following & -- & 1.0 & -- & 5,788 & 17.3 & 251.9 \\
Qwen3.5-9B & ALFWorld & 1,067.9 & 33.4 & 49.9\% & 71,900 & 39.8 & 614.2 \\
Qwen3.5-9B & WebShop & 259.3 & 8.1 & 49.6\% & 19,282 & 44.7 & 327.7 \\
Qwen3.5-9B & Search-QA & 94.8 & 3.0 & 45.1\% & 2,262 & 50.4 & 235.6 \\
\bottomrule
\end{tabular*}
\caption{Empirical training-batch statistics averaged over 500 steps per model size and domain pair across 10 methods and 50 domain updates each. Each step samples 32 prompts or tasks. Multi-turn agentic rollouts expand into turn-level supervision rows, rollout success is logged only for diagnostics and never enters any distillation objective, and step wall-clock reports equivalent single-run seconds per step after stripping duplicate post-resume XLA compilation overhead, matching Appendix~\ref{app:compute}.}
\label{tab:app_batch_stats}
\end{table*}

\begin{table*}[!tp]
\centering\scriptsize
\setlength{\tabcolsep}{4pt}
\begin{tabular*}{\textwidth}{@{\extracolsep{\fill}}lrrrrrrr@{}}
\toprule
\textbf{Scale} & $\mu_{\text{Math}}$ & $\mu_{\text{Code}}$ & $\mu_{\text{IF}}$ & $\mu_{\text{ALFWorld}}$ & $\mu_{\text{WebShop}}$ & $\mu_{\text{Search-QA}}$ & \textbf{Calibration Cost (TPU-h)} \\
\midrule
Qwen3.5-2B & 2.2012 & 2.9876 & 2.2131 & 2.7558 & 3.6245 & 2.7976 & 4.21 \\
Qwen3.5-4B & 1.7969 & 2.5526 & 2.2794 & 6.1233 & 5.2018 & 2.5486 & 7.38 \\
Qwen3.5-9B & 2.2597 & 2.4162 & 1.4892 & 4.8679 & 4.9901 & 2.3696 & 8.11 \\
\bottomrule
\end{tabular*}
\caption{Frozen offline-calibrated teacher displacement scales $\mu_i$ and calibration cost in TPU-hours for TrustMOPD across model sizes, estimated over eight initial student rollout batches prior to the 300 formal training steps.}
\label{tab:app_trust_calibration}
\end{table*}

Table~\ref{tab:app_batch_stats} reports empirical batch statistics averaged across all 500 domain updates, spanning 10 methods with 50 updates each, for every model-size and domain pair.
Two empirical properties help interpret MOPD dynamics.
First, equal update counts per domain do not imply equal supervised token budgets.
At 2B, code generation and mathematics supervise 141.7k and 125.2k valid response tokens per step on average, whereas Search-QA supervises only 1.3k tokens per step at 2B, 11.7k at 4B, and 2.3k at 9B.
Second, mean pre-clip global gradient norms range from $7.5$ on 4B Mathematics to $207.1$ on 2B ALFWorld, and individual steps exceed the $1.0$ clipping threshold on $81.91\%$ of all $9{,}000$ updates, rising from $27.93\%$ on Mathematics and $65.20\%$ on Code to at least $99.40\%$ across Instruction Following and the three multi-turn agentic domains.

For numerical stability on Google TPU v7x hardware, master weights and AdamW states are maintained in FP32, while forward and backward passes use BF16 weights with FP32 matrix-multiplication accumulation, FP32 recurrent states, and FP32 log-softmax computation.
Execution halts immediately if any non-finite token loss or gradient norm occurs.
Table~\ref{tab:app_trust_calibration} lists the frozen offline-calibrated teacher displacement scales $\{\mu_i\}_{i=1}^{6}$ for TrustMOPD, showing the substantially larger calibration norms of $\mu_{\text{ALFWorld}}$ and $\mu_{\text{WebShop}}$ at 4B and 9B relative to $\mu_{\text{IF}}$ and $\mu_{\text{Search-QA}}$.

\section{Additional Final Evaluation Breakdowns at Step 300}
\label{app:final-breakdowns}

\subsection{Six-Domain Equal-Weight and Grouped Averages}
\label{app:domain-equal}

\begin{table*}[!tp]
\centering
\begingroup
\definecolor{MainTableInk}{HTML}{2A2444}
\definecolor{MainTableAccent}{HTML}{43389B}
\definecolor{MainTableMuted}{HTML}{726C84}
\definecolor{MainTableTopFill}{HTML}{ECEAF6}
\definecolor{MainTableBand}{HTML}{E3DFF2}
\definecolor{MainTableHeader}{HTML}{F5F4F0}
\definecolor{MainTableFocus}{HTML}{F3F1FA}
\definecolor{MainTableBestFill}{HTML}{DDD7F5}

\newcommand{\MainTableValue}[2]{$#1_{\textcolor{MainTableMuted}{\pm #2}}$}
\newcommand{\MainTableBest}[1]{\textcolor{MainTableAccent}{\mathbf{#1}}}
\newcommand{\MainTableModel}[1]{\textcolor{MainTableInk}{\textbf{#1}}}

\scriptsize
\setlength{\tabcolsep}{3.0pt}
\setlength{\aboverulesep}{0pt}\setlength{\belowrulesep}{0pt}\setlength{\extrarowheight}{0.8pt}
\renewcommand{\arraystretch}{1.05}
\resizebox{\textwidth}{!}{%
\arrayrulecolor{MainTableInk}
\begin{tabular}{lcccccc cccc}
\toprule
\rowcolor{MainTableTopFill}
 & \multicolumn{6}{c}{\color{MainTableInk}\bfseries Per-Domain Scores} & \multicolumn{4}{c}{\color{MainTableInk}\bfseries Grouped \& Overall Averages} \\
\cmidrule(lr){2-7}\cmidrule(lr){8-11}
\rowcolor{MainTableTopFill}
{\color{MainTableInk}\bfseries Method} & {\color{MainTableInk}\bfseries Math (5)} & {\color{MainTableInk}\bfseries Code (4)} & {\color{MainTableInk}\bfseries IF (2)} & {\color{MainTableInk}\bfseries ALFWorld} & {\color{MainTableInk}\bfseries WebShop} & {\color{MainTableInk}\bfseries Search-QA} & {\color{MainTableInk}\bfseries ST-11} & {\color{MainTableInk}\bfseries Agent-3} & {\color{MainTableInk}\bfseries Avg-6} & {\color{MainTableInk}\bfseries Avg-14} \\
\midrule
\rowcolor{MainTableBand}
\multicolumn{11}{l}{\MainTableModel{Qwen3.5-2B}} \\
\rowcolor{MainTableHeader}
\textit{Pretrained} & \MainTableValue{38.54}{0.34} & \MainTableValue{31.69}{0.30} & \MainTableValue{46.29}{0.54} & \MainTableValue{10.00}{0.58} & \MainTableValue{5.40}{1.25} & \MainTableValue{13.74}{0.31} & \MainTableValue{37.46}{0.21} & \MainTableValue{9.71}{0.24} & \MainTableValue{24.28}{0.17} & \MainTableValue{31.51}{0.17} \\
\rowcolor{MainTableHeader}
\textit{Domain Teachers} & \MainTableValue{56.65}{0.33} & \MainTableValue{44.25}{0.63} & \MainTableValue{63.14}{0.57} & \MainTableValue{34.11}{1.88} & \MainTableValue{81.46}{0.92} & \MainTableValue{32.10}{0.11} & \MainTableValue{53.32}{0.29} & \MainTableValue{49.22}{0.35} & \MainTableValue{51.95}{0.23} & \MainTableValue{52.44}{0.24} \\
OPD (Sampled) & \MainTableValue{56.50}{0.33} & \MainTableValue{43.65}{0.23} & \MainTableValue{59.37}{0.32} & \MainTableValue{34.82}{0.90} & \MainTableValue{71.76}{1.22} & \MainTableValue{31.78}{0.10} & \MainTableValue{52.34}{0.18} & \MainTableValue{46.12}{0.25} & \MainTableValue{49.64}{0.15} & \MainTableValue{51.01}{0.15} \\
OPD (Student Top-K) & \MainTableValue{\underline{56.99}}{0.34} & \MainTableValue{43.74}{0.31} & \MainTableValue{62.88}{0.36} & \MainTableValue{31.96}{1.58} & \MainTableValue{\MainTableBest{81.69}}{1.21} & \MainTableValue{32.54}{0.08} & \MainTableValue{\underline{53.24}}{0.20} & \MainTableValue{\underline{48.73}}{0.33} & \MainTableValue{\underline{51.63}}{0.19} & \MainTableValue{\underline{52.27}}{0.17} \\
OPD (Teacher Top-K) & \MainTableValue{56.46}{0.39} & \MainTableValue{43.83}{0.33} & \MainTableValue{\underline{62.98}}{0.35} & \MainTableValue{\underline{35.71}}{1.54} & \MainTableValue{79.40}{0.74} & \MainTableValue{12.25}{0.16} & \MainTableValue{53.06}{0.22} & \MainTableValue{42.46}{0.29} & \MainTableValue{48.44}{0.18} & \MainTableValue{50.78}{0.19} \\
ExOPD & \MainTableValue{\MainTableBest{58.13}}{0.34} & \MainTableValue{44.18}{0.44} & \MainTableValue{60.12}{0.47} & \MainTableValue{\MainTableBest{35.89}}{1.58} & \MainTableValue{\underline{80.27}}{0.43} & \MainTableValue{31.98}{0.17} & \MainTableValue{\MainTableBest{53.42}}{0.24} & \MainTableValue{\MainTableBest{49.38}}{0.28} & \MainTableValue{\MainTableBest{51.76}}{0.18} & \MainTableValue{\MainTableBest{52.55}}{0.19} \\
EOPD & \MainTableValue{56.98}{0.33} & \MainTableValue{44.42}{0.23} & \MainTableValue{59.80}{0.31} & \MainTableValue{33.39}{1.88} & \MainTableValue{0.00}{0.00} & \MainTableValue{\MainTableBest{33.36}}{0.29} & \MainTableValue{52.93}{0.18} & \MainTableValue{22.25}{0.32} & \MainTableValue{37.99}{0.18} & \MainTableValue{46.35}{0.16} \\
AOPD & \MainTableValue{56.45}{0.32} & \MainTableValue{42.87}{0.35} & \MainTableValue{\MainTableBest{63.11}}{0.27} & \MainTableValue{30.89}{1.58} & \MainTableValue{58.72}{1.82} & \MainTableValue{32.27}{0.14} & \MainTableValue{52.72}{0.20} & \MainTableValue{40.63}{0.40} & \MainTableValue{47.39}{0.22} & \MainTableValue{50.13}{0.18} \\
vOPD & \MainTableValue{56.61}{0.36} & \MainTableValue{\MainTableBest{44.89}}{0.38} & \MainTableValue{58.61}{0.22} & \MainTableValue{34.29}{0.00} & \MainTableValue{0.00}{0.00} & \MainTableValue{32.26}{0.12} & \MainTableValue{52.72}{0.22} & \MainTableValue{22.18}{0.02} & \MainTableValue{37.78}{0.09} & \MainTableValue{46.17}{0.17} \\
Latent-MOPD & \MainTableValue{56.76}{0.34} & \MainTableValue{\underline{44.59}}{0.26} & \MainTableValue{58.95}{0.59} & \MainTableValue{\underline{35.71}}{1.93} & \MainTableValue{28.54}{3.09} & \MainTableValue{\underline{33.34}}{0.20} & \MainTableValue{52.73}{0.21} & \MainTableValue{32.53}{0.61} & \MainTableValue{42.98}{0.33} & \MainTableValue{48.40}{0.21} \\
MOPD-Router & \MainTableValue{50.12}{0.35} & \MainTableValue{41.34}{0.44} & \MainTableValue{52.62}{0.58} & \MainTableValue{13.93}{0.92} & \MainTableValue{79.60}{0.88} & \MainTableValue{32.18}{0.42} & \MainTableValue{47.38}{0.25} & \MainTableValue{41.90}{0.22} & \MainTableValue{44.97}{0.17} & \MainTableValue{46.21}{0.20} \\
TrustMOPD & \MainTableValue{55.67}{0.39} & \MainTableValue{43.88}{0.26} & \MainTableValue{61.93}{0.33} & \MainTableValue{21.61}{2.05} & \MainTableValue{62.34}{1.24} & \MainTableValue{32.17}{0.10} & \MainTableValue{52.52}{0.21} & \MainTableValue{38.70}{0.40} & \MainTableValue{46.27}{0.22} & \MainTableValue{49.56}{0.18} \\[1.2pt]
\midrule
\rowcolor{MainTableBand}
\multicolumn{11}{l}{\MainTableModel{Qwen3.5-4B}} \\
\rowcolor{MainTableHeader}
\textit{Pretrained} & \MainTableValue{64.38}{0.38} & \MainTableValue{62.91}{0.20} & \MainTableValue{54.77}{0.37} & \MainTableValue{35.54}{1.58} & \MainTableValue{7.99}{1.61} & \MainTableValue{23.55}{0.54} & \MainTableValue{62.09}{0.20} & \MainTableValue{22.36}{0.39} & \MainTableValue{41.52}{0.22} & \MainTableValue{53.58}{0.18} \\
\rowcolor{MainTableHeader}
\textit{Domain Teachers} & \MainTableValue{75.83}{0.32} & \MainTableValue{71.04}{0.35} & \MainTableValue{67.66}{0.39} & \MainTableValue{72.68}{1.07} & \MainTableValue{60.19}{2.22} & \MainTableValue{41.47}{0.30} & \MainTableValue{72.60}{0.20} & \MainTableValue{58.11}{0.41} & \MainTableValue{64.81}{0.23} & \MainTableValue{69.50}{0.18} \\
OPD (Sampled) & \MainTableValue{76.43}{0.31} & \MainTableValue{70.94}{0.25} & \MainTableValue{\MainTableBest{67.79}}{0.17} & \MainTableValue{\underline{75.00}}{1.84} & \MainTableValue{62.65}{2.71} & \MainTableValue{41.34}{0.26} & \MainTableValue{\MainTableBest{72.86}}{0.17} & \MainTableValue{59.66}{0.55} & \MainTableValue{65.69}{0.28} & \MainTableValue{70.03}{0.18} \\
OPD (Student Top-K) & \MainTableValue{\underline{76.61}}{0.38} & \MainTableValue{\underline{71.01}}{0.35} & \MainTableValue{67.11}{0.42} & \MainTableValue{73.57}{2.61} & \MainTableValue{63.45}{1.15} & \MainTableValue{41.54}{0.30} & \MainTableValue{\underline{72.85}}{0.23} & \MainTableValue{59.52}{0.48} & \MainTableValue{65.55}{0.26} & \MainTableValue{69.99}{0.21} \\
OPD (Teacher Top-K) & \MainTableValue{76.25}{0.34} & \MainTableValue{70.26}{0.55} & \MainTableValue{66.78}{0.47} & \MainTableValue{73.21}{1.24} & \MainTableValue{61.83}{1.31} & \MainTableValue{41.58}{0.50} & \MainTableValue{72.35}{0.27} & \MainTableValue{58.87}{0.31} & \MainTableValue{64.99}{0.21} & \MainTableValue{69.46}{0.22} \\
ExOPD & \MainTableValue{76.25}{0.30} & \MainTableValue{\MainTableBest{71.28}}{0.38} & \MainTableValue{67.31}{0.39} & \MainTableValue{\MainTableBest{76.43}}{1.01} & \MainTableValue{\underline{65.37}}{0.89} & \MainTableValue{41.60}{0.39} & \MainTableValue{72.82}{0.21} & \MainTableValue{\underline{61.13}}{0.23} & \MainTableValue{\underline{66.37}}{0.16} & \MainTableValue{\underline{70.31}}{0.17} \\
EOPD & \MainTableValue{\MainTableBest{76.70}}{0.34} & \MainTableValue{70.64}{0.22} & \MainTableValue{67.03}{0.27} & \MainTableValue{73.21}{1.24} & \MainTableValue{63.19}{1.02} & \MainTableValue{\underline{41.69}}{0.36} & \MainTableValue{72.74}{0.18} & \MainTableValue{59.36}{0.27} & \MainTableValue{65.41}{0.16} & \MainTableValue{69.87}{0.15} \\
AOPD & \MainTableValue{76.03}{0.39} & \MainTableValue{69.44}{0.25} & \MainTableValue{\underline{67.69}}{0.38} & \MainTableValue{74.46}{2.50} & \MainTableValue{60.36}{1.35} & \MainTableValue{41.53}{0.43} & \MainTableValue{72.12}{0.21} & \MainTableValue{58.78}{0.48} & \MainTableValue{64.92}{0.26} & \MainTableValue{69.26}{0.19} \\
vOPD & \MainTableValue{76.04}{0.35} & \MainTableValue{69.60}{0.21} & \MainTableValue{\underline{67.69}}{0.42} & \MainTableValue{72.68}{1.79} & \MainTableValue{61.36}{1.32} & \MainTableValue{\MainTableBest{41.71}}{0.61} & \MainTableValue{72.18}{0.19} & \MainTableValue{58.58}{0.38} & \MainTableValue{64.85}{0.22} & \MainTableValue{69.27}{0.17} \\
Latent-MOPD & \MainTableValue{76.04}{0.34} & \MainTableValue{70.12}{0.30} & \MainTableValue{67.44}{0.25} & \MainTableValue{73.75}{2.13} & \MainTableValue{61.63}{1.75} & \MainTableValue{41.67}{0.48} & \MainTableValue{72.32}{0.19} & \MainTableValue{59.02}{0.47} & \MainTableValue{65.11}{0.25} & \MainTableValue{69.47}{0.18} \\
MOPD-Router & \MainTableValue{71.11}{0.38} & \MainTableValue{68.07}{0.27} & \MainTableValue{61.27}{0.12} & \MainTableValue{43.57}{1.17} & \MainTableValue{51.02}{2.59} & \MainTableValue{29.90}{0.65} & \MainTableValue{68.21}{0.20} & \MainTableValue{41.50}{0.49} & \MainTableValue{54.16}{0.26} & \MainTableValue{62.49}{0.19} \\
TrustMOPD & \MainTableValue{76.41}{0.30} & \MainTableValue{70.61}{0.26} & \MainTableValue{66.73}{0.40} & \MainTableValue{68.75}{1.35} & \MainTableValue{\MainTableBest{76.87}}{1.22} & \MainTableValue{41.50}{0.11} & \MainTableValue{72.54}{0.18} & \MainTableValue{\MainTableBest{62.37}}{0.30} & \MainTableValue{\MainTableBest{66.81}}{0.18} & \MainTableValue{\MainTableBest{70.36}}{0.16} \\[1.2pt]
\midrule
\rowcolor{MainTableBand}
\multicolumn{11}{l}{\MainTableModel{Qwen3.5-9B}} \\
\rowcolor{MainTableHeader}
\textit{Pretrained} & \MainTableValue{70.63}{0.42} & \MainTableValue{71.37}{0.29} & \MainTableValue{59.84}{0.44} & \MainTableValue{35.18}{3.80} & \MainTableValue{9.57}{2.87} & \MainTableValue{26.79}{0.15} & \MainTableValue{68.94}{0.23} & \MainTableValue{23.85}{0.79} & \MainTableValue{45.56}{0.41} & \MainTableValue{59.28}{0.25} \\
\rowcolor{MainTableHeader}
\textit{Domain Teachers} & \MainTableValue{73.11}{0.38} & \MainTableValue{77.90}{0.26} & \MainTableValue{70.88}{0.58} & \MainTableValue{62.68}{2.50} & \MainTableValue{80.43}{0.92} & \MainTableValue{47.46}{0.05} & \MainTableValue{74.45}{0.22} & \MainTableValue{63.53}{0.44} & \MainTableValue{68.75}{0.25} & \MainTableValue{72.11}{0.20} \\
OPD (Sampled) & \MainTableValue{\MainTableBest{73.97}}{0.37} & \MainTableValue{\MainTableBest{77.10}}{0.29} & \MainTableValue{71.30}{0.35} & \MainTableValue{60.71}{1.54} & \MainTableValue{\MainTableBest{83.31}}{1.83} & \MainTableValue{47.35}{0.37} & \MainTableValue{\MainTableBest{74.62}}{0.21} & \MainTableValue{\MainTableBest{63.79}}{0.40} & \MainTableValue{\MainTableBest{68.96}}{0.22} & \MainTableValue{\MainTableBest{72.30}}{0.18} \\
OPD (Student Top-K) & \MainTableValue{73.12}{0.37} & \MainTableValue{76.47}{0.28} & \MainTableValue{70.73}{0.49} & \MainTableValue{60.18}{3.88} & \MainTableValue{77.92}{0.58} & \MainTableValue{47.05}{0.25} & \MainTableValue{73.91}{0.22} & \MainTableValue{61.72}{0.66} & \MainTableValue{67.58}{0.35} & \MainTableValue{71.29}{0.22} \\
OPD (Teacher Top-K) & \MainTableValue{73.32}{0.36} & \MainTableValue{76.75}{0.32} & \MainTableValue{71.17}{0.52} & \MainTableValue{60.89}{1.07} & \MainTableValue{77.95}{0.99} & \MainTableValue{\underline{47.45}}{0.28} & \MainTableValue{74.18}{0.22} & \MainTableValue{62.10}{0.25} & \MainTableValue{67.92}{0.17} & \MainTableValue{71.59}{0.18} \\
ExOPD & \MainTableValue{71.58}{0.30} & \MainTableValue{76.92}{0.26} & \MainTableValue{69.98}{0.25} & \MainTableValue{44.64}{1.70} & \MainTableValue{77.72}{0.65} & \MainTableValue{46.78}{0.40} & \MainTableValue{73.23}{0.17} & \MainTableValue{56.38}{0.31} & \MainTableValue{64.61}{0.17} & \MainTableValue{69.62}{0.15} \\
EOPD & \MainTableValue{72.93}{0.35} & \MainTableValue{76.38}{0.33} & \MainTableValue{71.16}{0.57} & \MainTableValue{61.43}{1.17} & \MainTableValue{\underline{80.01}}{1.78} & \MainTableValue{46.13}{0.24} & \MainTableValue{73.86}{0.22} & \MainTableValue{62.52}{0.36} & \MainTableValue{68.01}{0.22} & \MainTableValue{71.43}{0.19} \\
AOPD & \MainTableValue{73.07}{0.37} & \MainTableValue{77.00}{0.17} & \MainTableValue{\underline{72.65}}{0.73} & \MainTableValue{\underline{62.68}}{0.68} & \MainTableValue{79.99}{0.78} & \MainTableValue{46.58}{0.33} & \MainTableValue{\underline{74.42}}{0.22} & \MainTableValue{63.08}{0.18} & \MainTableValue{68.66}{0.17} & \MainTableValue{\underline{71.99}}{0.18} \\
vOPD & \MainTableValue{73.17}{0.38} & \MainTableValue{76.95}{0.21} & \MainTableValue{71.96}{0.28} & \MainTableValue{60.18}{3.56} & \MainTableValue{74.38}{1.67} & \MainTableValue{46.58}{0.42} & \MainTableValue{74.32}{0.20} & \MainTableValue{60.38}{0.66} & \MainTableValue{67.20}{0.34} & \MainTableValue{71.33}{0.21} \\
Latent-MOPD & \MainTableValue{73.18}{0.34} & \MainTableValue{75.76}{0.18} & \MainTableValue{\MainTableBest{73.32}}{0.50} & \MainTableValue{\MainTableBest{63.39}}{2.13} & \MainTableValue{79.57}{1.00} & \MainTableValue{\MainTableBest{47.51}}{0.39} & \MainTableValue{74.15}{0.19} & \MainTableValue{\underline{63.49}}{0.40} & \MainTableValue{\underline{68.79}}{0.23} & \MainTableValue{71.86}{0.17} \\
MOPD-Router & \MainTableValue{\underline{73.66}}{0.39} & \MainTableValue{75.40}{0.21} & \MainTableValue{63.77}{0.19} & \MainTableValue{37.50}{0.92} & \MainTableValue{33.88}{1.41} & \MainTableValue{43.33}{0.25} & \MainTableValue{72.49}{0.20} & \MainTableValue{38.24}{0.28} & \MainTableValue{54.59}{0.16} & \MainTableValue{65.15}{0.17} \\
TrustMOPD & \MainTableValue{72.88}{0.36} & \MainTableValue{\underline{77.03}}{0.23} & \MainTableValue{72.28}{0.40} & \MainTableValue{26.25}{1.35} & \MainTableValue{77.25}{0.88} & \MainTableValue{46.44}{0.18} & \MainTableValue{74.28}{0.20} & \MainTableValue{49.98}{0.27} & \MainTableValue{62.02}{0.17} & \MainTableValue{69.07}{0.16} \\[1.2pt]
\midrule
\rowcolor{MainTableBand}
\multicolumn{11}{l}{\MainTableModel{Three-Scale Equal Mean (2B / 4B / 9B)}} \\
\rowcolor{MainTableHeader}
\textit{Pretrained} & \MainTableValue{57.85}{0.22} & \MainTableValue{55.32}{0.15} & \MainTableValue{53.63}{0.26} & \MainTableValue{26.90}{0.69} & \MainTableValue{7.65}{0.59} & \MainTableValue{21.36}{0.11} & \MainTableValue{56.16}{0.12} & \MainTableValue{18.64}{0.30} & \MainTableValue{37.12}{0.16} & \MainTableValue{48.12}{0.12} \\
\rowcolor{MainTableHeader}
\textit{Domain Teachers} & \MainTableValue{68.53}{0.20} & \MainTableValue{64.40}{0.25} & \MainTableValue{67.23}{0.30} & \MainTableValue{56.49}{0.55} & \MainTableValue{74.03}{0.43} & \MainTableValue{40.34}{0.05} & \MainTableValue{66.79}{0.14} & \MainTableValue{56.95}{0.23} & \MainTableValue{61.84}{0.14} & \MainTableValue{64.68}{0.12} \\
OPD (Sampled) & \MainTableValue{\MainTableBest{68.97}}{0.19} & \MainTableValue{\underline{63.90}}{0.15} & \MainTableValue{66.15}{0.17} & \MainTableValue{\underline{56.84}}{0.43} & \MainTableValue{72.57}{0.58} & \MainTableValue{40.16}{0.08} & \MainTableValue{\underline{66.61}}{0.11} & \MainTableValue{\underline{56.52}}{0.24} & \MainTableValue{\underline{61.43}}{0.13} & \MainTableValue{\underline{64.45}}{0.10} \\
OPD (Student Top-K) & \MainTableValue{\underline{68.91}}{0.21} & \MainTableValue{63.74}{0.18} & \MainTableValue{66.91}{0.25} & \MainTableValue{55.24}{0.82} & \MainTableValue{\underline{74.35}}{0.29} & \MainTableValue{40.37}{0.07} & \MainTableValue{\MainTableBest{66.66}}{0.12} & \MainTableValue{\MainTableBest{56.65}}{0.29} & \MainTableValue{\MainTableBest{61.59}}{0.16} & \MainTableValue{\MainTableBest{64.52}}{0.12} \\
OPD (Teacher Top-K) & \MainTableValue{68.68}{0.21} & \MainTableValue{63.62}{0.24} & \MainTableValue{\underline{66.98}}{0.26} & \MainTableValue{56.61}{0.37} & \MainTableValue{73.06}{0.30} & \MainTableValue{33.76}{0.10} & \MainTableValue{66.53}{0.14} & \MainTableValue{54.47}{0.16} & \MainTableValue{60.45}{0.11} & \MainTableValue{63.95}{0.11} \\
ExOPD & \MainTableValue{68.65}{0.18} & \MainTableValue{\MainTableBest{64.13}}{0.21} & \MainTableValue{65.80}{0.22} & \MainTableValue{52.32}{0.42} & \MainTableValue{\MainTableBest{74.45}}{0.20} & \MainTableValue{40.12}{0.10} & \MainTableValue{66.49}{0.12} & \MainTableValue{55.63}{0.16} & \MainTableValue{60.91}{0.10} & \MainTableValue{64.16}{0.10} \\
EOPD & \MainTableValue{68.87}{0.20} & \MainTableValue{63.81}{0.15} & \MainTableValue{66.00}{0.23} & \MainTableValue{56.01}{0.42} & \MainTableValue{47.73}{0.34} & \MainTableValue{\underline{40.39}}{0.09} & \MainTableValue{66.51}{0.11} & \MainTableValue{48.05}{0.18} & \MainTableValue{57.14}{0.11} & \MainTableValue{62.55}{0.10} \\
AOPD & \MainTableValue{68.52}{0.21} & \MainTableValue{63.10}{0.15} & \MainTableValue{\MainTableBest{67.82}}{0.29} & \MainTableValue{56.01}{0.51} & \MainTableValue{66.35}{0.40} & \MainTableValue{40.13}{0.09} & \MainTableValue{66.42}{0.12} & \MainTableValue{54.16}{0.22} & \MainTableValue{60.32}{0.13} & \MainTableValue{63.79}{0.11} \\
vOPD & \MainTableValue{68.61}{0.21} & \MainTableValue{63.81}{0.16} & \MainTableValue{66.09}{0.18} & \MainTableValue{55.71}{0.66} & \MainTableValue{45.25}{0.36} & \MainTableValue{40.18}{0.13} & \MainTableValue{66.41}{0.12} & \MainTableValue{47.05}{0.25} & \MainTableValue{56.61}{0.14} & \MainTableValue{62.26}{0.11} \\
Latent-MOPD & \MainTableValue{68.66}{0.20} & \MainTableValue{63.49}{0.14} & \MainTableValue{66.57}{0.27} & \MainTableValue{\MainTableBest{57.62}}{0.60} & \MainTableValue{56.58}{0.61} & \MainTableValue{\MainTableBest{40.84}}{0.11} & \MainTableValue{66.40}{0.11} & \MainTableValue{51.68}{0.29} & \MainTableValue{58.96}{0.16} & \MainTableValue{63.25}{0.11} \\
MOPD-Router & \MainTableValue{64.96}{0.21} & \MainTableValue{61.60}{0.19} & \MainTableValue{59.22}{0.21} & \MainTableValue{31.67}{0.29} & \MainTableValue{54.84}{0.51} & \MainTableValue{35.14}{0.14} & \MainTableValue{62.70}{0.12} & \MainTableValue{40.55}{0.20} & \MainTableValue{51.24}{0.12} & \MainTableValue{57.95}{0.11} \\
TrustMOPD & \MainTableValue{68.32}{0.20} & \MainTableValue{63.84}{0.14} & \MainTableValue{\underline{66.98}}{0.22} & \MainTableValue{38.87}{0.47} & \MainTableValue{72.15}{0.32} & \MainTableValue{40.04}{0.04} & \MainTableValue{66.45}{0.11} & \MainTableValue{50.35}{0.19} & \MainTableValue{58.37}{0.11} & \MainTableValue{63.00}{0.10} \\[1.2pt]
\bottomrule
\end{tabular}%
}
\arrayrulecolor{black}
\endgroup
\caption{Domain-level scores in percent, single-turn 11-benchmark mean ST-11, multi-turn agentic 3-benchmark mean Agent-3, 6-domain equal-weight mean Avg-6, and 14-benchmark equal-weight mean Avg-14 at step 300, together with the three-scale equal average at the bottom. Single-benchmark domain entries for ALFWorld, WebShop, and Search-QA within each scale report mean$_{\pm\mathrm{SD}}$ over 4 evaluation seeds matching Table~\ref{tab:main_step300}, while all multi-benchmark and three-scale composite means report mean$_{\pm\mathrm{SE}}$ propagated from per-benchmark seed variances via $\mathrm{SE} = \sqrt{\sum_b w_b^2 s_b^2 / K_b}$.}
\label{tab:app_domain_equal}
\end{table*}

Because our 14 evaluation benchmarks comprise five mathematics suites, four coding suites, two instruction-following suites, and one benchmark for each of the three agentic domains, our primary 14-benchmark equal-weight average, denoted Avg-14 in Table~\ref{tab:app_domain_equal}, assigns $5/14$ weight to mathematics and $4/14$ to code generation.
Table~\ref{tab:app_domain_equal} complements Table~\ref{tab:main_step300} by reporting per-domain means alongside the 11-benchmark single-turn mean ST-11, the three-benchmark agentic mean Agent-3, and the six-domain equal-weight mean Avg-6, where each training domain receives $1/6$ weight.
Cross-scale rankings under Avg-6 align closely with those under Avg-14.
Specifically, OPD (Student Top-K) and OPD (Sampled) remain first and second overall at 61.59\% and 61.43\%, closely approaching the 61.84\% six-domain teacher composite and outperforming ExOPD at 60.91\% and OPD (Teacher Top-K) at 60.45\%.
Moreover, because multi-turn agentic domains carry $3/6$ weight in Avg-6 compared with $3/14$ in Avg-14, agentic failures incur even larger penalties under domain-equal weighting, pulling 2B EOPD and 2B vOPD down to 37.99\% and 37.78\% and reducing 9B TrustMOPD to 62.02\% versus 68.96\% for 9B OPD (Sampled).

\subsection{ALFWorld Task-Category Breakdown}
\label{app:alfworld-sub}

\begin{table*}[!tp]
\centering
\begingroup
\definecolor{MainTableInk}{HTML}{2A2444}
\definecolor{MainTableAccent}{HTML}{43389B}
\definecolor{MainTableMuted}{HTML}{726C84}
\definecolor{MainTableTopFill}{HTML}{ECEAF6}
\definecolor{MainTableBand}{HTML}{E3DFF2}
\definecolor{MainTableHeader}{HTML}{F5F4F0}
\definecolor{MainTableFocus}{HTML}{F3F1FA}
\definecolor{MainTableBestFill}{HTML}{DDD7F5}

\newcommand{\MainTableValue}[2]{$#1_{\textcolor{MainTableMuted}{\pm #2}}$}
\newcommand{\MainTableBest}[1]{\textcolor{MainTableAccent}{\mathbf{#1}}}
\newcommand{\MainTableModel}[1]{\textcolor{MainTableInk}{\textbf{#1}}}
\scriptsize
\setlength{\tabcolsep}{6.0pt}\setlength{\aboverulesep}{0pt}\setlength{\belowrulesep}{0pt}\setlength{\extrarowheight}{0.8pt}\renewcommand{\arraystretch}{1.05}
\arrayrulecolor{MainTableInk}
\begin{tabular}{lcccccc>{\columncolor{MainTableFocus}}c}
\toprule
\rowcolor{MainTableTopFill}{\color{MainTableInk}\bfseries Method} & {\color{MainTableInk}\bfseries Pick (35)} & {\color{MainTableInk}\bfseries Look (13)} & {\color{MainTableInk}\bfseries Clean (27)} & {\color{MainTableInk}\bfseries Heat (16)} & {\color{MainTableInk}\bfseries Cool (25)} & {\color{MainTableInk}\bfseries Pick2 (24)} & {\color{MainTableInk}\bfseries Overall (140)} \\
\midrule
\rowcolor{MainTableBand}\multicolumn{8}{l}{\MainTableModel{Qwen3.5-2B}} \\
\rowcolor{MainTableHeader}\textit{Pretrained} & \MainTableValue{22.14}{7.14} & \MainTableValue{26.92}{4.44} & \MainTableValue{0.93}{1.85} & \MainTableValue{0.00}{0.00} & \MainTableValue{6.00}{5.16} & \MainTableValue{4.17}{3.40} & \MainTableValue{10.00}{0.58} \\
\rowcolor{MainTableHeader}\textit{Domain Teachers} & \MainTableValue{75.71}{3.69} & \MainTableValue{75.00}{3.85} & \MainTableValue{0.00}{0.00} & \MainTableValue{0.00}{0.00} & \MainTableValue{0.00}{0.00} & \MainTableValue{47.92}{7.98} & \MainTableValue{34.11}{1.88} \\
OPD (Sampled) & \MainTableValue{72.14}{2.74} & \MainTableValue{61.54}{6.28} & \MainTableValue{0.00}{0.00} & \MainTableValue{1.56}{3.12} & \MainTableValue{0.00}{0.00} & \MainTableValue{\MainTableBest{63.54}}{5.24} & \MainTableValue{34.82}{0.90} \\
OPD (Student Top-K) & \MainTableValue{73.57}{4.88} & \MainTableValue{73.08}{4.44} & \MainTableValue{0.00}{0.00} & \MainTableValue{0.00}{0.00} & \MainTableValue{0.00}{0.00} & \MainTableValue{39.58}{4.17} & \MainTableValue{31.96}{1.58} \\
OPD (Teacher Top-K) & \MainTableValue{77.86}{2.74} & \MainTableValue{\MainTableBest{78.85}}{3.85} & \MainTableValue{0.00}{0.00} & \MainTableValue{0.00}{0.00} & \MainTableValue{0.00}{0.00} & \MainTableValue{52.08}{5.38} & \MainTableValue{\underline{35.71}}{1.54} \\
ExOPD & \MainTableValue{\underline{78.57}}{4.95} & \MainTableValue{75.00}{3.85} & \MainTableValue{0.00}{0.00} & \MainTableValue{0.00}{0.00} & \MainTableValue{0.00}{0.00} & \MainTableValue{54.17}{3.40} & \MainTableValue{\MainTableBest{35.89}}{1.58} \\
EOPD & \MainTableValue{71.43}{2.33} & \MainTableValue{67.31}{9.68} & \MainTableValue{0.00}{0.00} & \MainTableValue{0.00}{0.00} & \MainTableValue{0.00}{0.00} & \MainTableValue{54.17}{3.40} & \MainTableValue{33.39}{1.88} \\
AOPD & \MainTableValue{72.14}{4.29} & \MainTableValue{67.31}{3.85} & \MainTableValue{0.00}{0.00} & \MainTableValue{0.00}{0.00} & \MainTableValue{0.00}{0.00} & \MainTableValue{38.54}{7.89} & \MainTableValue{30.89}{1.58} \\
vOPD & \MainTableValue{\MainTableBest{80.00}}{0.00} & \MainTableValue{\underline{76.92}}{6.28} & \MainTableValue{0.00}{0.00} & \MainTableValue{\underline{3.12}}{3.61} & \MainTableValue{0.00}{0.00} & \MainTableValue{39.58}{4.17} & \MainTableValue{34.29}{0.00} \\
Latent-MOPD & \MainTableValue{77.14}{2.33} & \MainTableValue{61.54}{10.88} & \MainTableValue{0.00}{0.00} & \MainTableValue{0.00}{0.00} & \MainTableValue{0.00}{0.00} & \MainTableValue{\underline{62.50}}{5.89} & \MainTableValue{\underline{35.71}}{1.93} \\
MOPD-Router & \MainTableValue{35.00}{2.74} & \MainTableValue{30.77}{0.00} & \MainTableValue{0.00}{0.00} & \MainTableValue{0.00}{0.00} & \MainTableValue{0.00}{0.00} & \MainTableValue{13.54}{2.08} & \MainTableValue{13.93}{0.92} \\
TrustMOPD & \MainTableValue{45.71}{4.04} & \MainTableValue{40.38}{3.85} & \MainTableValue{0.00}{0.00} & \MainTableValue{\MainTableBest{6.25}}{0.00} & \MainTableValue{0.00}{0.00} & \MainTableValue{33.33}{7.61} & \MainTableValue{21.61}{2.05} \\[1.2pt]
\midrule
\rowcolor{MainTableBand}\multicolumn{8}{l}{\MainTableModel{Qwen3.5-4B}} \\
\rowcolor{MainTableHeader}\textit{Pretrained} & \MainTableValue{74.29}{2.33} & \MainTableValue{44.23}{3.85} & \MainTableValue{20.37}{4.78} & \MainTableValue{4.69}{5.98} & \MainTableValue{8.00}{3.27} & \MainTableValue{40.62}{5.24} & \MainTableValue{35.54}{1.58} \\
\rowcolor{MainTableHeader}\textit{Domain Teachers} & \MainTableValue{96.43}{3.60} & \MainTableValue{75.00}{7.37} & \MainTableValue{81.48}{6.76} & \MainTableValue{57.81}{7.86} & \MainTableValue{40.00}{4.62} & \MainTableValue{70.83}{3.40} & \MainTableValue{72.68}{1.07} \\
OPD (Sampled) & \MainTableValue{\MainTableBest{97.86}}{1.43} & \MainTableValue{\MainTableBest{82.69}}{3.85} & \MainTableValue{81.48}{7.41} & \MainTableValue{\underline{62.50}}{5.10} & \MainTableValue{44.00}{3.27} & \MainTableValue{\underline{70.83}}{3.40} & \MainTableValue{\underline{75.00}}{1.84} \\
OPD (Student Top-K) & \MainTableValue{95.00}{2.74} & \MainTableValue{76.92}{8.88} & \MainTableValue{79.63}{3.70} & \MainTableValue{56.25}{12.50} & \MainTableValue{\underline{52.00}}{3.27} & \MainTableValue{67.71}{2.08} & \MainTableValue{73.57}{2.61} \\
OPD (Teacher Top-K) & \MainTableValue{95.71}{1.65} & \MainTableValue{\underline{80.77}}{4.44} & \MainTableValue{80.56}{1.85} & \MainTableValue{\MainTableBest{65.62}}{3.61} & \MainTableValue{40.00}{3.27} & \MainTableValue{67.71}{6.25} & \MainTableValue{73.21}{1.24} \\
ExOPD & \MainTableValue{95.00}{1.43} & \MainTableValue{\MainTableBest{82.69}}{7.37} & \MainTableValue{\underline{82.41}}{1.85} & \MainTableValue{\underline{62.50}}{8.84} & \MainTableValue{\MainTableBest{54.00}}{4.00} & \MainTableValue{\MainTableBest{71.88}}{3.99} & \MainTableValue{\MainTableBest{76.43}}{1.01} \\
EOPD & \MainTableValue{\underline{96.43}}{2.74} & \MainTableValue{76.92}{6.28} & \MainTableValue{81.48}{4.28} & \MainTableValue{56.25}{8.84} & \MainTableValue{45.00}{6.83} & \MainTableValue{68.75}{5.38} & \MainTableValue{73.21}{1.24} \\
AOPD & \MainTableValue{\underline{96.43}}{1.43} & \MainTableValue{76.92}{0.00} & \MainTableValue{79.63}{4.78} & \MainTableValue{\underline{62.50}}{5.10} & \MainTableValue{49.00}{6.00} & \MainTableValue{69.79}{7.12} & \MainTableValue{74.46}{2.50} \\
vOPD & \MainTableValue{91.43}{2.33} & \MainTableValue{\MainTableBest{82.69}}{3.85} & \MainTableValue{\MainTableBest{83.33}}{7.09} & \MainTableValue{59.38}{11.97} & \MainTableValue{47.00}{5.03} & \MainTableValue{63.54}{7.89} & \MainTableValue{72.68}{1.79} \\
Latent-MOPD & \MainTableValue{95.00}{2.74} & \MainTableValue{78.85}{9.68} & \MainTableValue{79.63}{4.78} & \MainTableValue{\MainTableBest{65.62}}{8.07} & \MainTableValue{45.00}{7.57} & \MainTableValue{68.75}{2.41} & \MainTableValue{73.75}{2.13} \\
MOPD-Router & \MainTableValue{76.43}{3.60} & \MainTableValue{42.31}{4.44} & \MainTableValue{25.93}{3.02} & \MainTableValue{18.75}{5.10} & \MainTableValue{21.00}{2.00} & \MainTableValue{56.25}{2.41} & \MainTableValue{43.57}{1.17} \\
TrustMOPD & \MainTableValue{95.00}{4.88} & \MainTableValue{73.08}{7.69} & \MainTableValue{66.67}{5.24} & \MainTableValue{56.25}{13.50} & \MainTableValue{41.00}{3.83} & \MainTableValue{67.71}{5.24} & \MainTableValue{68.75}{1.35} \\[1.2pt]
\midrule
\rowcolor{MainTableBand}\multicolumn{8}{l}{\MainTableModel{Qwen3.5-9B}} \\
\rowcolor{MainTableHeader}\textit{Pretrained} & \MainTableValue{74.29}{4.04} & \MainTableValue{44.23}{3.85} & \MainTableValue{25.93}{8.00} & \MainTableValue{7.81}{5.98} & \MainTableValue{3.00}{2.00} & \MainTableValue{35.42}{5.38} & \MainTableValue{35.18}{3.80} \\
\rowcolor{MainTableHeader}\textit{Domain Teachers} & \MainTableValue{95.00}{4.29} & \MainTableValue{76.92}{14.04} & \MainTableValue{62.96}{7.41} & \MainTableValue{34.38}{6.25} & \MainTableValue{15.00}{3.83} & \MainTableValue{76.04}{7.12} & \MainTableValue{62.68}{2.50} \\
OPD (Sampled) & \MainTableValue{\MainTableBest{95.00}}{2.74} & \MainTableValue{\MainTableBest{86.54}}{3.85} & \MainTableValue{51.85}{5.24} & \MainTableValue{34.38}{3.61} & \MainTableValue{14.00}{5.16} & \MainTableValue{72.92}{7.98} & \MainTableValue{60.71}{1.54} \\
OPD (Student Top-K) & \MainTableValue{\underline{94.29}}{4.04} & \MainTableValue{73.08}{7.69} & \MainTableValue{\underline{57.41}}{11.52} & \MainTableValue{\underline{42.19}}{9.38} & \MainTableValue{11.00}{6.00} & \MainTableValue{69.79}{7.12} & \MainTableValue{60.18}{3.88} \\
OPD (Teacher Top-K) & \MainTableValue{93.57}{2.74} & \MainTableValue{\underline{80.77}}{4.44} & \MainTableValue{51.85}{3.02} & \MainTableValue{\underline{42.19}}{5.98} & \MainTableValue{12.00}{3.27} & \MainTableValue{\underline{76.04}}{3.99} & \MainTableValue{60.89}{1.07} \\
ExOPD & \MainTableValue{84.29}{1.65} & \MainTableValue{57.69}{4.44} & \MainTableValue{37.96}{3.55} & \MainTableValue{18.75}{8.84} & \MainTableValue{11.00}{2.00} & \MainTableValue{39.58}{2.41} & \MainTableValue{44.64}{1.70} \\
EOPD & \MainTableValue{93.57}{3.60} & \MainTableValue{\underline{80.77}}{7.69} & \MainTableValue{56.48}{1.85} & \MainTableValue{\MainTableBest{46.88}}{10.82} & \MainTableValue{11.00}{6.83} & \MainTableValue{71.88}{5.24} & \MainTableValue{61.43}{1.17} \\
AOPD & \MainTableValue{93.57}{1.43} & \MainTableValue{73.08}{9.93} & \MainTableValue{51.85}{6.76} & \MainTableValue{\underline{42.19}}{7.86} & \MainTableValue{\MainTableBest{22.00}}{5.16} & \MainTableValue{\MainTableBest{80.21}}{3.99} & \MainTableValue{\underline{62.68}}{0.68} \\
vOPD & \MainTableValue{93.57}{1.43} & \MainTableValue{78.85}{7.37} & \MainTableValue{53.70}{8.82} & \MainTableValue{37.50}{5.10} & \MainTableValue{15.00}{5.03} & \MainTableValue{70.83}{3.40} & \MainTableValue{60.18}{3.56} \\
Latent-MOPD & \MainTableValue{93.57}{2.74} & \MainTableValue{75.00}{7.37} & \MainTableValue{\MainTableBest{60.19}}{9.26} & \MainTableValue{\MainTableBest{46.88}}{3.61} & \MainTableValue{\underline{17.00}}{3.83} & \MainTableValue{\underline{76.04}}{2.08} & \MainTableValue{\MainTableBest{63.39}}{2.13} \\
MOPD-Router & \MainTableValue{67.86}{4.88} & \MainTableValue{44.23}{3.85} & \MainTableValue{34.26}{7.01} & \MainTableValue{7.81}{5.98} & \MainTableValue{6.00}{2.31} & \MainTableValue{45.83}{5.89} & \MainTableValue{37.50}{0.92} \\
TrustMOPD & \MainTableValue{52.86}{1.65} & \MainTableValue{38.46}{0.00} & \MainTableValue{17.59}{7.63} & \MainTableValue{4.69}{3.12} & \MainTableValue{4.00}{0.00} & \MainTableValue{28.12}{3.99} & \MainTableValue{26.25}{1.35} \\[1.2pt]
\bottomrule\end{tabular}\arrayrulecolor{black}\par\endgroup
\caption{Task-category success rates in percent, reporting mean$_{\pm\mathrm{SD}}$ over 4 seeds, and game-weighted Overall accuracy across all 140 ALFWorld seen validation games at step 300.}
\label{tab:app_alfworld_subsets}\end{table*}

Table~\ref{tab:app_alfworld_subsets} decomposes step-300 ALFWorld success rates across its six household task categories Pick, Look, Clean, Heat, Cool, and Pick2.
At 2B, the frozen ALFWorld GRPO teacher solves Pick at 75.71\%, Look at 75.00\%, and Pick2 at 47.92\%, but scores 0.00\% on Clean, Heat, and Cool.
All 10 distilled 2B students inherit this sub-task bottleneck, scoring 0.00\% on Clean and Cool and at most 6.25\% on Heat, which illustrates how student capabilities under MOPD remain closely constrained by the specialist teacher's support.
At 4B and 9B, where the specialist teachers succeed across all six categories, strong MOPD students match or slightly surpass the teacher, led by 4B ExOPD at 76.43\% versus 72.68\% and 9B Latent-MOPD at 63.39\% versus 62.68\%.
In contrast, 9B ExOPD at 44.64\%, 4B and 9B MOPD-Router at 43.57\% and 37.50\%, and 9B TrustMOPD at 26.25\% degrade sharply across categories, especially on multi-step cleaning, thermal-manipulation, and two-object tasks.

\subsection{Search-QA Source-Dataset Breakdown}
\label{app:searchqa-sub}

\begin{table*}[!tp]
\centering
\begingroup
\definecolor{MainTableInk}{HTML}{2A2444}
\definecolor{MainTableAccent}{HTML}{43389B}
\definecolor{MainTableMuted}{HTML}{726C84}
\definecolor{MainTableTopFill}{HTML}{ECEAF6}
\definecolor{MainTableBand}{HTML}{E3DFF2}
\definecolor{MainTableHeader}{HTML}{F5F4F0}
\definecolor{MainTableFocus}{HTML}{F3F1FA}
\definecolor{MainTableBestFill}{HTML}{DDD7F5}

\newcommand{\MainTableValue}[2]{$#1_{\textcolor{MainTableMuted}{\pm #2}}$}
\newcommand{\MainTableBest}[1]{\textcolor{MainTableAccent}{\mathbf{#1}}}
\newcommand{\MainTableModel}[1]{\textcolor{MainTableInk}{\textbf{#1}}}
\scriptsize
\setlength{\tabcolsep}{3.3pt}\setlength{\aboverulesep}{0pt}\setlength{\belowrulesep}{0pt}\setlength{\extrarowheight}{0.8pt}\renewcommand{\arraystretch}{1.05}
\arrayrulecolor{MainTableInk}
\resizebox{\textwidth}{!}{%
\begin{tabular}{lccccccc>{\columncolor{MainTableFocus}}c}
\toprule
\rowcolor{MainTableTopFill}{\color{MainTableInk}\bfseries Method} & {\color{MainTableInk}\bfseries NQ} & {\color{MainTableInk}\bfseries TriviaQA} & {\color{MainTableInk}\bfseries PopQA} & {\color{MainTableInk}\bfseries HotpotQA} & {\color{MainTableInk}\bfseries 2WikiMultiHopQA} & {\color{MainTableInk}\bfseries MuSiQue} & {\color{MainTableInk}\bfseries Bamboogle} & {\color{MainTableInk}\bfseries Overall} \\
\midrule
\rowcolor{MainTableBand}\multicolumn{9}{l}{\MainTableModel{Qwen3.5-2B}} \\
\rowcolor{MainTableHeader}\textit{Pretrained} & \MainTableValue{9.80}{0.43} & \MainTableValue{23.90}{1.40} & \MainTableValue{12.25}{1.43} & \MainTableValue{11.60}{0.43} & \MainTableValue{23.10}{1.91} & \MainTableValue{2.70}{0.66} & \MainTableValue{10.00}{1.90} & \MainTableValue{13.74}{0.31} \\
\rowcolor{MainTableHeader}\textit{Domain Teachers} & \MainTableValue{36.40}{0.16} & \MainTableValue{54.90}{0.20} & \MainTableValue{46.45}{0.25} & \MainTableValue{29.65}{0.44} & \MainTableValue{23.20}{0.28} & \MainTableValue{7.10}{0.38} & \MainTableValue{11.60}{0.80} & \MainTableValue{32.10}{0.11} \\
OPD (Sampled) & \MainTableValue{37.95}{0.41} & \MainTableValue{54.60}{0.36} & \MainTableValue{46.15}{0.41} & \MainTableValue{27.75}{0.30} & \MainTableValue{23.45}{0.19} & \MainTableValue{5.90}{0.12} & \MainTableValue{\MainTableBest{11.20}}{0.00} & \MainTableValue{31.78}{0.10} \\
OPD (Student Top-K) & \MainTableValue{37.85}{0.19} & \MainTableValue{55.05}{0.50} & \MainTableValue{46.25}{0.19} & \MainTableValue{27.00}{0.16} & \MainTableValue{\MainTableBest{28.30}}{0.26} & \MainTableValue{6.40}{0.00} & \MainTableValue{10.00}{0.46} & \MainTableValue{32.54}{0.08} \\
OPD (Teacher Top-K) & \MainTableValue{4.85}{0.25} & \MainTableValue{19.25}{0.50} & \MainTableValue{11.50}{0.42} & \MainTableValue{13.25}{0.44} & \MainTableValue{24.25}{0.55} & \MainTableValue{2.00}{0.46} & \MainTableValue{5.80}{1.01} & \MainTableValue{12.25}{0.16} \\
ExOPD & \MainTableValue{34.70}{0.48} & \MainTableValue{\MainTableBest{56.45}}{0.34} & \MainTableValue{47.95}{0.30} & \MainTableValue{28.25}{0.30} & \MainTableValue{23.45}{0.53} & \MainTableValue{6.55}{0.41} & \MainTableValue{10.20}{0.40} & \MainTableValue{31.98}{0.17} \\
EOPD & \MainTableValue{\underline{38.15}}{0.77} & \MainTableValue{\underline{56.25}}{0.25} & \MainTableValue{\MainTableBest{49.60}}{0.16} & \MainTableValue{\MainTableBest{29.70}}{0.74} & \MainTableValue{24.95}{0.96} & \MainTableValue{\underline{7.20}}{0.16} & \MainTableValue{10.60}{0.40} & \MainTableValue{\MainTableBest{33.36}}{0.29} \\
AOPD & \MainTableValue{35.95}{0.50} & \MainTableValue{54.80}{0.43} & \MainTableValue{46.50}{0.50} & \MainTableValue{28.85}{0.57} & \MainTableValue{25.70}{0.50} & \MainTableValue{\MainTableBest{7.30}}{0.26} & \MainTableValue{10.40}{0.65} & \MainTableValue{32.27}{0.14} \\
vOPD & \MainTableValue{38.00}{0.59} & \MainTableValue{55.35}{0.34} & \MainTableValue{46.95}{0.10} & \MainTableValue{28.90}{0.48} & \MainTableValue{23.90}{0.12} & \MainTableValue{5.70}{0.12} & \MainTableValue{\MainTableBest{11.20}}{0.65} & \MainTableValue{32.26}{0.12} \\
Latent-MOPD & \MainTableValue{37.35}{0.25} & \MainTableValue{55.95}{0.19} & \MainTableValue{\underline{49.10}}{0.35} & \MainTableValue{29.05}{0.10} & \MainTableValue{27.10}{0.50} & \MainTableValue{\underline{7.20}}{0.28} & \MainTableValue{10.60}{0.77} & \MainTableValue{\underline{33.34}}{0.20} \\
MOPD-Router & \MainTableValue{33.75}{0.41} & \MainTableValue{53.85}{0.68} & \MainTableValue{47.10}{0.48} & \MainTableValue{\underline{29.15}}{0.82} & \MainTableValue{\underline{28.15}}{1.04} & \MainTableValue{6.35}{0.81} & \MainTableValue{\underline{11.00}}{0.40} & \MainTableValue{32.18}{0.42} \\
TrustMOPD & \MainTableValue{\MainTableBest{38.40}}{0.28} & \MainTableValue{55.30}{0.38} & \MainTableValue{47.65}{0.19} & \MainTableValue{29.00}{0.16} & \MainTableValue{20.90}{0.35} & \MainTableValue{7.00}{0.16} & \MainTableValue{\MainTableBest{11.20}}{0.00} & \MainTableValue{32.17}{0.10} \\[1.2pt]
\midrule
\rowcolor{MainTableBand}\multicolumn{9}{l}{\MainTableModel{Qwen3.5-4B}} \\
\rowcolor{MainTableHeader}\textit{Pretrained} & \MainTableValue{16.70}{1.59} & \MainTableValue{46.85}{0.44} & \MainTableValue{20.50}{0.78} & \MainTableValue{21.15}{0.89} & \MainTableValue{27.80}{1.34} & \MainTableValue{5.70}{1.01} & \MainTableValue{34.00}{1.67} & \MainTableValue{23.55}{0.54} \\
\rowcolor{MainTableHeader}\textit{Domain Teachers} & \MainTableValue{40.60}{0.59} & \MainTableValue{64.65}{0.76} & \MainTableValue{43.60}{0.69} & \MainTableValue{42.95}{0.82} & \MainTableValue{37.40}{1.77} & \MainTableValue{19.65}{1.09} & \MainTableValue{41.40}{0.77} & \MainTableValue{41.47}{0.30} \\
OPD (Sampled) & \MainTableValue{39.15}{0.30} & \MainTableValue{64.15}{0.77} & \MainTableValue{43.10}{0.20} & \MainTableValue{\underline{44.65}}{0.94} & \MainTableValue{37.55}{1.39} & \MainTableValue{19.10}{0.89} & \MainTableValue{42.80}{2.31} & \MainTableValue{41.34}{0.26} \\
OPD (Student Top-K) & \MainTableValue{39.90}{0.48} & \MainTableValue{64.25}{1.80} & \MainTableValue{42.60}{0.16} & \MainTableValue{44.00}{0.43} & \MainTableValue{38.40}{1.16} & \MainTableValue{\underline{19.90}}{0.82} & \MainTableValue{42.20}{1.01} & \MainTableValue{41.54}{0.30} \\
OPD (Teacher Top-K) & \MainTableValue{40.10}{0.87} & \MainTableValue{63.85}{0.96} & \MainTableValue{43.00}{0.78} & \MainTableValue{44.30}{1.04} & \MainTableValue{\underline{38.70}}{0.42} & \MainTableValue{19.00}{0.16} & \MainTableValue{\MainTableBest{43.60}}{4.78} & \MainTableValue{41.58}{0.50} \\
ExOPD & \MainTableValue{39.35}{0.72} & \MainTableValue{63.80}{0.40} & \MainTableValue{\MainTableBest{44.00}}{1.23} & \MainTableValue{43.90}{1.25} & \MainTableValue{38.40}{0.46} & \MainTableValue{\MainTableBest{20.00}}{1.41} & \MainTableValue{42.20}{1.20} & \MainTableValue{41.60}{0.39} \\
EOPD & \MainTableValue{39.80}{1.12} & \MainTableValue{\MainTableBest{64.70}}{0.82} & \MainTableValue{\underline{43.90}}{0.66} & \MainTableValue{43.65}{0.82} & \MainTableValue{38.40}{0.85} & \MainTableValue{19.50}{0.66} & \MainTableValue{42.40}{2.35} & \MainTableValue{\underline{41.69}}{0.36} \\
AOPD & \MainTableValue{39.30}{1.37} & \MainTableValue{\underline{64.35}}{0.70} & \MainTableValue{43.35}{0.44} & \MainTableValue{\MainTableBest{44.70}}{0.12} & \MainTableValue{38.20}{1.21} & \MainTableValue{18.85}{1.28} & \MainTableValue{\underline{43.20}}{1.13} & \MainTableValue{41.53}{0.43} \\
vOPD & \MainTableValue{\MainTableBest{40.60}}{0.94} & \MainTableValue{\underline{64.35}}{1.94} & \MainTableValue{\MainTableBest{44.00}}{1.26} & \MainTableValue{44.30}{0.66} & \MainTableValue{37.65}{0.10} & \MainTableValue{19.25}{1.07} & \MainTableValue{42.20}{0.40} & \MainTableValue{\MainTableBest{41.71}}{0.61} \\
Latent-MOPD & \MainTableValue{\underline{40.45}}{0.50} & \MainTableValue{\underline{64.35}}{0.55} & \MainTableValue{43.15}{0.93} & \MainTableValue{44.30}{0.82} & \MainTableValue{37.60}{0.82} & \MainTableValue{19.70}{1.00} & \MainTableValue{\MainTableBest{43.60}}{1.39} & \MainTableValue{41.67}{0.48} \\
MOPD-Router & \MainTableValue{25.25}{1.47} & \MainTableValue{53.85}{1.00} & \MainTableValue{32.55}{0.87} & \MainTableValue{26.35}{0.44} & \MainTableValue{32.20}{1.12} & \MainTableValue{7.45}{0.57} & \MainTableValue{37.00}{0.77} & \MainTableValue{29.90}{0.65} \\
TrustMOPD & \MainTableValue{39.10}{0.26} & \MainTableValue{63.70}{0.70} & \MainTableValue{43.30}{0.94} & \MainTableValue{43.95}{0.93} & \MainTableValue{\MainTableBest{40.15}}{0.66} & \MainTableValue{19.35}{0.76} & \MainTableValue{39.40}{1.01} & \MainTableValue{41.50}{0.11} \\[1.2pt]
\midrule
\rowcolor{MainTableBand}\multicolumn{9}{l}{\MainTableModel{Qwen3.5-9B}} \\
\rowcolor{MainTableHeader}\textit{Pretrained} & \MainTableValue{18.50}{0.81} & \MainTableValue{56.00}{0.52} & \MainTableValue{23.80}{1.07} & \MainTableValue{20.95}{0.57} & \MainTableValue{30.45}{1.46} & \MainTableValue{7.05}{0.19} & \MainTableValue{42.80}{1.39} & \MainTableValue{26.79}{0.15} \\
\rowcolor{MainTableHeader}\textit{Domain Teachers} & \MainTableValue{47.55}{0.66} & \MainTableValue{67.70}{0.48} & \MainTableValue{54.50}{0.62} & \MainTableValue{47.85}{0.76} & \MainTableValue{45.60}{0.23} & \MainTableValue{21.90}{0.96} & \MainTableValue{46.20}{0.77} & \MainTableValue{47.46}{0.05} \\
OPD (Sampled) & \MainTableValue{\underline{47.70}}{0.60} & \MainTableValue{66.65}{0.53} & \MainTableValue{52.60}{0.43} & \MainTableValue{\underline{48.55}}{1.00} & \MainTableValue{\MainTableBest{47.60}}{1.08} & \MainTableValue{21.55}{0.34} & \MainTableValue{45.20}{1.90} & \MainTableValue{47.35}{0.37} \\
OPD (Student Top-K) & \MainTableValue{47.60}{0.73} & \MainTableValue{67.45}{1.04} & \MainTableValue{52.50}{0.68} & \MainTableValue{47.00}{0.52} & \MainTableValue{44.95}{0.76} & \MainTableValue{\MainTableBest{23.40}}{0.63} & \MainTableValue{44.60}{2.39} & \MainTableValue{47.05}{0.25} \\
OPD (Teacher Top-K) & \MainTableValue{46.40}{0.78} & \MainTableValue{67.40}{0.43} & \MainTableValue{\underline{53.25}}{0.57} & \MainTableValue{48.35}{1.09} & \MainTableValue{\underline{47.30}}{0.60} & \MainTableValue{\underline{22.75}}{1.33} & \MainTableValue{44.40}{1.03} & \MainTableValue{\underline{47.45}}{0.28} \\
ExOPD & \MainTableValue{46.80}{0.85} & \MainTableValue{66.95}{0.76} & \MainTableValue{52.65}{0.81} & \MainTableValue{48.30}{0.90} & \MainTableValue{46.55}{0.77} & \MainTableValue{20.00}{0.49} & \MainTableValue{44.60}{1.20} & \MainTableValue{46.78}{0.40} \\
EOPD & \MainTableValue{47.05}{0.53} & \MainTableValue{66.35}{0.47} & \MainTableValue{51.50}{0.74} & \MainTableValue{48.40}{0.57} & \MainTableValue{40.90}{0.84} & \MainTableValue{\underline{22.75}}{1.04} & \MainTableValue{\underline{45.40}}{1.37} & \MainTableValue{46.13}{0.24} \\
AOPD & \MainTableValue{46.60}{0.57} & \MainTableValue{67.00}{0.36} & \MainTableValue{52.45}{0.72} & \MainTableValue{47.70}{1.43} & \MainTableValue{45.75}{1.00} & \MainTableValue{20.90}{0.68} & \MainTableValue{43.00}{1.77} & \MainTableValue{46.58}{0.33} \\
vOPD & \MainTableValue{45.55}{0.34} & \MainTableValue{\MainTableBest{68.45}}{0.57} & \MainTableValue{52.20}{0.59} & \MainTableValue{46.45}{1.10} & \MainTableValue{44.15}{1.02} & \MainTableValue{22.55}{1.05} & \MainTableValue{\MainTableBest{47.20}}{1.85} & \MainTableValue{46.58}{0.42} \\
Latent-MOPD & \MainTableValue{\MainTableBest{48.50}}{0.58} & \MainTableValue{\underline{67.55}}{0.60} & \MainTableValue{\MainTableBest{53.85}}{0.60} & \MainTableValue{\MainTableBest{48.80}}{0.57} & \MainTableValue{45.50}{0.87} & \MainTableValue{22.35}{0.53} & \MainTableValue{41.60}{0.65} & \MainTableValue{\MainTableBest{47.51}}{0.39} \\
MOPD-Router & \MainTableValue{42.85}{1.04} & \MainTableValue{65.90}{0.70} & \MainTableValue{47.90}{1.05} & \MainTableValue{45.50}{0.48} & \MainTableValue{38.10}{1.27} & \MainTableValue{19.65}{1.51} & \MainTableValue{43.60}{1.67} & \MainTableValue{43.33}{0.25} \\
TrustMOPD & \MainTableValue{46.40}{0.59} & \MainTableValue{66.55}{0.87} & \MainTableValue{52.85}{0.60} & \MainTableValue{46.25}{0.77} & \MainTableValue{45.20}{1.37} & \MainTableValue{21.85}{0.44} & \MainTableValue{44.60}{0.40} & \MainTableValue{46.44}{0.18} \\[1.2pt]
\bottomrule\end{tabular}%
}\arrayrulecolor{black}\par\endgroup
\caption{Exact-match accuracy in percent, reporting mean$_{\pm\mathrm{SD}}$ over 4 seeds, across the seven Search-QA sources comprising 500 questions each for NQ, TriviaQA, PopQA, HotpotQA, 2WikiMultiHopQA, and MuSiQue and 125 for Bamboogle, alongside question-weighted Overall accuracy across all 3{,}125 questions at step 300.}
\label{tab:app_searchqa_subsets}\end{table*}

Table~\ref{tab:app_searchqa_subsets} reports exact-match accuracy across the three single-hop subsets NQ, TriviaQA, and PopQA and the four multi-hop subsets HotpotQA, 2WikiMultiHopQA, MuSiQue, and Bamboogle of Search-QA.
Following the standard Search-R1 training split of NQ and HotpotQA queries, most consolidated students transfer nearly the full teacher improvement to the five out-of-distribution TriviaQA, PopQA, 2WikiMultiHopQA, MuSiQue, and Bamboogle subsets at every model size.
The main exceptions are 2B OPD (Teacher Top-K) at 12.25\% overall, which falls below the pretrained backbone on five of the seven subsets and scores only 4.85\% on NQ versus 37.95\% for 2B OPD (Sampled), together with 4B and 9B MOPD-Router at 29.90\% and 43.33\% overall versus 41.47\% and 47.46\% for the corresponding teachers.

\subsection{WebShop, IFEval, and IFBench Multi-Criterion Results}
\label{app:multi-criteria}

\begin{table*}[!tp]
\centering
\begingroup
\definecolor{MainTableInk}{HTML}{2A2444}
\definecolor{MainTableAccent}{HTML}{43389B}
\definecolor{MainTableMuted}{HTML}{726C84}
\definecolor{MainTableTopFill}{HTML}{ECEAF6}
\definecolor{MainTableBand}{HTML}{E3DFF2}
\definecolor{MainTableHeader}{HTML}{F5F4F0}
\definecolor{MainTableFocus}{HTML}{F3F1FA}
\definecolor{MainTableBestFill}{HTML}{DDD7F5}

\newcommand{\MainTableValue}[2]{$#1_{\textcolor{MainTableMuted}{\pm #2}}$}
\newcommand{\MainTableBest}[1]{\textcolor{MainTableAccent}{\mathbf{#1}}}
\newcommand{\MainTableModel}[1]{\textcolor{MainTableInk}{\textbf{#1}}}
\scriptsize
\setlength{\tabcolsep}{3.0pt}\setlength{\aboverulesep}{0pt}\setlength{\belowrulesep}{0pt}\setlength{\extrarowheight}{0.8pt}\renewcommand{\arraystretch}{1.06}
\resizebox{\textwidth}{!}{%
\arrayrulecolor{MainTableInk}
\begin{tabular}{lcc cccc cccc}
\toprule
\rowcolor{MainTableTopFill} & \multicolumn{2}{c}{\color{MainTableInk}\bfseries WebShop} & \multicolumn{4}{c}{\color{MainTableInk}\bfseries IFEval} & \multicolumn{4}{c}{\color{MainTableInk}\bfseries IFBench} \\
\cmidrule(lr){2-3}\cmidrule(lr){4-7}\cmidrule(lr){8-11}
\rowcolor{MainTableTopFill}{\color{MainTableInk}\bfseries Method} & {\color{MainTableInk}\bfseries \makecell{Task\\Score}} & {\color{MainTableInk}\bfseries \makecell{Strict\\Acc.}} & {\color{MainTableInk}\bfseries \makecell{Prompt\\Strict}} & {\color{MainTableInk}\bfseries \makecell{Instruction\\Strict}} & {\color{MainTableInk}\bfseries \makecell{Prompt\\Loose}} & {\color{MainTableInk}\bfseries \makecell{Instruction\\Loose}} & {\color{MainTableInk}\bfseries \makecell{Prompt\\Strict}} & {\color{MainTableInk}\bfseries \makecell{Instruction\\Strict}} & {\color{MainTableInk}\bfseries \makecell{Prompt\\Loose}} & {\color{MainTableInk}\bfseries \makecell{Instruction\\Loose}} \\
\midrule
\rowcolor{MainTableBand}\multicolumn{11}{l}{\MainTableModel{Qwen3.5-2B}} \\
\rowcolor{MainTableHeader}\textit{Pretrained} & \MainTableValue{5.40}{1.25} & \MainTableValue{1.37}{0.75} & \MainTableValue{67.33}{0.90} & \MainTableValue{75.75}{0.83} & \MainTableValue{71.35}{0.84} & \MainTableValue{79.38}{0.84} & \MainTableValue{25.25}{1.95} & \MainTableValue{27.11}{2.07} & \MainTableValue{29.33}{0.90} & \MainTableValue{32.05}{0.73} \\
\rowcolor{MainTableHeader}\textit{Domain Teachers} & \MainTableValue{81.46}{0.92} & \MainTableValue{66.02}{0.78} & \MainTableValue{79.21}{0.44} & \MainTableValue{85.43}{0.35} & \MainTableValue{82.39}{0.32} & \MainTableValue{87.71}{0.32} & \MainTableValue{47.08}{2.22} & \MainTableValue{49.27}{1.88} & \MainTableValue{49.50}{2.35} & \MainTableValue{52.54}{2.28} \\
OPD (Sampled) & \MainTableValue{71.76}{1.22} & \MainTableValue{57.42}{1.35} & \MainTableValue{76.06}{0.57} & \MainTableValue{82.19}{0.23} & \MainTableValue{78.97}{0.41} & \MainTableValue{84.74}{0.33} & \MainTableValue{42.67}{1.12} & \MainTableValue{45.35}{0.63} & \MainTableValue{46.50}{1.23} & \MainTableValue{50.00}{1.03} \\
OPD (Student Top-K) & \MainTableValue{\MainTableBest{81.69}}{1.21} & \MainTableValue{\MainTableBest{67.97}}{1.43} & \MainTableValue{\underline{78.83}}{0.49} & \MainTableValue{84.50}{0.34} & \MainTableValue{80.92}{0.89} & \MainTableValue{86.24}{0.70} & \MainTableValue{46.92}{1.37} & \MainTableValue{48.04}{1.84} & \MainTableValue{\underline{50.25}}{1.34} & \MainTableValue{\underline{53.12}}{1.65} \\
OPD (Teacher Top-K) & \MainTableValue{79.40}{0.74} & \MainTableValue{\underline{63.87}}{0.75} & \MainTableValue{\MainTableBest{78.88}}{0.63} & \MainTableValue{\underline{84.77}}{0.45} & \MainTableValue{\MainTableBest{81.89}}{0.45} & \MainTableValue{\MainTableBest{87.50}}{0.15} & \MainTableValue{\underline{47.08}}{1.26} & \MainTableValue{\MainTableBest{49.42}}{1.21} & \MainTableValue{\MainTableBest{50.50}}{1.04} & \MainTableValue{\MainTableBest{53.92}}{0.73} \\
ExOPD & \MainTableValue{\underline{80.27}}{0.43} & \MainTableValue{62.70}{0.75} & \MainTableValue{75.65}{0.73} & \MainTableValue{82.67}{0.57} & \MainTableValue{78.93}{0.66} & \MainTableValue{85.37}{0.51} & \MainTableValue{44.58}{1.73} & \MainTableValue{46.88}{1.24} & \MainTableValue{47.50}{1.04} & \MainTableValue{50.87}{0.79} \\
EOPD & \MainTableValue{0.00}{0.00} & \MainTableValue{0.00}{0.00} & \MainTableValue{76.02}{0.97} & \MainTableValue{82.58}{0.96} & \MainTableValue{78.33}{0.98} & \MainTableValue{84.41}{0.75} & \MainTableValue{43.58}{0.74} & \MainTableValue{46.22}{0.92} & \MainTableValue{46.92}{1.10} & \MainTableValue{49.93}{0.96} \\
AOPD & \MainTableValue{58.72}{1.82} & \MainTableValue{46.68}{1.17} & \MainTableValue{\MainTableBest{78.88}}{0.63} & \MainTableValue{\MainTableBest{85.13}}{0.72} & \MainTableValue{\underline{81.61}}{0.61} & \MainTableValue{\underline{87.26}}{0.64} & \MainTableValue{\MainTableBest{47.33}}{0.86} & \MainTableValue{\MainTableBest{49.42}}{0.71} & \MainTableValue{50.00}{1.56} & \MainTableValue{\underline{53.12}}{1.31} \\
vOPD & \MainTableValue{0.00}{0.00} & \MainTableValue{0.00}{0.00} & \MainTableValue{75.14}{0.44} & \MainTableValue{81.83}{0.37} & \MainTableValue{78.00}{0.58} & \MainTableValue{84.14}{0.49} & \MainTableValue{42.08}{0.74} & \MainTableValue{43.90}{0.75} & \MainTableValue{45.33}{0.67} & \MainTableValue{48.47}{0.65} \\
Latent-MOPD & \MainTableValue{28.54}{3.09} & \MainTableValue{20.90}{2.06} & \MainTableValue{77.40}{1.26} & \MainTableValue{84.17}{0.78} & \MainTableValue{80.04}{1.12} & \MainTableValue{86.12}{0.69} & \MainTableValue{40.50}{2.01} & \MainTableValue{42.66}{2.06} & \MainTableValue{44.33}{1.47} & \MainTableValue{48.18}{1.26} \\
MOPD-Router & \MainTableValue{79.60}{0.88} & \MainTableValue{63.09}{0.39} & \MainTableValue{72.41}{1.15} & \MainTableValue{79.74}{0.74} & \MainTableValue{76.02}{0.74} & \MainTableValue{82.76}{0.75} & \MainTableValue{32.83}{1.99} & \MainTableValue{35.39}{2.07} & \MainTableValue{38.00}{2.09} & \MainTableValue{41.93}{1.99} \\
TrustMOPD & \MainTableValue{62.34}{1.24} & \MainTableValue{49.61}{0.78} & \MainTableValue{77.45}{1.15} & \MainTableValue{83.51}{0.65} & \MainTableValue{80.50}{1.26} & \MainTableValue{86.18}{0.73} & \MainTableValue{46.42}{0.63} & \MainTableValue{\underline{48.55}}{1.23} & \MainTableValue{49.67}{0.47} & \MainTableValue{52.91}{0.98} \\[1.2pt]
\midrule
\rowcolor{MainTableBand}\multicolumn{11}{l}{\MainTableModel{Qwen3.5-4B}} \\
\rowcolor{MainTableHeader}\textit{Pretrained} & \MainTableValue{7.99}{1.61} & \MainTableValue{4.49}{0.75} & \MainTableValue{80.45}{1.02} & \MainTableValue{86.30}{0.71} & \MainTableValue{84.33}{0.89} & \MainTableValue{89.33}{0.35} & \MainTableValue{29.08}{1.07} & \MainTableValue{31.90}{0.80} & \MainTableValue{33.58}{0.83} & \MainTableValue{36.70}{1.10} \\
\rowcolor{MainTableHeader}\textit{Domain Teachers} & \MainTableValue{60.19}{2.22} & \MainTableValue{48.44}{1.69} & \MainTableValue{85.07}{0.76} & \MainTableValue{89.66}{0.69} & \MainTableValue{86.74}{0.57} & \MainTableValue{91.04}{0.54} & \MainTableValue{50.25}{1.34} & \MainTableValue{54.07}{1.52} & \MainTableValue{53.75}{1.89} & \MainTableValue{58.07}{1.73} \\
OPD (Sampled) & \MainTableValue{62.65}{2.71} & \MainTableValue{50.00}{2.12} & \MainTableValue{\underline{85.91}}{0.51} & \MainTableValue{90.02}{0.38} & \MainTableValue{87.34}{0.24} & \MainTableValue{91.10}{0.25} & \MainTableValue{49.67}{0.47} & \MainTableValue{52.25}{0.37} & \MainTableValue{51.92}{0.92} & \MainTableValue{55.16}{0.80} \\
OPD (Student Top-K) & \MainTableValue{63.45}{1.15} & \MainTableValue{\underline{51.37}}{1.33} & \MainTableValue{83.55}{0.26} & \MainTableValue{88.34}{0.38} & \MainTableValue{85.21}{0.40} & \MainTableValue{89.81}{0.29} & \MainTableValue{\underline{50.67}}{1.66} & \MainTableValue{53.34}{1.72} & \MainTableValue{52.17}{1.50} & \MainTableValue{55.67}{1.47} \\
OPD (Teacher Top-K) & \MainTableValue{61.83}{1.31} & \MainTableValue{49.22}{1.43} & \MainTableValue{84.57}{0.53} & \MainTableValue{89.18}{0.25} & \MainTableValue{86.32}{0.54} & \MainTableValue{90.56}{0.25} & \MainTableValue{49.00}{1.80} & \MainTableValue{52.54}{1.83} & \MainTableValue{51.58}{1.42} & \MainTableValue{55.60}{1.39} \\
ExOPD & \MainTableValue{\underline{65.37}}{0.89} & \MainTableValue{50.78}{0.90} & \MainTableValue{83.46}{0.92} & \MainTableValue{88.10}{0.63} & \MainTableValue{85.03}{0.84} & \MainTableValue{89.45}{0.51} & \MainTableValue{\MainTableBest{51.17}}{1.23} & \MainTableValue{\MainTableBest{53.85}}{1.12} & \MainTableValue{\MainTableBest{53.42}}{1.45} & \MainTableValue{\underline{56.69}}{1.54} \\
EOPD & \MainTableValue{63.19}{1.02} & \MainTableValue{49.61}{1.63} & \MainTableValue{84.89}{0.80} & \MainTableValue{89.15}{0.57} & \MainTableValue{86.83}{0.73} & \MainTableValue{90.77}{0.52} & \MainTableValue{49.17}{0.69} & \MainTableValue{52.03}{0.75} & \MainTableValue{52.75}{1.34} & \MainTableValue{56.18}{1.41} \\
AOPD & \MainTableValue{60.36}{1.35} & \MainTableValue{48.63}{1.73} & \MainTableValue{84.80}{1.24} & \MainTableValue{89.39}{0.79} & \MainTableValue{86.46}{0.91} & \MainTableValue{90.62}{0.56} & \MainTableValue{50.58}{0.88} & \MainTableValue{\underline{53.42}}{1.04} & \MainTableValue{52.92}{0.83} & \MainTableValue{56.18}{1.04} \\
vOPD & \MainTableValue{61.36}{1.32} & \MainTableValue{48.44}{3.12} & \MainTableValue{\MainTableBest{86.04}}{0.61} & \MainTableValue{\MainTableBest{90.38}}{0.32} & \MainTableValue{\underline{87.62}}{0.30} & \MainTableValue{\MainTableBest{91.70}}{0.25} & \MainTableValue{49.33}{1.56} & \MainTableValue{53.05}{1.51} & \MainTableValue{51.50}{1.75} & \MainTableValue{55.89}{1.53} \\
Latent-MOPD & \MainTableValue{61.63}{1.75} & \MainTableValue{46.88}{2.30} & \MainTableValue{\MainTableBest{86.04}}{0.78} & \MainTableValue{\underline{90.14}}{0.68} & \MainTableValue{\MainTableBest{87.71}}{0.57} & \MainTableValue{\underline{91.52}}{0.52} & \MainTableValue{48.83}{0.64} & \MainTableValue{51.96}{1.02} & \MainTableValue{\underline{53.00}}{1.70} & \MainTableValue{\MainTableBest{56.76}}{1.60} \\
MOPD-Router & \MainTableValue{51.02}{2.59} & \MainTableValue{39.84}{2.78} & \MainTableValue{84.38}{0.44} & \MainTableValue{88.73}{0.28} & \MainTableValue{86.60}{0.75} & \MainTableValue{90.68}{0.34} & \MainTableValue{38.17}{0.19} & \MainTableValue{41.21}{0.44} & \MainTableValue{40.25}{0.50} & \MainTableValue{44.04}{0.50} \\
TrustMOPD & \MainTableValue{\MainTableBest{76.87}}{1.22} & \MainTableValue{\MainTableBest{54.49}}{0.98} & \MainTableValue{83.46}{0.82} & \MainTableValue{88.46}{0.42} & \MainTableValue{85.40}{0.92} & \MainTableValue{89.87}{0.53} & \MainTableValue{50.00}{1.36} & \MainTableValue{53.05}{0.87} & \MainTableValue{52.50}{1.23} & \MainTableValue{56.03}{0.96} \\[1.2pt]
\midrule
\rowcolor{MainTableBand}\multicolumn{11}{l}{\MainTableModel{Qwen3.5-9B}} \\
\rowcolor{MainTableHeader}\textit{Pretrained} & \MainTableValue{9.57}{2.87} & \MainTableValue{6.05}{3.21} & \MainTableValue{84.10}{0.89} & \MainTableValue{89.09}{0.60} & \MainTableValue{87.75}{0.61} & \MainTableValue{91.79}{0.37} & \MainTableValue{35.58}{1.52} & \MainTableValue{38.88}{1.35} & \MainTableValue{40.33}{1.70} & \MainTableValue{43.53}{1.77} \\
\rowcolor{MainTableHeader}\textit{Domain Teachers} & \MainTableValue{80.43}{0.92} & \MainTableValue{67.19}{0.90} & \MainTableValue{90.43}{0.93} & \MainTableValue{93.34}{0.65} & \MainTableValue{92.84}{1.09} & \MainTableValue{95.11}{0.71} & \MainTableValue{51.33}{2.13} & \MainTableValue{55.09}{1.53} & \MainTableValue{56.50}{1.86} & \MainTableValue{60.17}{1.44} \\
OPD (Sampled) & \MainTableValue{\MainTableBest{83.31}}{1.83} & \MainTableValue{\MainTableBest{68.56}}{1.61} & \MainTableValue{90.34}{0.97} & \MainTableValue{\underline{93.47}}{0.65} & \MainTableValue{\underline{92.56}}{0.79} & \MainTableValue{\underline{95.02}}{0.54} & \MainTableValue{52.25}{0.99} & \MainTableValue{55.60}{1.02} & \MainTableValue{56.00}{0.98} & \MainTableValue{59.74}{0.77} \\
OPD (Student Top-K) & \MainTableValue{77.92}{0.58} & \MainTableValue{65.82}{0.75} & \MainTableValue{89.05}{0.95} & \MainTableValue{92.51}{0.57} & \MainTableValue{92.14}{1.01} & \MainTableValue{94.75}{0.61} & \MainTableValue{52.42}{1.73} & \MainTableValue{56.10}{1.76} & \MainTableValue{56.25}{1.29} & \MainTableValue{60.03}{1.29} \\
OPD (Teacher Top-K) & \MainTableValue{77.95}{0.99} & \MainTableValue{66.80}{0.78} & \MainTableValue{89.00}{0.49} & \MainTableValue{92.45}{0.35} & \MainTableValue{91.36}{0.18} & \MainTableValue{94.22}{0.15} & \MainTableValue{53.33}{2.02} & \MainTableValue{57.05}{1.51} & \MainTableValue{57.42}{1.64} & \MainTableValue{61.05}{1.36} \\
ExOPD & \MainTableValue{77.72}{0.65} & \MainTableValue{64.45}{1.01} & \MainTableValue{89.46}{0.30} & \MainTableValue{92.78}{0.15} & \MainTableValue{91.96}{0.32} & \MainTableValue{94.66}{0.21} & \MainTableValue{50.50}{0.96} & \MainTableValue{53.78}{0.98} & \MainTableValue{55.17}{1.29} & \MainTableValue{58.43}{1.23} \\
EOPD & \MainTableValue{\underline{80.01}}{1.78} & \MainTableValue{67.77}{1.33} & \MainTableValue{89.23}{0.46} & \MainTableValue{92.54}{0.34} & \MainTableValue{91.77}{0.39} & \MainTableValue{94.36}{0.29} & \MainTableValue{53.08}{2.23} & \MainTableValue{56.69}{1.88} & \MainTableValue{56.83}{3.05} & \MainTableValue{60.61}{2.73} \\
AOPD & \MainTableValue{79.99}{0.78} & \MainTableValue{\underline{67.97}}{1.10} & \MainTableValue{89.88}{0.41} & \MainTableValue{93.05}{0.33} & \MainTableValue{91.96}{0.47} & \MainTableValue{94.51}{0.41} & \MainTableValue{\underline{55.42}}{2.91} & \MainTableValue{\underline{58.58}}{2.75} & \MainTableValue{\underline{58.92}}{2.46} & \MainTableValue{\underline{62.35}}{2.14} \\
vOPD & \MainTableValue{74.38}{1.67} & \MainTableValue{62.30}{2.06} & \MainTableValue{\MainTableBest{90.76}}{0.26} & \MainTableValue{\MainTableBest{93.53}}{0.20} & \MainTableValue{\MainTableBest{92.70}}{0.44} & \MainTableValue{\underline{95.02}}{0.23} & \MainTableValue{53.17}{1.11} & \MainTableValue{56.40}{1.26} & \MainTableValue{57.25}{1.62} & \MainTableValue{60.68}{1.62} \\
Latent-MOPD & \MainTableValue{79.57}{1.00} & \MainTableValue{64.45}{1.50} & \MainTableValue{\underline{90.39}}{0.69} & \MainTableValue{93.34}{0.48} & \MainTableValue{\MainTableBest{92.70}}{0.75} & \MainTableValue{\MainTableBest{95.14}}{0.48} & \MainTableValue{\MainTableBest{56.25}}{1.87} & \MainTableValue{\MainTableBest{59.88}}{1.73} & \MainTableValue{\MainTableBest{60.17}}{1.86} & \MainTableValue{\MainTableBest{63.95}}{1.66} \\
MOPD-Router & \MainTableValue{33.88}{1.41} & \MainTableValue{24.02}{1.95} & \MainTableValue{86.88}{0.69} & \MainTableValue{90.89}{0.38} & \MainTableValue{89.93}{0.56} & \MainTableValue{93.14}{0.36} & \MainTableValue{40.67}{0.27} & \MainTableValue{44.98}{0.50} & \MainTableValue{43.58}{0.32} & \MainTableValue{47.97}{0.63} \\
TrustMOPD & \MainTableValue{77.25}{0.88} & \MainTableValue{66.41}{0.64} & \MainTableValue{90.06}{0.79} & \MainTableValue{93.14}{0.57} & \MainTableValue{92.47}{0.95} & \MainTableValue{94.93}{0.67} & \MainTableValue{54.50}{1.37} & \MainTableValue{58.28}{1.35} & \MainTableValue{58.42}{1.10} & \MainTableValue{62.21}{1.03} \\[1.2pt]
\bottomrule\end{tabular}%
}\arrayrulecolor{black}\endgroup
\caption{Multi-criterion evaluation results in percent, reporting mean$_{\pm\mathrm{SD}}$ over 4 seeds at step 300, covering graded Task Score and Strict Goal-Completion Accuracy on WebShop as well as Prompt-Strict, Instruction-Strict, Prompt-Loose, and Instruction-Loose accuracy on IFEval and IFBench.}
\label{tab:app_webshop_if_criteria}\end{table*}

Table~\ref{tab:app_webshop_if_criteria} reports secondary evaluation metrics on WebShop, comparing graded attribute-matching Task Score with strict goal-completion Accuracy, alongside prompt-level and instruction-level strict and loose accuracy on IFEval and IFBench.
Method rankings remain consistent across strict and loose instruction-following criteria at all three scales.
On WebShop, strict goal-completion accuracy closely tracks graded task score across all runs, with 4B TrustMOPD reaching 54.49\% strict completion versus 48.44\% for the 4B specialist teacher and 9B OPD (Sampled) reaching 68.56\% versus 67.19\% for the 9B teacher.

\section{Computational Cost and Evaluation Timing Ledger}
\label{app:compute}

\subsection{Stage-Level and Per-Domain Training Compute}
\label{app:train-compute}

\begin{figure*}[!tp]
\centering
\includegraphics[width=\textwidth]{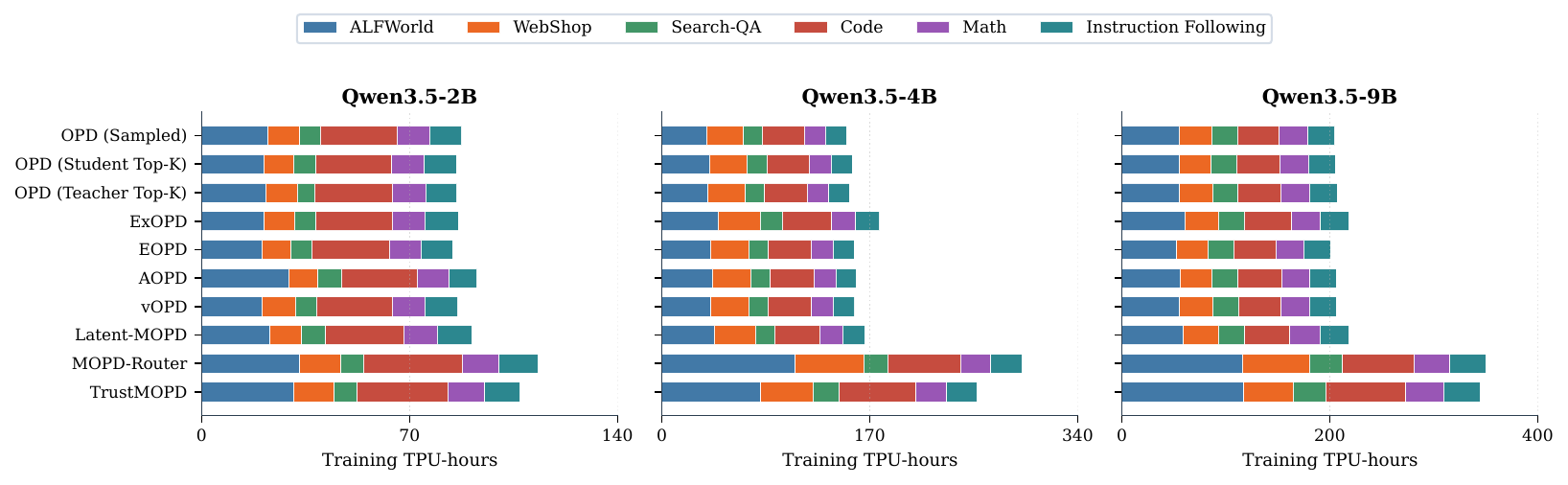}
\caption{Per-domain training cost breakdown in TPU-hours across the 300-step loop for all 10 evaluated methods across Qwen3.5-2B, 4B, and 9B.}
\label{fig:app_domain_tpuh}
\end{figure*}

\begin{figure*}[!tp]
\centering
\includegraphics[width=0.97\textwidth]{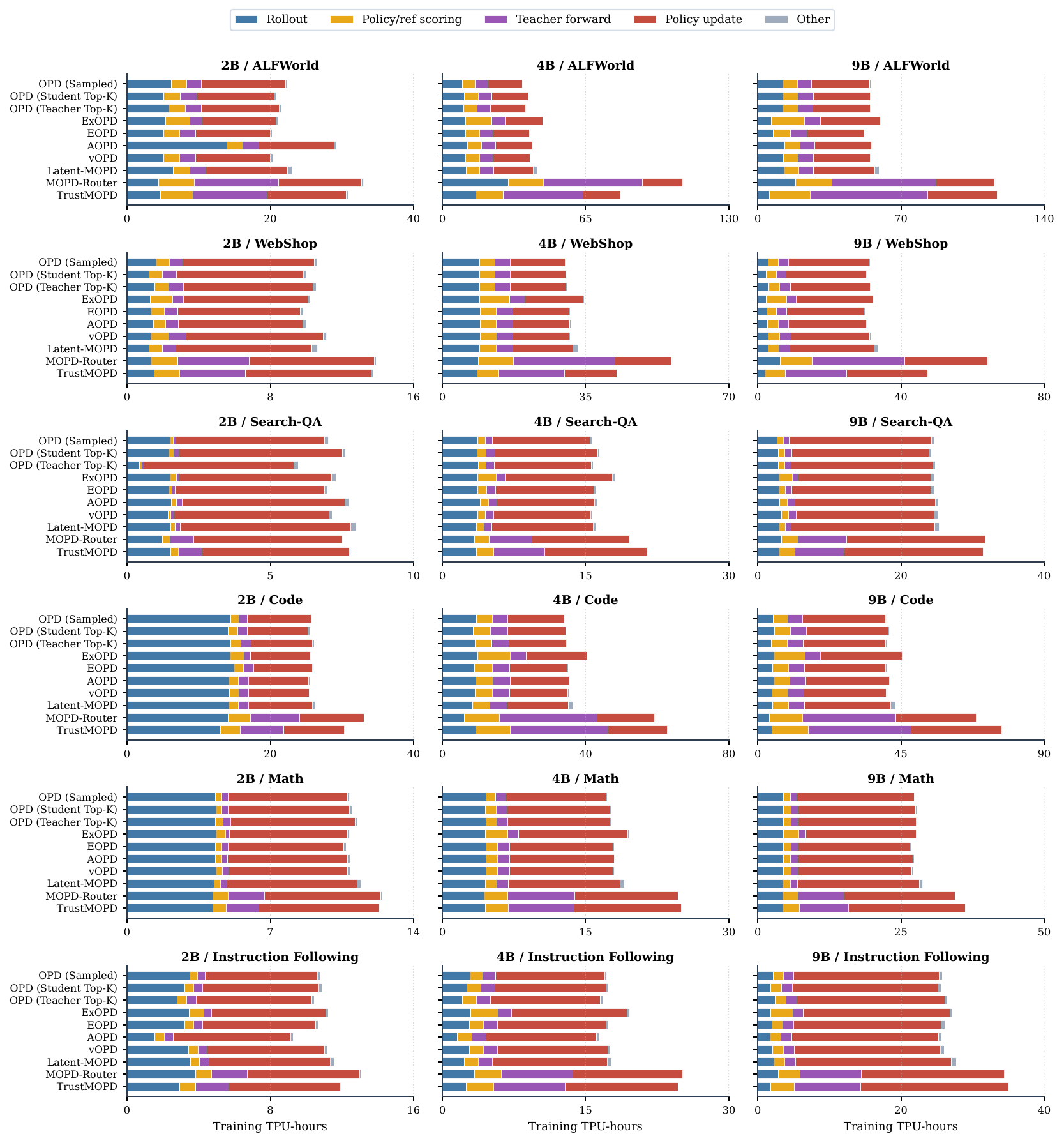}
\caption{Stage-level training cost breakdown in TPU-hours across rollout generation, policy and reference scoring, teacher forward passes, policy updates including weight synchronization, and auxiliary overhead across all six training domains and three model sizes.}
\label{fig:app_stage_tpuh}
\end{figure*}

\begin{table*}[!tp]\centering\scriptsize\setlength{\tabcolsep}{1.5pt}\renewcommand{\arraystretch}{0.92}
\begin{tabular*}{\textwidth}{@{\extracolsep{\fill}}llrrrrrrrr@{}}
\toprule
\textbf{Scale} & \textbf{Method} & \textbf{Rollout} & \textbf{Policy/Ref Scoring} & \textbf{Teacher Forward} & \textbf{Policy Update} & \textbf{(Weight Sync)} & \textbf{Other} & \textbf{Startup/Calib.} & \textbf{Total (TPU-h)} \\
\midrule
2B & OPD (Sampled) & 31.6 (36.1\%) & 4.9 (5.5\%) & 4.9 (5.5\%) & 45.3 (51.8\%) & 12.5 & 0.9 & 1.2 & \textbf{88.7} (1.00$\times$) \\
2B & OPD (Student Top-K) & 29.4 (34.3\%) & 5.4 (6.3\%) & 5.4 (6.3\%) & 44.4 (51.8\%) & 13.0 & 1.1 & 1.3 & \textbf{87.1} (0.98$\times$) \\
2B & OPD (Teacher Top-K) & 29.3 (34.2\%) & 5.5 (6.4\%) & 5.5 (6.4\%) & 44.5 (51.8\%) & 12.8 & 1.1 & 1.3 & \textbf{87.2} (0.98$\times$) \\
2B & ExOPD & 30.3 (35.1\%) & 8.0 (9.3\%) & 3.9 (4.6\%) & 43.2 (50.0\%) & 13.1 & 0.8 & 1.3 & \textbf{87.6} (0.99$\times$) \\
2B & EOPD & 30.3 (35.9\%) & 5.3 (6.2\%) & 5.3 (6.2\%) & 42.6 (50.5\%) & 12.5 & 1.0 & 1.3 & \textbf{85.7} (0.97$\times$) \\
2B & AOPD & 36.9 (39.9\%) & 5.3 (5.7\%) & 5.3 (5.7\%) & 44.1 (47.6\%) & 13.5 & 1.0 & 1.2 & \textbf{93.9} (1.06$\times$) \\
2B & vOPD & 29.8 (34.6\%) & 5.5 (6.4\%) & 5.5 (6.4\%) & 44.3 (51.3\%) & 13.6 & 1.1 & 1.2 & \textbf{87.5} (0.99$\times$) \\
2B & Latent-MOPD & 31.2 (34.3\%) & 5.4 (5.9\%) & 5.4 (5.9\%) & 47.0 (51.7\%) & 15.5 & 2.0 & 1.3 & \textbf{92.2} (1.04$\times$) \\
2B & MOPD-Router & 29.1 (25.7\%) & 11.5 (10.2\%) & 27.2 (24.0\%) & 44.7 (39.5\%) & 12.3 & 0.7 & 1.4 & \textbf{114.5} (1.29$\times$) \\
2B & TrustMOPD & 27.9 (26.0\%) & 10.5 (9.8\%) & 24.4 (22.8\%) & 43.6 (40.7\%) & 11.4 & 0.8 & 5.6 & \textbf{112.8} (1.27$\times$) \\
\midrule
4B & OPD (Sampled) & 38.8 (25.7\%) & 16.9 (11.2\%) & 16.9 (11.2\%) & 77.1 (51.1\%) & 20.4 & 1.1 & 1.3 & \textbf{152.2} (1.00$\times$) \\
4B & OPD (Student Top-K) & 38.1 (24.5\%) & 18.4 (11.8\%) & 18.4 (11.8\%) & 79.3 (51.0\%) & 21.9 & 1.4 & 1.3 & \textbf{156.8} (1.03$\times$) \\
4B & OPD (Teacher Top-K) & 38.1 (24.9\%) & 18.0 (11.7\%) & 18.0 (11.7\%) & 77.9 (50.8\%) & 20.3 & 1.3 & 1.2 & \textbf{154.4} (1.01$\times$) \\
4B & ExOPD & 40.5 (22.7\%) & 35.6 (20.0\%) & 17.4 (9.8\%) & 83.1 (46.7\%) & 21.8 & 1.5 & 1.4 & \textbf{179.4} (1.18$\times$) \\
4B & EOPD & 39.7 (25.2\%) & 18.7 (11.9\%) & 18.7 (11.9\%) & 78.8 (50.0\%) & 20.8 & 1.5 & 1.4 & \textbf{158.8} (1.04$\times$) \\
4B & AOPD & 39.8 (25.1\%) & 18.8 (11.8\%) & 18.8 (11.8\%) & 79.7 (50.3\%) & 20.8 & 1.5 & 1.4 & \textbf{160.0} (1.05$\times$) \\
4B & vOPD & 39.8 (25.2\%) & 18.6 (11.8\%) & 18.6 (11.8\%) & 79.1 (50.1\%) & 20.6 & 1.6 & 1.4 & \textbf{159.1} (1.05$\times$) \\
4B & Latent-MOPD & 38.3 (23.1\%) & 18.7 (11.3\%) & 18.7 (11.3\%) & 84.0 (50.7\%) & 23.8 & 5.9 & 1.3 & \textbf{166.9} (1.10$\times$) \\
4B & MOPD-Router & 55.6 (18.9\%) & 41.1 (14.0\%) & 115.9 (39.4\%) & 80.8 (27.5\%) & 20.6 & 0.7 & 1.8 & \textbf{295.9} (1.94$\times$) \\
4B & TrustMOPD & 43.2 (16.8\%) & 34.8 (13.5\%) & 98.9 (38.4\%) & 80.1 (31.1\%) & 21.2 & 0.7 & 9.2 & \textbf{266.9} (1.75$\times$) \\
\midrule
9B & OPD (Sampled) & 29.3 (14.3\%) & 17.9 (8.8\%) & 17.9 (8.8\%) & 137.2 (67.1\%) & 32.5 & 2.2 & 1.4 & \textbf{206.1} (1.00$\times$) \\
9B & OPD (Student Top-K) & 29.0 (14.1\%) & 18.8 (9.2\%) & 18.8 (9.2\%) & 135.9 (66.3\%) & 30.3 & 2.5 & 1.4 & \textbf{206.4} (1.00$\times$) \\
9B & OPD (Teacher Top-K) & 29.3 (14.2\%) & 19.1 (9.2\%) & 19.1 (9.2\%) & 137.0 (66.3\%) & 30.3 & 2.3 & 1.5 & \textbf{208.2} (1.01$\times$) \\
9B & ExOPD & 23.0 (10.6\%) & 39.4 (18.0\%) & 18.8 (8.6\%) & 134.8 (61.8\%) & 31.6 & 2.2 & 1.6 & \textbf{219.8} (1.07$\times$) \\
9B & EOPD & 23.9 (11.9\%) & 19.7 (9.8\%) & 19.7 (9.8\%) & 134.8 (67.2\%) & 31.8 & 2.6 & 1.5 & \textbf{202.2} (0.98$\times$) \\
9B & AOPD & 30.1 (14.6\%) & 19.1 (9.3\%) & 19.1 (9.3\%) & 135.7 (65.8\%) & 31.4 & 2.3 & 1.4 & \textbf{207.7} (1.01$\times$) \\
9B & vOPD & 29.6 (14.3\%) & 19.4 (9.4\%) & 19.4 (9.4\%) & 135.1 (65.5\%) & 30.0 & 2.6 & 1.4 & \textbf{207.5} (1.01$\times$) \\
9B & Latent-MOPD & 29.7 (13.6\%) & 19.0 (8.7\%) & 19.0 (8.7\%) & 143.2 (65.7\%) & 36.9 & 7.1 & 1.4 & \textbf{219.4} (1.06$\times$) \\
9B & MOPD-Router & 38.8 (11.1\%) & 45.1 (12.9\%) & 129.3 (37.0\%) & 135.8 (38.8\%) & 28.0 & 0.8 & 2.3 & \textbf{352.1} (1.71$\times$) \\
9B & TrustMOPD & 21.1 (6.1\%) & 45.4 (13.2\%) & 131.5 (38.2\%) & 145.4 (42.2\%) & 27.5 & 0.9 & 10.3 & \textbf{354.5} (1.72$\times$) \\
\midrule
\multicolumn{2}{l}{\textbf{Total (30 runs)}} & \textbf{1,001.4} & \textbf{569.8} & \textbf{865.7} & \textbf{2,618.6} & \textbf{652.7} & \textbf{53.3} & \textbf{62.8} & \textbf{5,171.5} \\
\bottomrule\end{tabular*}
\caption{Stage-level training cost breakdown in TPU-hours across all 30 runs, where percentages are relative to the 300-step loop, Weight Sync is a sub-component of Policy Update, Other records auxiliary per-step overhead, Startup/Calib.\ sums initial startup and offline TrustMOPD calibration, and total cost ratios are relative to OPD (Sampled) within each model size. Row and column totals and cost ratios are computed from unrounded timings before rounding.}
\label{tab:app_train_stage_tpuh}\end{table*}

\begin{table*}[!tp]\centering\scriptsize\setlength{\tabcolsep}{1.8pt}\renewcommand{\arraystretch}{0.92}
\begin{tabular*}{\textwidth}{@{\extracolsep{\fill}}llrrrrrrrr@{}}
\toprule
\textbf{Scale} & \textbf{Method} & \textbf{Math} & \textbf{Code} & \textbf{Instruction Following} & \textbf{ALFWorld} & \textbf{WebShop} & \textbf{Search-QA} & \textbf{Startup/Calib.} & \textbf{Total (TPU-h)} \\
\midrule
2B & OPD (Sampled) & 10.9 (12\%) & 25.8 (30\%) & 10.8 (12\%) & 22.4 (26\%) & 10.6 (12\%) & 7.0 (8\%) & 1.2 & \textbf{88.7} \\
2B & OPD (Student Top-K) & 11.0 (13\%) & 25.5 (30\%) & 10.9 (13\%) & 20.8 (24\%) & 10.0 (12\%) & 7.6 (9\%) & 1.3 & \textbf{87.1} \\
2B & OPD (Teacher Top-K) & 11.3 (13\%) & 26.1 (30\%) & 10.4 (12\%) & 21.5 (25\%) & 10.6 (12\%) & 6.0 (7\%) & 1.3 & \textbf{87.2} \\
2B & ExOPD & 10.9 (13\%) & 25.7 (30\%) & 11.2 (13\%) & 21.0 (24\%) & 10.2 (12\%) & 7.3 (8\%) & 1.3 & \textbf{87.6} \\
2B & EOPD & 10.7 (13\%) & 26.1 (31\%) & 10.7 (13\%) & 20.2 (24\%) & 9.8 (12\%) & 7.0 (8\%) & 1.3 & \textbf{85.7} \\
2B & AOPD & 10.9 (12\%) & 25.5 (28\%) & 9.3 (10\%) & 29.2 (32\%) & 10.0 (11\%) & 7.8 (8\%) & 1.2 & \textbf{93.9} \\
2B & vOPD & 10.9 (13\%) & 25.6 (30\%) & 11.2 (13\%) & 20.3 (24\%) & 11.1 (13\%) & 7.2 (8\%) & 1.2 & \textbf{87.5} \\
2B & Latent-MOPD & 11.4 (13\%) & 26.3 (29\%) & 11.6 (13\%) & 23.0 (25\%) & 10.6 (12\%) & 8.0 (9\%) & 1.3 & \textbf{92.2} \\
2B & MOPD-Router & 12.5 (11\%) & 33.2 (29\%) & 13.0 (12\%) & 33.0 (29\%) & 13.9 (12\%) & 7.6 (7\%) & 1.4 & \textbf{114.5} \\
2B & TrustMOPD & 12.4 (12\%) & 30.4 (28\%) & 12.0 (11\%) & 30.9 (29\%) & 13.7 (13\%) & 7.8 (7\%) & 5.6 & \textbf{112.8} \\
\midrule
4B & OPD (Sampled) & 17.2 (11\%) & 34.2 (23\%) & 17.2 (11\%) & 36.5 (24\%) & 30.1 (20\%) & 15.6 (10\%) & 1.3 & \textbf{152.2} \\
4B & OPD (Student Top-K) & 17.7 (11\%) & 34.6 (22\%) & 17.3 (11\%) & 39.2 (25\%) & 30.3 (19\%) & 16.4 (11\%) & 1.3 & \textbf{156.8} \\
4B & OPD (Teacher Top-K) & 17.7 (12\%) & 34.8 (23\%) & 16.8 (11\%) & 37.9 (25\%) & 30.4 (20\%) & 15.8 (10\%) & 1.2 & \textbf{154.4} \\
4B & ExOPD & 19.6 (11\%) & 40.5 (23\%) & 19.6 (11\%) & 45.8 (26\%) & 34.6 (19\%) & 18.0 (10\%) & 1.4 & \textbf{179.4} \\
4B & EOPD & 18.0 (11\%) & 35.1 (22\%) & 17.3 (11\%) & 39.7 (25\%) & 31.2 (20\%) & 16.1 (10\%) & 1.4 & \textbf{158.8} \\
4B & AOPD & 18.1 (11\%) & 35.5 (22\%) & 16.4 (10\%) & 41.1 (26\%) & 31.3 (20\%) & 16.2 (10\%) & 1.4 & \textbf{160.0} \\
4B & vOPD & 18.0 (11\%) & 35.3 (22\%) & 17.5 (11\%) & 40.0 (25\%) & 31.2 (20\%) & 15.7 (10\%) & 1.4 & \textbf{159.1} \\
4B & Latent-MOPD & 19.0 (12\%) & 36.5 (22\%) & 17.7 (11\%) & 43.1 (26\%) & 33.2 (20\%) & 16.1 (10\%) & 1.3 & \textbf{166.9} \\
4B & MOPD-Router & 24.7 (8\%) & 59.3 (20\%) & 25.2 (9\%) & 109.1 (37\%) & 56.2 (19\%) & 19.6 (7\%) & 1.8 & \textbf{295.9} \\
4B & TrustMOPD & 25.1 (10\%) & 62.9 (24\%) & 24.7 (10\%) & 80.9 (31\%) & 42.6 (17\%) & 21.5 (8\%) & 9.2 & \textbf{266.9} \\
\midrule
9B & OPD (Sampled) & 27.5 (13\%) & 40.4 (20\%) & 25.8 (13\%) & 55.1 (27\%) & 31.3 (15\%) & 24.6 (12\%) & 1.4 & \textbf{206.1} \\
9B & OPD (Student Top-K) & 27.8 (14\%) & 41.4 (20\%) & 25.6 (12\%) & 55.3 (27\%) & 30.7 (15\%) & 24.2 (12\%) & 1.4 & \textbf{206.4} \\
9B & OPD (Teacher Top-K) & 27.9 (13\%) & 40.6 (20\%) & 26.5 (13\%) & 55.3 (27\%) & 31.7 (15\%) & 24.8 (12\%) & 1.5 & \textbf{208.2} \\
9B & ExOPD & 27.9 (13\%) & 45.6 (21\%) & 27.1 (12\%) & 60.4 (28\%) & 32.6 (15\%) & 24.6 (11\%) & 1.6 & \textbf{219.8} \\
9B & EOPD & 26.7 (13\%) & 40.6 (20\%) & 26.1 (13\%) & 52.7 (26\%) & 30.0 (15\%) & 24.7 (12\%) & 1.5 & \textbf{202.2} \\
9B & AOPD & 27.3 (13\%) & 41.7 (20\%) & 25.6 (12\%) & 55.9 (27\%) & 30.7 (15\%) & 25.1 (12\%) & 1.4 & \textbf{207.7} \\
9B & vOPD & 27.1 (13\%) & 40.8 (20\%) & 26.0 (13\%) & 55.5 (27\%) & 31.6 (15\%) & 25.1 (12\%) & 1.4 & \textbf{207.5} \\
9B & Latent-MOPD & 28.8 (13\%) & 43.3 (20\%) & 27.7 (13\%) & 59.1 (27\%) & 33.7 (15\%) & 25.3 (12\%) & 1.4 & \textbf{219.4} \\
9B & MOPD-Router & 34.5 (10\%) & 68.7 (20\%) & 34.5 (10\%) & 116.0 (33\%) & 64.3 (18\%) & 31.8 (9\%) & 2.3 & \textbf{352.1} \\
9B & TrustMOPD & 36.2 (11\%) & 76.7 (22\%) & 35.1 (10\%) & 117.1 (34\%) & 47.5 (14\%) & 31.5 (9\%) & 10.3 & \textbf{354.5} \\
\midrule
\multicolumn{2}{l}{\textbf{Total (30 runs)}} & \textbf{599.5} & \textbf{1,158.7} & \textbf{580.6} & \textbf{1,438.2} & \textbf{825.8} & \textbf{505.9} & \textbf{62.8} & \textbf{5,171.5} \\
\bottomrule\end{tabular*}
\caption{Per-domain training cost breakdown in TPU-hours, percentage share of 300-step loop time, and startup plus offline calibration overhead across all 30 runs. Row and column totals are computed from unrounded timings before rounding to one decimal place.}
\label{tab:app_train_domain_tpuh}\end{table*}

Figures~\ref{fig:app_domain_tpuh} and~\ref{fig:app_stage_tpuh} break down equivalent single-run training TPU-hours by domain and execution stage across all 30 runs after stripping duplicate post-resume XLA compilation overhead across preempted worker segments, with complete numerical ledgers in Tables~\ref{tab:app_train_stage_tpuh} and~\ref{tab:app_train_domain_tpuh}.
Across the \PaperTrainTPUHours{} total training TPU-hours, policy updates comprising backward passes, FP32 optimizer steps, and rollout-engine weight synchronization represent the largest component at 2,618.6 TPU-hours, of which weight synchronization accounts for 652.7 TPU-hours.
On-policy rollout generation consumes 1,001.4 TPU-hours, teacher forward passes consume 865.7 TPU-hours, student and reference scoring consume 569.8 TPU-hours, and auxiliary step overhead consumes 53.3 TPU-hours, supplemented by 43.1 TPU-hours for initial startup and 19.7 TPU-hours for TrustMOPD's eight-batch offline calibration.
Across the 5,108.7 TPU-hours of the 300-step loop in Figure~\ref{fig:app_domain_tpuh}, which together with the 62.8 TPU-hours of startup and offline calibration sum to 5,171.5 TPU-hours, multi-turn ALFWorld with up to 50 turns per episode and long-horizon code generation with up to 16,384 output tokens dominate training cost at 1,438.2 and 1,158.7 TPU-hours, followed by WebShop at 825.8, Mathematics at 599.5, Instruction Following at 580.6, and Search-QA at 505.9 TPU-hours.

\subsection{Equal Training-Compute Budget Analysis}
\label{app:budget-compute}

\begin{table*}[!tp]\centering\scriptsize\setlength{\tabcolsep}{3.5pt}\renewcommand{\arraystretch}{0.94}
\begin{tabular*}{\textwidth}{@{\extracolsep{\fill}}llrrrrrr@{}}
\toprule
\textbf{Scale} & \textbf{Method} & \textbf{Full TPU-h} & \textbf{Cost Ratio} & \textbf{Step @ Budget} & \textbf{Used TPU-h} & \textbf{Overall @ Budget} & \textbf{Overall @ Step 300} \\
\midrule
2B & OPD (Sampled) & 88.7 & 1.00$\times$ & 300 & 88.7 & 50.85 & 50.85 \\
2B & OPD (Student Top-K) & 87.1 & 0.98$\times$ & 300 & 87.1 & 51.58 & 51.58 \\
2B & OPD (Teacher Top-K) & 87.2 & 0.98$\times$ & 300 & 87.2 & 50.88 & 50.88 \\
2B & ExOPD & 87.6 & 0.99$\times$ & 300 & 87.6 & 52.73 & 52.73 \\
2B & EOPD & 85.7 & 0.97$\times$ & 300 & 85.7 & 46.37 & 46.37 \\
2B & AOPD & 93.9 & 1.06$\times$ & 280 & 88.1 & 51.65 & 50.29 \\
2B & vOPD & 87.5 & 0.99$\times$ & 300 & 87.5 & 45.24 & 45.24 \\
2B & Latent-MOPD & 92.2 & 1.04$\times$ & 280 & 86.4 & 52.38 & 47.51 \\
2B & MOPD-Router & 114.5 & 1.29$\times$ & 220 & 84.6 & 45.84 & 46.95 \\
2B & TrustMOPD & 112.8 & 1.27$\times$ & 220 & 85.9 & 50.25 & 48.97 \\
\midrule
4B & OPD (Sampled) & 152.2 & 1.00$\times$ & 300 & 152.2 & 69.64 & 69.64 \\
4B & OPD (Student Top-K) & 156.8 & 1.03$\times$ & 280 & 146.6 & 69.86 & 69.82 \\
4B & OPD (Teacher Top-K) & 154.4 & 1.01$\times$ & 280 & 144.5 & 69.69 & 69.45 \\
4B & ExOPD & 179.4 & 1.18$\times$ & 240 & 145.8 & 69.31 & 70.28 \\
4B & EOPD & 158.8 & 1.04$\times$ & 280 & 148.7 & 69.29 & 69.77 \\
4B & AOPD & 160.0 & 1.05$\times$ & 280 & 149.9 & 69.20 & 69.91 \\
4B & vOPD & 159.1 & 1.05$\times$ & 280 & 149.3 & 69.72 & 69.28 \\
4B & Latent-MOPD & 166.9 & 1.10$\times$ & 260 & 146.3 & 69.92 & 70.00 \\
4B & MOPD-Router & 295.9 & 1.94$\times$ & 140 & 140.9 & 62.86 & 62.90 \\
4B & TrustMOPD & 266.9 & 1.75$\times$ & 160 & 152.0 & 70.93 & 70.31 \\
\midrule
9B & OPD (Sampled) & 206.1 & 1.00$\times$ & 300 & 206.1 & 71.98 & 71.98 \\
9B & OPD (Student Top-K) & 206.4 & 1.00$\times$ & 280 & 193.4 & 71.33 & 71.27 \\
9B & OPD (Teacher Top-K) & 208.2 & 1.01$\times$ & 280 & 195.5 & 72.05 & 71.49 \\
9B & ExOPD & 219.8 & 1.07$\times$ & 280 & 206.1 & 71.17 & 70.05 \\
9B & EOPD & 202.2 & 0.98$\times$ & 300 & 202.2 & 71.12 & 71.12 \\
9B & AOPD & 207.7 & 1.01$\times$ & 280 & 195.3 & 71.86 & 72.37 \\
9B & vOPD & 207.5 & 1.01$\times$ & 280 & 194.8 & 70.50 & 71.31 \\
9B & Latent-MOPD & 219.4 & 1.06$\times$ & 260 & 194.4 & 72.47 & 71.67 \\
9B & MOPD-Router & 352.1 & 1.71$\times$ & 160 & 194.1 & 66.34 & 66.09 \\
9B & TrustMOPD & 354.5 & 1.72$\times$ & 160 & 198.8 & 68.91 & 68.81 \\
\bottomrule\end{tabular*}
\caption{Equal training-compute budget comparison. Each method is evaluated at the latest 20-step checkpoint completed within the training TPU-hour budget of OPD (Sampled) at the same model size, corresponding to 88.7, 152.2, and 206.1 TPU-hours at 2B, 4B, and 9B, using the 15-checkpoint evaluation protocol for consistent comparison with step-300 scores.}
\label{tab:app_budget_aligned}\end{table*}

Table~\ref{tab:app_budget_aligned} compares all methods under a fixed training compute budget matched to OPD (Sampled), which requires 88.7 TPU-hours at 2B, 152.2 at 4B, and 206.1 at 9B, evaluating the latest 20-step checkpoint completed within that budget.
Because MOPD-Router and TrustMOPD run six teacher forward passes and one reference forward pass on every batch, they complete only 220 steps at 2B, 140--160 steps at 4B, and 160 steps at 9B within OPD (Sampled)'s budget.
Under equal training compute, 4B TrustMOPD still leads at 70.93\% by step 160 due to rapid early convergence, whereas at 2B and 9B both six-teacher methods at 45.84\%--50.25\% and 66.34\%--68.91\% trail OPD (Sampled) at 50.85\% and 71.98\% as well as OPD (Student Top-K) at 51.58\% and 71.33\%.

\subsection{Evaluation Timing Ledger}
\label{app:eval-timing}

\begin{table*}[!tp]\centering\footnotesize\setlength{\tabcolsep}{2.2pt}
\resizebox{\textwidth}{!}{%
\begin{tabular}{llrrrrrrrrrrrrrrrrr}
\toprule
\textbf{Scale} & \textbf{Method} & \textbf{20} & \textbf{40} & \textbf{60} & \textbf{80} & \textbf{100} & \textbf{120} & \textbf{140} & \textbf{160} & \textbf{180} & \textbf{200} & \textbf{220} & \textbf{240} & \textbf{260} & \textbf{280} & \textbf{300} & \textbf{Sum (h)} & \textbf{TPU-h} \\
\midrule
2B & OPD (Sampled) & 129.1 & 120.6 & 119.0 & 123.9 & 119.4 & 122.3 & 122.8 & 119.7 & 123.3 & 118.5 & 117.9 & 122.3 & 119.8 & 121.8 & 118.3 & 30.3 & \textbf{242.5} \\
2B & OPD (Student Top-K) & 101.2 & 96.0 & 100.1 & 104.6 & 99.3 & 96.7 & 97.1 & 99.3 & 97.9 & 96.6 & 96.2 & 96.1 & 96.8 & 97.7 & 96.8 & 24.5 & \textbf{196.3} \\
2B & OPD (Teacher Top-K) & 127.8 & 120.4 & 119.0 & 121.6 & 119.2 & 121.8 & 120.5 & 121.2 & 125.0 & 118.7 & 117.2 & 123.2 & 119.8 & 122.2 & 119.5 & 30.3 & \textbf{242.3} \\
2B & ExOPD & 102.7 & 97.9 & 100.8 & 99.8 & 99.2 & 99.1 & 98.0 & 96.7 & 97.9 & 97.4 & 96.7 & 97.8 & 99.2 & 98.4 & 95.6 & 24.6 & \textbf{196.9} \\
2B & EOPD & 102.9 & 96.9 & 100.4 & 97.5 & 98.7 & 96.6 & 96.7 & 97.3 & 96.4 & 97.2 & 96.2 & 96.0 & 97.0 & 97.3 & 101.4 & 24.5 & \textbf{195.8} \\
2B & AOPD & 101.8 & 97.0 & 100.5 & 97.8 & 100.5 & 95.9 & 100.0 & 96.2 & 96.2 & 99.7 & 95.6 & 96.6 & 97.8 & 97.1 & 99.3 & 24.5 & \textbf{196.3} \\
2B & vOPD & 102.3 & 98.3 & 100.9 & 97.3 & 100.4 & 95.4 & 97.2 & 97.5 & 96.9 & 96.8 & 96.9 & 95.8 & 98.0 & 98.0 & 96.9 & 24.5 & \textbf{195.8} \\
2B & Latent-MOPD & 102.3 & 96.1 & 101.5 & 98.0 & 98.3 & 97.4 & 97.7 & 97.4 & 96.8 & 97.0 & 98.7 & 96.0 & 97.1 & 96.7 & 97.6 & 24.5 & \textbf{195.8} \\
2B & MOPD-Router & 111.0 & 97.0 & 103.3 & 97.4 & 98.8 & 96.3 & 97.5 & 97.3 & 99.2 & 96.6 & 95.8 & 94.6 & 97.4 & 97.0 & 96.1 & 24.6 & \textbf{196.7} \\
2B & TrustMOPD & 106.0 & 104.8 & 107.9 & 104.8 & 95.0 & 105.0 & 94.5 & 95.4 & 105.3 & 97.4 & 94.7 & 104.0 & 94.5 & 95.1 & 105.2 & 25.2 & \textbf{201.3} \\
\midrule
4B & OPD (Sampled) & 124.8 & 119.7 & 116.5 & 119.0 & 118.8 & 116.6 & 118.2 & 115.8 & 117.0 & 117.5 & 117.3 & 116.2 & 118.4 & 119.1 & 117.1 & 29.5 & \textbf{236.3} \\
4B & OPD (Student Top-K) & 123.8 & 119.2 & 116.2 & 118.5 & 118.7 & 115.7 & 118.3 & 116.8 & 117.8 & 117.4 & 117.8 & 117.0 & 117.9 & 120.1 & 118.7 & 29.6 & \textbf{236.5} \\
4B & OPD (Teacher Top-K) & 124.4 & 120.1 & 117.3 & 119.0 & 118.2 & 117.6 & 118.4 & 117.3 & 117.5 & 118.3 & 117.4 & 116.2 & 117.8 & 117.9 & 118.7 & 29.6 & \textbf{236.8} \\
4B & ExOPD & 124.9 & 119.3 & 115.7 & 117.5 & 119.1 & 116.2 & 119.1 & 117.4 & 118.1 & 117.7 & 117.7 & 116.5 & 118.1 & 119.0 & 118.6 & 29.6 & \textbf{236.7} \\
4B & EOPD & 126.8 & 120.7 & 120.1 & 123.1 & 120.3 & 122.1 & 120.8 & 120.5 & 122.9 & 119.5 & 118.7 & 122.7 & 119.9 & 123.0 & 118.5 & 30.3 & \textbf{242.6} \\
4B & AOPD & 127.9 & 120.7 & 118.9 & 122.1 & 120.0 & 122.7 & 120.0 & 119.5 & 121.7 & 118.1 & 117.6 & 122.7 & 120.7 & 121.4 & 118.6 & 30.2 & \textbf{241.7} \\
4B & vOPD & 128.7 & 119.9 & 119.9 & 122.2 & 120.1 & 122.8 & 120.2 & 120.3 & 122.8 & 120.2 & 118.2 & 123.0 & 121.3 & 122.3 & 119.1 & 30.3 & \textbf{242.8} \\
4B & Latent-MOPD & 128.5 & 120.5 & 119.7 & 122.1 & 119.3 & 122.0 & 119.6 & 121.2 & 123.2 & 119.5 & 116.7 & 122.7 & 118.8 & 121.6 & 118.6 & 30.2 & \textbf{241.9} \\
4B & MOPD-Router & 128.6 & 121.9 & 119.7 & 123.2 & 119.3 & 122.3 & 121.0 & 120.2 & 122.7 & 117.7 & 117.6 & 122.5 & 121.3 & 123.0 & 118.1 & 30.3 & \textbf{242.6} \\
4B & TrustMOPD & 128.9 & 121.9 & 120.2 & 123.1 & 119.7 & 122.3 & 121.1 & 120.1 & 122.5 & 118.5 & 117.5 & 122.4 & 119.5 & 120.8 & 118.9 & 30.3 & \textbf{242.3} \\
\midrule
9B & OPD (Sampled) & 113.6 & 104.4 & 107.3 & 112.2 & 102.5 & 112.0 & 109.9 & 108.1 & 110.8 & 109.0 & 109.1 & 110.3 & 108.5 & 100.3 & 100.3 & 27.0 & \textbf{215.8} \\
9B & OPD (Student Top-K) & 115.4 & 104.5 & 109.4 & 112.1 & 100.8 & 111.7 & 108.6 & 109.4 & 111.6 & 108.8 & 110.2 & 111.9 & 107.8 & 100.6 & 102.2 & 27.1 & \textbf{216.7} \\
9B & OPD (Teacher Top-K) & 115.1 & 104.5 & 107.4 & 112.5 & 101.3 & 111.7 & 109.0 & 107.7 & 111.4 & 107.3 & 108.0 & 111.8 & 108.5 & 100.8 & 102.3 & 27.0 & \textbf{215.9} \\
9B & ExOPD & 116.7 & 105.9 & 108.7 & 110.3 & 102.3 & 111.3 & 109.9 & 108.8 & 110.3 & 108.0 & 108.6 & 111.0 & 108.6 & 101.1 & 102.0 & 27.1 & \textbf{216.5} \\
9B & EOPD & 115.0 & 105.0 & 107.2 & 112.3 & 102.1 & 112.3 & 109.2 & 107.8 & 112.4 & 108.2 & 109.8 & 112.4 & 109.3 & 99.8 & 102.9 & 27.1 & \textbf{216.8} \\
9B & AOPD & 116.0 & 104.8 & 107.4 & 111.8 & 103.8 & 111.9 & 109.8 & 107.7 & 111.4 & 107.0 & 109.8 & 111.6 & 108.4 & 100.2 & 101.0 & 27.0 & \textbf{216.3} \\
9B & vOPD & 114.7 & 106.2 & 106.2 & 112.0 & 101.5 & 111.7 & 108.8 & 108.7 & 110.8 & 109.4 & 108.8 & 111.9 & 107.6 & 99.1 & 102.5 & 27.0 & \textbf{216.0} \\
9B & Latent-MOPD & 126.5 & 119.5 & 115.0 & 117.9 & 119.5 & 117.2 & 118.4 & 116.4 & 117.4 & 118.9 & 117.1 & 116.7 & 117.0 & 119.7 & 119.0 & 29.6 & \textbf{236.9} \\
9B & MOPD-Router & 126.3 & 119.6 & 116.0 & 118.7 & 120.0 & 118.0 & 119.1 & 117.3 & 116.7 & 119.1 & 117.5 & 116.8 & 118.9 & 120.2 & 118.4 & 29.7 & \textbf{237.7} \\
9B & TrustMOPD & 126.9 & 119.6 & 116.1 & 119.8 & 119.0 & 115.9 & 118.2 & 118.0 & 115.8 & 118.2 & 116.2 & 117.2 & 118.5 & 118.6 & 120.3 & 29.6 & \textbf{237.1} \\
\midrule
\multicolumn{17}{l}{\textbf{Total 15-Checkpoint Trajectory Evaluation Compute (450 full-suite checkpoint evaluations)}} & \textbf{835.7} & \textbf{6,685.3} \\
\bottomrule\end{tabular}%
}
\caption{Elapsed wall-clock minutes for each of the 450 checkpoint evaluations from step 20 to step 300 across all 14 benchmarks, total wall-clock hours per setting, and corresponding TPU-hours across 8 TPU v7x chips per job. Row and column totals are computed from unrounded timings before rounding to one decimal place.}
\label{tab:app_eval_15ckpts_timing}\end{table*}

\begin{table*}[!tp]\centering\footnotesize\setlength{\tabcolsep}{1.8pt}
\resizebox{\textwidth}{!}{%
\begin{tabular}{llrrrrrrrrrrrrrrrrrr}
\toprule
\textbf{Scale} & \textbf{Model / Method} & \textbf{GSM8K} & \textbf{MATH500} & \textbf{AIME24} & \textbf{AIME25} & \textbf{HMMT25} & \textbf{HumanEval+} & \textbf{MBPP+} & \textbf{LCB-v5} & \textbf{LCB-v6} & \textbf{IFEval} & \textbf{IFBench} & \textbf{ALFWorld} & \textbf{WebShop} & \textbf{Search-QA} & \textbf{Gen.} & \textbf{Grade} & \textbf{Total (m)} & \textbf{TPU-h} \\
\midrule
2B & \textit{Pretrained} & 12.8 & 13.4 & 11.1 & 11.0 & 11.7 & 12.6 & 14.7 & 21.7 & 24.8 & 12.1 & 12.2 & 19.4 & 5.4 & 12.4 & 209.8 & 39.0 & 248.8 & \textbf{33.2} \\
2B & \textit{Domain Teachers} & 12.3 & 12.6 & 9.2 & 9.1 & 9.2 & 16.7 & 18.9 & 22.0 & 23.6 & 11.8 & 11.6 & 10.6 & 2.5 & 4.7 & 209.9 & 37.9 & 247.8 & \textbf{33.0} \\
2B & OPD (Sampled) & 12.6 & 13.7 & 9.4 & 9.5 & 9.7 & 18.7 & 19.0 & 24.3 & 25.0 & 12.6 & 12.2 & 11.3 & 3.2 & 4.7 & 190.9 & 41.4 & 232.3 & \textbf{31.0} \\
2B & OPD (Student Top-K) & 12.5 & 13.3 & 9.3 & 9.5 & 9.7 & 16.0 & 16.7 & 22.8 & 24.3 & 13.1 & 12.6 & 10.8 & 2.6 & 4.5 & 171.0 & 35.6 & 206.6 & \textbf{27.6} \\
2B & OPD (Teacher Top-K) & 13.1 & 13.6 & 9.6 & 9.5 & 9.7 & 16.8 & 19.1 & 24.2 & 25.2 & 12.7 & 12.5 & 11.1 & 2.8 & 1.2 & 190.9 & 39.2 & 230.1 & \textbf{30.7} \\
2B & ExOPD & 12.0 & 13.1 & 9.3 & 9.2 & 9.7 & 16.9 & 19.0 & 22.7 & 25.0 & 12.5 & 12.4 & 10.6 & 2.6 & 4.8 & 171.0 & 37.6 & 208.7 & \textbf{27.8} \\
2B & EOPD & 12.4 & 13.5 & 9.5 & 9.6 & 9.8 & 17.1 & 19.8 & 23.5 & 25.1 & 12.7 & 12.6 & 10.8 & 2.4 & 4.6 & 171.1 & 38.7 & 209.8 & \textbf{28.0} \\
2B & AOPD & 11.7 & 13.3 & 9.5 & 9.4 & 9.9 & 18.9 & 28.7 & 27.0 & 24.5 & 12.5 & 12.6 & 10.6 & 3.2 & 4.7 & 171.0 & 52.6 & 223.7 & \textbf{29.8} \\
2B & vOPD & 11.7 & 13.4 & 9.4 & 9.3 & 9.6 & 16.9 & 23.5 & 22.9 & 31.1 & 12.6 & 12.3 & 10.8 & 2.8 & 4.5 & 171.1 & 48.5 & 219.5 & \textbf{29.3} \\
2B & Latent-MOPD & 12.9 & 13.4 & 9.3 & 9.2 & 9.4 & 16.9 & 18.4 & 23.3 & 25.0 & 12.9 & 12.7 & 10.6 & 3.3 & 4.5 & 171.1 & 36.9 & 208.0 & \textbf{27.7} \\
2B & MOPD-Router & 12.7 & 13.2 & 9.3 & 9.1 & 9.5 & 17.0 & 16.5 & 22.9 & 27.6 & 12.9 & 13.0 & 10.6 & 2.8 & 5.5 & 171.1 & 37.7 & 208.7 & \textbf{27.8} \\
2B & TrustMOPD & 12.8 & 13.2 & 9.1 & 9.2 & 9.7 & 17.1 & 18.2 & 22.7 & 29.7 & 12.9 & 13.0 & 10.3 & 2.7 & 4.5 & 168.8 & 41.3 & 210.1 & \textbf{28.0} \\
\midrule
4B & \textit{Pretrained} & 12.6 & 13.0 & 11.2 & 10.8 & 11.9 & 14.2 & 16.3 & 23.9 & 25.1 & 11.9 & 12.3 & 20.2 & 5.7 & 14.0 & 209.9 & 45.5 & 255.4 & \textbf{34.1} \\
4B & \textit{Domain Teachers} & 8.6 & 12.1 & 9.2 & 9.3 & 10.2 & 8.8 & 12.1 & 23.5 & 25.4 & 11.7 & 11.8 & 11.7 & 5.6 & 17.3 & 209.8 & 39.8 & 249.6 & \textbf{33.3} \\
4B & OPD (Sampled) & 11.9 & 13.7 & 9.6 & 9.4 & 10.9 & 9.9 & 14.0 & 25.2 & 24.6 & 12.6 & 12.3 & 12.2 & 5.9 & 17.4 & 184.0 & 39.0 & 222.9 & \textbf{29.7} \\
4B & OPD (Student Top-K) & 7.8 & 12.8 & 9.5 & 9.4 & 10.6 & 7.7 & 14.5 & 24.0 & 24.8 & 12.7 & 12.7 & 12.2 & 5.9 & 17.6 & 184.0 & 39.2 & 223.2 & \textbf{29.8} \\
4B & OPD (Teacher Top-K) & 7.9 & 13.3 & 9.6 & 9.4 & 10.5 & 8.1 & 17.0 & 24.0 & 25.7 & 13.0 & 12.8 & 12.4 & 7.1 & 18.0 & 184.0 & 36.6 & 220.6 & \textbf{29.4} \\
4B & ExOPD & 9.1 & 13.6 & 9.9 & 10.0 & 10.9 & 7.1 & 16.8 & 25.1 & 25.9 & 12.9 & 12.9 & 12.2 & 6.0 & 17.4 & 184.0 & 39.9 & 223.9 & \textbf{29.9} \\
4B & EOPD & 10.1 & 13.0 & 9.8 & 9.6 & 10.8 & 7.5 & 13.4 & 24.1 & 25.6 & 12.8 & 12.8 & 12.9 & 5.8 & 17.6 & 190.9 & 39.6 & 230.5 & \textbf{30.7} \\
4B & AOPD & 8.5 & 13.6 & 9.8 & 9.7 & 10.9 & 8.3 & 14.9 & 25.1 & 25.3 & 12.8 & 12.6 & 12.2 & 5.9 & 18.0 & 190.9 & 37.2 & 228.1 & \textbf{30.4} \\
4B & vOPD & 9.3 & 13.4 & 9.8 & 9.6 & 10.8 & 12.9 & 17.4 & 24.5 & 25.3 & 13.1 & 12.9 & 12.5 & 5.9 & 17.4 & 190.9 & 38.5 & 229.4 & \textbf{30.6} \\
4B & Latent-MOPD & 8.8 & 13.4 & 10.0 & 9.6 & 11.4 & 10.9 & 17.0 & 23.6 & 26.4 & 13.0 & 13.0 & 12.3 & 6.1 & 17.3 & 190.9 & 39.6 & 230.5 & \textbf{30.7} \\
4B & MOPD-Router & 8.4 & 13.1 & 9.3 & 9.1 & 10.2 & 15.9 & 16.1 & 23.2 & 24.7 & 13.1 & 13.3 & 20.8 & 5.7 & 16.1 & 190.9 & 38.5 & 229.3 & \textbf{30.6} \\
4B & TrustMOPD & 8.2 & 12.1 & 9.8 & 9.8 & 10.6 & 10.1 & 16.3 & 24.3 & 25.7 & 12.7 & 12.7 & 14.9 & 5.8 & 17.3 & 190.9 & 39.3 & 230.1 & \textbf{30.7} \\
\midrule
9B & \textit{Pretrained} & 12.8 & 13.3 & 11.6 & 11.7 & 12.9 & 7.6 & 14.6 & 22.7 & 24.9 & 11.7 & 12.1 & 20.5 & 5.9 & 14.5 & 209.9 & 43.2 & 253.1 & \textbf{33.8} \\
9B & \textit{Domain Teachers} & 3.7 & 7.0 & 8.3 & 8.4 & 8.4 & 5.9 & 14.8 & 24.9 & 26.6 & 12.0 & 12.2 & 12.6 & 2.9 & 11.7 & 209.8 & 39.6 & 249.5 & \textbf{33.3} \\
9B & OPD (Sampled) & 3.6 & 7.8 & 8.5 & 8.5 & 8.7 & 8.1 & 13.3 & 24.8 & 26.7 & 12.5 & 12.9 & 13.1 & 3.4 & 10.6 & 149.9 & 41.2 & 191.2 & \textbf{25.5} \\
9B & OPD (Student Top-K) & 3.7 & 7.9 & 8.6 & 8.4 & 8.8 & 8.6 & 12.5 & 26.5 & 26.8 & 12.9 & 12.8 & 12.7 & 3.1 & 12.3 & 149.9 & 44.1 & 194.1 & \textbf{25.9} \\
9B & OPD (Teacher Top-K) & 3.9 & 6.0 & 8.6 & 8.4 & 8.6 & 7.6 & 13.5 & 24.9 & 27.1 & 12.9 & 12.8 & 12.8 & 3.8 & 11.7 & 149.9 & 41.9 & 191.8 & \textbf{25.6} \\
9B & ExOPD & 3.2 & 7.0 & 7.5 & 8.3 & 7.1 & 7.2 & 11.4 & 24.4 & 27.4 & 12.3 & 12.5 & 10.9 & 3.1 & 9.8 & 149.9 & 41.1 & 191.1 & \textbf{25.5} \\
9B & EOPD & 4.1 & 10.4 & 7.8 & 8.2 & 8.7 & 8.1 & 13.9 & 24.2 & 26.7 & 12.7 & 12.8 & 13.4 & 3.7 & 11.7 & 149.9 & 41.8 & 191.7 & \textbf{25.6} \\
9B & AOPD & 3.9 & 9.6 & 8.6 & 8.3 & 8.8 & 5.0 & 10.9 & 25.1 & 26.0 & 12.7 & 12.8 & 12.8 & 3.1 & 11.8 & 149.9 & 37.6 & 187.5 & \textbf{25.0} \\
9B & vOPD & 3.9 & 5.6 & 8.6 & 8.4 & 8.8 & 6.8 & 14.8 & 25.8 & 26.6 & 12.7 & 12.8 & 12.7 & 3.8 & 12.2 & 149.9 & 40.1 & 190.0 & \textbf{25.3} \\
9B & Latent-MOPD & 4.0 & 6.3 & 8.7 & 8.5 & 8.8 & 5.6 & 13.8 & 24.5 & 25.6 & 12.5 & 13.0 & 12.8 & 4.3 & 10.8 & 184.0 & 38.3 & 222.2 & \textbf{29.6} \\
9B & MOPD-Router & 9.2 & 9.9 & 8.9 & 8.7 & 9.2 & 7.3 & 13.5 & 24.6 & 26.6 & 12.7 & 13.1 & 17.5 & 6.7 & 12.6 & 183.9 & 42.1 & 226.0 & \textbf{30.1} \\
9B & TrustMOPD & 3.8 & 7.1 & 8.3 & 8.4 & 8.8 & 6.2 & 14.4 & 24.3 & 26.6 & 12.9 & 12.9 & 10.8 & 3.0 & 11.1 & 183.9 & 39.6 & 223.5 & \textbf{29.8} \\
\midrule
\multicolumn{18}{l}{\textbf{Total Final Multi-Seed Evaluation Compute (30 trained models + Pretrained / Domain Teachers)}} & \textbf{7,939.5} & \textbf{1,058.6} \\
\bottomrule\end{tabular}%
}
\caption{Elapsed wall-clock minutes per benchmark, total generation and grading minutes including engine startup and XLA compilation, and corresponding TPU-hours across 8 TPU v7x chips per evaluation job for the multi-seed step-300 final evaluations. Row and column totals are computed from unrounded timings before rounding to one decimal place.}
\label{tab:app_eval_step300_timing}\end{table*}

Tables~\ref{tab:app_eval_15ckpts_timing} and~\ref{tab:app_eval_step300_timing} report the wall-clock minutes and TPU-hours expended across all evaluation runs.
Evaluating all 450 checkpoints from step 20 to step 300 across the 14-benchmark suite required 835.7 wall-clock hours on 8-chip TPU v7x workers, corresponding to \PaperProgressEvalTPUHours{} TPU-hours at an average of 111.4 minutes per checkpoint in Table~\ref{tab:app_eval_15ckpts_timing}.
Multi-seed final evaluations at step 300 required an additional \PaperFinalEvalTPUHours{} TPU-hours in Table~\ref{tab:app_eval_step300_timing}.
This total comprises \PaperFinalTrainedEvalTPUHours{} TPU-hours across the 30 distilled checkpoints at an average of 214.5 minutes per model, together with \PaperFinalRefEvalTPUHours{} TPU-hours for the pretrained backbones and specialist teachers, bringing recorded evaluation compute to \PaperEvalTPUHours{} TPU-hours.

\section{Training Dynamics, Failure Diagnostics, and Per-Checkpoint Results}
\label{app:dynamics}

\subsection{Trajectory AUC, Early Consolidation, and Late Regressions}
\label{app:traj-summary}

\begin{figure*}[!tp]
\centering
\includegraphics[width=\textwidth]{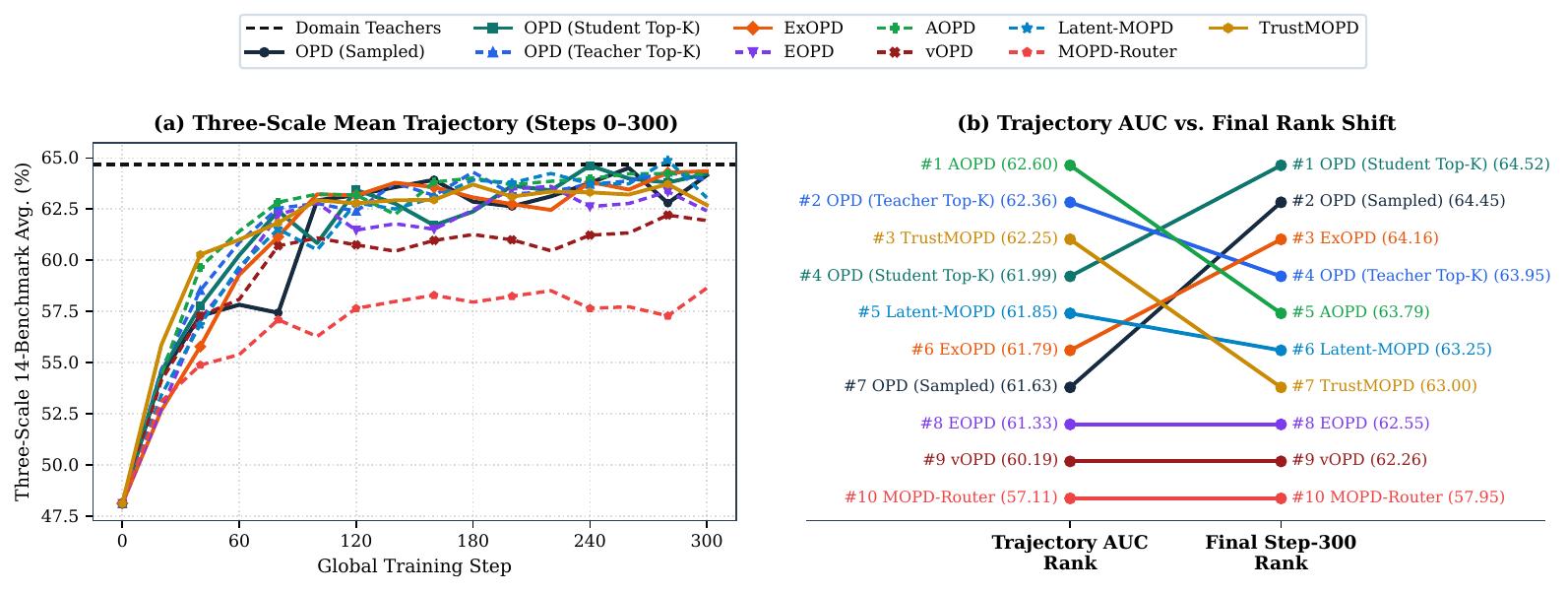}
\caption{Aggregate training dynamics and rank shifts across all three model sizes. \textbf{(a)} Three-scale mean 14-benchmark learning trajectories from the pretrained backbone at step 0 to step 300. \textbf{(b)} Method rankings under 15-checkpoint trajectory AUC versus final step-300 multi-seed evaluation, illustrating how rapid early convergence in methods such as AOPD and late-stage consolidation in methods such as OPD (Sampled) yield distinct orderings.}
\label{fig:app_rank_flow}
\end{figure*}

Figure~\ref{fig:app_rank_flow} compares three-scale mean learning curves and method rankings under 15-checkpoint trajectory AUC versus step-300 final evaluation, while Table~\ref{tab:app_trajectory_summary} reports peak, endpoint, and single-benchmark drop statistics across all 30 runs.
At 2B, seven of the ten runs exhibit a single-benchmark peak-to-final drop exceeding 10 percentage points, occurring exclusively on WebShop or Search-QA.
Cyclic multi-domain updates therefore induce substantial late-stage instability on smaller models even when aggregate 14-benchmark curves appear relatively smooth.

\begin{table*}[!tp]\centering\scriptsize\setlength{\tabcolsep}{1.7pt}\renewcommand{\arraystretch}{0.96}
\begin{tabular*}{\textwidth}{@{\extracolsep{\fill}}llrrrrrrl@{}}
\toprule
\textbf{Scale} & \textbf{Method} & \textbf{Early Avg.\ (Step 60)} & \textbf{AUC (20--300)} & \textbf{Peak Step} & \textbf{Peak Avg.} & \textbf{Step 300} & \textbf{Peak$\to$300} & \textbf{Largest Single-Task Drop (Peak$\to$300)} \\
\midrule
2B & OPD (Sampled) & $42.58$ & $47.78$ & 260 & $51.94$ & $50.85$ & $-1.09$ & WebShop: $84.82\to72.85$ ($-11.97$) \\
2B & OPD (Student Top-K) & $44.17$ & $48.02$ & 240 & $52.40$ & $51.58$ & $-0.82$ & ALFWorld: $37.14\to30.71$ ($-6.43$) \\
2B & OPD (Teacher Top-K) & $45.74$ & $48.49$ & 180 & $51.38$ & $50.88$ & $-0.50$ & Search-QA: $28.67\to12.10$ ($-16.57$) \\
2B & ExOPD & $43.93$ & $48.80$ & 300 & $52.73$ & $52.73$ & $+0.00$ & ALFWorld: $38.57\to33.57$ ($-5.00$) \\
2B & EOPD & $43.79$ & $47.74$ & 200 & $51.98$ & $46.37$ & $-5.61$ & WebShop: $84.52\to0.00$ ($-84.52$) \\
2B & AOPD & $49.40$ & $49.68$ & 260 & $51.86$ & $50.29$ & $-1.57$ & WebShop: $83.61\to57.99$ ($-25.62$) \\
2B & vOPD & $43.75$ & $45.20$ & 260 & $46.88$ & $45.24$ & $-1.64$ & WebShop: $27.11\to0.00$ ($-27.11$) \\
2B & Latent-MOPD & $43.18$ & $47.81$ & 280 & $52.38$ & $47.51$ & $-4.87$ & WebShop: $81.69\to24.37$ ($-57.32$) \\
2B & MOPD-Router & $41.02$ & $43.72$ & 300 & $46.95$ & $46.95$ & $+0.00$ & IFBench: $37.33\to31.00$ ($-6.33$) \\
2B & TrustMOPD & $46.59$ & $48.95$ & 280 & $51.58$ & $48.97$ & $-2.61$ & WebShop: $83.33\to63.15$ ($-20.18$) \\
\midrule
4B & OPD (Sampled) & $67.92$ & $68.16$ & 160 & $70.11$ & $69.64$ & $-0.47$ & WebShop: $67.99\to60.14$ ($-7.85$) \\
4B & OPD (Student Top-K) & $67.34$ & $68.17$ & 260 & $70.90$ & $69.82$ & $-1.08$ & WebShop: $69.28\to59.08$ ($-10.20$) \\
4B & OPD (Teacher Top-K) & $68.41$ & $68.53$ & 180 & $70.19$ & $69.45$ & $-0.74$ & ALFWorld: $78.57\to73.57$ ($-5.00$) \\
4B & ExOPD & $65.97$ & $68.11$ & 260 & $70.34$ & $70.28$ & $-0.06$ & HMMT25: $56.25\to50.83$ ($-5.42$) \\
4B & EOPD & $67.37$ & $68.04$ & 300 & $69.77$ & $69.77$ & $+0.00$ & AIME25: $67.08\to61.67$ ($-5.41$) \\
4B & AOPD & $65.94$ & $67.83$ & 300 & $69.91$ & $69.91$ & $+0.00$ & ALFWorld: $79.29\to72.86$ ($-6.43$) \\
4B & vOPD & $67.10$ & $68.14$ & 180 & $70.45$ & $69.28$ & $-1.17$ & AIME24: $81.67\to74.17$ ($-7.50$) \\
4B & Latent-MOPD & $66.44$ & $68.07$ & 280 & $70.19$ & $70.00$ & $-0.19$ & ALFWorld: $77.14\to71.43$ ($-5.71$) \\
4B & MOPD-Router & $61.72$ & $62.44$ & 240 & $63.57$ & $62.90$ & $-0.67$ & Search-QA: $36.42\to29.63$ ($-6.79$) \\
4B & TrustMOPD & $68.91$ & $69.47$ & 160 & $70.93$ & $70.31$ & $-0.62$ & HMMT25: $52.50\to46.67$ ($-5.83$) \\
\midrule
9B & OPD (Sampled) & $62.98$ & $68.95$ & 280 & $72.46$ & $71.98$ & $-0.48$ & ALFWorld: $63.57\to57.86$ ($-5.71$) \\
9B & OPD (Student Top-K) & $69.24$ & $69.78$ & 240 & $71.99$ & $71.27$ & $-0.72$ & HMMT25: $49.58\to43.75$ ($-5.83$) \\
9B & OPD (Teacher Top-K) & $68.47$ & $70.07$ & 240 & $72.33$ & $71.49$ & $-0.84$ & IFBench: $56.33\to51.00$ ($-5.33$) \\
9B & ExOPD & $67.98$ & $68.46$ & 280 & $71.17$ & $70.05$ & $-1.12$ & HMMT25: $46.25\to39.17$ ($-7.08$) \\
9B & EOPD & $67.28$ & $68.20$ & 300 & $71.12$ & $71.12$ & $+0.00$ & HMMT25: $47.08\to41.67$ ($-5.41$) \\
9B & AOPD & $68.90$ & $70.29$ & 300 & $72.37$ & $72.37$ & $+0.00$ & HMMT25: $49.17\to43.75$ ($-5.42$) \\
9B & vOPD & $63.44$ & $67.24$ & 300 & $71.31$ & $71.31$ & $+0.00$ & AIME24: $80.83\to73.75$ ($-7.08$) \\
9B & Latent-MOPD & $69.42$ & $69.67$ & 260 & $72.47$ & $71.67$ & $-0.80$ & HMMT25: $45.83\to40.83$ ($-5.00$) \\
9B & MOPD-Router & $63.44$ & $65.18$ & 220 & $67.27$ & $66.09$ & $-1.18$ & WebShop: $70.33\to35.17$ ($-35.16$) \\
9B & TrustMOPD & $67.51$ & $68.32$ & 220 & $69.61$ & $68.81$ & $-0.80$ & WebShop: $82.27\to77.68$ ($-4.59$) \\
\bottomrule\end{tabular*}
\caption{Per-run training-dynamics profile across the 15 evaluated checkpoints, showing early 14-benchmark average at step 60 after 10 updates per domain, 15-checkpoint trajectory AUC, peak step and peak 14-benchmark average, step-300 average, aggregate peak-to-final change, and the largest single-benchmark peak-to-step-300 drop.}
\label{tab:app_trajectory_summary}\end{table*}

\subsection{Per-Domain 15-Checkpoint Learning Trajectories}
\label{app:domain-curves}

\begin{figure*}[!tp]
\centering
\includegraphics[width=0.98\textwidth]{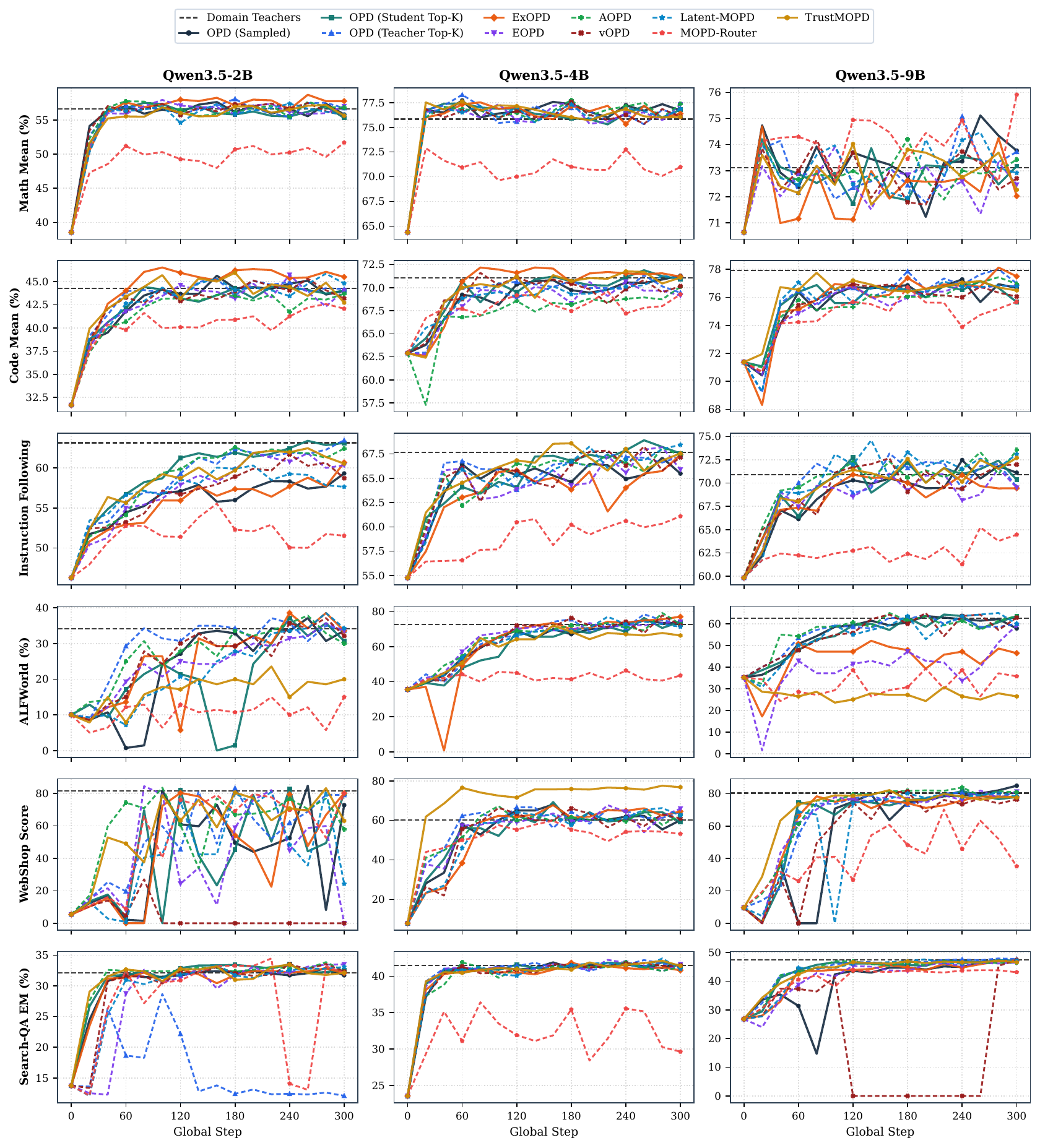}
\caption{Complete 15-checkpoint domain-level learning trajectories across all six domains by row and three Qwen3.5 model sizes by column for all 10 evaluated methods. The top three rows for Math, Code, and Instruction Following exhibit smooth, tightly clustered progression, whereas the bottom three rows for ALFWorld, WebShop, and Search-QA display marked oscillations, transient drops, and method-specific regressions.}
\label{fig:app_18panel_curves}
\end{figure*}

Figure~\ref{fig:app_18panel_curves} presents the 18-panel 15-checkpoint learning curves across all six domains and three model sizes for all 10 methods.
Comparing the top three rows for Mathematics, Code, and Instruction Following against the bottom three rows for ALFWorld, WebShop, and Search-QA reinforces Section~\ref{sec:domain-divergence}.
Single-turn domain curves rise rapidly within the first 60--100 steps and remain tightly clustered thereafter.
In contrast, multi-turn agentic trajectories exhibit pronounced oscillations, transient collapses such as 2B OPD (Sampled) on WebShop, 4B ExOPD on ALFWorld at step 40, and 9B Latent-MOPD on WebShop at step 100, as well as persistent endpoint gaps.

\subsection{Agentic Failure Cases and Multi-Teacher Routing Diagnostics}
\label{app:failure-diagnostics}

\begin{figure*}[!tp]
\centering
\includegraphics[width=\textwidth]{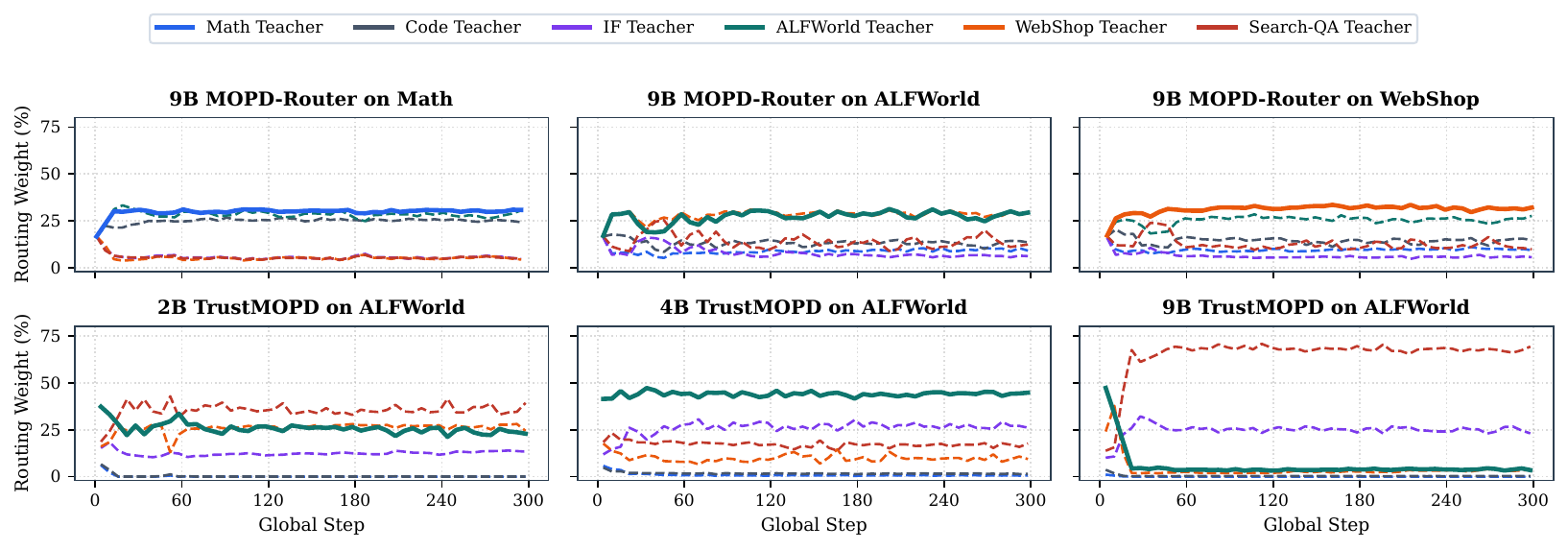}
\caption{Evolution of token-level teacher routing weights in percent across the 50 domain updates for 9B MOPD-Router on Math, ALFWorld, and WebShop in the top row and for 2B, 4B, and 9B TrustMOPD on ALFWorld in the bottom row. Solid curves mark the matched in-domain specialist teacher, while dashed curves denote out-of-domain teachers.}
\label{fig:app_routing_evolution}
\end{figure*}

Whereas eight of the ten evaluated methods route each training task directly to its domain-matched specialist teacher $q_d$, MOPD-Router and TrustMOPD operate without domain labels and infer token-level weights across all six teachers.
Table~\ref{tab:app_routing_weights} and Figure~\ref{fig:app_routing_evolution} summarize their logged token-level routing weights across active training domains.

\begin{table*}[!tp]\centering\scriptsize\setlength{\tabcolsep}{3.5pt}\renewcommand{\arraystretch}{0.91}
\begin{tabular*}{\textwidth}{@{\extracolsep{\fill}}lllrrrrrrr>{\bfseries}r@{}}
\toprule
\textbf{Method} & \textbf{Scale} & \textbf{Active Domain} & $w_{\text{Math}}$ & $w_{\text{Code}}$ & $w_{\text{IF}}$ & $w_{\text{ALFWorld}}$ & $w_{\text{WebShop}}$ & $w_{\text{Search-QA}}$ & \textbf{Routed (\%)} & \textbf{In-Domain $w$ (Late)} \\
\midrule
MOPD-Router & 2B & Math & \textbf{27.2} & 16.7 & 2.5 & 3.8 & 2.6 & 2.7 & 55.5\% & 26.3\% \\
 &  & Code & 14.6 & \textbf{63.0} & 4.1 & 1.7 & 2.3 & 2.3 & 88.1\% & 61.5\% \\
 &  & IF & 11.1 & 16.9 & \textbf{39.8} & 3.9 & 4.7 & 8.4 & 84.7\% & 36.1\% \\
 &  & ALFWorld & 2.5 & 3.2 & 7.7 & \textbf{16.6} & 41.3 & 26.7 & 97.9\% & 15.2\% \\
 &  & WebShop & 2.6 & 2.9 & 6.2 & 11.9 & \textbf{54.6} & 19.4 & 97.6\% & 59.7\% \\
 &  & Search-QA & 4.1 & 2.9 & 7.1 & 8.6 & 13.1 & \textbf{62.9} & 98.7\% & 60.7\% \\
\cmidrule(lr){2-11}
 & 4B & Math & \textbf{21.3} & 33.9 & 16.9 & 15.8 & 7.2 & 4.9 & 100.0\% & 20.7\% \\
 &  & Code & 16.5 & \textbf{58.1} & 5.3 & 10.8 & 4.1 & 5.0 & 99.8\% & 58.9\% \\
 &  & IF & 14.7 & 22.3 & \textbf{29.3} & 16.0 & 8.2 & 9.5 & 99.9\% & 32.0\% \\
 &  & ALFWorld & 11.5 & 14.8 & 12.3 & \textbf{25.7} & 23.6 & 12.0 & 99.9\% & 25.3\% \\
 &  & WebShop & 9.1 & 11.5 & 10.1 & 26.4 & \textbf{33.2} & 9.7 & 99.9\% & 33.4\% \\
 &  & Search-QA & 9.4 & 15.8 & 12.3 & 19.1 & 19.4 & \textbf{23.8} & 99.9\% & 24.3\% \\
\cmidrule(lr){2-11}
 & 9B & Math & \textbf{29.8} & 24.9 & 5.8 & 28.2 & 5.5 & 5.6 & 99.9\% & 30.4\% \\
 &  & Code & 5.7 & \textbf{54.3} & 2.5 & 32.0 & 2.4 & 2.8 & 99.8\% & 56.3\% \\
 &  & IF & 12.6 & 20.6 & \textbf{23.7} & 22.2 & 13.9 & 6.9 & 100.0\% & 26.7\% \\
 &  & ALFWorld & 8.9 & 13.3 & 8.0 & \textbf{27.2} & 28.3 & 14.2 & 99.9\% & 27.9\% \\
 &  & WebShop & 9.6 & 14.5 & 6.3 & 25.3 & \textbf{31.2} & 12.7 & 99.7\% & 31.4\% \\
 &  & Search-QA & 12.7 & 8.2 & 6.0 & 19.3 & 19.3 & \textbf{34.5} & 99.9\% & 37.8\% \\
\midrule
TrustMOPD & 2B & Math & \textbf{90.3} & 8.2 & 1.0 & 0.0 & 0.0 & 0.4 & 100.0\% & 90.0\% \\
 &  & Code & 9.6 & \textbf{88.8} & 1.1 & 0.1 & 0.1 & 0.3 & 100.0\% & 88.7\% \\
 &  & IF & 6.1 & 5.0 & \textbf{85.3} & 0.2 & 0.1 & 3.3 & 100.0\% & 90.5\% \\
 &  & ALFWorld & 0.2 & 0.3 & 12.5 & \textbf{25.8} & 25.9 & 35.3 & 100.0\% & 23.7\% \\
 &  & WebShop & 0.2 & 0.2 & 11.2 & 12.6 & \textbf{58.6} & 17.2 & 100.0\% & 60.3\% \\
 &  & Search-QA & 0.0 & 0.1 & 4.9 & 1.9 & 0.4 & \textbf{92.7} & 100.0\% & 93.1\% \\
\cmidrule(lr){2-11}
 & 4B & Math & \textbf{71.3} & 22.5 & 5.9 & 0.1 & 0.0 & 0.1 & 100.0\% & 71.6\% \\
 &  & Code & 2.5 & \textbf{96.4} & 1.1 & 0.0 & 0.0 & 0.0 & 100.0\% & 96.6\% \\
 &  & IF & 2.7 & 8.4 & \textbf{88.6} & 0.0 & 0.0 & 0.3 & 100.0\% & 94.6\% \\
 &  & ALFWorld & 1.0 & 1.8 & 26.0 & \textbf{44.0} & 9.9 & 17.3 & 100.0\% & 44.3\% \\
 &  & WebShop & 3.1 & 2.9 & 16.9 & 5.8 & \textbf{56.0} & 15.2 & 100.0\% & 55.9\% \\
 &  & Search-QA & 1.2 & 2.4 & 7.5 & 1.4 & 0.7 & \textbf{86.8} & 100.0\% & 86.9\% \\
\cmidrule(lr){2-11}
 & 9B & Math & \textbf{95.4} & 2.7 & 1.8 & 0.0 & 0.0 & 0.1 & 100.0\% & 95.4\% \\
 &  & Code & 0.3 & \textbf{99.4} & 0.3 & 0.0 & 0.0 & 0.0 & 100.0\% & 99.5\% \\
 &  & IF & 2.2 & 10.6 & \textbf{86.3} & 0.0 & 0.0 & 0.9 & 100.0\% & 89.7\% \\
 &  & ALFWorld & 0.0 & 0.4 & 24.8 & \textbf{5.6} & 4.0 & 65.2 & 100.0\% & 3.9\% \\
 &  & WebShop & 0.1 & 0.3 & 10.1 & 0.8 & \textbf{26.2} & 62.6 & 100.0\% & 25.1\% \\
 &  & Search-QA & 0.1 & 0.1 & 2.2 & 0.1 & 0.6 & \textbf{97.0} & 100.0\% & 97.3\% \\
\bottomrule\end{tabular*}
\caption{Mean token-level teacher routing weights in percent across all 50 updates per active domain, percentage of valid tokens receiving non-zero routing equal to $\sum_{i=1}^{6} w_i$, and matched teacher weight over the final 10 domain updates on the right. Bold diagonal entries mark the matched specialist. For MOPD-Router, row sums fall below $100\%$ whenever tokens have no teacher passing $\langle e_{i,t}, g_{i,t}\rangle > \epsilon_{\mathrm{align}}$ where $z_t = 0$ in Algorithm~\ref{alg:m10_router}, and unsharpened cosine normalization dilutes weight across positively aligned out-of-domain teachers.}
\label{tab:app_routing_weights}\end{table*}

Three diagnostic patterns emerge from the logged routing weights and evaluation transcripts.
{\emergencystretch=2.5em
\begin{enumerate}
    \item \textbf{Out-of-domain dilution and zero-weight gating in MOPD-Router.} Unlike TrustMOPD's sharp $\gamma=7$ power concentration, which assigns $71.3\%$--$99.4\%$ weight to the matched specialist on single-turn domains and Search-QA, MOPD-Router linearly normalizes unsharpened cosine similarities across all specialists satisfying $\langle e_{i,t}, g_{i,t}\rangle > \epsilon_{\mathrm{align}}$ in Algorithm~\ref{alg:m10_router}. Two mechanisms depress its matched in-domain weight in Table~\ref{tab:app_routing_weights}. First, at 2B, tokens where no teacher passes the positive-alignment threshold receive $w_{i,t}=0$ across all six teachers, reducing the routed-token share $\sum_{i=1}^{6} w_i$ to $55.5\%$ on 2B Math, $84.7\%$ on 2B Instruction Following, and $88.1\%$ on 2B Code. Second, even when $99.7\%$--$100.0\%$ of tokens are routed at 4B and 9B, teachers trained from the same backbone $\pi_{\mathrm{ref}}$ share positively correlated shifts. Consequently, the matched specialist receives only $16.6\%$--$27.2\%$ mean weight on ALFWorld, $21.3\%$--$29.8\%$ on Math, and $23.7\%$--$39.8\%$ on Instruction Following, diluting $60\%$--$83\%$ of supervision across mismatched teachers or zero-gated tokens. Because positive-alignment gating still suppresses opposing gradient directions on general reasoning tokens, this dilution causes only mild under-consolidation on single-turn tasks at $62.70\%$ on ST-11 versus $66.66\%$ for OPD (Student Top-K), yet triggers severe $20$--$47$ point drops below the specialist teachers on multi-turn agentic tasks where strict action syntax compounds mismatched supervision across turns.
    \item \textbf{Offline-calibration drift under rollout contraction in 9B TrustMOPD.} TrustMOPD divides each teacher's candidate-centered displacement norm $\rho_{i,t}$ by its frozen calibration constant $\mu_i$ estimated on verbose initial $\pi_{\mathrm{ref}}$ rollouts and raises the ratio to $\gamma=7$. Static calibration ratios alone do not cause routing collapse, as the baseline denominator penalty $(\mu_{\text{ALFWorld}}/\mu_{\text{Search-QA}})^7$ in Table~\ref{tab:app_trust_calibration} is even larger for 4B, reaching $462\times$ under $6.1233/2.5486$, than for 9B, which reaches $154\times$ under $4.8679/2.3696$, and matched ALFWorld weight at the first ALFWorld update at step 4 starts high for both 4B at 41.5\% and 9B at 47.3\%. At 4B, ALFWorld responses retain substantive reasoning and action prefixes averaging 85.2 tokens per turn across steps 64--298 compared with 362.4 at step 4 and 68.2 for 4B OPD (Sampled), keeping live $\rho_{\text{ALFWorld},t}$ aligned with $\mu_{\text{ALFWorld}}$ and stabilizing matched weight at 44.0\%. At 9B, however, cross-domain updates with the concise Search-QA specialist rapidly contract ALFWorld rollouts from 308.0 tokens per turn at step 4 to 18.8 by step 16 and 12.8 across steps 64--298, compared with 80.9 for 9B OPD (Sampled). On these truncated prefixes, $\rho_{\text{ALFWorld},t}$ falls far below its frozen $\mu_{\text{ALFWorld}}=4.8679$, and $\gamma=7$ amplification drives matched ALFWorld weight down to 5.6\% over the run, 3.9\% across the final 10 ALFWorld updates, and 3.5\% at the final update, while the Search-QA teacher absorbs 65.2\% on average and 69.3\% at the final update. A parallel contraction and suppression appear on 9B WebShop, where matched in-domain weight averages 26.2\% compared with 62.6\% routed to Search-QA.
    \item \textbf{Missing action brackets on 2B WebShop.} Step-300 evaluation transcripts for 2B EOPD and 2B vOPD on WebShop show that both models still produce coherent \texttt{<think>...</think>} reasoning traces identifying relevant search queries or product clicks. However, both models emit malformed actions such as \texttt{<action>\allowbreak searchpatina...\allowbreak</action>} or \texttt{<action>\allowbreak clickb09...\allowbreak</action>}, omitting the square brackets required by \texttt{search[...]} and \texttt{click[...]}. Because WebShop's parser enforces exact bracket delimiters, every episode receives zero reward across all four evaluation seeds.
\end{enumerate}
\par}

\subsection{Complete Per-Checkpoint Evaluation Tables from Step 20 to Step 300}
\label{app:per-ckpt-tables}

{\emergencystretch=1.5em
Tables~\ref{tab:app_ckpt_20}--\ref{tab:app_ckpt_300} report per-benchmark scores and 14-benchmark equal-weight averages to two decimal places across all 15 checkpoints from step 20 to step 300 for all 30 training runs, alongside the multi-seed reference rows from Table~\ref{tab:main_step300}.\par}

\begin{table*}[!tp]
\centering
\begingroup
\definecolor{MainTableInk}{HTML}{2A2444}
\definecolor{MainTableAccent}{HTML}{43389B}
\definecolor{MainTableMuted}{HTML}{726C84}
\definecolor{MainTableTopFill}{HTML}{ECEAF6}
\definecolor{MainTableBand}{HTML}{E3DFF2}
\definecolor{MainTableHeader}{HTML}{F5F4F0}
\definecolor{MainTableFocus}{HTML}{F3F1FA}
\definecolor{MainTableBestFill}{HTML}{DDD7F5}

\newcommand{\MainTableValue}[2]{$#1_{\textcolor{MainTableMuted}{\pm #2}}$}
\newcommand{\MainTableBest}[1]{\textcolor{MainTableAccent}{\mathbf{#1}}}
\newcommand{\MainTableModel}[1]{\textcolor{MainTableInk}{\textbf{#1}}}
\footnotesize
\setlength{\tabcolsep}{3.7pt}\setlength{\aboverulesep}{0pt}\setlength{\belowrulesep}{0pt}\setlength{\extrarowheight}{0.55pt}\renewcommand{\arraystretch}{0.94}
\resizebox{\textwidth}{!}{%
\arrayrulecolor{MainTableInk}
\begin{tabular}{lccccc cccc cc ccc >{\columncolor{MainTableFocus}}c}
\toprule
\rowcolor{MainTableTopFill}
\multicolumn{16}{c}{\color{MainTableInk}\bfseries Checkpoint Evaluation at Global Step 20} \\
\midrule
{\color{MainTableInk}\bfseries Method} & {\color{MainTableInk}GSM8K} & {\color{MainTableInk}MATH500} & {\color{MainTableInk}AIME24} & {\color{MainTableInk}AIME25} & {\color{MainTableInk}HMMT25} & {\color{MainTableInk}HumanEval+} & {\color{MainTableInk}MBPP+} & {\color{MainTableInk}LCB-v5} & {\color{MainTableInk}LCB-v6} & {\color{MainTableInk}IFEval} & {\color{MainTableInk}IFBench} & {\color{MainTableInk}ALFWorld} & {\color{MainTableInk}WebShop} & {\color{MainTableInk}Search-QA} & {\color{MainTableInk}\bfseries Overall} \\
\midrule
\rowcolor{MainTableBand}\multicolumn{16}{l}{\MainTableModel{Qwen3.5-2B}} \\
\rowcolor{MainTableHeader}\textit{Pretrained (ref.)} & $79.55$ & $75.35$ & $15.62$ & $15.10$ & $7.08$ & $50.00$ & $40.67$ & $17.73$ & $18.34$ & $67.33$ & $25.25$ & $10.00$ & $5.40$ & $13.74$ & $31.51$ \\
\rowcolor{MainTableHeader}\textit{Domain Teachers (ref.)} & $87.93$ & $90.75$ & $46.35$ & $35.62$ & $22.60$ & $63.87$ & $57.41$ & $28.24$ & $27.49$ & $79.21$ & $47.08$ & $34.11$ & $81.46$ & $32.10$ & $52.44$ \\
OPD (Sampled) & $85.97$ & $87.60$ & $\MainTableBest{40.83}$ & $\MainTableBest{33.33}$ & $\MainTableBest{22.92}$ & $57.93$ & $45.77$ & $26.48$ & $24.36$ & $71.17$ & $32.33$ & $8.57$ & $12.44$ & $24.48$ & \cellcolor{MainTableBestFill}$\MainTableBest{41.01}$ \\
OPD (Student Top-K) & $86.73$ & $87.60$ & $34.17$ & $30.83$ & $17.50$ & $56.71$ & $46.03$ & $\MainTableBest{27.16}$ & $25.12$ & $71.53$ & $\MainTableBest{33.33}$ & $\underline{12.86}$ & $13.44$ & $26.66$ & $40.69$ \\
OPD (Teacher Top-K) & $86.35$ & $87.80$ & $\underline{39.17}$ & $29.17$ & $21.25$ & $\underline{60.37}$ & $44.97$ & $\MainTableBest{27.16}$ & $24.08$ & $\underline{72.83}$ & $\underline{33.00}$ & $8.57$ & $14.85$ & $13.60$ & $40.23$ \\
ExOPD & $\MainTableBest{87.72}$ & $87.20$ & $34.58$ & $25.00$ & $18.33$ & $56.10$ & $44.97$ & $25.23$ & $25.02$ & $70.98$ & $30.67$ & $8.57$ & $10.29$ & $23.49$ & $39.15$ \\
EOPD & $85.75$ & $88.00$ & $33.75$ & $27.50$ & $20.83$ & $54.88$ & $44.97$ & $26.25$ & $\MainTableBest{25.78}$ & $71.17$ & $29.67$ & $9.29$ & $\underline{15.26}$ & $12.51$ & $38.97$ \\
AOPD & $86.73$ & $\MainTableBest{89.00}$ & $35.42$ & $30.83$ & $19.58$ & $51.83$ & $\MainTableBest{47.62}$ & $26.02$ & $23.98$ & $69.50$ & $\MainTableBest{33.33}$ & $\MainTableBest{13.57}$ & $\MainTableBest{17.13}$ & $\underline{27.62}$ & $40.87$ \\
vOPD & $86.73$ & $\underline{88.60}$ & $37.92$ & $\underline{32.50}$ & $\underline{21.67}$ & $57.32$ & $46.03$ & $\underline{26.82}$ & $24.55$ & $71.53$ & $\MainTableBest{33.33}$ & $8.57$ & $10.42$ & $13.38$ & $39.95$ \\
Latent-MOPD & $85.52$ & $86.40$ & $33.33$ & $28.33$ & $17.92$ & $59.76$ & $45.50$ & $26.36$ & $23.51$ & $\MainTableBest{73.57}$ & $\MainTableBest{33.33}$ & $9.29$ & $13.01$ & $12.06$ & $39.14$ \\
MOPD-Router & $85.06$ & $84.40$ & $25.42$ & $25.00$ & $16.67$ & $57.93$ & $45.50$ & $23.41$ & $23.22$ & $68.95$ & $27.00$ & $5.00$ & $10.81$ & $12.13$ & $36.46$ \\
TrustMOPD & $\underline{87.19}$ & $86.00$ & $35.42$ & $29.58$ & $20.00$ & $\MainTableBest{60.98}$ & $\underline{46.30}$ & $\MainTableBest{27.16}$ & $\underline{25.31}$ & $71.35$ & $\MainTableBest{33.33}$ & $7.86$ & $12.81$ & $\MainTableBest{29.06}$ & $\underline{40.88}$ \\[1.1pt]
\midrule
\rowcolor{MainTableBand}\multicolumn{16}{l}{\MainTableModel{Qwen3.5-4B}} \\
\rowcolor{MainTableHeader}\textit{Pretrained (ref.)} & $93.52$ & $93.05$ & $57.29$ & $43.02$ & $35.00$ & $78.05$ & $65.74$ & $55.51$ & $52.32$ & $80.45$ & $29.08$ & $35.54$ & $7.99$ & $23.55$ & $53.58$ \\
\rowcolor{MainTableHeader}\textit{Domain Teachers (ref.)} & $95.19$ & $97.10$ & $76.98$ & $60.52$ & $49.38$ & $87.50$ & $71.49$ & $64.38$ & $60.78$ & $85.07$ & $50.25$ & $72.68$ & $60.19$ & $41.47$ & $69.50$ \\
OPD (Sampled) & $95.15$ & $\underline{97.60}$ & $75.00$ & $64.17$ & $\MainTableBest{51.67}$ & $82.93$ & $67.20$ & $54.66$ & $50.43$ & $83.18$ & $34.33$ & $39.29$ & $28.16$ & $37.15$ & $61.49$ \\
OPD (Student Top-K) & $\underline{95.22}$ & $\MainTableBest{97.80}$ & $76.25$ & $62.50$ & $\MainTableBest{51.67}$ & $\MainTableBest{85.37}$ & $67.20$ & $53.41$ & $52.04$ & $\MainTableBest{84.47}$ & $37.33$ & $39.29$ & $29.59$ & $\underline{38.91}$ & $62.22$ \\
OPD (Teacher Top-K) & $\MainTableBest{95.68}$ & $97.40$ & $\underline{76.67}$ & $\underline{64.58}$ & $49.58$ & $81.71$ & $\MainTableBest{70.11}$ & $52.27$ & $47.77$ & $83.55$ & $34.00$ & $\MainTableBest{44.29}$ & $37.89$ & $\MainTableBest{39.26}$ & $\underline{62.48}$ \\
ExOPD & $94.84$ & $\underline{97.60}$ & $71.25$ & $\MainTableBest{65.42}$ & $\underline{50.83}$ & $82.32$ & $66.40$ & $52.61$ & $49.10$ & $82.62$ & $32.33$ & $37.14$ & $23.33$ & $38.08$ & $60.28$ \\
EOPD & $95.00$ & $\MainTableBest{97.80}$ & $74.17$ & $64.17$ & $\MainTableBest{51.67}$ & $80.49$ & $67.99$ & $51.36$ & $51.28$ & $81.89$ & $36.33$ & $\underline{42.14}$ & $37.97$ & $38.59$ & $62.20$ \\
AOPD & $95.15$ & $97.40$ & $72.92$ & $62.92$ & $\MainTableBest{51.67}$ & $79.27$ & $66.93$ & $41.70$ & $41.23$ & $82.44$ & $\underline{38.00}$ & $39.29$ & $41.08$ & $37.28$ & $60.52$ \\
vOPD & $\underline{95.22}$ & $\MainTableBest{97.80}$ & $75.83$ & $\underline{64.58}$ & $\underline{50.83}$ & $\underline{84.15}$ & $68.52$ & $53.30$ & $49.95$ & $\underline{84.10}$ & $35.33$ & $40.71$ & $26.34$ & $37.34$ & $61.72$ \\
Latent-MOPD & $95.00$ & $\underline{97.60}$ & $76.25$ & $\MainTableBest{65.42}$ & $47.50$ & $\underline{84.15}$ & $\underline{68.78}$ & $\underline{55.91}$ & $\underline{53.74}$ & $83.18$ & $33.67$ & $40.00$ & $23.39$ & $37.31$ & $61.56$ \\
MOPD-Router & $93.86$ & $95.60$ & $75.00$ & $58.33$ & $41.67$ & $\MainTableBest{85.37}$ & $66.93$ & $\MainTableBest{58.64}$ & $\MainTableBest{55.92}$ & $81.89$ & $31.00$ & $41.43$ & $\underline{44.02}$ & $29.31$ & $61.35$ \\
TrustMOPD & $\underline{95.22}$ & $\MainTableBest{97.80}$ & $\MainTableBest{80.00}$ & $\underline{64.58}$ & $50.00$ & $\underline{84.15}$ & $67.99$ & $49.89$ & $47.58$ & $83.92$ & $\MainTableBest{39.00}$ & $40.00$ & $\MainTableBest{61.84}$ & $\MainTableBest{39.26}$ & \cellcolor{MainTableBestFill}$\MainTableBest{64.37}$ \\[1.1pt]
\midrule
\rowcolor{MainTableBand}\multicolumn{16}{l}{\MainTableModel{Qwen3.5-9B}} \\
\rowcolor{MainTableHeader}\textit{Pretrained (ref.)} & $95.38$ & $95.40$ & $68.65$ & $53.75$ & $40.00$ & $85.37$ & $68.78$ & $67.59$ & $63.74$ & $84.10$ & $35.58$ & $35.18$ & $9.57$ & $26.79$ & $59.28$ \\
\rowcolor{MainTableHeader}\textit{Domain Teachers (ref.)} & $96.13$ & $97.55$ & $74.27$ & $54.79$ & $42.81$ & $89.79$ & $76.85$ & $74.23$ & $70.73$ & $90.43$ & $51.33$ & $62.68$ & $80.43$ & $47.46$ & $72.11$ \\
OPD (Sampled) & $\underline{95.83}$ & $96.20$ & $77.50$ & $55.42$ & $\underline{48.75}$ & $\underline{85.98}$ & $70.37$ & $64.66$ & $60.66$ & $84.66$ & $39.67$ & $36.43$ & $0.62$ & $\underline{33.50}$ & $60.73$ \\
OPD (Student Top-K) & $\MainTableBest{95.91}$ & $96.80$ & $74.58$ & $54.17$ & $\MainTableBest{49.58}$ & $83.54$ & $\underline{73.02}$ & $\underline{65.34}$ & $\MainTableBest{62.37}$ & $85.77$ & $42.00$ & $\underline{38.57}$ & $0.29$ & $29.44$ & $60.81$ \\
OPD (Teacher Top-K) & $95.68$ & $\MainTableBest{97.80}$ & $75.00$ & $53.75$ & $47.08$ & $80.49$ & $70.64$ & $64.55$ & $61.14$ & $85.58$ & $39.67$ & $\MainTableBest{40.00}$ & $14.07$ & $32.32$ & $61.27$ \\
ExOPD & $95.68$ & $97.00$ & $76.25$ & $\MainTableBest{58.75}$ & $45.83$ & $82.32$ & $70.64$ & $61.59$ & $58.67$ & $\underline{87.06}$ & $41.00$ & $17.14$ & $0.00$ & $28.00$ & $58.57$ \\
EOPD & $95.68$ & $95.60$ & $77.50$ & $54.17$ & $42.92$ & $\underline{85.98}$ & $70.90$ & $64.32$ & $60.66$ & $86.51$ & $39.00$ & $1.43$ & $0.00$ & $23.97$ & $57.04$ \\
AOPD & $95.60$ & $96.60$ & $77.50$ & $56.67$ & $44.17$ & $\underline{85.98}$ & $\MainTableBest{73.81}$ & $63.86$ & $60.28$ & $85.40$ & $\MainTableBest{45.00}$ & $32.14$ & $18.40$ & $30.24$ & $\underline{61.83}$ \\
vOPD & $95.45$ & $\underline{97.60}$ & $\MainTableBest{80.83}$ & $50.42$ & $45.00$ & $\MainTableBest{86.58}$ & $71.16$ & $63.64$ & $61.23$ & $\MainTableBest{87.25}$ & $\underline{42.67}$ & $\MainTableBest{40.00}$ & $0.00$ & $27.84$ & $60.69$ \\
Latent-MOPD & $95.38$ & $97.40$ & $\underline{78.75}$ & $55.42$ & $43.33$ & $82.32$ & $69.58$ & $64.20$ & $61.04$ & $84.10$ & $39.33$ & $30.71$ & $4.45$ & $27.74$ & $59.55$ \\
MOPD-Router & $95.68$ & $96.20$ & $77.08$ & $\underline{57.08}$ & $44.58$ & $84.76$ & $71.96$ & $65.11$ & $60.95$ & $86.14$ & $37.33$ & $34.29$ & $\underline{19.52}$ & $30.53$ & $61.51$ \\
TrustMOPD & $95.60$ & $97.00$ & $78.33$ & $55.42$ & $41.67$ & $\underline{85.98}$ & $72.49$ & $\MainTableBest{67.05}$ & $\underline{62.27}$ & $85.58$ & $39.67$ & $28.57$ & $\MainTableBest{28.73}$ & $\MainTableBest{34.21}$ & \cellcolor{MainTableBestFill}$\MainTableBest{62.33}$ \\[1.1pt]
\bottomrule\end{tabular}%
}\arrayrulecolor{black}\endgroup
\caption{Per-benchmark evaluation scores in percent and 14-benchmark equal-weight average at global step 20 across all 30 settings evaluated at $T=0.4$ with 8 seeds on competition math and 1 seed elsewhere, alongside multi-seed \textit{Pretrained} and \textit{Domain Teachers} references.}
\label{tab:app_ckpt_20}
\end{table*}

\begin{table*}[!tp]
\centering
\begingroup
\definecolor{MainTableInk}{HTML}{2A2444}
\definecolor{MainTableAccent}{HTML}{43389B}
\definecolor{MainTableMuted}{HTML}{726C84}
\definecolor{MainTableTopFill}{HTML}{ECEAF6}
\definecolor{MainTableBand}{HTML}{E3DFF2}
\definecolor{MainTableHeader}{HTML}{F5F4F0}
\definecolor{MainTableFocus}{HTML}{F3F1FA}
\definecolor{MainTableBestFill}{HTML}{DDD7F5}

\newcommand{\MainTableValue}[2]{$#1_{\textcolor{MainTableMuted}{\pm #2}}$}
\newcommand{\MainTableBest}[1]{\textcolor{MainTableAccent}{\mathbf{#1}}}
\newcommand{\MainTableModel}[1]{\textcolor{MainTableInk}{\textbf{#1}}}
\footnotesize
\setlength{\tabcolsep}{3.7pt}\setlength{\aboverulesep}{0pt}\setlength{\belowrulesep}{0pt}\setlength{\extrarowheight}{0.55pt}\renewcommand{\arraystretch}{0.94}
\resizebox{\textwidth}{!}{%
\arrayrulecolor{MainTableInk}
\begin{tabular}{lccccc cccc cc ccc >{\columncolor{MainTableFocus}}c}
\toprule
\rowcolor{MainTableTopFill}
\multicolumn{16}{c}{\color{MainTableInk}\bfseries Checkpoint Evaluation at Global Step 40} \\
\midrule
{\color{MainTableInk}\bfseries Method} & {\color{MainTableInk}GSM8K} & {\color{MainTableInk}MATH500} & {\color{MainTableInk}AIME24} & {\color{MainTableInk}AIME25} & {\color{MainTableInk}HMMT25} & {\color{MainTableInk}HumanEval+} & {\color{MainTableInk}MBPP+} & {\color{MainTableInk}LCB-v5} & {\color{MainTableInk}LCB-v6} & {\color{MainTableInk}IFEval} & {\color{MainTableInk}IFBench} & {\color{MainTableInk}ALFWorld} & {\color{MainTableInk}WebShop} & {\color{MainTableInk}Search-QA} & {\color{MainTableInk}\bfseries Overall} \\
\midrule
\rowcolor{MainTableBand}\multicolumn{16}{l}{\MainTableModel{Qwen3.5-2B}} \\
\rowcolor{MainTableHeader}\textit{Pretrained (ref.)} & $79.55$ & $75.35$ & $15.62$ & $15.10$ & $7.08$ & $50.00$ & $40.67$ & $17.73$ & $18.34$ & $67.33$ & $25.25$ & $10.00$ & $5.40$ & $13.74$ & $31.51$ \\
\rowcolor{MainTableHeader}\textit{Domain Teachers (ref.)} & $87.93$ & $90.75$ & $46.35$ & $35.62$ & $22.60$ & $63.87$ & $57.41$ & $28.24$ & $27.49$ & $79.21$ & $47.08$ & $34.11$ & $81.46$ & $32.10$ & $52.44$ \\
OPD (Sampled) & $86.96$ & $90.00$ & $\MainTableBest{50.00}$ & $35.00$ & $20.00$ & $53.66$ & $48.41$ & $28.18$ & $27.77$ & $69.13$ & $35.67$ & $10.71$ & $17.03$ & $30.78$ & $43.09$ \\
OPD (Student Top-K) & $87.26$ & $90.60$ & $\underline{47.50}$ & $33.75$ & $\underline{23.75}$ & $55.49$ & $50.27$ & $29.20$ & $27.49$ & $\underline{73.38}$ & $36.33$ & $9.29$ & $17.70$ & $\underline{31.62}$ & $43.83$ \\
OPD (Teacher Top-K) & $\underline{87.87}$ & $90.20$ & $45.42$ & $\underline{37.08}$ & $19.58$ & $56.71$ & $\underline{51.59}$ & $29.55$ & $27.87$ & $69.87$ & $36.67$ & $\MainTableBest{18.57}$ & $25.43$ & $26.34$ & $44.48$ \\
ExOPD & $\MainTableBest{87.94}$ & $\underline{91.00}$ & $41.67$ & $\MainTableBest{40.00}$ & $20.42$ & $56.71$ & $\MainTableBest{53.70}$ & $\MainTableBest{30.57}$ & $\MainTableBest{29.48}$ & $69.50$ & $35.00$ & $12.14$ & $15.48$ & $31.20$ & $43.91$ \\
EOPD & $\underline{87.87}$ & $90.60$ & $47.08$ & $35.00$ & $19.58$ & $54.27$ & $51.06$ & $28.30$ & $\underline{29.10}$ & $65.25$ & $\underline{37.33}$ & $12.14$ & $21.58$ & $12.29$ & $42.25$ \\
AOPD & $87.19$ & $89.80$ & $\MainTableBest{50.00}$ & $33.75$ & $\underline{23.75}$ & $56.71$ & $48.41$ & $26.93$ & $28.15$ & $69.32$ & $36.33$ & $14.29$ & $\MainTableBest{59.81}$ & $\MainTableBest{32.61}$ & \cellcolor{MainTableBestFill}$\MainTableBest{46.93}$ \\
vOPD & $86.66$ & $90.80$ & $46.67$ & $36.25$ & $\MainTableBest{25.00}$ & $\underline{60.98}$ & $48.94$ & $\underline{30.34}$ & $28.06$ & $69.87$ & $35.33$ & $12.86$ & $14.03$ & $30.72$ & $44.04$ \\
Latent-MOPD & $\underline{87.87}$ & $\MainTableBest{91.80}$ & $46.25$ & $36.25$ & $20.83$ & $54.88$ & $50.00$ & $29.20$ & $25.78$ & $72.46$ & $36.00$ & $10.00$ & $2.92$ & $25.28$ & $42.11$ \\
MOPD-Router & $84.84$ & $83.80$ & $31.67$ & $24.58$ & $17.92$ & $\MainTableBest{61.59}$ & $50.27$ & $25.11$ & $24.55$ & $68.39$ & $33.00$ & $6.43$ & $16.12$ & $26.30$ & $39.61$ \\
TrustMOPD & $86.66$ & $90.00$ & $43.33$ & $34.58$ & $21.67$ & $\MainTableBest{61.59}$ & $50.27$ & $28.64$ & $27.87$ & $\MainTableBest{73.75}$ & $\MainTableBest{39.00}$ & $\underline{15.00}$ & $\underline{52.90}$ & $31.52$ & $\underline{46.91}$ \\[1.1pt]
\midrule
\rowcolor{MainTableBand}\multicolumn{16}{l}{\MainTableModel{Qwen3.5-4B}} \\
\rowcolor{MainTableHeader}\textit{Pretrained (ref.)} & $93.52$ & $93.05$ & $57.29$ & $43.02$ & $35.00$ & $78.05$ & $65.74$ & $55.51$ & $52.32$ & $80.45$ & $29.08$ & $35.54$ & $7.99$ & $23.55$ & $53.58$ \\
\rowcolor{MainTableHeader}\textit{Domain Teachers (ref.)} & $95.19$ & $97.10$ & $76.98$ & $60.52$ & $49.38$ & $87.50$ & $71.49$ & $64.38$ & $60.78$ & $85.07$ & $50.25$ & $72.68$ & $60.19$ & $41.47$ & $69.50$ \\
OPD (Sampled) & $94.92$ & $97.60$ & $77.92$ & $63.33$ & $48.75$ & $\MainTableBest{87.81}$ & $71.43$ & $55.11$ & $51.85$ & $82.25$ & $44.67$ & $43.57$ & $33.53$ & $40.86$ & $63.83$ \\
OPD (Student Top-K) & $\underline{95.38}$ & $97.00$ & $\MainTableBest{79.17}$ & $64.17$ & $\underline{51.25}$ & $85.37$ & $71.69$ & $58.18$ & $54.41$ & $81.15$ & $43.67$ & $37.86$ & $40.47$ & $40.58$ & $64.31$ \\
OPD (Teacher Top-K) & $95.30$ & $\underline{97.80}$ & $78.33$ & $\underline{67.08}$ & $47.50$ & $86.58$ & $71.96$ & $59.09$ & $55.55$ & $\underline{82.81}$ & $\MainTableBest{50.33}$ & $40.00$ & $45.55$ & $\MainTableBest{41.06}$ & $\underline{65.64}$ \\
ExOPD & $\MainTableBest{95.68}$ & $97.60$ & $77.92$ & $62.08$ & $48.75$ & $86.58$ & $\MainTableBest{72.75}$ & $53.30$ & $50.05$ & $81.70$ & $42.33$ & $0.71$ & $25.75$ & $40.29$ & $59.68$ \\
EOPD & $95.00$ & $97.60$ & $77.08$ & $62.92$ & $\MainTableBest{51.67}$ & $\underline{87.19}$ & $\underline{72.49}$ & $54.66$ & $52.04$ & $82.62$ & $\underline{49.00}$ & $\underline{45.00}$ & $35.62$ & $\underline{41.02}$ & $64.57$ \\
AOPD & $94.92$ & $\MainTableBest{98.00}$ & $77.08$ & $\MainTableBest{67.50}$ & $47.92$ & $\underline{87.19}$ & $70.90$ & $57.61$ & $51.85$ & $82.62$ & $48.33$ & $\MainTableBest{49.29}$ & $44.87$ & $38.82$ & $65.49$ \\
vOPD & $95.15$ & $\underline{97.80}$ & $76.25$ & $64.17$ & $46.67$ & $\underline{87.19}$ & $72.22$ & $\MainTableBest{60.23}$ & $54.88$ & $81.70$ & $48.33$ & $40.71$ & $21.98$ & $40.32$ & $63.40$ \\
Latent-MOPD & $94.47$ & $97.60$ & $76.25$ & $66.25$ & $50.00$ & $85.98$ & $71.69$ & $55.80$ & $52.51$ & $81.70$ & $46.33$ & $43.57$ & $27.05$ & $40.96$ & $63.58$ \\
MOPD-Router & $93.78$ & $95.60$ & $72.92$ & $53.33$ & $42.50$ & $83.54$ & $69.58$ & $\underline{60.11}$ & $\underline{57.73}$ & $\MainTableBest{82.99}$ & $30.00$ & $42.14$ & $\underline{46.08}$ & $35.14$ & $61.82$ \\
TrustMOPD & $94.69$ & $96.80$ & $\underline{78.75}$ & $62.92$ & $50.83$ & $84.15$ & $70.11$ & $\MainTableBest{60.23}$ & $\MainTableBest{58.96}$ & $81.33$ & $46.00$ & $\underline{45.00}$ & $\MainTableBest{68.53}$ & $40.54$ & \cellcolor{MainTableBestFill}$\MainTableBest{67.06}$ \\[1.1pt]
\midrule
\rowcolor{MainTableBand}\multicolumn{16}{l}{\MainTableModel{Qwen3.5-9B}} \\
\rowcolor{MainTableHeader}\textit{Pretrained (ref.)} & $95.38$ & $95.40$ & $68.65$ & $53.75$ & $40.00$ & $85.37$ & $68.78$ & $67.59$ & $63.74$ & $84.10$ & $35.58$ & $35.18$ & $9.57$ & $26.79$ & $59.28$ \\
\rowcolor{MainTableHeader}\textit{Domain Teachers (ref.)} & $96.13$ & $97.55$ & $74.27$ & $54.79$ & $42.81$ & $89.79$ & $76.85$ & $74.23$ & $70.73$ & $90.43$ & $51.33$ & $62.68$ & $80.43$ & $47.46$ & $72.11$ \\
OPD (Sampled) & $95.98$ & $97.40$ & $\underline{77.08}$ & $51.25$ & $42.92$ & $87.81$ & $73.02$ & $69.66$ & $65.78$ & $86.88$ & $47.33$ & $40.71$ & $37.73$ & $35.36$ & $64.92$ \\
OPD (Student Top-K) & $\MainTableBest{96.21}$ & $\MainTableBest{97.80}$ & $\underline{77.08}$ & $55.00$ & $39.58$ & $89.02$ & $72.75$ & $\underline{72.61}$ & $67.30$ & $87.80$ & $49.67$ & $42.14$ & $23.87$ & $\underline{41.22}$ & $65.15$ \\
OPD (Teacher Top-K) & $95.60$ & $\underline{97.60}$ & $\MainTableBest{77.50}$ & $55.83$ & $44.17$ & $\underline{90.24}$ & $73.02$ & $70.80$ & $\MainTableBest{68.25}$ & $87.43$ & $48.33$ & $\underline{44.29}$ & $21.47$ & $\MainTableBest{42.05}$ & $65.47$ \\
ExOPD & $95.83$ & $96.20$ & $71.25$ & $53.33$ & $38.33$ & $88.42$ & $72.75$ & $70.80$ & $67.87$ & $87.62$ & $46.67$ & $32.86$ & $37.84$ & $32.86$ & $63.76$ \\
EOPD & $95.60$ & $\MainTableBest{97.80}$ & $72.92$ & $55.83$ & $37.92$ & $88.42$ & $72.49$ & $69.55$ & $66.35$ & $86.51$ & $\MainTableBest{51.67}$ & $32.14$ & $\underline{43.34}$ & $33.79$ & $64.59$ \\
AOPD & $95.91$ & $97.40$ & $72.50$ & $52.08$ & $\underline{45.83}$ & $85.37$ & $72.22$ & $\underline{72.61}$ & $\underline{67.96}$ & $87.06$ & $\underline{51.33}$ & $\MainTableBest{55.00}$ & $35.05$ & $\MainTableBest{42.05}$ & $\underline{66.60}$ \\
vOPD & $\underline{96.06}$ & $97.00$ & $\underline{77.08}$ & $54.17$ & $37.08$ & $87.81$ & $71.43$ & $70.11$ & $67.01$ & $\underline{88.36}$ & $45.00$ & $\underline{44.29}$ & $28.75$ & $37.38$ & $64.39$ \\
Latent-MOPD & $95.75$ & $96.60$ & $73.33$ & $\MainTableBest{57.92}$ & $40.00$ & $\MainTableBest{91.46}$ & $\underline{73.28}$ & $71.59$ & $66.73$ & $87.43$ & $50.67$ & $40.00$ & $29.46$ & $34.11$ & $64.88$ \\
MOPD-Router & $95.75$ & $96.40$ & $75.83$ & $\underline{56.67}$ & $\MainTableBest{46.67}$ & $89.63$ & $72.75$ & $68.41$ & $65.69$ & $86.88$ & $38.00$ & $24.29$ & $31.83$ & $36.32$ & $63.22$ \\
TrustMOPD & $95.83$ & $\MainTableBest{97.80}$ & $73.75$ & $54.58$ & $40.00$ & $\MainTableBest{91.46}$ & $\MainTableBest{75.13}$ & $\MainTableBest{72.84}$ & $67.49$ & $\MainTableBest{89.09}$ & $47.67$ & $27.86$ & $\MainTableBest{63.37}$ & $39.20$ & \cellcolor{MainTableBestFill}$\MainTableBest{66.86}$ \\[1.1pt]
\bottomrule\end{tabular}%
}\arrayrulecolor{black}\endgroup
\caption{Per-benchmark evaluation scores in percent and 14-benchmark equal-weight average at global step 40 across all 30 settings evaluated at $T=0.4$ with 8 seeds on competition math and 1 seed elsewhere, alongside multi-seed \textit{Pretrained} and \textit{Domain Teachers} references.}
\label{tab:app_ckpt_40}
\end{table*}

\begin{table*}[!tp]
\centering
\begingroup
\definecolor{MainTableInk}{HTML}{2A2444}
\definecolor{MainTableAccent}{HTML}{43389B}
\definecolor{MainTableMuted}{HTML}{726C84}
\definecolor{MainTableTopFill}{HTML}{ECEAF6}
\definecolor{MainTableBand}{HTML}{E3DFF2}
\definecolor{MainTableHeader}{HTML}{F5F4F0}
\definecolor{MainTableFocus}{HTML}{F3F1FA}
\definecolor{MainTableBestFill}{HTML}{DDD7F5}

\newcommand{\MainTableValue}[2]{$#1_{\textcolor{MainTableMuted}{\pm #2}}$}
\newcommand{\MainTableBest}[1]{\textcolor{MainTableAccent}{\mathbf{#1}}}
\newcommand{\MainTableModel}[1]{\textcolor{MainTableInk}{\textbf{#1}}}
\footnotesize
\setlength{\tabcolsep}{3.7pt}\setlength{\aboverulesep}{0pt}\setlength{\belowrulesep}{0pt}\setlength{\extrarowheight}{0.55pt}\renewcommand{\arraystretch}{0.94}
\resizebox{\textwidth}{!}{%
\arrayrulecolor{MainTableInk}
\begin{tabular}{lccccc cccc cc ccc >{\columncolor{MainTableFocus}}c}
\toprule
\rowcolor{MainTableTopFill}
\multicolumn{16}{c}{\color{MainTableInk}\bfseries Checkpoint Evaluation at Global Step 60} \\
\midrule
{\color{MainTableInk}\bfseries Method} & {\color{MainTableInk}GSM8K} & {\color{MainTableInk}MATH500} & {\color{MainTableInk}AIME24} & {\color{MainTableInk}AIME25} & {\color{MainTableInk}HMMT25} & {\color{MainTableInk}HumanEval+} & {\color{MainTableInk}MBPP+} & {\color{MainTableInk}LCB-v5} & {\color{MainTableInk}LCB-v6} & {\color{MainTableInk}IFEval} & {\color{MainTableInk}IFBench} & {\color{MainTableInk}ALFWorld} & {\color{MainTableInk}WebShop} & {\color{MainTableInk}Search-QA} & {\color{MainTableInk}\bfseries Overall} \\
\midrule
\rowcolor{MainTableBand}\multicolumn{16}{l}{\MainTableModel{Qwen3.5-2B}} \\
\rowcolor{MainTableHeader}\textit{Pretrained (ref.)} & $79.55$ & $75.35$ & $15.62$ & $15.10$ & $7.08$ & $50.00$ & $40.67$ & $17.73$ & $18.34$ & $67.33$ & $25.25$ & $10.00$ & $5.40$ & $13.74$ & $31.51$ \\
\rowcolor{MainTableHeader}\textit{Domain Teachers (ref.)} & $87.93$ & $90.75$ & $46.35$ & $35.62$ & $22.60$ & $63.87$ & $57.41$ & $28.24$ & $27.49$ & $79.21$ & $47.08$ & $34.11$ & $81.46$ & $32.10$ & $52.44$ \\
OPD (Sampled) & $87.11$ & $91.00$ & $45.42$ & $\MainTableBest{40.42}$ & $21.25$ & $59.15$ & $51.32$ & $27.84$ & $28.91$ & $71.90$ & $37.00$ & $0.71$ & $2.21$ & $31.94$ & $42.58$ \\
OPD (Student Top-K) & $87.26$ & $90.00$ & $\underline{48.75}$ & $35.00$ & $\MainTableBest{22.92}$ & $\underline{60.98}$ & $50.27$ & $28.07$ & $29.19$ & $\underline{74.12}$ & $\MainTableBest{39.33}$ & $17.14$ & $3.64$ & $31.78$ & $44.17$ \\
OPD (Teacher Top-K) & $87.94$ & $90.80$ & $45.83$ & $\underline{38.33}$ & $\underline{22.50}$ & $\MainTableBest{64.02}$ & $50.27$ & $\underline{31.14}$ & $30.43$ & $72.09$ & $\MainTableBest{39.33}$ & $\MainTableBest{29.29}$ & $19.69$ & $18.66$ & $45.74$ \\
ExOPD & $\MainTableBest{88.78}$ & $91.00$ & $47.92$ & $37.92$ & $\underline{22.50}$ & $59.15$ & $\underline{51.59}$ & $\MainTableBest{32.50}$ & $\MainTableBest{32.89}$ & $68.58$ & $37.33$ & $13.57$ & $0.00$ & $31.26$ & $43.93$ \\
EOPD & $86.58$ & $\underline{91.40}$ & $45.42$ & $\underline{38.33}$ & $17.92$ & $59.15$ & $49.47$ & $30.23$ & $28.25$ & $72.64$ & $37.33$ & $19.29$ & $8.31$ & $28.77$ & $43.79$ \\
AOPD & $\underline{88.55}$ & $\MainTableBest{92.00}$ & $\MainTableBest{50.00}$ & $36.67$ & $21.67$ & $53.66$ & $\MainTableBest{52.38}$ & $30.11$ & $26.54$ & $69.50$ & $\underline{38.67}$ & $\underline{25.00}$ & $\MainTableBest{74.38}$ & $32.45$ & \cellcolor{MainTableBestFill}$\MainTableBest{49.40}$ \\
vOPD & $87.49$ & $90.40$ & $45.00$ & $36.25$ & $\underline{22.50}$ & $60.37$ & $\MainTableBest{52.38}$ & $30.00$ & $30.43$ & $70.80$ & $35.67$ & $15.00$ & $4.69$ & $31.52$ & $43.75$ \\
Latent-MOPD & $86.96$ & $90.60$ & $47.08$ & $36.67$ & $20.42$ & $60.37$ & $50.27$ & $30.45$ & $29.48$ & $73.94$ & $\MainTableBest{39.33}$ & $7.14$ & $0.78$ & $30.98$ & $43.18$ \\
MOPD-Router & $84.46$ & $87.80$ & $36.25$ & $27.50$ & $20.00$ & $55.49$ & $50.79$ & $27.39$ & $25.50$ & $71.90$ & $33.67$ & $12.14$ & $8.93$ & $\underline{32.48}$ & $41.02$ \\
TrustMOPD & $88.25$ & $90.80$ & $43.75$ & $32.92$ & $22.08$ & $58.54$ & $\MainTableBest{52.38}$ & $\underline{31.14}$ & $\underline{31.47}$ & $\MainTableBest{74.31}$ & $37.00$ & $7.86$ & $\underline{49.14}$ & $\MainTableBest{32.67}$ & $\underline{46.59}$ \\[1.1pt]
\midrule
\rowcolor{MainTableBand}\multicolumn{16}{l}{\MainTableModel{Qwen3.5-4B}} \\
\rowcolor{MainTableHeader}\textit{Pretrained (ref.)} & $93.52$ & $93.05$ & $57.29$ & $43.02$ & $35.00$ & $78.05$ & $65.74$ & $55.51$ & $52.32$ & $80.45$ & $29.08$ & $35.54$ & $7.99$ & $23.55$ & $53.58$ \\
\rowcolor{MainTableHeader}\textit{Domain Teachers (ref.)} & $95.19$ & $97.10$ & $76.98$ & $60.52$ & $49.38$ & $87.50$ & $71.49$ & $64.38$ & $60.78$ & $85.07$ & $50.25$ & $72.68$ & $60.19$ & $41.47$ & $69.50$ \\
OPD (Sampled) & $94.54$ & $\underline{97.40}$ & $\underline{80.00}$ & $\MainTableBest{66.67}$ & $50.00$ & $85.98$ & $71.43$ & $61.14$ & $58.39$ & $\underline{84.84}$ & $\underline{48.00}$ & $53.57$ & $57.90$ & $41.09$ & $67.92$ \\
OPD (Student Top-K) & $95.07$ & $\MainTableBest{97.80}$ & $79.17$ & $63.75$ & $51.25$ & $\underline{87.81}$ & $\MainTableBest{74.07}$ & $\underline{62.61}$ & $58.20$ & $83.55$ & $44.67$ & $47.86$ & $56.04$ & $40.93$ & $67.34$ \\
OPD (Teacher Top-K) & $94.92$ & $\MainTableBest{97.80}$ & $79.17$ & $\MainTableBest{66.67}$ & $52.92$ & $86.58$ & $\underline{71.96}$ & $62.16$ & $59.24$ & $\underline{84.84}$ & $\MainTableBest{48.67}$ & $50.00$ & $\underline{62.27}$ & $40.61$ & $\underline{68.41}$ \\
ExOPD & $95.07$ & $\MainTableBest{97.80}$ & $74.58$ & $62.92$ & $\MainTableBest{56.25}$ & $\MainTableBest{88.42}$ & $71.69$ & $62.05$ & $\underline{60.47}$ & $82.07$ & $44.00$ & $49.29$ & $38.41$ & $40.61$ & $65.97$ \\
EOPD & $94.84$ & $96.20$ & $76.67$ & $\underline{64.58}$ & $51.25$ & $82.93$ & $\underline{71.96}$ & $59.43$ & $57.54$ & $\MainTableBest{85.03}$ & $47.00$ & $\MainTableBest{57.14}$ & $57.35$ & $41.22$ & $67.37$ \\
AOPD & $\underline{95.53}$ & $\underline{97.40}$ & $\MainTableBest{80.42}$ & $62.50$ & $48.33$ & $84.76$ & $70.37$ & $57.73$ & $54.31$ & $83.36$ & $41.00$ & $\underline{54.29}$ & $51.21$ & $\MainTableBest{41.89}$ & $65.94$ \\
vOPD & $\MainTableBest{95.68}$ & $\underline{97.40}$ & $75.42$ & $60.00$ & $\underline{54.58}$ & $83.54$ & $69.58$ & $62.50$ & $59.43$ & $84.10$ & $\underline{48.00}$ & $52.14$ & $55.66$ & $\underline{41.34}$ & $67.10$ \\
Latent-MOPD & $95.38$ & $97.20$ & $74.58$ & $\underline{64.58}$ & $50.83$ & $87.19$ & $69.58$ & $60.80$ & $57.82$ & $84.10$ & $47.67$ & $53.57$ & $46.15$ & $40.77$ & $66.44$ \\
MOPD-Router & $93.56$ & $\underline{97.40}$ & $70.42$ & $55.42$ & $37.92$ & $84.76$ & $67.46$ & $60.91$ & $57.73$ & $84.47$ & $28.67$ & $44.29$ & $50.03$ & $31.10$ & $61.72$ \\
TrustMOPD & $94.84$ & $\MainTableBest{97.80}$ & $\underline{80.00}$ & $63.75$ & $51.67$ & $84.76$ & $70.90$ & $\MainTableBest{63.75}$ & $\MainTableBest{60.57}$ & $82.07$ & $47.00$ & $50.71$ & $\MainTableBest{76.50}$ & $40.45$ & \cellcolor{MainTableBestFill}$\MainTableBest{68.91}$ \\[1.1pt]
\midrule
\rowcolor{MainTableBand}\multicolumn{16}{l}{\MainTableModel{Qwen3.5-9B}} \\
\rowcolor{MainTableHeader}\textit{Pretrained (ref.)} & $95.38$ & $95.40$ & $68.65$ & $53.75$ & $40.00$ & $85.37$ & $68.78$ & $67.59$ & $63.74$ & $84.10$ & $35.58$ & $35.18$ & $9.57$ & $26.79$ & $59.28$ \\
\rowcolor{MainTableHeader}\textit{Domain Teachers (ref.)} & $96.13$ & $97.55$ & $74.27$ & $54.79$ & $42.81$ & $89.79$ & $76.85$ & $74.23$ & $70.73$ & $90.43$ & $51.33$ & $62.68$ & $80.43$ & $47.46$ & $72.11$ \\
OPD (Sampled) & $96.13$ & $97.00$ & $71.67$ & $53.75$ & $43.33$ & $\MainTableBest{90.24}$ & $\underline{75.13}$ & $72.73$ & $67.39$ & $87.62$ & $44.67$ & $50.71$ & $0.00$ & $31.36$ & $62.98$ \\
OPD (Student Top-K) & $\MainTableBest{96.59}$ & $\underline{97.80}$ & $74.17$ & $50.83$ & $\underline{45.00}$ & $\underline{89.63}$ & $73.81$ & $72.16$ & $\MainTableBest{69.95}$ & $86.88$ & $46.00$ & $47.86$ & $\MainTableBest{74.75}$ & $\underline{43.90}$ & $\underline{69.24}$ \\
OPD (Teacher Top-K) & $95.68$ & $\MainTableBest{98.00}$ & $70.83$ & $52.50$ & $43.75$ & $88.42$ & $\underline{75.13}$ & $\underline{73.41}$ & $69.00$ & $\MainTableBest{90.02}$ & $\underline{50.00}$ & $\underline{53.57}$ & $54.85$ & $43.46$ & $68.47$ \\
ExOPD & $95.68$ & $97.60$ & $72.50$ & $51.67$ & $38.33$ & $87.19$ & $73.55$ & $72.05$ & $67.77$ & $87.06$ & $47.67$ & $50.71$ & $66.34$ & $43.65$ & $67.98$ \\
EOPD & $95.98$ & $96.80$ & $71.67$ & $\MainTableBest{57.50}$ & $42.50$ & $89.02$ & $71.69$ & $70.68$ & $67.96$ & $87.62$ & $47.33$ & $42.86$ & $61.59$ & $38.72$ & $67.28$ \\
AOPD & $96.06$ & $96.40$ & $74.58$ & $53.33$ & $42.92$ & $89.02$ & $\MainTableBest{75.40}$ & $71.36$ & $67.49$ & $88.72$ & $\MainTableBest{50.33}$ & $\MainTableBest{54.29}$ & $61.41$ & $43.30$ & $68.90$ \\
vOPD & $96.13$ & $97.60$ & $\MainTableBest{76.25}$ & $54.17$ & $40.83$ & $88.42$ & $\underline{75.13}$ & $70.91$ & $67.30$ & $\underline{88.91}$ & $47.33$ & $47.86$ & $0.00$ & $37.28$ & $63.44$ \\
Latent-MOPD & $96.13$ & $97.40$ & $71.67$ & $54.17$ & $42.92$ & $\underline{89.63}$ & $74.87$ & $\MainTableBest{74.09}$ & $69.67$ & $88.54$ & $49.33$ & $50.00$ & $68.89$ & $\MainTableBest{44.64}$ & \cellcolor{MainTableBestFill}$\MainTableBest{69.42}$ \\
MOPD-Router & $95.30$ & $96.20$ & $\underline{75.83}$ & $\underline{57.08}$ & $\MainTableBest{47.08}$ & $85.98$ & $73.02$ & $70.91$ & $67.01$ & $86.51$ & $38.00$ & $28.57$ & $26.10$ & $40.58$ & $63.44$ \\
TrustMOPD & $\underline{96.44}$ & $97.60$ & $70.83$ & $53.75$ & $42.08$ & $\underline{89.63}$ & $\MainTableBest{75.40}$ & $71.25$ & $\underline{69.86}$ & $88.72$ & $47.33$ & $26.43$ & $\underline{73.46}$ & $42.37$ & $67.51$ \\[1.1pt]
\bottomrule\end{tabular}%
}\arrayrulecolor{black}\endgroup
\caption{Per-benchmark evaluation scores in percent and 14-benchmark equal-weight average at global step 60 across all 30 settings evaluated at $T=0.4$ with 8 seeds on competition math and 1 seed elsewhere, alongside multi-seed \textit{Pretrained} and \textit{Domain Teachers} references.}
\label{tab:app_ckpt_60}
\end{table*}

\begin{table*}[!tp]
\centering
\begingroup
\definecolor{MainTableInk}{HTML}{2A2444}
\definecolor{MainTableAccent}{HTML}{43389B}
\definecolor{MainTableMuted}{HTML}{726C84}
\definecolor{MainTableTopFill}{HTML}{ECEAF6}
\definecolor{MainTableBand}{HTML}{E3DFF2}
\definecolor{MainTableHeader}{HTML}{F5F4F0}
\definecolor{MainTableFocus}{HTML}{F3F1FA}
\definecolor{MainTableBestFill}{HTML}{DDD7F5}

\newcommand{\MainTableValue}[2]{$#1_{\textcolor{MainTableMuted}{\pm #2}}$}
\newcommand{\MainTableBest}[1]{\textcolor{MainTableAccent}{\mathbf{#1}}}
\newcommand{\MainTableModel}[1]{\textcolor{MainTableInk}{\textbf{#1}}}
\footnotesize
\setlength{\tabcolsep}{3.7pt}\setlength{\aboverulesep}{0pt}\setlength{\belowrulesep}{0pt}\setlength{\extrarowheight}{0.55pt}\renewcommand{\arraystretch}{0.94}
\resizebox{\textwidth}{!}{%
\arrayrulecolor{MainTableInk}
\begin{tabular}{lccccc cccc cc ccc >{\columncolor{MainTableFocus}}c}
\toprule
\rowcolor{MainTableTopFill}
\multicolumn{16}{c}{\color{MainTableInk}\bfseries Checkpoint Evaluation at Global Step 80} \\
\midrule
{\color{MainTableInk}\bfseries Method} & {\color{MainTableInk}GSM8K} & {\color{MainTableInk}MATH500} & {\color{MainTableInk}AIME24} & {\color{MainTableInk}AIME25} & {\color{MainTableInk}HMMT25} & {\color{MainTableInk}HumanEval+} & {\color{MainTableInk}MBPP+} & {\color{MainTableInk}LCB-v5} & {\color{MainTableInk}LCB-v6} & {\color{MainTableInk}IFEval} & {\color{MainTableInk}IFBench} & {\color{MainTableInk}ALFWorld} & {\color{MainTableInk}WebShop} & {\color{MainTableInk}Search-QA} & {\color{MainTableInk}\bfseries Overall} \\
\midrule
\rowcolor{MainTableBand}\multicolumn{16}{l}{\MainTableModel{Qwen3.5-2B}} \\
\rowcolor{MainTableHeader}\textit{Pretrained (ref.)} & $79.55$ & $75.35$ & $15.62$ & $15.10$ & $7.08$ & $50.00$ & $40.67$ & $17.73$ & $18.34$ & $67.33$ & $25.25$ & $10.00$ & $5.40$ & $13.74$ & $31.51$ \\
\rowcolor{MainTableHeader}\textit{Domain Teachers (ref.)} & $87.93$ & $90.75$ & $46.35$ & $35.62$ & $22.60$ & $63.87$ & $57.41$ & $28.24$ & $27.49$ & $79.21$ & $47.08$ & $34.11$ & $81.46$ & $32.10$ & $52.44$ \\
OPD (Sampled) & $87.26$ & $90.00$ & $47.50$ & $35.83$ & $19.17$ & $\MainTableBest{64.63}$ & $51.85$ & $29.09$ & $28.44$ & $72.83$ & $37.67$ & $1.43$ & $1.43$ & $31.42$ & $42.75$ \\
OPD (Student Top-K) & $87.79$ & $\MainTableBest{91.60}$ & $\MainTableBest{49.58}$ & $35.83$ & $22.92$ & $62.20$ & $52.38$ & $31.82$ & $31.28$ & $74.12$ & $\MainTableBest{42.33}$ & $21.43$ & $69.79$ & $32.35$ & $50.39$ \\
OPD (Teacher Top-K) & $87.04$ & $90.20$ & $\MainTableBest{49.58}$ & $35.00$ & $22.08$ & $\MainTableBest{64.63}$ & $52.65$ & $30.45$ & $28.63$ & $73.57$ & $40.33$ & $\MainTableBest{34.29}$ & $49.65$ & $18.27$ & $48.31$ \\
ExOPD & $87.19$ & $\underline{91.20}$ & $47.50$ & $35.42$ & $23.33$ & $\underline{64.02}$ & $\MainTableBest{55.29}$ & $\MainTableBest{33.30}$ & $\underline{31.56}$ & $70.98$ & $35.33$ & $26.43$ & $0.00$ & $32.16$ & $45.27$ \\
EOPD & $87.57$ & $90.60$ & $46.25$ & $\underline{36.67}$ & $\underline{24.17}$ & $59.76$ & $51.06$ & $30.23$ & $29.10$ & $71.53$ & $39.33$ & $24.29$ & $\MainTableBest{84.52}$ & $\MainTableBest{32.64}$ & \cellcolor{MainTableBestFill}$\MainTableBest{50.55}$ \\
AOPD & $\MainTableBest{88.48}$ & $91.00$ & $\underline{47.92}$ & $\MainTableBest{38.75}$ & $22.50$ & $60.98$ & $50.79$ & $28.75$ & $28.53$ & $\underline{74.68}$ & $\underline{40.67}$ & $\underline{30.71}$ & $\underline{70.93}$ & $\underline{32.45}$ & $\underline{50.51}$ \\
vOPD & $87.34$ & $\MainTableBest{91.60}$ & $44.58$ & $35.00$ & $\MainTableBest{24.58}$ & $60.98$ & $51.85$ & $29.20$ & $28.72$ & $72.64$ & $36.00$ & $27.86$ & $27.11$ & $31.52$ & $46.36$ \\
Latent-MOPD & $\underline{87.94}$ & $90.20$ & $46.25$ & $34.17$ & $\underline{24.17}$ & $54.27$ & $52.65$ & $\underline{32.95}$ & $\MainTableBest{31.75}$ & $74.31$ & $40.00$ & $15.00$ & $40.50$ & $30.27$ & $46.75$ \\
MOPD-Router & $83.70$ & $86.40$ & $35.00$ & $28.33$ & $16.25$ & $61.59$ & $\underline{52.91}$ & $27.27$ & $24.74$ & $71.53$ & $34.00$ & $12.86$ & $66.09$ & $27.17$ & $44.85$ \\
TrustMOPD & $87.72$ & $89.80$ & $42.50$ & $36.25$ & $21.25$ & $62.80$ & $\underline{52.91}$ & $\underline{32.95}$ & $29.10$ & $\MainTableBest{75.23}$ & $40.00$ & $15.71$ & $37.53$ & $32.35$ & $46.87$ \\[1.1pt]
\midrule
\rowcolor{MainTableBand}\multicolumn{16}{l}{\MainTableModel{Qwen3.5-4B}} \\
\rowcolor{MainTableHeader}\textit{Pretrained (ref.)} & $93.52$ & $93.05$ & $57.29$ & $43.02$ & $35.00$ & $78.05$ & $65.74$ & $55.51$ & $52.32$ & $80.45$ & $29.08$ & $35.54$ & $7.99$ & $23.55$ & $53.58$ \\
\rowcolor{MainTableHeader}\textit{Domain Teachers (ref.)} & $95.19$ & $97.10$ & $76.98$ & $60.52$ & $49.38$ & $87.50$ & $71.49$ & $64.38$ & $60.78$ & $85.07$ & $50.25$ & $72.68$ & $60.19$ & $41.47$ & $69.50$ \\
OPD (Sampled) & $94.24$ & $97.00$ & $75.42$ & $62.08$ & $51.25$ & $85.98$ & $72.49$ & $60.80$ & $56.49$ & $81.89$ & $\underline{48.00}$ & $59.29$ & $52.79$ & $40.80$ & $67.04$ \\
OPD (Student Top-K) & $95.15$ & $\MainTableBest{97.40}$ & $\MainTableBest{80.42}$ & $60.42$ & $\underline{51.67}$ & $85.37$ & $71.96$ & $59.55$ & $56.78$ & $83.18$ & $43.67$ & $52.14$ & $56.07$ & $41.06$ & $66.77$ \\
OPD (Teacher Top-K) & $94.39$ & $\underline{97.20}$ & $77.92$ & $\underline{65.00}$ & $51.25$ & $84.76$ & $\underline{73.02}$ & $61.70$ & $\underline{60.19}$ & $82.25$ & $\MainTableBest{49.67}$ & $61.43$ & $\underline{63.84}$ & $40.70$ & $\underline{68.81}$ \\
ExOPD & $\underline{95.22}$ & $\MainTableBest{97.40}$ & $77.08$ & $\MainTableBest{65.83}$ & $\MainTableBest{52.08}$ & $88.42$ & $\MainTableBest{74.60}$ & $\MainTableBest{65.11}$ & $\MainTableBest{60.57}$ & $82.44$ & $44.67$ & $60.00$ & $59.10$ & $40.77$ & $\underline{68.81}$ \\
EOPD & $95.00$ & $96.60$ & $77.50$ & $62.08$ & $48.75$ & $87.81$ & $71.16$ & $60.57$ & $59.43$ & $83.36$ & $42.33$ & $\MainTableBest{66.43}$ & $57.82$ & $40.90$ & $67.84$ \\
AOPD & $94.84$ & $\MainTableBest{97.40}$ & $\underline{79.17}$ & $63.33$ & $48.75$ & $87.19$ & $71.43$ & $56.02$ & $53.17$ & $82.44$ & $44.67$ & $\underline{65.00}$ & $62.10$ & $\underline{41.22}$ & $67.62$ \\
vOPD & $94.92$ & $\MainTableBest{97.40}$ & $75.42$ & $\underline{65.00}$ & $51.25$ & $\MainTableBest{90.85}$ & $72.49$ & $\underline{63.07}$ & $60.00$ & $81.52$ & $43.67$ & $60.00$ & $59.23$ & $40.38$ & $68.23$ \\
Latent-MOPD & $\MainTableBest{95.45}$ & $\MainTableBest{97.40}$ & $\MainTableBest{80.42}$ & $62.92$ & $49.58$ & $86.58$ & $72.22$ & $60.11$ & $58.01$ & $83.36$ & $46.33$ & $63.57$ & $58.74$ & $\MainTableBest{41.31}$ & $68.29$ \\
MOPD-Router & $93.94$ & $96.00$ & $72.08$ & $52.08$ & $43.33$ & $84.15$ & $67.99$ & $59.32$ & $56.68$ & $\underline{84.29}$ & $31.00$ & $40.00$ & $51.83$ & $36.42$ & $62.08$ \\
TrustMOPD & $94.84$ & $\MainTableBest{97.40}$ & $76.67$ & $63.33$ & $51.25$ & $\underline{89.02}$ & $69.84$ & $62.84$ & $59.81$ & $\MainTableBest{84.47}$ & $46.33$ & $\underline{65.00}$ & $\MainTableBest{74.10}$ & $40.86$ & \cellcolor{MainTableBestFill}$\MainTableBest{69.70}$ \\[1.1pt]
\midrule
\rowcolor{MainTableBand}\multicolumn{16}{l}{\MainTableModel{Qwen3.5-9B}} \\
\rowcolor{MainTableHeader}\textit{Pretrained (ref.)} & $95.38$ & $95.40$ & $68.65$ & $53.75$ & $40.00$ & $85.37$ & $68.78$ & $67.59$ & $63.74$ & $84.10$ & $35.58$ & $35.18$ & $9.57$ & $26.79$ & $59.28$ \\
\rowcolor{MainTableHeader}\textit{Domain Teachers (ref.)} & $96.13$ & $97.55$ & $74.27$ & $54.79$ & $42.81$ & $89.79$ & $76.85$ & $74.23$ & $70.73$ & $90.43$ & $51.33$ & $62.68$ & $80.43$ & $47.46$ & $72.11$ \\
OPD (Sampled) & $\underline{96.36}$ & $96.60$ & $74.17$ & $\MainTableBest{58.33}$ & $44.17$ & $87.81$ & $74.60$ & $69.89$ & $67.87$ & $86.51$ & $50.00$ & $54.29$ & $0.00$ & $14.69$ & $62.52$ \\
OPD (Student Top-K) & $95.60$ & $96.60$ & $71.25$ & $57.08$ & $42.08$ & $\MainTableBest{91.46}$ & $\underline{74.87}$ & $\underline{72.84}$ & $68.34$ & $88.54$ & $\underline{50.67}$ & $52.86$ & $72.84$ & $\MainTableBest{45.66}$ & $70.05$ \\
OPD (Teacher Top-K) & $96.13$ & $96.40$ & $74.58$ & $55.42$ & $43.33$ & $89.02$ & $73.28$ & $71.93$ & $67.39$ & $\MainTableBest{90.20}$ & $\MainTableBest{54.00}$ & $\underline{57.14}$ & $74.13$ & $44.10$ & \cellcolor{MainTableBestFill}$\MainTableBest{70.50}$ \\
ExOPD & $95.91$ & $97.40$ & $74.58$ & $55.42$ & $41.67$ & $88.42$ & $74.60$ & $72.05$ & $68.25$ & $88.72$ & $45.33$ & $47.14$ & $\MainTableBest{78.47}$ & $43.52$ & $69.39$ \\
EOPD & $95.83$ & $\MainTableBest{98.20}$ & $72.50$ & $54.58$ & $42.92$ & $87.19$ & $73.81$ & $71.48$ & $\underline{69.76}$ & $\underline{89.09}$ & $50.33$ & $37.14$ & $70.43$ & $42.82$ & $68.29$ \\
AOPD & $96.13$ & $96.20$ & $74.17$ & $54.17$ & $43.75$ & $86.58$ & $74.34$ & $71.70$ & $67.77$ & $87.43$ & $\MainTableBest{54.00}$ & $\MainTableBest{58.57}$ & $75.84$ & $44.67$ & $\underline{70.38}$ \\
vOPD & $96.21$ & $\underline{98.00}$ & $\underline{75.83}$ & $52.92$ & $\MainTableBest{47.92}$ & $89.02$ & $73.02$ & $72.73$ & $68.44$ & $88.17$ & $45.00$ & $52.14$ & $49.65$ & $36.38$ & $67.53$ \\
Latent-MOPD & $95.83$ & $97.60$ & $\MainTableBest{76.67}$ & $55.00$ & $42.92$ & $89.02$ & $74.34$ & $\underline{72.84}$ & $67.01$ & $88.54$ & $50.33$ & $52.14$ & $67.15$ & $44.51$ & $69.56$ \\
MOPD-Router & $95.53$ & $96.80$ & $\underline{75.83}$ & $57.08$ & $\underline{45.00}$ & $85.37$ & $73.02$ & $71.93$ & $66.83$ & $87.25$ & $36.67$ & $27.14$ & $40.72$ & $41.95$ & $64.36$ \\
TrustMOPD & $\MainTableBest{96.44}$ & $97.00$ & $72.08$ & $\underline{57.50}$ & $42.92$ & $\underline{90.24}$ & $\MainTableBest{76.72}$ & $\MainTableBest{73.52}$ & $\MainTableBest{70.52}$ & $\underline{89.09}$ & $49.67$ & $28.57$ & $\underline{75.96}$ & $\underline{44.80}$ & $68.93$ \\[1.1pt]
\bottomrule\end{tabular}%
}\arrayrulecolor{black}\endgroup
\caption{Per-benchmark evaluation scores in percent and 14-benchmark equal-weight average at global step 80 across all 30 settings evaluated at $T=0.4$ with 8 seeds on competition math and 1 seed elsewhere, alongside multi-seed \textit{Pretrained} and \textit{Domain Teachers} references.}
\label{tab:app_ckpt_80}
\end{table*}

\begin{table*}[!tp]
\centering
\begingroup
\definecolor{MainTableInk}{HTML}{2A2444}
\definecolor{MainTableAccent}{HTML}{43389B}
\definecolor{MainTableMuted}{HTML}{726C84}
\definecolor{MainTableTopFill}{HTML}{ECEAF6}
\definecolor{MainTableBand}{HTML}{E3DFF2}
\definecolor{MainTableHeader}{HTML}{F5F4F0}
\definecolor{MainTableFocus}{HTML}{F3F1FA}
\definecolor{MainTableBestFill}{HTML}{DDD7F5}

\newcommand{\MainTableValue}[2]{$#1_{\textcolor{MainTableMuted}{\pm #2}}$}
\newcommand{\MainTableBest}[1]{\textcolor{MainTableAccent}{\mathbf{#1}}}
\newcommand{\MainTableModel}[1]{\textcolor{MainTableInk}{\textbf{#1}}}
\footnotesize
\setlength{\tabcolsep}{3.7pt}\setlength{\aboverulesep}{0pt}\setlength{\belowrulesep}{0pt}\setlength{\extrarowheight}{0.55pt}\renewcommand{\arraystretch}{0.94}
\resizebox{\textwidth}{!}{%
\arrayrulecolor{MainTableInk}
\begin{tabular}{lccccc cccc cc ccc >{\columncolor{MainTableFocus}}c}
\toprule
\rowcolor{MainTableTopFill}
\multicolumn{16}{c}{\color{MainTableInk}\bfseries Checkpoint Evaluation at Global Step 100} \\
\midrule
{\color{MainTableInk}\bfseries Method} & {\color{MainTableInk}GSM8K} & {\color{MainTableInk}MATH500} & {\color{MainTableInk}AIME24} & {\color{MainTableInk}AIME25} & {\color{MainTableInk}HMMT25} & {\color{MainTableInk}HumanEval+} & {\color{MainTableInk}MBPP+} & {\color{MainTableInk}LCB-v5} & {\color{MainTableInk}LCB-v6} & {\color{MainTableInk}IFEval} & {\color{MainTableInk}IFBench} & {\color{MainTableInk}ALFWorld} & {\color{MainTableInk}WebShop} & {\color{MainTableInk}Search-QA} & {\color{MainTableInk}\bfseries Overall} \\
\midrule
\rowcolor{MainTableBand}\multicolumn{16}{l}{\MainTableModel{Qwen3.5-2B}} \\
\rowcolor{MainTableHeader}\textit{Pretrained (ref.)} & $79.55$ & $75.35$ & $15.62$ & $15.10$ & $7.08$ & $50.00$ & $40.67$ & $17.73$ & $18.34$ & $67.33$ & $25.25$ & $10.00$ & $5.40$ & $13.74$ & $31.51$ \\
\rowcolor{MainTableHeader}\textit{Domain Teachers (ref.)} & $87.93$ & $90.75$ & $46.35$ & $35.62$ & $22.60$ & $63.87$ & $57.41$ & $28.24$ & $27.49$ & $79.21$ & $47.08$ & $34.11$ & $81.46$ & $32.10$ & $52.44$ \\
OPD (Sampled) & $\MainTableBest{88.17}$ & $90.80$ & $44.17$ & $36.67$ & $22.92$ & $62.80$ & $53.44$ & $30.91$ & $29.38$ & $73.01$ & $40.67$ & $24.29$ & $\underline{81.76}$ & $\underline{31.49}$ & $50.75$ \\
OPD (Student Top-K) & $87.42$ & $89.80$ & $\MainTableBest{47.50}$ & $38.33$ & $23.75$ & $62.80$ & $52.12$ & $30.68$ & $31.00$ & $75.42$ & $\underline{42.00}$ & $24.29$ & $0.00$ & $31.26$ & $45.45$ \\
OPD (Teacher Top-K) & $87.04$ & $\MainTableBest{91.40}$ & $\underline{47.08}$ & $36.67$ & $21.67$ & $60.37$ & $52.12$ & $31.59$ & $\underline{31.28}$ & $72.46$ & $41.33$ & $\MainTableBest{31.43}$ & $59.97$ & $28.67$ & $49.51$ \\
ExOPD & $87.49$ & $89.80$ & $46.25$ & $37.92$ & $\MainTableBest{25.00}$ & $\MainTableBest{66.46}$ & $54.23$ & $\MainTableBest{34.20}$ & $31.18$ & $73.57$ & $38.33$ & $\underline{26.43}$ & $72.42$ & $30.69$ & $\underline{51.00}$ \\
EOPD & $86.81$ & $\MainTableBest{91.40}$ & $\MainTableBest{47.50}$ & $\underline{40.00}$ & $\underline{24.17}$ & $60.37$ & $52.38$ & $31.59$ & $29.48$ & $73.01$ & $39.33$ & $20.71$ & $79.52$ & $30.59$ & $50.49$ \\
AOPD & $87.42$ & $89.40$ & $\underline{47.08}$ & $38.75$ & $21.67$ & $59.15$ & $51.32$ & $30.57$ & $\MainTableBest{31.56}$ & $\underline{75.79}$ & $\MainTableBest{43.00}$ & $23.57$ & $\MainTableBest{83.61}$ & $\MainTableBest{32.35}$ & \cellcolor{MainTableBestFill}$\MainTableBest{51.09}$ \\
vOPD & $\MainTableBest{88.17}$ & $\underline{91.00}$ & $44.17$ & $\MainTableBest{40.83}$ & $22.92$ & $\underline{63.41}$ & $\underline{54.76}$ & $30.00$ & $28.63$ & $73.38$ & $41.00$ & $24.29$ & $0.00$ & $30.37$ & $45.21$ \\
Latent-MOPD & $87.79$ & $90.00$ & $45.42$ & $37.92$ & $\underline{24.17}$ & $62.20$ & $51.06$ & $33.30$ & $30.90$ & $73.20$ & $40.00$ & $17.14$ & $42.38$ & $31.26$ & $47.62$ \\
MOPD-Router & $84.53$ & $85.00$ & $38.33$ & $24.17$ & $19.58$ & $56.71$ & $52.38$ & $26.14$ & $24.74$ & $70.24$ & $32.67$ & $6.43$ & $40.34$ & $30.53$ & $42.27$ \\
TrustMOPD & $\underline{87.94}$ & $90.20$ & $45.00$ & $37.50$ & $23.75$ & $62.20$ & $\MainTableBest{55.82}$ & $\underline{33.98}$ & $30.81$ & $\MainTableBest{77.45}$ & $41.00$ & $17.86$ & $79.08$ & $30.75$ & $50.95$ \\[1.1pt]
\midrule
\rowcolor{MainTableBand}\multicolumn{16}{l}{\MainTableModel{Qwen3.5-4B}} \\
\rowcolor{MainTableHeader}\textit{Pretrained (ref.)} & $93.52$ & $93.05$ & $57.29$ & $43.02$ & $35.00$ & $78.05$ & $65.74$ & $55.51$ & $52.32$ & $80.45$ & $29.08$ & $35.54$ & $7.99$ & $23.55$ & $53.58$ \\
\rowcolor{MainTableHeader}\textit{Domain Teachers (ref.)} & $95.19$ & $97.10$ & $76.98$ & $60.52$ & $49.38$ & $87.50$ & $71.49$ & $64.38$ & $60.78$ & $85.07$ & $50.25$ & $72.68$ & $60.19$ & $41.47$ & $69.50$ \\
OPD (Sampled) & $94.39$ & $97.20$ & $\underline{77.92}$ & $62.92$ & $49.58$ & $84.76$ & $69.58$ & $60.11$ & $58.10$ & $82.44$ & $\MainTableBest{49.67}$ & $\underline{65.71}$ & $60.11$ & $\underline{41.25}$ & $68.12$ \\
OPD (Student Top-K) & $94.47$ & $97.40$ & $75.00$ & $\MainTableBest{67.08}$ & $50.42$ & $87.19$ & $\MainTableBest{72.75}$ & $62.61$ & $\underline{59.34}$ & $82.25$ & $47.00$ & $54.29$ & $52.17$ & $40.86$ & $67.35$ \\
OPD (Teacher Top-K) & $94.24$ & $\MainTableBest{98.00}$ & $75.00$ & $62.50$ & $47.50$ & $87.19$ & $\underline{72.49}$ & $62.73$ & $\underline{59.34}$ & $83.73$ & $48.00$ & $65.00$ & $59.80$ & $\MainTableBest{41.38}$ & $68.35$ \\
ExOPD & $95.15$ & $97.60$ & $\underline{77.92}$ & $\underline{65.00}$ & $48.75$ & $\MainTableBest{91.46}$ & $70.64$ & $\MainTableBest{66.02}$ & $\MainTableBest{59.72}$ & $82.62$ & $48.67$ & $\underline{65.71}$ & $62.32$ & $40.54$ & $\underline{69.44}$ \\
EOPD & $94.54$ & $\underline{97.80}$ & $\underline{77.92}$ & $\MainTableBest{67.08}$ & $49.58$ & $85.98$ & $71.69$ & $61.82$ & $59.15$ & $82.81$ & $43.33$ & $\MainTableBest{67.86}$ & $59.67$ & $\underline{41.25}$ & $68.61$ \\
AOPD & $\underline{95.30}$ & $97.40$ & $75.00$ & $\underline{65.00}$ & $47.50$ & $85.98$ & $\underline{72.49}$ & $58.18$ & $53.74$ & $\underline{84.10}$ & $46.00$ & $65.00$ & $\underline{67.25}$ & $39.78$ & $68.05$ \\
vOPD & $\MainTableBest{95.38}$ & $\underline{97.80}$ & $\MainTableBest{79.17}$ & $57.92$ & $49.58$ & $87.19$ & $72.22$ & $\underline{63.64}$ & $58.10$ & $83.18$ & $\underline{49.00}$ & $62.14$ & $66.34$ & $40.45$ & $68.72$ \\
Latent-MOPD & $95.22$ & $\underline{97.80}$ & $75.00$ & $60.00$ & $\underline{52.08}$ & $86.58$ & $70.90$ & $62.05$ & $58.48$ & $81.89$ & $46.33$ & $62.14$ & $58.77$ & $40.26$ & $67.68$ \\
MOPD-Router & $93.86$ & $96.00$ & $71.25$ & $48.75$ & $38.33$ & $85.37$ & $71.16$ & $60.57$ & $56.97$ & $83.36$ & $32.00$ & $45.71$ & $57.59$ & $33.50$ & $62.46$ \\
TrustMOPD & $95.15$ & $96.40$ & $\MainTableBest{79.17}$ & $62.92$ & $\MainTableBest{52.50}$ & $\underline{88.42}$ & $\MainTableBest{72.75}$ & $61.25$ & $57.91$ & $\MainTableBest{84.66}$ & $47.67$ & $60.00$ & $\MainTableBest{72.49}$ & $41.12$ & \cellcolor{MainTableBestFill}$\MainTableBest{69.46}$ \\[1.1pt]
\midrule
\rowcolor{MainTableBand}\multicolumn{16}{l}{\MainTableModel{Qwen3.5-9B}} \\
\rowcolor{MainTableHeader}\textit{Pretrained (ref.)} & $95.38$ & $95.40$ & $68.65$ & $53.75$ & $40.00$ & $85.37$ & $68.78$ & $67.59$ & $63.74$ & $84.10$ & $35.58$ & $35.18$ & $9.57$ & $26.79$ & $59.28$ \\
\rowcolor{MainTableHeader}\textit{Domain Teachers (ref.)} & $96.13$ & $97.55$ & $74.27$ & $54.79$ & $42.81$ & $89.79$ & $76.85$ & $74.23$ & $70.73$ & $90.43$ & $51.33$ & $62.68$ & $80.43$ & $47.46$ & $72.11$ \\
OPD (Sampled) & $\underline{96.21}$ & $97.60$ & $74.58$ & $53.33$ & $40.83$ & $88.42$ & $75.13$ & $73.30$ & $68.15$ & $89.46$ & $50.00$ & $\underline{58.57}$ & $70.87$ & $42.37$ & $69.92$ \\
OPD (Student Top-K) & $95.75$ & $97.60$ & $\underline{76.25}$ & $52.92$ & $42.08$ & $89.02$ & $74.34$ & $71.02$ & $67.96$ & $\MainTableBest{90.02}$ & $51.33$ & $54.29$ & $67.06$ & $\underline{46.56}$ & $69.73$ \\
OPD (Teacher Top-K) & $\MainTableBest{96.36}$ & $\underline{97.80}$ & $72.08$ & $\underline{54.58}$ & $38.75$ & $88.42$ & $74.87$ & $\underline{74.20}$ & $68.63$ & $89.46$ & $52.67$ & $\MainTableBest{59.29}$ & $73.72$ & $45.89$ & $\underline{70.48}$ \\
ExOPD & $96.13$ & $97.60$ & $69.17$ & $52.50$ & $40.42$ & $\underline{89.63}$ & $75.40$ & $72.84$ & $\MainTableBest{69.95}$ & $88.17$ & $51.33$ & $47.14$ & $75.11$ & $43.97$ & $69.24$ \\
EOPD & $96.06$ & $96.80$ & $75.00$ & $\underline{54.58}$ & $\MainTableBest{47.08}$ & $\MainTableBest{90.24}$ & $74.07$ & $71.82$ & $69.10$ & $88.91$ & $50.00$ & $37.14$ & $\underline{77.87}$ & $41.66$ & $69.31$ \\
AOPD & $95.75$ & $97.40$ & $73.33$ & $\underline{54.58}$ & $42.50$ & $87.81$ & $72.49$ & $71.70$ & $69.19$ & $87.80$ & $\underline{54.33}$ & $\underline{58.57}$ & $75.44$ & $\MainTableBest{46.94}$ & \cellcolor{MainTableBestFill}$\MainTableBest{70.56}$ \\
vOPD & $\underline{96.21}$ & $\MainTableBest{98.00}$ & $71.67$ & $52.50$ & $\underline{45.42}$ & $88.42$ & $\underline{75.66}$ & $73.30$ & $68.81$ & $89.28$ & $53.00$ & $55.00$ & $62.14$ & $41.41$ & $69.34$ \\
Latent-MOPD & $95.98$ & $96.80$ & $\MainTableBest{77.50}$ & $\MainTableBest{57.50}$ & $42.08$ & $89.02$ & $75.13$ & $\MainTableBest{74.32}$ & $68.63$ & $\underline{89.83}$ & $\MainTableBest{56.33}$ & $\MainTableBest{59.29}$ & $0.00$ & $44.64$ & $66.22$ \\
MOPD-Router & $95.83$ & $96.80$ & $75.42$ & $51.67$ & $43.33$ & $88.42$ & $74.07$ & $71.70$ & $66.92$ & $85.58$ & $39.33$ & $29.29$ & $41.12$ & $38.08$ & $64.11$ \\
TrustMOPD & $95.91$ & $97.20$ & $\MainTableBest{77.50}$ & $51.25$ & $40.42$ & $88.42$ & $\MainTableBest{76.98}$ & $71.36$ & $\underline{69.48}$ & $89.28$ & $52.33$ & $23.57$ & $\MainTableBest{79.07}$ & $44.80$ & $68.40$ \\[1.1pt]
\bottomrule\end{tabular}%
}\arrayrulecolor{black}\endgroup
\caption{Per-benchmark evaluation scores in percent and 14-benchmark equal-weight average at global step 100 across all 30 settings evaluated at $T=0.4$ with 8 seeds on competition math and 1 seed elsewhere, alongside multi-seed \textit{Pretrained} and \textit{Domain Teachers} references.}
\label{tab:app_ckpt_100}
\end{table*}

\begin{table*}[!tp]
\centering
\begingroup
\definecolor{MainTableInk}{HTML}{2A2444}
\definecolor{MainTableAccent}{HTML}{43389B}
\definecolor{MainTableMuted}{HTML}{726C84}
\definecolor{MainTableTopFill}{HTML}{ECEAF6}
\definecolor{MainTableBand}{HTML}{E3DFF2}
\definecolor{MainTableHeader}{HTML}{F5F4F0}
\definecolor{MainTableFocus}{HTML}{F3F1FA}
\definecolor{MainTableBestFill}{HTML}{DDD7F5}

\newcommand{\MainTableValue}[2]{$#1_{\textcolor{MainTableMuted}{\pm #2}}$}
\newcommand{\MainTableBest}[1]{\textcolor{MainTableAccent}{\mathbf{#1}}}
\newcommand{\MainTableModel}[1]{\textcolor{MainTableInk}{\textbf{#1}}}
\footnotesize
\setlength{\tabcolsep}{3.7pt}\setlength{\aboverulesep}{0pt}\setlength{\belowrulesep}{0pt}\setlength{\extrarowheight}{0.55pt}\renewcommand{\arraystretch}{0.94}
\resizebox{\textwidth}{!}{%
\arrayrulecolor{MainTableInk}
\begin{tabular}{lccccc cccc cc ccc >{\columncolor{MainTableFocus}}c}
\toprule
\rowcolor{MainTableTopFill}
\multicolumn{16}{c}{\color{MainTableInk}\bfseries Checkpoint Evaluation at Global Step 120} \\
\midrule
{\color{MainTableInk}\bfseries Method} & {\color{MainTableInk}GSM8K} & {\color{MainTableInk}MATH500} & {\color{MainTableInk}AIME24} & {\color{MainTableInk}AIME25} & {\color{MainTableInk}HMMT25} & {\color{MainTableInk}HumanEval+} & {\color{MainTableInk}MBPP+} & {\color{MainTableInk}LCB-v5} & {\color{MainTableInk}LCB-v6} & {\color{MainTableInk}IFEval} & {\color{MainTableInk}IFBench} & {\color{MainTableInk}ALFWorld} & {\color{MainTableInk}WebShop} & {\color{MainTableInk}Search-QA} & {\color{MainTableInk}\bfseries Overall} \\
\midrule
\rowcolor{MainTableBand}\multicolumn{16}{l}{\MainTableModel{Qwen3.5-2B}} \\
\rowcolor{MainTableHeader}\textit{Pretrained (ref.)} & $79.55$ & $75.35$ & $15.62$ & $15.10$ & $7.08$ & $50.00$ & $40.67$ & $17.73$ & $18.34$ & $67.33$ & $25.25$ & $10.00$ & $5.40$ & $13.74$ & $31.51$ \\
\rowcolor{MainTableHeader}\textit{Domain Teachers (ref.)} & $87.93$ & $90.75$ & $46.35$ & $35.62$ & $22.60$ & $63.87$ & $57.41$ & $28.24$ & $27.49$ & $79.21$ & $47.08$ & $34.11$ & $81.46$ & $32.10$ & $52.44$ \\
OPD (Sampled) & $86.81$ & $90.80$ & $42.50$ & $37.08$ & $\underline{23.75}$ & $62.20$ & $52.12$ & $29.55$ & $\underline{30.81}$ & $73.20$ & $41.00$ & $27.14$ & $60.97$ & $31.68$ & $49.26$ \\
OPD (Student Top-K) & $86.88$ & $\underline{91.40}$ & $\MainTableBest{49.17}$ & $35.83$ & $18.75$ & $62.20$ & $51.06$ & $29.09$ & $30.43$ & $\MainTableBest{76.53}$ & $\MainTableBest{46.00}$ & $21.43$ & $\MainTableBest{82.16}$ & $\MainTableBest{32.90}$ & \cellcolor{MainTableBestFill}$\MainTableBest{50.99}$ \\
OPD (Teacher Top-K) & $\underline{87.79}$ & $90.00$ & $43.75$ & $38.33$ & $19.58$ & $59.76$ & $53.70$ & $28.30$ & $\MainTableBest{31.47}$ & $73.94$ & $44.67$ & $\MainTableBest{30.71}$ & $45.57$ & $22.18$ & $47.84$ \\
ExOPD & $\MainTableBest{88.10}$ & $\MainTableBest{92.80}$ & $\underline{47.92}$ & $\underline{38.75}$ & $22.50$ & $\MainTableBest{65.24}$ & $53.44$ & $\MainTableBest{33.64}$ & $\MainTableBest{31.47}$ & $73.20$ & $38.67$ & $5.71$ & $\underline{80.41}$ & $32.70$ & $\underline{50.32}$ \\
EOPD & $87.34$ & $90.40$ & $\underline{47.92}$ & $35.00$ & $\MainTableBest{25.00}$ & $\underline{64.02}$ & $53.44$ & $\underline{31.82}$ & $29.19$ & $72.46$ & $43.33$ & $25.00$ & $24.38$ & $31.30$ & $47.19$ \\
AOPD & $87.57$ & $91.00$ & $44.17$ & $\MainTableBest{39.58}$ & $20.42$ & $60.98$ & $53.44$ & $30.23$ & $28.15$ & $74.68$ & $\underline{45.00}$ & $27.86$ & $60.66$ & $32.51$ & $49.73$ \\
vOPD & $\MainTableBest{88.10}$ & $90.60$ & $45.83$ & $33.75$ & $20.42$ & $57.93$ & $\underline{54.50}$ & $30.45$ & $28.72$ & $75.42$ & $38.00$ & $\underline{30.00}$ & $0.00$ & $32.32$ & $44.72$ \\
Latent-MOPD & $87.64$ & $89.60$ & $40.00$ & $35.00$ & $20.83$ & $59.15$ & $\MainTableBest{55.03}$ & $29.66$ & $29.10$ & $74.49$ & $42.67$ & $20.71$ & $75.07$ & $31.81$ & $49.34$ \\
MOPD-Router & $83.70$ & $85.60$ & $35.42$ & $24.17$ & $17.50$ & $57.93$ & $50.79$ & $26.59$ & $25.02$ & $69.13$ & $33.67$ & $12.86$ & $76.12$ & $30.88$ & $44.96$ \\
TrustMOPD & $87.19$ & $91.00$ & $45.83$ & $35.83$ & $20.42$ & $61.59$ & $52.38$ & $29.66$ & $29.19$ & $\underline{75.79}$ & $41.67$ & $17.14$ & $63.36$ & $\underline{32.74}$ & $48.84$ \\[1.1pt]
\midrule
\rowcolor{MainTableBand}\multicolumn{16}{l}{\MainTableModel{Qwen3.5-4B}} \\
\rowcolor{MainTableHeader}\textit{Pretrained (ref.)} & $93.52$ & $93.05$ & $57.29$ & $43.02$ & $35.00$ & $78.05$ & $65.74$ & $55.51$ & $52.32$ & $80.45$ & $29.08$ & $35.54$ & $7.99$ & $23.55$ & $53.58$ \\
\rowcolor{MainTableHeader}\textit{Domain Teachers (ref.)} & $95.19$ & $97.10$ & $76.98$ & $60.52$ & $49.38$ & $87.50$ & $71.49$ & $64.38$ & $60.78$ & $85.07$ & $50.25$ & $72.68$ & $60.19$ & $41.47$ & $69.50$ \\
OPD (Sampled) & $94.54$ & $97.20$ & $76.67$ & $\MainTableBest{67.50}$ & $47.08$ & $86.58$ & $\underline{73.02}$ & $62.16$ & $59.62$ & $84.29$ & $46.33$ & $69.29$ & $65.01$ & $40.90$ & $69.30$ \\
OPD (Student Top-K) & $95.15$ & $96.80$ & $\MainTableBest{78.33}$ & $63.33$ & $\underline{50.83}$ & $87.81$ & $70.64$ & $61.48$ & $58.10$ & $\MainTableBest{85.77}$ & $42.33$ & $68.57$ & $62.49$ & $\MainTableBest{41.57}$ & $68.80$ \\
OPD (Teacher Top-K) & $95.07$ & $97.40$ & $73.33$ & $63.33$ & $48.75$ & $87.19$ & $72.49$ & $63.52$ & $59.34$ & $82.62$ & $45.00$ & $66.43$ & $\underline{66.64}$ & $\underline{41.41}$ & $68.75$ \\
ExOPD & $95.07$ & $\underline{97.60}$ & $\underline{77.50}$ & $65.83$ & $49.17$ & $86.58$ & $72.49$ & $\MainTableBest{65.23}$ & $\MainTableBest{62.09}$ & $82.25$ & $\underline{49.33}$ & $\underline{70.00}$ & $61.88$ & $40.51$ & $69.68$ \\
EOPD & $\MainTableBest{95.60}$ & $97.40$ & $75.00$ & $62.92$ & $47.50$ & $85.37$ & $71.16$ & $61.48$ & $57.35$ & $82.07$ & $45.67$ & $\underline{70.00}$ & $59.02$ & $40.93$ & $67.96$ \\
AOPD & $\underline{95.53}$ & $\underline{97.60}$ & $\MainTableBest{78.33}$ & $62.08$ & $48.75$ & $85.98$ & $\MainTableBest{73.81}$ & $58.30$ & $56.11$ & $83.36$ & $\MainTableBest{49.67}$ & $69.29$ & $60.00$ & $41.09$ & $68.56$ \\
vOPD & $94.69$ & $97.40$ & $75.00$ & $65.42$ & $\underline{50.83}$ & $\underline{89.02}$ & $71.43$ & $\underline{64.32}$ & $\underline{59.72}$ & $84.10$ & $47.33$ & $\MainTableBest{72.14}$ & $63.41$ & $40.90$ & $\underline{69.69}$ \\
Latent-MOPD & $95.07$ & $\MainTableBest{98.00}$ & $\underline{77.50}$ & $62.08$ & $\MainTableBest{52.50}$ & $83.54$ & $69.58$ & $64.20$ & $58.86$ & $83.73$ & $47.00$ & $66.43$ & $64.19$ & $40.06$ & $68.77$ \\
MOPD-Router & $94.62$ & $95.00$ & $71.67$ & $51.67$ & $37.08$ & $87.81$ & $70.37$ & $59.89$ & $58.58$ & $84.29$ & $36.67$ & $45.00$ & $55.29$ & $31.90$ & $62.84$ \\
TrustMOPD & $95.00$ & $97.40$ & $76.67$ & $\underline{66.67}$ & $50.00$ & $\MainTableBest{89.63}$ & $71.96$ & $63.86$ & $59.24$ & $\underline{84.66}$ & $49.00$ & $64.29$ & $\MainTableBest{71.56}$ & $40.96$ & \cellcolor{MainTableBestFill}$\MainTableBest{70.06}$ \\[1.1pt]
\midrule
\rowcolor{MainTableBand}\multicolumn{16}{l}{\MainTableModel{Qwen3.5-9B}} \\
\rowcolor{MainTableHeader}\textit{Pretrained (ref.)} & $95.38$ & $95.40$ & $68.65$ & $53.75$ & $40.00$ & $85.37$ & $68.78$ & $67.59$ & $63.74$ & $84.10$ & $35.58$ & $35.18$ & $9.57$ & $26.79$ & $59.28$ \\
\rowcolor{MainTableHeader}\textit{Domain Teachers (ref.)} & $96.13$ & $97.55$ & $74.27$ & $54.79$ & $42.81$ & $89.79$ & $76.85$ & $74.23$ & $70.73$ & $90.43$ & $51.33$ & $62.68$ & $80.43$ & $47.46$ & $72.11$ \\
OPD (Sampled) & $96.06$ & $97.40$ & $\underline{77.50}$ & $55.00$ & $42.50$ & $88.42$ & $74.07$ & $\underline{74.43}$ & $\underline{70.05}$ & $87.62$ & $53.00$ & $\underline{59.29}$ & $75.10$ & $43.58$ & $\underline{71.00}$ \\
OPD (Student Top-K) & $\MainTableBest{96.44}$ & $\MainTableBest{98.00}$ & $75.00$ & $51.67$ & $37.50$ & $87.81$ & $73.81$ & $72.50$ & $68.25$ & $\MainTableBest{90.20}$ & $\underline{55.33}$ & $\underline{59.29}$ & $75.43$ & $46.14$ & $70.53$ \\
OPD (Teacher Top-K) & $\underline{96.21}$ & $97.20$ & $73.75$ & $53.75$ & $40.83$ & $\underline{89.02}$ & $\underline{75.66}$ & $72.61$ & $69.38$ & $88.54$ & $49.33$ & $58.57$ & $77.11$ & $46.53$ & $70.61$ \\
ExOPD & $96.13$ & $97.40$ & $69.58$ & $50.42$ & $42.08$ & $\underline{89.02}$ & $73.81$ & $\MainTableBest{74.55}$ & $69.86$ & $88.17$ & $53.67$ & $47.14$ & $77.17$ & $43.87$ & $69.49$ \\
EOPD & $95.98$ & $96.60$ & $73.33$ & $52.08$ & $\MainTableBest{44.58}$ & $88.42$ & $\MainTableBest{76.72}$ & $73.07$ & $69.00$ & $88.72$ & $48.33$ & $41.43$ & $76.29$ & $45.28$ & $69.27$ \\
AOPD & $96.06$ & $97.60$ & $76.25$ & $51.67$ & $\underline{43.33}$ & $85.98$ & $73.02$ & $72.61$ & $69.57$ & $88.54$ & $\MainTableBest{56.00}$ & $\MainTableBest{60.71}$ & $\MainTableBest{79.70}$ & $\MainTableBest{46.88}$ & \cellcolor{MainTableBestFill}$\MainTableBest{71.28}$ \\
vOPD & $\underline{96.21}$ & $96.80$ & $73.33$ & $\underline{58.75}$ & $\underline{43.33}$ & $88.42$ & $75.40$ & $73.52$ & $\MainTableBest{70.43}$ & $89.09$ & $54.33$ & $55.71$ & $74.55$ & $0.00$ & $67.85$ \\
Latent-MOPD & $95.83$ & $97.40$ & $77.08$ & $54.17$ & $37.92$ & $87.81$ & $75.40$ & $71.25$ & $68.06$ & $\underline{89.65}$ & $54.33$ & $55.00$ & $74.39$ & $46.11$ & $70.31$ \\
MOPD-Router & $95.68$ & $\underline{97.80}$ & $\MainTableBest{78.75}$ & $\MainTableBest{59.17}$ & $\underline{43.33}$ & $88.42$ & $75.13$ & $70.91$ & $68.25$ & $86.51$ & $39.00$ & $38.57$ & $26.88$ & $43.78$ & $65.15$ \\
TrustMOPD & $95.83$ & $97.20$ & $76.67$ & $55.83$ & $\MainTableBest{44.58}$ & $\MainTableBest{90.24}$ & $\underline{75.66}$ & $73.07$ & $69.86$ & $\MainTableBest{90.20}$ & $52.67$ & $25.00$ & $\underline{78.78}$ & $\underline{46.59}$ & $69.44$ \\[1.1pt]
\bottomrule\end{tabular}%
}\arrayrulecolor{black}\endgroup
\caption{Per-benchmark evaluation scores in percent and 14-benchmark equal-weight average at global step 120 across all 30 settings evaluated at $T=0.4$ with 8 seeds on competition math and 1 seed elsewhere, alongside multi-seed \textit{Pretrained} and \textit{Domain Teachers} references.}
\label{tab:app_ckpt_120}
\end{table*}

\begin{table*}[!tp]
\centering
\begingroup
\definecolor{MainTableInk}{HTML}{2A2444}
\definecolor{MainTableAccent}{HTML}{43389B}
\definecolor{MainTableMuted}{HTML}{726C84}
\definecolor{MainTableTopFill}{HTML}{ECEAF6}
\definecolor{MainTableBand}{HTML}{E3DFF2}
\definecolor{MainTableHeader}{HTML}{F5F4F0}
\definecolor{MainTableFocus}{HTML}{F3F1FA}
\definecolor{MainTableBestFill}{HTML}{DDD7F5}

\newcommand{\MainTableValue}[2]{$#1_{\textcolor{MainTableMuted}{\pm #2}}$}
\newcommand{\MainTableBest}[1]{\textcolor{MainTableAccent}{\mathbf{#1}}}
\newcommand{\MainTableModel}[1]{\textcolor{MainTableInk}{\textbf{#1}}}
\footnotesize
\setlength{\tabcolsep}{3.7pt}\setlength{\aboverulesep}{0pt}\setlength{\belowrulesep}{0pt}\setlength{\extrarowheight}{0.55pt}\renewcommand{\arraystretch}{0.94}
\resizebox{\textwidth}{!}{%
\arrayrulecolor{MainTableInk}
\begin{tabular}{lccccc cccc cc ccc >{\columncolor{MainTableFocus}}c}
\toprule
\rowcolor{MainTableTopFill}
\multicolumn{16}{c}{\color{MainTableInk}\bfseries Checkpoint Evaluation at Global Step 140} \\
\midrule
{\color{MainTableInk}\bfseries Method} & {\color{MainTableInk}GSM8K} & {\color{MainTableInk}MATH500} & {\color{MainTableInk}AIME24} & {\color{MainTableInk}AIME25} & {\color{MainTableInk}HMMT25} & {\color{MainTableInk}HumanEval+} & {\color{MainTableInk}MBPP+} & {\color{MainTableInk}LCB-v5} & {\color{MainTableInk}LCB-v6} & {\color{MainTableInk}IFEval} & {\color{MainTableInk}IFBench} & {\color{MainTableInk}ALFWorld} & {\color{MainTableInk}WebShop} & {\color{MainTableInk}Search-QA} & {\color{MainTableInk}\bfseries Overall} \\
\midrule
\rowcolor{MainTableBand}\multicolumn{16}{l}{\MainTableModel{Qwen3.5-2B}} \\
\rowcolor{MainTableHeader}\textit{Pretrained (ref.)} & $79.55$ & $75.35$ & $15.62$ & $15.10$ & $7.08$ & $50.00$ & $40.67$ & $17.73$ & $18.34$ & $67.33$ & $25.25$ & $10.00$ & $5.40$ & $13.74$ & $31.51$ \\
\rowcolor{MainTableHeader}\textit{Domain Teachers (ref.)} & $87.93$ & $90.75$ & $46.35$ & $35.62$ & $22.60$ & $63.87$ & $57.41$ & $28.24$ & $27.49$ & $79.21$ & $47.08$ & $34.11$ & $81.46$ & $32.10$ & $52.44$ \\
OPD (Sampled) & $\underline{87.64}$ & $\underline{90.80}$ & $\underline{48.75}$ & $36.25$ & $22.92$ & $62.20$ & $52.65$ & $30.68$ & $29.19$ & $74.12$ & $41.67$ & $\underline{32.86}$ & $59.81$ & $32.29$ & $50.13$ \\
OPD (Student Top-K) & $87.42$ & $87.40$ & $48.33$ & $\underline{38.75}$ & $\underline{23.33}$ & $60.98$ & $52.38$ & $30.11$ & $27.87$ & $\MainTableBest{78.00}$ & $\underline{45.67}$ & $20.00$ & $41.77$ & $\MainTableBest{33.31}$ & $48.24$ \\
OPD (Teacher Top-K) & $87.42$ & $90.60$ & $47.08$ & $37.08$ & $20.83$ & $\underline{64.63}$ & $54.76$ & $31.70$ & $28.72$ & $75.60$ & $\MainTableBest{47.00}$ & $\MainTableBest{35.00}$ & $\MainTableBest{81.29}$ & $12.80$ & $\underline{51.04}$ \\
ExOPD & $\MainTableBest{88.02}$ & $\MainTableBest{91.40}$ & $45.42$ & $\MainTableBest{39.58}$ & $\MainTableBest{24.58}$ & $62.20$ & $54.23$ & $\MainTableBest{33.18}$ & $\MainTableBest{32.32}$ & $75.42$ & $40.00$ & $31.43$ & $\underline{78.21}$ & $31.87$ & \cellcolor{MainTableBestFill}$\MainTableBest{51.99}$ \\
EOPD & $87.42$ & $90.20$ & $45.42$ & $38.33$ & $\underline{23.33}$ & $61.59$ & $\MainTableBest{55.56}$ & $30.23$ & $28.72$ & $74.49$ & $43.67$ & $24.29$ & $34.15$ & $32.80$ & $47.87$ \\
AOPD & $87.19$ & $\underline{90.80}$ & $46.67$ & $31.67$ & $21.67$ & $60.98$ & $52.38$ & $29.09$ & $29.38$ & $\underline{77.26}$ & $45.33$ & $30.71$ & $33.91$ & $\underline{33.02}$ & $47.86$ \\
vOPD & $87.19$ & $\MainTableBest{91.40}$ & $\MainTableBest{49.17}$ & $35.00$ & $21.25$ & $58.54$ & $53.44$ & $32.39$ & $30.14$ & $77.08$ & $37.67$ & $\underline{32.86}$ & $0.00$ & $32.06$ & $45.58$ \\
Latent-MOPD & $87.42$ & $89.20$ & $\MainTableBest{49.17}$ & $36.67$ & $19.17$ & $62.80$ & $53.70$ & $\underline{32.50}$ & $\underline{30.24}$ & $75.97$ & $40.00$ & $18.57$ & $42.50$ & $32.26$ & $47.87$ \\
MOPD-Router & $83.55$ & $85.20$ & $32.50$ & $25.83$ & $17.92$ & $57.93$ & $50.53$ & $26.36$ & $25.40$ & $73.01$ & $34.67$ & $10.71$ & $72.53$ & $32.32$ & $44.89$ \\
TrustMOPD & $87.19$ & $90.60$ & $42.50$ & $38.33$ & $19.17$ & $\MainTableBest{65.85}$ & $\underline{55.29}$ & $31.59$ & $28.63$ & $75.79$ & $44.33$ & $20.00$ & $76.19$ & $32.67$ & $50.58$ \\[1.1pt]
\midrule
\rowcolor{MainTableBand}\multicolumn{16}{l}{\MainTableModel{Qwen3.5-4B}} \\
\rowcolor{MainTableHeader}\textit{Pretrained (ref.)} & $93.52$ & $93.05$ & $57.29$ & $43.02$ & $35.00$ & $78.05$ & $65.74$ & $55.51$ & $52.32$ & $80.45$ & $29.08$ & $35.54$ & $7.99$ & $23.55$ & $53.58$ \\
\rowcolor{MainTableHeader}\textit{Domain Teachers (ref.)} & $95.19$ & $97.10$ & $76.98$ & $60.52$ & $49.38$ & $87.50$ & $71.49$ & $64.38$ & $60.78$ & $85.07$ & $50.25$ & $72.68$ & $60.19$ & $41.47$ & $69.50$ \\
OPD (Sampled) & $94.77$ & $97.20$ & $77.92$ & $63.75$ & $\underline{50.83}$ & $87.81$ & $\underline{73.02}$ & $62.61$ & $59.34$ & $83.36$ & $48.67$ & $65.00$ & $65.00$ & $41.12$ & $69.31$ \\
OPD (Student Top-K) & $95.07$ & $97.20$ & $76.67$ & $61.25$ & $\MainTableBest{51.67}$ & $\MainTableBest{89.63}$ & $71.43$ & $62.73$ & $59.81$ & $84.10$ & $\underline{50.33}$ & $65.71$ & $59.01$ & $41.15$ & $68.98$ \\
OPD (Teacher Top-K) & $95.15$ & $97.00$ & $\underline{80.42}$ & $\MainTableBest{65.42}$ & $47.92$ & $87.19$ & $70.64$ & $\underline{64.20}$ & $59.34$ & $81.33$ & $48.67$ & $69.29$ & $\underline{66.58}$ & $\MainTableBest{41.82}$ & \cellcolor{MainTableBestFill}$\MainTableBest{69.64}$ \\
ExOPD & $\underline{95.60}$ & $97.20$ & $75.42$ & $63.75$ & $48.75$ & $\underline{89.02}$ & $72.49$ & $\MainTableBest{64.55}$ & $\MainTableBest{62.65}$ & $80.96$ & $48.33$ & $\MainTableBest{72.14}$ & $62.84$ & $40.26$ & $\underline{69.57}$ \\
EOPD & $95.30$ & $\underline{97.60}$ & $75.83$ & $62.50$ & $46.25$ & $88.42$ & $\MainTableBest{73.55}$ & $60.23$ & $58.20$ & $81.89$ & $47.00$ & $\underline{71.43}$ & $61.11$ & $40.99$ & $68.59$ \\
AOPD & $94.77$ & $\MainTableBest{97.80}$ & $\MainTableBest{80.83}$ & $61.25$ & $43.33$ & $85.98$ & $72.49$ & $55.91$ & $55.26$ & $82.62$ & $49.67$ & $68.57$ & $62.08$ & $40.67$ & $67.95$ \\
vOPD & $94.84$ & $\underline{97.60}$ & $78.33$ & $60.00$ & $49.17$ & $87.81$ & $71.96$ & $62.73$ & $59.05$ & $\underline{84.47}$ & $44.67$ & $\MainTableBest{72.14}$ & $60.00$ & $40.45$ & $68.80$ \\
Latent-MOPD & $\MainTableBest{96.06}$ & $97.20$ & $76.25$ & $57.08$ & $\underline{50.83}$ & $86.58$ & $70.90$ & $61.14$ & $58.29$ & $81.89$ & $47.00$ & $68.57$ & $62.82$ & $\underline{41.25}$ & $68.28$ \\
MOPD-Router & $94.16$ & $95.60$ & $70.83$ & $51.25$ & $40.00$ & $87.19$ & $68.78$ & $60.34$ & $\underline{60.57}$ & $\MainTableBest{85.95}$ & $35.67$ & $40.71$ & $57.87$ & $31.10$ & $62.86$ \\
TrustMOPD & $94.24$ & $\underline{97.60}$ & $78.33$ & $\underline{64.17}$ & $49.58$ & $82.93$ & $71.69$ & $62.27$ & $58.67$ & $81.52$ & $\MainTableBest{51.67}$ & $64.29$ & $\MainTableBest{75.70}$ & $40.70$ & $69.53$ \\[1.1pt]
\midrule
\rowcolor{MainTableBand}\multicolumn{16}{l}{\MainTableModel{Qwen3.5-9B}} \\
\rowcolor{MainTableHeader}\textit{Pretrained (ref.)} & $95.38$ & $95.40$ & $68.65$ & $53.75$ & $40.00$ & $85.37$ & $68.78$ & $67.59$ & $63.74$ & $84.10$ & $35.58$ & $35.18$ & $9.57$ & $26.79$ & $59.28$ \\
\rowcolor{MainTableHeader}\textit{Domain Teachers (ref.)} & $96.13$ & $97.55$ & $74.27$ & $54.79$ & $42.81$ & $89.79$ & $76.85$ & $74.23$ & $70.73$ & $90.43$ & $51.33$ & $62.68$ & $80.43$ & $47.46$ & $72.11$ \\
OPD (Sampled) & $96.06$ & $97.00$ & $75.83$ & $\underline{56.67}$ & $41.67$ & $88.42$ & $73.81$ & $\MainTableBest{75.45}$ & $68.91$ & $88.54$ & $51.33$ & $\underline{61.43}$ & $\MainTableBest{79.79}$ & $42.98$ & $\underline{71.28}$ \\
OPD (Student Top-K) & $95.91$ & $\underline{98.00}$ & $76.25$ & $\underline{56.67}$ & $42.50$ & $\underline{89.63}$ & $74.34$ & $73.64$ & $\underline{69.57}$ & $89.28$ & $48.67$ & $60.00$ & $74.64$ & $46.11$ & $71.09$ \\
OPD (Teacher Top-K) & $95.75$ & $96.80$ & $76.25$ & $52.08$ & $42.08$ & $87.81$ & $73.81$ & $73.30$ & $69.19$ & $88.91$ & $50.00$ & $57.86$ & $78.77$ & $\MainTableBest{46.66}$ & $70.66$ \\
ExOPD & $\MainTableBest{96.28}$ & $\MainTableBest{98.20}$ & $70.83$ & $56.25$ & $\underline{43.33}$ & $\underline{89.63}$ & $72.75$ & $73.52$ & $68.06$ & $87.80$ & $\underline{53.33}$ & $52.14$ & $71.06$ & $44.26$ & $69.82$ \\
EOPD & $\underline{96.21}$ & $\underline{98.00}$ & $72.08$ & $55.00$ & $36.25$ & $88.42$ & $75.13$ & $71.48$ & $69.10$ & $88.91$ & $50.67$ & $42.86$ & $75.42$ & $45.02$ & $68.90$ \\
AOPD & $95.53$ & $97.20$ & $76.67$ & $50.83$ & $42.92$ & $88.42$ & $74.34$ & $73.41$ & $68.63$ & $89.83$ & $51.00$ & $58.57$ & $\underline{79.60}$ & $45.92$ & $70.92$ \\
vOPD & $95.68$ & $97.00$ & $73.33$ & $51.25$ & $42.50$ & $88.42$ & $74.34$ & $\underline{75.11}$ & $69.19$ & $90.76$ & $\underline{53.33}$ & $\MainTableBest{62.14}$ & $64.35$ & $0.00$ & $66.96$ \\
Latent-MOPD & $96.13$ & $97.00$ & $\underline{77.92}$ & $54.58$ & $38.75$ & $87.19$ & $\underline{75.40}$ & $73.41$ & $\MainTableBest{70.62}$ & $\MainTableBest{91.87}$ & $\MainTableBest{57.33}$ & $57.14$ & $75.65$ & $\underline{46.30}$ & \cellcolor{MainTableBestFill}$\MainTableBest{71.38}$ \\
MOPD-Router & $95.53$ & $97.80$ & $\MainTableBest{78.75}$ & $\MainTableBest{57.92}$ & $\MainTableBest{44.58}$ & $86.58$ & $\MainTableBest{75.93}$ & $71.25$ & $68.25$ & $86.69$ & $39.67$ & $26.43$ & $54.35$ & $43.33$ & $66.22$ \\
TrustMOPD & $96.06$ & $97.40$ & $72.50$ & $51.25$ & $41.25$ & $\MainTableBest{90.24}$ & $75.13$ & $73.64$ & $68.63$ & $\underline{91.13}$ & $51.00$ & $27.86$ & $79.42$ & $46.27$ & $68.70$ \\[1.1pt]
\bottomrule\end{tabular}%
}\arrayrulecolor{black}\endgroup
\caption{Per-benchmark evaluation scores in percent and 14-benchmark equal-weight average at global step 140 across all 30 settings evaluated at $T=0.4$ with 8 seeds on competition math and 1 seed elsewhere, alongside multi-seed \textit{Pretrained} and \textit{Domain Teachers} references.}
\label{tab:app_ckpt_140}
\end{table*}

\begin{table*}[!tp]
\centering
\begingroup
\definecolor{MainTableInk}{HTML}{2A2444}
\definecolor{MainTableAccent}{HTML}{43389B}
\definecolor{MainTableMuted}{HTML}{726C84}
\definecolor{MainTableTopFill}{HTML}{ECEAF6}
\definecolor{MainTableBand}{HTML}{E3DFF2}
\definecolor{MainTableHeader}{HTML}{F5F4F0}
\definecolor{MainTableFocus}{HTML}{F3F1FA}
\definecolor{MainTableBestFill}{HTML}{DDD7F5}

\newcommand{\MainTableValue}[2]{$#1_{\textcolor{MainTableMuted}{\pm #2}}$}
\newcommand{\MainTableBest}[1]{\textcolor{MainTableAccent}{\mathbf{#1}}}
\newcommand{\MainTableModel}[1]{\textcolor{MainTableInk}{\textbf{#1}}}
\footnotesize
\setlength{\tabcolsep}{3.7pt}\setlength{\aboverulesep}{0pt}\setlength{\belowrulesep}{0pt}\setlength{\extrarowheight}{0.55pt}\renewcommand{\arraystretch}{0.94}
\resizebox{\textwidth}{!}{%
\arrayrulecolor{MainTableInk}
\begin{tabular}{lccccc cccc cc ccc >{\columncolor{MainTableFocus}}c}
\toprule
\rowcolor{MainTableTopFill}
\multicolumn{16}{c}{\color{MainTableInk}\bfseries Checkpoint Evaluation at Global Step 160} \\
\midrule
{\color{MainTableInk}\bfseries Method} & {\color{MainTableInk}GSM8K} & {\color{MainTableInk}MATH500} & {\color{MainTableInk}AIME24} & {\color{MainTableInk}AIME25} & {\color{MainTableInk}HMMT25} & {\color{MainTableInk}HumanEval+} & {\color{MainTableInk}MBPP+} & {\color{MainTableInk}LCB-v5} & {\color{MainTableInk}LCB-v6} & {\color{MainTableInk}IFEval} & {\color{MainTableInk}IFBench} & {\color{MainTableInk}ALFWorld} & {\color{MainTableInk}WebShop} & {\color{MainTableInk}Search-QA} & {\color{MainTableInk}\bfseries Overall} \\
\midrule
\rowcolor{MainTableBand}\multicolumn{16}{l}{\MainTableModel{Qwen3.5-2B}} \\
\rowcolor{MainTableHeader}\textit{Pretrained (ref.)} & $79.55$ & $75.35$ & $15.62$ & $15.10$ & $7.08$ & $50.00$ & $40.67$ & $17.73$ & $18.34$ & $67.33$ & $25.25$ & $10.00$ & $5.40$ & $13.74$ & $31.51$ \\
\rowcolor{MainTableHeader}\textit{Domain Teachers (ref.)} & $87.93$ & $90.75$ & $46.35$ & $35.62$ & $22.60$ & $63.87$ & $57.41$ & $28.24$ & $27.49$ & $79.21$ & $47.08$ & $34.11$ & $81.46$ & $32.10$ & $52.44$ \\
OPD (Sampled) & $\underline{88.78}$ & $91.60$ & $\MainTableBest{48.75}$ & $37.92$ & $21.25$ & $\underline{64.63}$ & $\MainTableBest{55.03}$ & $\underline{32.27}$ & $\underline{30.62}$ & $75.23$ & $36.33$ & $\underline{33.57}$ & $73.11$ & $32.38$ & \cellcolor{MainTableBestFill}$\MainTableBest{51.53}$ \\
OPD (Student Top-K) & $88.17$ & $90.20$ & $40.83$ & $\underline{38.75}$ & $22.08$ & $60.98$ & $53.17$ & $30.57$ & $29.38$ & $75.79$ & $\MainTableBest{47.00}$ & $0.00$ & $23.30$ & $\underline{33.34}$ & $45.25$ \\
OPD (Teacher Top-K) & $86.88$ & $\underline{92.40}$ & $\underline{47.92}$ & $34.58$ & $\underline{23.75}$ & $\underline{64.63}$ & $53.97$ & $\MainTableBest{32.95}$ & $29.67$ & $75.05$ & $46.00$ & $\MainTableBest{35.00}$ & $48.99$ & $13.79$ & $48.97$ \\
ExOPD & $88.40$ & $\MainTableBest{92.60}$ & $46.67$ & $\MainTableBest{39.58}$ & $\MainTableBest{24.17}$ & $62.80$ & $54.50$ & $31.02$ & $\MainTableBest{32.23}$ & $73.38$ & $39.67$ & $29.29$ & $69.49$ & $30.43$ & $\underline{51.02}$ \\
EOPD & $\MainTableBest{88.86}$ & $91.00$ & $47.08$ & $35.00$ & $22.50$ & $60.37$ & $54.50$ & $30.91$ & $29.86$ & $72.83$ & $43.67$ & $24.29$ & $11.24$ & $29.57$ & $45.83$ \\
AOPD & $87.87$ & $89.20$ & $43.33$ & $35.83$ & $23.33$ & $62.20$ & $53.70$ & $29.89$ & $28.53$ & $\underline{76.16}$ & $\underline{46.33}$ & $26.43$ & $\underline{77.08}$ & $32.86$ & $50.91$ \\
vOPD & $87.64$ & $92.20$ & $46.25$ & $34.58$ & $20.83$ & $59.15$ & $54.50$ & $29.43$ & $29.38$ & $75.23$ & $40.67$ & $29.29$ & $0.00$ & $33.06$ & $45.16$ \\
Latent-MOPD & $87.26$ & $90.80$ & $46.25$ & $38.33$ & $\MainTableBest{24.17}$ & $\underline{64.63}$ & $\underline{54.76}$ & $\underline{32.27}$ & $29.57$ & $\MainTableBest{77.08}$ & $43.00$ & $25.00$ & $42.50$ & $\MainTableBest{33.47}$ & $49.22$ \\
MOPD-Router & $84.91$ & $84.60$ & $30.42$ & $23.75$ & $16.25$ & $56.10$ & $53.44$ & $28.41$ & $25.50$ & $73.75$ & $37.33$ & $11.43$ & $\MainTableBest{79.09}$ & $33.22$ & $45.59$ \\
TrustMOPD & $87.72$ & $91.60$ & $39.58$ & $37.50$ & $21.67$ & $\MainTableBest{65.85}$ & $53.44$ & $30.11$ & $\underline{30.62}$ & $74.49$ & $42.67$ & $18.57$ & $59.09$ & $33.18$ & $49.01$ \\[1.1pt]
\midrule
\rowcolor{MainTableBand}\multicolumn{16}{l}{\MainTableModel{Qwen3.5-4B}} \\
\rowcolor{MainTableHeader}\textit{Pretrained (ref.)} & $93.52$ & $93.05$ & $57.29$ & $43.02$ & $35.00$ & $78.05$ & $65.74$ & $55.51$ & $52.32$ & $80.45$ & $29.08$ & $35.54$ & $7.99$ & $23.55$ & $53.58$ \\
\rowcolor{MainTableHeader}\textit{Domain Teachers (ref.)} & $95.19$ & $97.10$ & $76.98$ & $60.52$ & $49.38$ & $87.50$ & $71.49$ & $64.38$ & $60.78$ & $85.07$ & $50.25$ & $72.68$ & $60.19$ & $41.47$ & $69.50$ \\
OPD (Sampled) & $94.62$ & $96.60$ & $\MainTableBest{80.83}$ & $\underline{64.58}$ & $51.25$ & $87.19$ & $71.96$ & $63.41$ & $60.66$ & $83.55$ & $47.00$ & $70.00$ & $67.99$ & $\MainTableBest{41.89}$ & $\underline{70.11}$ \\
OPD (Student Top-K) & $94.84$ & $\underline{97.60}$ & $75.42$ & $63.75$ & $49.17$ & $\underline{88.42}$ & $70.64$ & $\underline{64.89}$ & $60.85$ & $82.62$ & $\MainTableBest{52.00}$ & $65.71$ & $\underline{69.28}$ & $40.96$ & $69.73$ \\
OPD (Teacher Top-K) & $\underline{95.30}$ & $97.00$ & $77.50$ & $59.17$ & $\underline{52.08}$ & $86.58$ & $\MainTableBest{72.75}$ & $61.93$ & $59.05$ & $82.44$ & $50.33$ & $\MainTableBest{74.29}$ & $56.13$ & $41.22$ & $68.98$ \\
ExOPD & $\MainTableBest{95.45}$ & $97.40$ & $75.83$ & $61.67$ & $48.75$ & $\underline{88.42}$ & $\underline{72.49}$ & $\MainTableBest{65.91}$ & $\MainTableBest{61.42}$ & $80.41$ & $49.67$ & $\underline{73.57}$ & $67.72$ & $40.90$ & $69.97$ \\
EOPD & $\MainTableBest{95.45}$ & $97.40$ & $\underline{79.58}$ & $\underline{64.58}$ & $48.75$ & $85.98$ & $71.16$ & $62.16$ & $59.53$ & $82.99$ & $48.67$ & $69.29$ & $63.49$ & $\underline{41.66}$ & $69.34$ \\
AOPD & $94.31$ & $97.00$ & $75.83$ & $63.75$ & $\MainTableBest{52.50}$ & $\MainTableBest{89.63}$ & $70.90$ & $58.86$ & $54.03$ & $84.66$ & $49.00$ & $70.00$ & $59.78$ & $41.34$ & $68.69$ \\
vOPD & $95.00$ & $\MainTableBest{98.00}$ & $78.33$ & $60.42$ & $49.17$ & $87.19$ & $72.22$ & $64.66$ & $59.34$ & $\underline{84.84}$ & $43.33$ & $71.43$ & $59.95$ & $\underline{41.66}$ & $68.97$ \\
Latent-MOPD & $95.07$ & $96.40$ & $78.75$ & $\MainTableBest{65.42}$ & $47.08$ & $85.98$ & $71.16$ & $63.52$ & $59.91$ & $83.73$ & $48.00$ & $69.29$ & $62.57$ & $41.09$ & $69.14$ \\
MOPD-Router & $94.24$ & $95.00$ & $73.33$ & $53.75$ & $42.50$ & $84.76$ & $71.43$ & $59.89$ & $56.40$ & $83.92$ & $32.33$ & $42.14$ & $59.91$ & $31.87$ & $62.96$ \\
TrustMOPD & $94.69$ & $97.40$ & $75.83$ & $64.17$ & $49.58$ & $\underline{88.42}$ & $71.96$ & $64.09$ & $\underline{60.95}$ & $\MainTableBest{85.40}$ & $\underline{51.67}$ & $72.14$ & $\MainTableBest{75.69}$ & $41.09$ & \cellcolor{MainTableBestFill}$\MainTableBest{70.93}$ \\[1.1pt]
\midrule
\rowcolor{MainTableBand}\multicolumn{16}{l}{\MainTableModel{Qwen3.5-9B}} \\
\rowcolor{MainTableHeader}\textit{Pretrained (ref.)} & $95.38$ & $95.40$ & $68.65$ & $53.75$ & $40.00$ & $85.37$ & $68.78$ & $67.59$ & $63.74$ & $84.10$ & $35.58$ & $35.18$ & $9.57$ & $26.79$ & $59.28$ \\
\rowcolor{MainTableHeader}\textit{Domain Teachers (ref.)} & $96.13$ & $97.55$ & $74.27$ & $54.79$ & $42.81$ & $89.79$ & $76.85$ & $74.23$ & $70.73$ & $90.43$ & $51.33$ & $62.68$ & $80.43$ & $47.46$ & $72.11$ \\
OPD (Sampled) & $\underline{96.06}$ & $\underline{97.60}$ & $\MainTableBest{77.08}$ & $54.58$ & $40.83$ & $\MainTableBest{89.63}$ & $73.55$ & $73.07$ & $\MainTableBest{70.90}$ & $89.65$ & $51.33$ & $59.29$ & $63.77$ & $44.70$ & $70.15$ \\
OPD (Student Top-K) & $95.98$ & $\MainTableBest{97.80}$ & $72.92$ & $51.25$ & $42.08$ & $88.42$ & $\MainTableBest{76.45}$ & $72.16$ & $68.91$ & $\MainTableBest{91.31}$ & $49.33$ & $57.14$ & $72.80$ & $45.50$ & $70.15$ \\
OPD (Teacher Top-K) & $95.91$ & $\underline{97.60}$ & $74.17$ & $55.83$ & $42.08$ & $\underline{89.02}$ & $74.87$ & $\underline{73.86}$ & $68.25$ & $90.02$ & $\MainTableBest{56.33}$ & $62.86$ & $75.18$ & $45.70$ & $\underline{71.55}$ \\
ExOPD & $95.98$ & $97.40$ & $72.50$ & $53.33$ & $40.42$ & $88.42$ & $74.60$ & $71.48$ & $\underline{70.24}$ & $86.14$ & $55.00$ & $49.29$ & $75.70$ & $45.60$ & $69.72$ \\
EOPD & $95.91$ & $\MainTableBest{97.80}$ & $72.08$ & $54.58$ & $\underline{44.58}$ & $87.19$ & $74.07$ & $72.16$ & $68.06$ & $\underline{90.76}$ & $51.33$ & $40.71$ & $78.45$ & $43.74$ & $69.39$ \\
AOPD & $95.75$ & $\underline{97.60}$ & $71.25$ & $57.08$ & $43.75$ & $85.37$ & $75.93$ & $73.41$ & $69.29$ & $\MainTableBest{91.31}$ & $53.33$ & $\MainTableBest{65.00}$ & $\underline{81.62}$ & $45.44$ & \cellcolor{MainTableBestFill}$\MainTableBest{71.87}$ \\
vOPD & $\underline{96.06}$ & $97.00$ & $73.33$ & $57.08$ & $41.25$ & $88.42$ & $75.40$ & $\MainTableBest{74.20}$ & $69.67$ & $90.02$ & $\underline{55.33}$ & $\underline{64.29}$ & $80.95$ & $0.00$ & $68.79$ \\
Latent-MOPD & $95.68$ & $96.40$ & $73.33$ & $50.42$ & $\MainTableBest{45.00}$ & $86.58$ & $\underline{76.19}$ & $73.75$ & $\underline{70.24}$ & $90.20$ & $51.00$ & $59.29$ & $76.95$ & $\MainTableBest{46.62}$ & $70.83$ \\
MOPD-Router & $95.75$ & $96.20$ & $\underline{76.67}$ & $\MainTableBest{59.17}$ & $\underline{44.58}$ & $86.58$ & $74.34$ & $70.34$ & $68.72$ & $85.77$ & $37.33$ & $29.29$ & $60.80$ & $43.20$ & $66.34$ \\
TrustMOPD & $\MainTableBest{96.28}$ & $97.20$ & $72.08$ & $\underline{58.33}$ & $38.33$ & $87.19$ & $\underline{76.19}$ & $73.30$ & $69.29$ & $89.28$ & $51.67$ & $27.14$ & $\MainTableBest{82.27}$ & $\underline{46.11}$ & $68.91$ \\[1.1pt]
\bottomrule\end{tabular}%
}\arrayrulecolor{black}\endgroup
\caption{Per-benchmark evaluation scores in percent and 14-benchmark equal-weight average at global step 160 across all 30 settings evaluated at $T=0.4$ with 8 seeds on competition math and 1 seed elsewhere, alongside multi-seed \textit{Pretrained} and \textit{Domain Teachers} references.}
\label{tab:app_ckpt_160}
\end{table*}

\begin{table*}[!tp]
\centering
\begingroup
\definecolor{MainTableInk}{HTML}{2A2444}
\definecolor{MainTableAccent}{HTML}{43389B}
\definecolor{MainTableMuted}{HTML}{726C84}
\definecolor{MainTableTopFill}{HTML}{ECEAF6}
\definecolor{MainTableBand}{HTML}{E3DFF2}
\definecolor{MainTableHeader}{HTML}{F5F4F0}
\definecolor{MainTableFocus}{HTML}{F3F1FA}
\definecolor{MainTableBestFill}{HTML}{DDD7F5}

\newcommand{\MainTableValue}[2]{$#1_{\textcolor{MainTableMuted}{\pm #2}}$}
\newcommand{\MainTableBest}[1]{\textcolor{MainTableAccent}{\mathbf{#1}}}
\newcommand{\MainTableModel}[1]{\textcolor{MainTableInk}{\textbf{#1}}}
\footnotesize
\setlength{\tabcolsep}{3.7pt}\setlength{\aboverulesep}{0pt}\setlength{\belowrulesep}{0pt}\setlength{\extrarowheight}{0.55pt}\renewcommand{\arraystretch}{0.94}
\resizebox{\textwidth}{!}{%
\arrayrulecolor{MainTableInk}
\begin{tabular}{lccccc cccc cc ccc >{\columncolor{MainTableFocus}}c}
\toprule
\rowcolor{MainTableTopFill}
\multicolumn{16}{c}{\color{MainTableInk}\bfseries Checkpoint Evaluation at Global Step 180} \\
\midrule
{\color{MainTableInk}\bfseries Method} & {\color{MainTableInk}GSM8K} & {\color{MainTableInk}MATH500} & {\color{MainTableInk}AIME24} & {\color{MainTableInk}AIME25} & {\color{MainTableInk}HMMT25} & {\color{MainTableInk}HumanEval+} & {\color{MainTableInk}MBPP+} & {\color{MainTableInk}LCB-v5} & {\color{MainTableInk}LCB-v6} & {\color{MainTableInk}IFEval} & {\color{MainTableInk}IFBench} & {\color{MainTableInk}ALFWorld} & {\color{MainTableInk}WebShop} & {\color{MainTableInk}Search-QA} & {\color{MainTableInk}\bfseries Overall} \\
\midrule
\rowcolor{MainTableBand}\multicolumn{16}{l}{\MainTableModel{Qwen3.5-2B}} \\
\rowcolor{MainTableHeader}\textit{Pretrained (ref.)} & $79.55$ & $75.35$ & $15.62$ & $15.10$ & $7.08$ & $50.00$ & $40.67$ & $17.73$ & $18.34$ & $67.33$ & $25.25$ & $10.00$ & $5.40$ & $13.74$ & $31.51$ \\
\rowcolor{MainTableHeader}\textit{Domain Teachers (ref.)} & $87.93$ & $90.75$ & $46.35$ & $35.62$ & $22.60$ & $63.87$ & $57.41$ & $28.24$ & $27.49$ & $79.21$ & $47.08$ & $34.11$ & $81.46$ & $32.10$ & $52.44$ \\
OPD (Sampled) & $87.49$ & $90.80$ & $44.58$ & $35.00$ & $22.92$ & $62.20$ & $\MainTableBest{55.82}$ & $30.45$ & $28.63$ & $74.31$ & $37.67$ & $32.86$ & $49.71$ & $32.26$ & $48.91$ \\
OPD (Student Top-K) & $87.26$ & $89.80$ & $43.75$ & $35.00$ & $23.33$ & $62.20$ & $55.03$ & $32.05$ & $27.87$ & $76.53$ & $\MainTableBest{47.33}$ & $1.43$ & $45.41$ & $\MainTableBest{33.41}$ & $47.17$ \\
OPD (Teacher Top-K) & $\underline{87.94}$ & $\underline{91.40}$ & $\MainTableBest{50.42}$ & $36.67$ & $\MainTableBest{24.17}$ & $59.15$ & $54.23$ & $30.34$ & $30.24$ & $\MainTableBest{78.74}$ & $46.00$ & $\MainTableBest{34.29}$ & $\MainTableBest{83.36}$ & $12.42$ & $\underline{51.38}$ \\
ExOPD & $\MainTableBest{89.23}$ & $\MainTableBest{91.60}$ & $44.58$ & $\underline{37.08}$ & $23.33$ & $\underline{66.46}$ & $54.23$ & $\underline{32.95}$ & $\MainTableBest{31.18}$ & $73.38$ & $41.33$ & $29.29$ & $54.15$ & $31.74$ & $50.04$ \\
EOPD & $87.87$ & $91.00$ & $42.92$ & $36.67$ & $20.83$ & $57.93$ & $54.50$ & $31.70$ & $28.53$ & $74.86$ & $44.67$ & $27.14$ & $58.91$ & $31.78$ & $49.24$ \\
AOPD & $87.04$ & $91.00$ & $46.25$ & $35.42$ & $21.25$ & $63.41$ & $51.59$ & $31.25$ & $27.58$ & $\underline{78.19}$ & $\underline{47.00}$ & $\underline{33.57}$ & $66.98$ & $32.32$ & $50.92$ \\
vOPD & $87.49$ & $91.20$ & $\underline{48.33}$ & $36.25$ & $23.33$ & $62.80$ & $54.50$ & $30.45$ & $28.15$ & $76.16$ & $41.67$ & $29.29$ & $0.00$ & $32.03$ & $45.83$ \\
Latent-MOPD & $87.49$ & $90.40$ & $46.25$ & $35.42$ & $20.00$ & $60.98$ & $\underline{55.29}$ & $30.80$ & $29.29$ & $77.45$ & $42.33$ & $27.86$ & $80.34$ & $31.71$ & $51.11$ \\
MOPD-Router & $84.91$ & $87.40$ & $35.42$ & $30.00$ & $15.83$ & $58.54$ & $51.85$ & $26.93$ & $26.26$ & $73.94$ & $30.67$ & $10.71$ & $69.21$ & $\underline{33.28}$ & $45.35$ \\
TrustMOPD & $87.34$ & $90.20$ & $42.92$ & $\MainTableBest{40.83}$ & $\underline{23.75}$ & $\MainTableBest{67.07}$ & $52.91$ & $\MainTableBest{33.52}$ & $\underline{30.33}$ & $76.71$ & $42.67$ & $20.00$ & $\underline{80.59}$ & $30.98$ & \cellcolor{MainTableBestFill}$\MainTableBest{51.42}$ \\[1.1pt]
\midrule
\rowcolor{MainTableBand}\multicolumn{16}{l}{\MainTableModel{Qwen3.5-4B}} \\
\rowcolor{MainTableHeader}\textit{Pretrained (ref.)} & $93.52$ & $93.05$ & $57.29$ & $43.02$ & $35.00$ & $78.05$ & $65.74$ & $55.51$ & $52.32$ & $80.45$ & $29.08$ & $35.54$ & $7.99$ & $23.55$ & $53.58$ \\
\rowcolor{MainTableHeader}\textit{Domain Teachers (ref.)} & $95.19$ & $97.10$ & $76.98$ & $60.52$ & $49.38$ & $87.50$ & $71.49$ & $64.38$ & $60.78$ & $85.07$ & $50.25$ & $72.68$ & $60.19$ & $41.47$ & $69.50$ \\
OPD (Sampled) & $95.30$ & $\underline{97.20}$ & $76.25$ & $\MainTableBest{68.33}$ & $49.58$ & $85.37$ & $69.31$ & $\underline{63.18}$ & $\MainTableBest{61.04}$ & $83.55$ & $45.67$ & $67.14$ & $60.89$ & $41.12$ & $68.85$ \\
OPD (Student Top-K) & $95.15$ & $\underline{97.20}$ & $76.67$ & $62.50$ & $47.92$ & $\MainTableBest{88.42}$ & $71.69$ & $\MainTableBest{63.64}$ & $58.96$ & $83.92$ & $49.67$ & $69.29$ & $58.58$ & $41.44$ & $68.93$ \\
OPD (Teacher Top-K) & $95.38$ & $\MainTableBest{97.80}$ & $79.17$ & $63.75$ & $48.75$ & $\underline{87.81}$ & $72.75$ & $61.70$ & $\underline{60.57}$ & $83.36$ & $\underline{50.00}$ & $\underline{75.71}$ & $64.47$ & $41.41$ & $70.19$ \\
ExOPD & $\underline{95.53}$ & $\MainTableBest{97.80}$ & $75.42$ & $\underline{66.25}$ & $\underline{50.83}$ & $86.58$ & $\underline{73.28}$ & $62.61$ & $59.81$ & $82.99$ & $44.67$ & $70.00$ & $61.32$ & $\MainTableBest{41.86}$ & $69.21$ \\
EOPD & $\MainTableBest{95.60}$ & $97.00$ & $\underline{80.42}$ & $65.00$ & $50.00$ & $85.98$ & $70.64$ & $59.89$ & $56.78$ & $83.18$ & $45.33$ & $69.29$ & $59.82$ & $41.34$ & $68.59$ \\
AOPD & $94.92$ & $96.40$ & $77.92$ & $65.42$ & $\MainTableBest{54.17}$ & $87.19$ & $72.22$ & $58.75$ & $54.50$ & $84.66$ & $48.67$ & $72.14$ & $61.58$ & $41.47$ & $69.29$ \\
vOPD & $94.16$ & $\MainTableBest{97.80}$ & $\MainTableBest{81.67}$ & $64.58$ & $49.58$ & $\MainTableBest{88.42}$ & $71.69$ & $62.05$ & $59.53$ & $83.92$ & $49.00$ & $\MainTableBest{76.43}$ & $\underline{66.04}$ & $41.47$ & \cellcolor{MainTableBestFill}$\MainTableBest{70.45}$ \\
Latent-MOPD & $95.38$ & $97.00$ & $73.75$ & $\underline{66.25}$ & $\MainTableBest{54.17}$ & $84.76$ & $\MainTableBest{73.81}$ & $61.48$ & $57.16$ & $\MainTableBest{85.03}$ & $48.33$ & $69.29$ & $57.73$ & $\underline{41.50}$ & $68.97$ \\
MOPD-Router & $93.63$ & $96.40$ & $74.17$ & $50.83$ & $40.00$ & $81.71$ & $68.52$ & $61.14$ & $58.48$ & $84.10$ & $36.33$ & $41.43$ & $55.32$ & $35.42$ & $62.68$ \\
TrustMOPD & $94.77$ & $96.60$ & $78.33$ & $62.08$ & $48.33$ & $87.19$ & $\underline{73.28}$ & $\underline{63.18}$ & $59.24$ & $\underline{84.84}$ & $\MainTableBest{52.33}$ & $68.57$ & $\MainTableBest{75.87}$ & $40.90$ & $\underline{70.39}$ \\[1.1pt]
\midrule
\rowcolor{MainTableBand}\multicolumn{16}{l}{\MainTableModel{Qwen3.5-9B}} \\
\rowcolor{MainTableHeader}\textit{Pretrained (ref.)} & $95.38$ & $95.40$ & $68.65$ & $53.75$ & $40.00$ & $85.37$ & $68.78$ & $67.59$ & $63.74$ & $84.10$ & $35.58$ & $35.18$ & $9.57$ & $26.79$ & $59.28$ \\
\rowcolor{MainTableHeader}\textit{Domain Teachers (ref.)} & $96.13$ & $97.55$ & $74.27$ & $54.79$ & $42.81$ & $89.79$ & $76.85$ & $74.23$ & $70.73$ & $90.43$ & $51.33$ & $62.68$ & $80.43$ & $47.46$ & $72.11$ \\
OPD (Sampled) & $95.75$ & $\underline{97.40}$ & $73.33$ & $51.67$ & $45.83$ & $\underline{90.85}$ & $\MainTableBest{76.72}$ & $71.25$ & $68.63$ & $\MainTableBest{91.13}$ & $49.00$ & $60.71$ & $74.69$ & $44.67$ & $70.83$ \\
OPD (Student Top-K) & $\MainTableBest{96.28}$ & $97.20$ & $73.75$ & $50.42$ & $41.67$ & $89.63$ & $75.13$ & $71.70$ & $69.95$ & $90.39$ & $54.00$ & $\underline{62.86}$ & $76.00$ & $45.60$ & $71.04$ \\
OPD (Teacher Top-K) & $96.06$ & $97.00$ & $72.92$ & $54.58$ & $41.67$ & $90.24$ & $\underline{76.45}$ & $\underline{73.75}$ & $\MainTableBest{71.00}$ & $88.91$ & $54.33$ & $62.14$ & $73.20$ & $46.69$ & $71.35$ \\
ExOPD & $95.68$ & $96.60$ & $72.50$ & $\MainTableBest{57.08}$ & $41.25$ & $\MainTableBest{91.46}$ & $74.07$ & $\MainTableBest{74.32}$ & $69.67$ & $88.72$ & $51.33$ & $47.86$ & $74.25$ & $44.77$ & $69.97$ \\
EOPD & $95.98$ & $96.60$ & $\MainTableBest{74.58}$ & $55.00$ & $42.08$ & $86.58$ & $74.07$ & $72.95$ & $\underline{70.33}$ & $90.39$ & $48.00$ & $47.14$ & $76.68$ & $43.55$ & $69.57$ \\
AOPD & $96.13$ & $\underline{97.40}$ & $\MainTableBest{74.58}$ & $53.75$ & $\MainTableBest{49.17}$ & $87.81$ & $75.13$ & $72.73$ & $68.53$ & $90.20$ & $51.00$ & $61.43$ & $\MainTableBest{81.71}$ & $46.43$ & \cellcolor{MainTableBestFill}$\MainTableBest{71.86}$ \\
vOPD & $95.91$ & $97.20$ & $71.25$ & $55.83$ & $38.75$ & $89.02$ & $75.13$ & $72.50$ & $69.76$ & $\MainTableBest{91.13}$ & $47.00$ & $60.00$ & $\underline{81.38}$ & $0.00$ & $67.49$ \\
Latent-MOPD & $95.75$ & $\MainTableBest{97.80}$ & $73.33$ & $52.08$ & $40.83$ & $87.81$ & $\underline{76.45}$ & $72.84$ & $69.29$ & $\underline{90.94}$ & $\MainTableBest{55.67}$ & $\MainTableBest{63.57}$ & $80.26$ & $\MainTableBest{46.94}$ & $\underline{71.68}$ \\
MOPD-Router & $95.68$ & $97.00$ & $\underline{74.17}$ & $54.17$ & $\underline{46.25}$ & $88.42$ & $75.13$ & $73.18$ & $70.14$ & $86.51$ & $38.33$ & $30.71$ & $48.34$ & $43.71$ & $65.84$ \\
TrustMOPD & $\underline{96.21}$ & $\underline{97.40}$ & $73.33$ & $\underline{56.25}$ & $45.83$ & $90.24$ & $75.93$ & $71.59$ & $67.87$ & $90.20$ & $\underline{55.00}$ & $27.14$ & $76.33$ & $\underline{46.88}$ & $69.30$ \\[1.1pt]
\bottomrule\end{tabular}%
}\arrayrulecolor{black}\endgroup
\caption{Per-benchmark evaluation scores in percent and 14-benchmark equal-weight average at global step 180 across all 30 settings evaluated at $T=0.4$ with 8 seeds on competition math and 1 seed elsewhere, alongside multi-seed \textit{Pretrained} and \textit{Domain Teachers} references.}
\label{tab:app_ckpt_180}
\end{table*}

\begin{table*}[!tp]
\centering
\begingroup
\definecolor{MainTableInk}{HTML}{2A2444}
\definecolor{MainTableAccent}{HTML}{43389B}
\definecolor{MainTableMuted}{HTML}{726C84}
\definecolor{MainTableTopFill}{HTML}{ECEAF6}
\definecolor{MainTableBand}{HTML}{E3DFF2}
\definecolor{MainTableHeader}{HTML}{F5F4F0}
\definecolor{MainTableFocus}{HTML}{F3F1FA}
\definecolor{MainTableBestFill}{HTML}{DDD7F5}

\newcommand{\MainTableValue}[2]{$#1_{\textcolor{MainTableMuted}{\pm #2}}$}
\newcommand{\MainTableBest}[1]{\textcolor{MainTableAccent}{\mathbf{#1}}}
\newcommand{\MainTableModel}[1]{\textcolor{MainTableInk}{\textbf{#1}}}
\footnotesize
\setlength{\tabcolsep}{3.7pt}\setlength{\aboverulesep}{0pt}\setlength{\belowrulesep}{0pt}\setlength{\extrarowheight}{0.55pt}\renewcommand{\arraystretch}{0.94}
\resizebox{\textwidth}{!}{%
\arrayrulecolor{MainTableInk}
\begin{tabular}{lccccc cccc cc ccc >{\columncolor{MainTableFocus}}c}
\toprule
\rowcolor{MainTableTopFill}
\multicolumn{16}{c}{\color{MainTableInk}\bfseries Checkpoint Evaluation at Global Step 200} \\
\midrule
{\color{MainTableInk}\bfseries Method} & {\color{MainTableInk}GSM8K} & {\color{MainTableInk}MATH500} & {\color{MainTableInk}AIME24} & {\color{MainTableInk}AIME25} & {\color{MainTableInk}HMMT25} & {\color{MainTableInk}HumanEval+} & {\color{MainTableInk}MBPP+} & {\color{MainTableInk}LCB-v5} & {\color{MainTableInk}LCB-v6} & {\color{MainTableInk}IFEval} & {\color{MainTableInk}IFBench} & {\color{MainTableInk}ALFWorld} & {\color{MainTableInk}WebShop} & {\color{MainTableInk}Search-QA} & {\color{MainTableInk}\bfseries Overall} \\
\midrule
\rowcolor{MainTableBand}\multicolumn{16}{l}{\MainTableModel{Qwen3.5-2B}} \\
\rowcolor{MainTableHeader}\textit{Pretrained (ref.)} & $79.55$ & $75.35$ & $15.62$ & $15.10$ & $7.08$ & $50.00$ & $40.67$ & $17.73$ & $18.34$ & $67.33$ & $25.25$ & $10.00$ & $5.40$ & $13.74$ & $31.51$ \\
\rowcolor{MainTableHeader}\textit{Domain Teachers (ref.)} & $87.93$ & $90.75$ & $46.35$ & $35.62$ & $22.60$ & $63.87$ & $57.41$ & $28.24$ & $27.49$ & $79.21$ & $47.08$ & $34.11$ & $81.46$ & $32.10$ & $52.44$ \\
OPD (Sampled) & $87.19$ & $90.80$ & $47.50$ & $36.25$ & $\underline{23.75}$ & $60.37$ & $\underline{56.09}$ & $31.70$ & $29.48$ & $75.05$ & $40.00$ & $27.86$ & $44.12$ & $32.45$ & $48.76$ \\
OPD (Student Top-K) & $87.64$ & $91.60$ & $\MainTableBest{48.75}$ & $32.50$ & $20.83$ & $59.76$ & $53.17$ & $30.57$ & $29.38$ & $75.79$ & $\MainTableBest{47.00}$ & $24.29$ & $\underline{79.13}$ & $\underline{33.15}$ & $\underline{50.97}$ \\
OPD (Teacher Top-K) & $87.42$ & $\MainTableBest{92.40}$ & $46.67$ & $36.25$ & $20.42$ & $\MainTableBest{65.24}$ & $54.76$ & $31.59$ & $28.72$ & $\MainTableBest{79.11}$ & $44.67$ & $\underline{31.43}$ & $64.35$ & $13.12$ & $49.72$ \\
ExOPD & $\MainTableBest{88.48}$ & $91.60$ & $47.50$ & $\underline{38.75}$ & $\underline{23.75}$ & $62.20$ & $\MainTableBest{56.88}$ & $\MainTableBest{33.18}$ & $\MainTableBest{33.17}$ & $74.68$ & $40.00$ & $\MainTableBest{32.14}$ & $45.42$ & $32.42$ & $50.01$ \\
EOPD & $\MainTableBest{88.48}$ & $\MainTableBest{92.40}$ & $46.67$ & $35.83$ & $22.50$ & $\underline{64.63}$ & $53.97$ & $30.57$ & $29.95$ & $78.37$ & $45.33$ & $30.00$ & $75.98$ & $33.02$ & \cellcolor{MainTableBestFill}$\MainTableBest{51.98}$ \\
AOPD & $87.11$ & $91.00$ & $43.75$ & $37.08$ & $\MainTableBest{25.00}$ & $62.80$ & $51.32$ & $29.20$ & $28.53$ & $\underline{78.56}$ & $44.67$ & $\MainTableBest{32.14}$ & $67.49$ & $32.64$ & $50.81$ \\
vOPD & $\underline{87.79}$ & $\underline{91.80}$ & $\underline{47.92}$ & $35.83$ & $22.08$ & $\MainTableBest{65.24}$ & $53.70$ & $31.93$ & $29.57$ & $74.49$ & $45.33$ & $\MainTableBest{32.14}$ & $0.00$ & $31.65$ & $46.39$ \\
Latent-MOPD & $86.96$ & $90.20$ & $47.50$ & $35.83$ & $21.67$ & $58.54$ & $55.82$ & $\underline{33.07}$ & $\underline{30.05}$ & $77.63$ & $43.00$ & $26.43$ & $73.33$ & $31.26$ & $50.81$ \\
MOPD-Router & $84.23$ & $86.00$ & $38.75$ & $27.08$ & $20.00$ & $59.76$ & $52.65$ & $26.48$ & $26.16$ & $71.53$ & $32.67$ & $11.43$ & $\MainTableBest{79.66}$ & $\MainTableBest{33.25}$ & $46.40$ \\
TrustMOPD & $86.43$ & $90.00$ & $45.42$ & $\MainTableBest{40.42}$ & $22.92$ & $59.15$ & $54.50$ & $31.48$ & $29.57$ & $77.45$ & $\underline{46.33}$ & $18.57$ & $77.09$ & $31.14$ & $50.75$ \\[1.1pt]
\midrule
\rowcolor{MainTableBand}\multicolumn{16}{l}{\MainTableModel{Qwen3.5-4B}} \\
\rowcolor{MainTableHeader}\textit{Pretrained (ref.)} & $93.52$ & $93.05$ & $57.29$ & $43.02$ & $35.00$ & $78.05$ & $65.74$ & $55.51$ & $52.32$ & $80.45$ & $29.08$ & $35.54$ & $7.99$ & $23.55$ & $53.58$ \\
\rowcolor{MainTableHeader}\textit{Domain Teachers (ref.)} & $95.19$ & $97.10$ & $76.98$ & $60.52$ & $49.38$ & $87.50$ & $71.49$ & $64.38$ & $60.78$ & $85.07$ & $50.25$ & $72.68$ & $60.19$ & $41.47$ & $69.50$ \\
OPD (Sampled) & $95.07$ & $97.40$ & $\underline{77.50}$ & $62.08$ & $\underline{50.83}$ & $86.58$ & $71.16$ & $61.02$ & $59.05$ & $83.92$ & $49.00$ & $70.00$ & $60.28$ & $41.50$ & $68.96$ \\
OPD (Student Top-K) & $94.84$ & $97.20$ & $75.00$ & $\underline{64.17}$ & $47.92$ & $\underline{87.81}$ & $70.90$ & $62.61$ & $59.81$ & $84.47$ & $50.33$ & $67.86$ & $\underline{64.07}$ & $41.12$ & $69.15$ \\
OPD (Teacher Top-K) & $94.69$ & $\MainTableBest{98.20}$ & $\underline{77.50}$ & $\MainTableBest{65.42}$ & $47.50$ & $87.19$ & $73.02$ & $61.93$ & $57.63$ & $83.73$ & $48.67$ & $68.57$ & $58.28$ & $40.70$ & $68.79$ \\
ExOPD & $\underline{95.53}$ & $97.60$ & $76.67$ & $62.92$ & $50.42$ & $\MainTableBest{89.02}$ & $72.75$ & $63.98$ & $\underline{60.38}$ & $81.70$ & $49.67$ & $70.71$ & $61.89$ & $41.25$ & $\underline{69.61}$ \\
EOPD & $\MainTableBest{95.68}$ & $\underline{97.80}$ & $74.17$ & $60.42$ & $48.75$ & $86.58$ & $70.64$ & $\MainTableBest{64.89}$ & $\underline{60.38}$ & $83.36$ & $45.67$ & $\MainTableBest{73.57}$ & $59.65$ & $40.83$ & $68.74$ \\
AOPD & $94.54$ & $97.60$ & $76.25$ & $60.42$ & $\MainTableBest{52.08}$ & $85.98$ & $\MainTableBest{73.81}$ & $58.64$ & $56.78$ & $\underline{85.21}$ & $47.33$ & $\underline{72.14}$ & $60.35$ & $41.28$ & $68.74$ \\
vOPD & $94.92$ & $97.20$ & $\MainTableBest{79.17}$ & $61.25$ & $48.75$ & $85.98$ & $70.11$ & $63.64$ & $59.62$ & $\MainTableBest{85.77}$ & $49.67$ & $\underline{72.14}$ & $63.40$ & $41.18$ & $69.48$ \\
Latent-MOPD & $94.69$ & $97.60$ & $\MainTableBest{79.17}$ & $60.00$ & $47.92$ & $85.37$ & $\underline{73.28}$ & $60.68$ & $58.10$ & $84.84$ & $\MainTableBest{51.67}$ & $70.71$ & $63.88$ & $\underline{41.73}$ & $69.26$ \\
MOPD-Router & $94.01$ & $95.00$ & $74.17$ & $48.75$ & $41.67$ & $84.76$ & $69.05$ & $60.91$ & $58.86$ & $83.73$ & $34.67$ & $45.00$ & $53.84$ & $28.42$ & $62.34$ \\
TrustMOPD & $94.92$ & $\underline{97.80}$ & $74.17$ & $63.75$ & $47.92$ & $85.98$ & $73.02$ & $\underline{64.66}$ & $\MainTableBest{60.47}$ & $83.18$ & $\underline{51.00}$ & $64.29$ & $\MainTableBest{75.61}$ & $\MainTableBest{41.89}$ & \cellcolor{MainTableBestFill}$\MainTableBest{69.90}$ \\[1.1pt]
\midrule
\rowcolor{MainTableBand}\multicolumn{16}{l}{\MainTableModel{Qwen3.5-9B}} \\
\rowcolor{MainTableHeader}\textit{Pretrained (ref.)} & $95.38$ & $95.40$ & $68.65$ & $53.75$ & $40.00$ & $85.37$ & $68.78$ & $67.59$ & $63.74$ & $84.10$ & $35.58$ & $35.18$ & $9.57$ & $26.79$ & $59.28$ \\
\rowcolor{MainTableHeader}\textit{Domain Teachers (ref.)} & $96.13$ & $97.55$ & $74.27$ & $54.79$ & $42.81$ & $89.79$ & $76.85$ & $74.23$ & $70.73$ & $90.43$ & $51.33$ & $62.68$ & $80.43$ & $47.46$ & $72.11$ \\
OPD (Sampled) & $\underline{96.21}$ & $97.00$ & $72.08$ & $50.00$ & $40.83$ & $87.19$ & $75.66$ & $72.61$ & $68.53$ & $88.91$ & $50.00$ & $63.57$ & $76.05$ & $44.06$ & $70.19$ \\
OPD (Student Top-K) & $96.13$ & $\underline{97.80}$ & $74.58$ & $54.17$ & $43.33$ & $85.98$ & $75.66$ & $73.52$ & $68.81$ & $89.46$ & $50.67$ & $58.57$ & $77.20$ & $45.34$ & $70.80$ \\
OPD (Teacher Top-K) & $95.45$ & $\MainTableBest{98.00}$ & $72.92$ & $53.33$ & $39.17$ & $\MainTableBest{89.02}$ & $74.34$ & $73.41$ & $69.29$ & $90.20$ & $\MainTableBest{54.33}$ & $\underline{64.29}$ & $76.33$ & $\underline{46.69}$ & $71.20$ \\
ExOPD & $95.68$ & $97.20$ & $73.75$ & $\MainTableBest{55.42}$ & $40.83$ & $87.19$ & $75.66$ & $73.52$ & $\MainTableBest{70.05}$ & $88.91$ & $48.00$ & $39.29$ & $71.30$ & $43.81$ & $68.61$ \\
EOPD & $\MainTableBest{96.59}$ & $\MainTableBest{98.00}$ & $73.75$ & $54.17$ & $43.33$ & $\underline{87.81}$ & $74.87$ & $73.18$ & $\underline{69.76}$ & $\MainTableBest{90.57}$ & $51.00$ & $42.86$ & $74.62$ & $45.70$ & $69.73$ \\
AOPD & $95.38$ & $97.00$ & $72.08$ & $54.17$ & $\underline{44.58}$ & $85.37$ & $75.66$ & $\underline{73.64}$ & $69.48$ & $89.09$ & $53.67$ & $63.57$ & $\MainTableBest{82.13}$ & $45.63$ & \cellcolor{MainTableBestFill}$\MainTableBest{71.53}$ \\
vOPD & $96.06$ & $97.00$ & $70.42$ & $54.17$ & $40.83$ & $87.19$ & $74.87$ & $\MainTableBest{75.00}$ & $67.87$ & $88.54$ & $\underline{54.00}$ & $\MainTableBest{65.00}$ & $68.82$ & $0.00$ & $67.13$ \\
Latent-MOPD & $96.06$ & $97.40$ & $\underline{78.75}$ & $53.75$ & $\MainTableBest{45.00}$ & $87.19$ & $\underline{75.93}$ & $72.73$ & $69.57$ & $\MainTableBest{90.57}$ & $53.00$ & $52.86$ & $\underline{77.48}$ & $\MainTableBest{47.62}$ & $\underline{71.28}$ \\
MOPD-Router & $95.68$ & $\underline{97.80}$ & $\MainTableBest{80.42}$ & $\underline{55.00}$ & $43.33$ & $87.19$ & $74.07$ & $72.61$ & $68.63$ & $86.69$ & $37.00$ & $39.29$ & $42.87$ & $43.26$ & $65.99$ \\
TrustMOPD & $96.06$ & $\underline{97.80}$ & $75.42$ & $\underline{55.00}$ & $44.17$ & $87.19$ & $\MainTableBest{76.19}$ & $73.30$ & $\underline{69.76}$ & $\underline{90.39}$ & $49.67$ & $24.29$ & $76.10$ & $46.30$ & $68.69$ \\[1.1pt]
\bottomrule\end{tabular}%
}\arrayrulecolor{black}\endgroup
\caption{Per-benchmark evaluation scores in percent and 14-benchmark equal-weight average at global step 200 across all 30 settings evaluated at $T=0.4$ with 8 seeds on competition math and 1 seed elsewhere, alongside multi-seed \textit{Pretrained} and \textit{Domain Teachers} references.}
\label{tab:app_ckpt_200}
\end{table*}

\begin{table*}[!tp]
\centering
\begingroup
\definecolor{MainTableInk}{HTML}{2A2444}
\definecolor{MainTableAccent}{HTML}{43389B}
\definecolor{MainTableMuted}{HTML}{726C84}
\definecolor{MainTableTopFill}{HTML}{ECEAF6}
\definecolor{MainTableBand}{HTML}{E3DFF2}
\definecolor{MainTableHeader}{HTML}{F5F4F0}
\definecolor{MainTableFocus}{HTML}{F3F1FA}
\definecolor{MainTableBestFill}{HTML}{DDD7F5}

\newcommand{\MainTableValue}[2]{$#1_{\textcolor{MainTableMuted}{\pm #2}}$}
\newcommand{\MainTableBest}[1]{\textcolor{MainTableAccent}{\mathbf{#1}}}
\newcommand{\MainTableModel}[1]{\textcolor{MainTableInk}{\textbf{#1}}}
\footnotesize
\setlength{\tabcolsep}{3.7pt}\setlength{\aboverulesep}{0pt}\setlength{\belowrulesep}{0pt}\setlength{\extrarowheight}{0.55pt}\renewcommand{\arraystretch}{0.94}
\resizebox{\textwidth}{!}{%
\arrayrulecolor{MainTableInk}
\begin{tabular}{lccccc cccc cc ccc >{\columncolor{MainTableFocus}}c}
\toprule
\rowcolor{MainTableTopFill}
\multicolumn{16}{c}{\color{MainTableInk}\bfseries Checkpoint Evaluation at Global Step 220} \\
\midrule
{\color{MainTableInk}\bfseries Method} & {\color{MainTableInk}GSM8K} & {\color{MainTableInk}MATH500} & {\color{MainTableInk}AIME24} & {\color{MainTableInk}AIME25} & {\color{MainTableInk}HMMT25} & {\color{MainTableInk}HumanEval+} & {\color{MainTableInk}MBPP+} & {\color{MainTableInk}LCB-v5} & {\color{MainTableInk}LCB-v6} & {\color{MainTableInk}IFEval} & {\color{MainTableInk}IFBench} & {\color{MainTableInk}ALFWorld} & {\color{MainTableInk}WebShop} & {\color{MainTableInk}Search-QA} & {\color{MainTableInk}\bfseries Overall} \\
\midrule
\rowcolor{MainTableBand}\multicolumn{16}{l}{\MainTableModel{Qwen3.5-2B}} \\
\rowcolor{MainTableHeader}\textit{Pretrained (ref.)} & $79.55$ & $75.35$ & $15.62$ & $15.10$ & $7.08$ & $50.00$ & $40.67$ & $17.73$ & $18.34$ & $67.33$ & $25.25$ & $10.00$ & $5.40$ & $13.74$ & $31.51$ \\
\rowcolor{MainTableHeader}\textit{Domain Teachers (ref.)} & $87.93$ & $90.75$ & $46.35$ & $35.62$ & $22.60$ & $63.87$ & $57.41$ & $28.24$ & $27.49$ & $79.21$ & $47.08$ & $34.11$ & $81.46$ & $32.10$ & $52.44$ \\
OPD (Sampled) & $88.40$ & $89.40$ & $46.67$ & $35.42$ & $20.00$ & $61.59$ & $\underline{55.56}$ & $31.59$ & $28.15$ & $75.05$ & $41.67$ & $\underline{34.29}$ & $48.02$ & $32.00$ & $49.13$ \\
OPD (Student Top-K) & $87.57$ & $90.20$ & $41.25$ & $37.92$ & $21.25$ & $62.80$ & $54.23$ & $30.91$ & $29.86$ & $\underline{78.19}$ & $45.33$ & $30.00$ & $50.31$ & $32.83$ & $49.48$ \\
OPD (Teacher Top-K) & $87.57$ & $90.20$ & $44.58$ & $34.17$ & $\underline{23.75}$ & $62.20$ & $53.70$ & $\underline{31.82}$ & $31.00$ & $77.26$ & $\underline{45.67}$ & $\MainTableBest{37.14}$ & $52.21$ & $12.35$ & $48.83$ \\
ExOPD & $\MainTableBest{89.31}$ & $89.80$ & $\MainTableBest{49.58}$ & $\underline{38.33}$ & $22.50$ & $\MainTableBest{64.63}$ & $\MainTableBest{55.82}$ & $\MainTableBest{33.30}$ & $\underline{31.18}$ & $71.17$ & $41.67$ & $30.00$ & $22.48$ & $32.45$ & $48.02$ \\
EOPD & $87.57$ & $\underline{91.00}$ & $\underline{48.75}$ & $37.08$ & $22.50$ & $60.37$ & $55.29$ & $29.89$ & $27.58$ & $76.89$ & $\underline{45.67}$ & $29.29$ & $\MainTableBest{82.14}$ & $32.10$ & \cellcolor{MainTableBestFill}$\MainTableBest{51.86}$ \\
AOPD & $87.57$ & $90.40$ & $47.92$ & $36.67$ & $22.92$ & $\MainTableBest{64.63}$ & $53.17$ & $28.75$ & $27.77$ & $78.00$ & $\MainTableBest{46.67}$ & $33.57$ & $69.41$ & $\underline{33.09}$ & $51.47$ \\
vOPD & $\underline{88.63}$ & $89.80$ & $47.50$ & $36.67$ & $\MainTableBest{24.58}$ & $\underline{63.41}$ & $54.23$ & $30.34$ & $30.14$ & $75.05$ & $44.33$ & $26.43$ & $0.00$ & $31.81$ & $45.92$ \\
Latent-MOPD & $87.49$ & $89.40$ & $44.58$ & $\MainTableBest{39.58}$ & $22.92$ & $59.76$ & $54.23$ & $31.14$ & $31.09$ & $76.34$ & $40.67$ & $32.86$ & $\underline{80.96}$ & $32.16$ & $\underline{51.66}$ \\
MOPD-Router & $83.47$ & $85.60$ & $34.58$ & $28.75$ & $17.50$ & $53.66$ & $53.17$ & $26.02$ & $26.07$ & $71.17$ & $34.67$ & $15.00$ & $77.67$ & $\MainTableBest{34.46}$ & $45.84$ \\
TrustMOPD & $87.42$ & $\MainTableBest{91.80}$ & $42.08$ & $35.42$ & $\underline{23.75}$ & $62.20$ & $53.97$ & $31.25$ & $\MainTableBest{31.37}$ & $\MainTableBest{78.93}$ & $45.33$ & $23.57$ & $63.43$ & $33.06$ & $50.25$ \\[1.1pt]
\midrule
\rowcolor{MainTableBand}\multicolumn{16}{l}{\MainTableModel{Qwen3.5-4B}} \\
\rowcolor{MainTableHeader}\textit{Pretrained (ref.)} & $93.52$ & $93.05$ & $57.29$ & $43.02$ & $35.00$ & $78.05$ & $65.74$ & $55.51$ & $52.32$ & $80.45$ & $29.08$ & $35.54$ & $7.99$ & $23.55$ & $53.58$ \\
\rowcolor{MainTableHeader}\textit{Domain Teachers (ref.)} & $95.19$ & $97.10$ & $76.98$ & $60.52$ & $49.38$ & $87.50$ & $71.49$ & $64.38$ & $60.78$ & $85.07$ & $50.25$ & $72.68$ & $60.19$ & $41.47$ & $69.50$ \\
OPD (Sampled) & $94.92$ & $\underline{97.60}$ & $74.17$ & $62.08$ & $\MainTableBest{51.25}$ & $85.98$ & $72.22$ & $62.05$ & $58.86$ & $82.99$ & $49.67$ & $70.71$ & $60.33$ & $41.44$ & $68.88$ \\
OPD (Student Top-K) & $\underline{95.38}$ & $\MainTableBest{98.20}$ & $77.08$ & $56.67$ & $49.17$ & $87.19$ & $71.69$ & $63.30$ & $58.67$ & $83.18$ & $51.00$ & $71.43$ & $59.40$ & $\underline{41.86}$ & $68.87$ \\
OPD (Teacher Top-K) & $95.00$ & $97.20$ & $75.42$ & $60.42$ & $50.00$ & $\underline{87.81}$ & $70.64$ & $61.93$ & $\underline{59.43}$ & $84.29$ & $50.67$ & $72.86$ & $65.48$ & $41.41$ & $69.47$ \\
ExOPD & $94.77$ & $97.40$ & $75.83$ & $\MainTableBest{66.67}$ & $\MainTableBest{51.25}$ & $\MainTableBest{88.42}$ & $\underline{72.75}$ & $\MainTableBest{64.66}$ & $\MainTableBest{60.95}$ & $76.16$ & $47.00$ & $\underline{74.29}$ & $65.20$ & $41.38$ & $\underline{69.77}$ \\
EOPD & $95.00$ & $97.00$ & $\MainTableBest{79.17}$ & $59.17$ & $47.50$ & $83.54$ & $71.69$ & $62.73$ & $58.39$ & $81.52$ & $\MainTableBest{53.00}$ & $70.71$ & $\underline{67.69}$ & $\MainTableBest{42.24}$ & $69.24$ \\
AOPD & $\MainTableBest{95.53}$ & $97.20$ & $76.25$ & $\underline{64.58}$ & $\underline{50.42}$ & $85.37$ & $71.16$ & $60.57$ & $56.68$ & $\underline{86.14}$ & $48.67$ & $73.57$ & $60.83$ & $41.22$ & $69.16$ \\
vOPD & $95.07$ & $96.60$ & $75.83$ & $63.75$ & $47.50$ & $83.54$ & $70.37$ & $59.89$ & $59.24$ & $\MainTableBest{86.69}$ & $49.00$ & $71.43$ & $56.44$ & $41.34$ & $68.34$ \\
Latent-MOPD & $95.15$ & $97.40$ & $\underline{77.50}$ & $62.50$ & $48.75$ & $86.58$ & $\MainTableBest{73.02}$ & $60.91$ & $58.67$ & $83.73$ & $48.33$ & $\MainTableBest{77.14}$ & $59.71$ & $41.79$ & $69.37$ \\
MOPD-Router & $94.09$ & $95.60$ & $72.50$ & $52.92$ & $38.33$ & $84.15$ & $71.96$ & $\underline{63.41}$ & $58.86$ & $84.66$ & $35.33$ & $41.43$ & $49.43$ & $31.42$ & $62.43$ \\
TrustMOPD & $95.15$ & $97.00$ & $77.08$ & $63.33$ & $49.17$ & $\MainTableBest{88.42}$ & $72.22$ & $62.27$ & $\MainTableBest{60.95}$ & $80.22$ & $\underline{51.33}$ & $67.86$ & $\MainTableBest{76.58}$ & $41.28$ & \cellcolor{MainTableBestFill}$\MainTableBest{70.20}$ \\[1.1pt]
\midrule
\rowcolor{MainTableBand}\multicolumn{16}{l}{\MainTableModel{Qwen3.5-9B}} \\
\rowcolor{MainTableHeader}\textit{Pretrained (ref.)} & $95.38$ & $95.40$ & $68.65$ & $53.75$ & $40.00$ & $85.37$ & $68.78$ & $67.59$ & $63.74$ & $84.10$ & $35.58$ & $35.18$ & $9.57$ & $26.79$ & $59.28$ \\
\rowcolor{MainTableHeader}\textit{Domain Teachers (ref.)} & $96.13$ & $97.55$ & $74.27$ & $54.79$ & $42.81$ & $89.79$ & $76.85$ & $74.23$ & $70.73$ & $90.43$ & $51.33$ & $62.68$ & $80.43$ & $47.46$ & $72.11$ \\
OPD (Sampled) & $95.98$ & $96.80$ & $\underline{75.83}$ & $\MainTableBest{57.50}$ & $40.42$ & $\underline{89.63}$ & $\underline{75.93}$ & $73.64$ & $68.06$ & $89.28$ & $49.67$ & $\underline{62.86}$ & $78.47$ & $45.12$ & $71.37$ \\
OPD (Student Top-K) & $\MainTableBest{96.28}$ & $\underline{97.80}$ & $73.75$ & $53.33$ & $\underline{44.58}$ & $\MainTableBest{90.85}$ & $74.60$ & $73.86$ & $68.06$ & $88.91$ & $\MainTableBest{54.33}$ & $\MainTableBest{64.29}$ & $78.83$ & $\underline{47.23}$ & \cellcolor{MainTableBestFill}$\MainTableBest{71.91}$ \\
OPD (Teacher Top-K) & $95.98$ & $\MainTableBest{98.00}$ & $75.00$ & $53.75$ & $40.83$ & $\underline{89.63}$ & $75.13$ & $73.64$ & $\MainTableBest{71.00}$ & $\underline{90.57}$ & $\underline{53.67}$ & $60.00$ & $\underline{80.35}$ & $\MainTableBest{47.39}$ & $\underline{71.78}$ \\
ExOPD & $95.91$ & $\underline{97.80}$ & $74.58$ & $\underline{55.42}$ & $39.17$ & $87.81$ & $74.87$ & $\MainTableBest{75.34}$ & $69.67$ & $88.17$ & $51.00$ & $45.71$ & $72.87$ & $46.02$ & $69.59$ \\
EOPD & $95.91$ & $97.40$ & $72.50$ & $52.08$ & $43.33$ & $87.81$ & $74.87$ & $\underline{73.98}$ & $69.00$ & $89.65$ & $52.33$ & $42.14$ & $79.10$ & $46.21$ & $69.74$ \\
AOPD & $95.98$ & $96.80$ & $71.25$ & $54.17$ & $41.25$ & $86.58$ & $73.81$ & $73.52$ & $70.62$ & $89.28$ & $52.00$ & $59.29$ & $\MainTableBest{81.82}$ & $47.10$ & $70.96$ \\
vOPD & $95.75$ & $97.20$ & $72.92$ & $55.00$ & $\MainTableBest{45.00}$ & $88.42$ & $75.13$ & $73.41$ & $67.58$ & $88.72$ & $50.33$ & $54.29$ & $76.21$ & $0.00$ & $67.14$ \\
Latent-MOPD & $\underline{96.13}$ & $\underline{97.80}$ & $73.75$ & $\underline{55.42}$ & $40.83$ & $89.02$ & $\MainTableBest{76.19}$ & $72.50$ & $\underline{70.81}$ & $\MainTableBest{91.87}$ & $53.00$ & $60.00$ & $80.12$ & $46.37$ & $71.70$ \\
MOPD-Router & $95.45$ & $96.40$ & $\MainTableBest{78.33}$ & $55.00$ & $\underline{44.58}$ & $87.19$ & $75.13$ & $72.16$ & $67.96$ & $87.25$ & $39.00$ & $30.00$ & $70.33$ & $43.01$ & $67.27$ \\
TrustMOPD & $\underline{96.13}$ & $97.00$ & $\underline{75.83}$ & $53.33$ & $\underline{44.58}$ & $88.42$ & $75.40$ & $72.61$ & $70.62$ & $\underline{90.57}$ & $52.67$ & $30.71$ & $79.92$ & $46.78$ & $69.61$ \\[1.1pt]
\bottomrule\end{tabular}%
}\arrayrulecolor{black}\endgroup
\caption{Per-benchmark evaluation scores in percent and 14-benchmark equal-weight average at global step 220 across all 30 settings evaluated at $T=0.4$ with 8 seeds on competition math and 1 seed elsewhere, alongside multi-seed \textit{Pretrained} and \textit{Domain Teachers} references.}
\label{tab:app_ckpt_220}
\end{table*}

\begin{table*}[!tp]
\centering
\begingroup
\definecolor{MainTableInk}{HTML}{2A2444}
\definecolor{MainTableAccent}{HTML}{43389B}
\definecolor{MainTableMuted}{HTML}{726C84}
\definecolor{MainTableTopFill}{HTML}{ECEAF6}
\definecolor{MainTableBand}{HTML}{E3DFF2}
\definecolor{MainTableHeader}{HTML}{F5F4F0}
\definecolor{MainTableFocus}{HTML}{F3F1FA}
\definecolor{MainTableBestFill}{HTML}{DDD7F5}

\newcommand{\MainTableValue}[2]{$#1_{\textcolor{MainTableMuted}{\pm #2}}$}
\newcommand{\MainTableBest}[1]{\textcolor{MainTableAccent}{\mathbf{#1}}}
\newcommand{\MainTableModel}[1]{\textcolor{MainTableInk}{\textbf{#1}}}
\footnotesize
\setlength{\tabcolsep}{3.7pt}\setlength{\aboverulesep}{0pt}\setlength{\belowrulesep}{0pt}\setlength{\extrarowheight}{0.55pt}\renewcommand{\arraystretch}{0.94}
\resizebox{\textwidth}{!}{%
\arrayrulecolor{MainTableInk}
\begin{tabular}{lccccc cccc cc ccc >{\columncolor{MainTableFocus}}c}
\toprule
\rowcolor{MainTableTopFill}
\multicolumn{16}{c}{\color{MainTableInk}\bfseries Checkpoint Evaluation at Global Step 240} \\
\midrule
{\color{MainTableInk}\bfseries Method} & {\color{MainTableInk}GSM8K} & {\color{MainTableInk}MATH500} & {\color{MainTableInk}AIME24} & {\color{MainTableInk}AIME25} & {\color{MainTableInk}HMMT25} & {\color{MainTableInk}HumanEval+} & {\color{MainTableInk}MBPP+} & {\color{MainTableInk}LCB-v5} & {\color{MainTableInk}LCB-v6} & {\color{MainTableInk}IFEval} & {\color{MainTableInk}IFBench} & {\color{MainTableInk}ALFWorld} & {\color{MainTableInk}WebShop} & {\color{MainTableInk}Search-QA} & {\color{MainTableInk}\bfseries Overall} \\
\midrule
\rowcolor{MainTableBand}\multicolumn{16}{l}{\MainTableModel{Qwen3.5-2B}} \\
\rowcolor{MainTableHeader}\textit{Pretrained (ref.)} & $79.55$ & $75.35$ & $15.62$ & $15.10$ & $7.08$ & $50.00$ & $40.67$ & $17.73$ & $18.34$ & $67.33$ & $25.25$ & $10.00$ & $5.40$ & $13.74$ & $31.51$ \\
\rowcolor{MainTableHeader}\textit{Domain Teachers (ref.)} & $87.93$ & $90.75$ & $46.35$ & $35.62$ & $22.60$ & $63.87$ & $57.41$ & $28.24$ & $27.49$ & $79.21$ & $47.08$ & $34.11$ & $81.46$ & $32.10$ & $52.44$ \\
OPD (Sampled) & $87.34$ & $90.40$ & $47.50$ & $35.00$ & $\underline{22.92}$ & $66.46$ & $\underline{53.70}$ & $30.11$ & $28.82$ & $77.63$ & $39.00$ & $33.57$ & $52.53$ & $31.71$ & $49.76$ \\
OPD (Student Top-K) & $86.88$ & $90.40$ & $41.67$ & $37.08$ & $21.67$ & $66.46$ & $51.85$ & $29.43$ & $29.67$ & $77.26$ & $\MainTableBest{47.67}$ & $\underline{37.14}$ & $\MainTableBest{82.92}$ & $\MainTableBest{33.50}$ & \cellcolor{MainTableBestFill}$\MainTableBest{52.40}$ \\
OPD (Teacher Top-K) & $87.19$ & $90.80$ & $40.83$ & $\underline{37.50}$ & $20.83$ & $65.24$ & $53.44$ & $\MainTableBest{33.30}$ & $27.77$ & $77.45$ & $46.33$ & $35.71$ & $61.95$ & $12.42$ & $49.34$ \\
ExOPD & $\MainTableBest{88.55}$ & $91.00$ & $\MainTableBest{49.17}$ & $34.58$ & $19.58$ & $\MainTableBest{68.29}$ & $51.06$ & $\underline{32.39}$ & $29.76$ & $75.42$ & $40.00$ & $\MainTableBest{38.57}$ & $\underline{79.47}$ & $32.16$ & $\underline{52.14}$ \\
EOPD & $87.11$ & $90.80$ & $45.83$ & $34.58$ & $22.50$ & $\underline{67.07}$ & $\MainTableBest{53.97}$ & $31.48$ & $\MainTableBest{30.43}$ & $\MainTableBest{78.56}$ & $43.00$ & $31.43$ & $44.78$ & $32.16$ & $49.55$ \\
AOPD & $86.66$ & $89.20$ & $44.17$ & $33.75$ & $\MainTableBest{23.33}$ & $59.76$ & $51.06$ & $29.55$ & $26.64$ & $\underline{78.37}$ & $45.67$ & $35.71$ & $76.76$ & $32.80$ & $50.96$ \\
vOPD & $\underline{88.02}$ & $91.00$ & $47.92$ & $35.83$ & $20.83$ & $62.80$ & $53.17$ & $30.23$ & $\underline{30.05}$ & $\underline{78.37}$ & $45.00$ & $35.71$ & $0.00$ & $\MainTableBest{33.50}$ & $46.60$ \\
Latent-MOPD & $87.57$ & $\MainTableBest{91.60}$ & $\underline{48.33}$ & $\MainTableBest{39.58}$ & $20.00$ & $62.80$ & $51.85$ & $30.68$ & $28.44$ & $78.19$ & $40.33$ & $33.57$ & $48.50$ & $32.54$ & $49.57$ \\
MOPD-Router & $83.78$ & $85.40$ & $36.25$ & $27.50$ & $18.33$ & $60.37$ & $52.38$ & $25.34$ & $26.92$ & $69.13$ & $31.00$ & $10.00$ & $69.94$ & $14.08$ & $43.60$ \\
TrustMOPD & $87.19$ & $\underline{91.40}$ & $\MainTableBest{49.17}$ & $33.75$ & $21.25$ & $65.24$ & $52.65$ & $30.11$ & $29.67$ & $77.26$ & $\underline{46.67}$ & $15.00$ & $70.84$ & $\underline{33.47}$ & $50.26$ \\[1.1pt]
\midrule
\rowcolor{MainTableBand}\multicolumn{16}{l}{\MainTableModel{Qwen3.5-4B}} \\
\rowcolor{MainTableHeader}\textit{Pretrained (ref.)} & $93.52$ & $93.05$ & $57.29$ & $43.02$ & $35.00$ & $78.05$ & $65.74$ & $55.51$ & $52.32$ & $80.45$ & $29.08$ & $35.54$ & $7.99$ & $23.55$ & $53.58$ \\
\rowcolor{MainTableHeader}\textit{Domain Teachers (ref.)} & $95.19$ & $97.10$ & $76.98$ & $60.52$ & $49.38$ & $87.50$ & $71.49$ & $64.38$ & $60.78$ & $85.07$ & $50.25$ & $72.68$ & $60.19$ & $41.47$ & $69.50$ \\
OPD (Sampled) & $95.22$ & $\underline{97.60}$ & $77.92$ & $62.50$ & $\MainTableBest{52.92}$ & $88.42$ & $71.43$ & $61.70$ & $60.66$ & $84.84$ & $45.00$ & $\underline{73.57}$ & $61.86$ & $41.63$ & $\underline{69.66}$ \\
OPD (Student Top-K) & $94.92$ & $\underline{97.60}$ & $77.50$ & $61.67$ & $50.42$ & $86.58$ & $70.37$ & $\underline{64.77}$ & $\MainTableBest{62.75}$ & $85.40$ & $50.33$ & $68.57$ & $60.34$ & $41.73$ & $69.50$ \\
OPD (Teacher Top-K) & $95.22$ & $\MainTableBest{98.00}$ & $75.00$ & $\underline{62.92}$ & $50.42$ & $85.98$ & $71.69$ & $61.93$ & $59.81$ & $83.36$ & $\underline{51.00}$ & $70.71$ & $64.84$ & $41.57$ & $69.46$ \\
ExOPD & $\underline{95.45}$ & $97.00$ & $74.58$ & $60.42$ & $49.17$ & $\underline{89.02}$ & $\MainTableBest{73.28}$ & $63.30$ & $60.57$ & $83.36$ & $44.67$ & $\underline{73.57}$ & $\underline{64.86}$ & $41.09$ & $69.31$ \\
EOPD & $95.22$ & $\MainTableBest{98.00}$ & $77.50$ & $62.08$ & $49.17$ & $87.19$ & $71.96$ & $63.64$ & $59.81$ & $84.10$ & $47.00$ & $72.86$ & $64.36$ & $\underline{41.82}$ & $69.62$ \\
AOPD & $\MainTableBest{95.53}$ & $\MainTableBest{98.00}$ & $\MainTableBest{80.83}$ & $61.67$ & $49.58$ & $85.98$ & $\underline{72.49}$ & $60.23$ & $56.49$ & $84.47$ & $48.67$ & $71.43$ & $59.54$ & $\MainTableBest{41.89}$ & $69.06$ \\
vOPD & $94.69$ & $96.60$ & $79.17$ & $60.00$ & $50.83$ & $86.58$ & $71.16$ & $63.07$ & $58.58$ & $\underline{85.58}$ & $47.00$ & $\MainTableBest{74.29}$ & $61.25$ & $41.73$ & $69.32$ \\
Latent-MOPD & $94.84$ & $96.80$ & $\underline{80.42}$ & $61.25$ & $\underline{51.25}$ & $88.42$ & $70.64$ & $61.93$ & $59.43$ & $\MainTableBest{86.88}$ & $47.00$ & $72.86$ & $61.37$ & $41.54$ & $69.62$ \\
MOPD-Router & $94.47$ & $96.40$ & $68.75$ & $60.00$ & $44.17$ & $82.32$ & $68.25$ & $60.34$ & $57.91$ & $83.55$ & $37.67$ & $46.43$ & $54.19$ & $35.55$ & $63.57$ \\
TrustMOPD & $94.62$ & $\underline{97.60}$ & $80.00$ & $\MainTableBest{64.58}$ & $47.50$ & $\MainTableBest{89.63}$ & $71.43$ & $\MainTableBest{65.11}$ & $\underline{60.85}$ & $83.36$ & $\MainTableBest{52.67}$ & $67.14$ & $\MainTableBest{76.26}$ & $41.54$ & \cellcolor{MainTableBestFill}$\MainTableBest{70.88}$ \\[1.1pt]
\midrule
\rowcolor{MainTableBand}\multicolumn{16}{l}{\MainTableModel{Qwen3.5-9B}} \\
\rowcolor{MainTableHeader}\textit{Pretrained (ref.)} & $95.38$ & $95.40$ & $68.65$ & $53.75$ & $40.00$ & $85.37$ & $68.78$ & $67.59$ & $63.74$ & $84.10$ & $35.58$ & $35.18$ & $9.57$ & $26.79$ & $59.28$ \\
\rowcolor{MainTableHeader}\textit{Domain Teachers (ref.)} & $96.13$ & $97.55$ & $74.27$ & $54.79$ & $42.81$ & $89.79$ & $76.85$ & $74.23$ & $70.73$ & $90.43$ & $51.33$ & $62.68$ & $80.43$ & $47.46$ & $72.11$ \\
OPD (Sampled) & $96.06$ & $\underline{97.80}$ & $73.75$ & $56.25$ & $42.92$ & $\underline{89.02}$ & $75.93$ & $\underline{74.32}$ & $69.86$ & $89.28$ & $\MainTableBest{55.67}$ & $62.14$ & $78.91$ & $44.90$ & $71.91$ \\
OPD (Student Top-K) & $95.83$ & $97.20$ & $74.58$ & $57.92$ & $42.08$ & $\underline{89.02}$ & $74.87$ & $73.18$ & $69.00$ & $\MainTableBest{92.24}$ & $49.67$ & $\MainTableBest{63.57}$ & $\underline{81.76}$ & $\underline{46.91}$ & $71.99$ \\
OPD (Teacher Top-K) & $95.91$ & $97.40$ & $\underline{77.50}$ & $\underline{59.17}$ & $\MainTableBest{45.42}$ & $88.42$ & $74.07$ & $\MainTableBest{74.55}$ & $\underline{70.52}$ & $88.91$ & $50.00$ & $\underline{62.86}$ & $80.40$ & $\MainTableBest{47.52}$ & \cellcolor{MainTableBestFill}$\MainTableBest{72.33}$ \\
ExOPD & $\underline{96.13}$ & $97.40$ & $76.25$ & $56.67$ & $37.08$ & $\MainTableBest{90.24}$ & $74.07$ & $73.41$ & $69.57$ & $88.72$ & $53.00$ & $47.14$ & $75.90$ & $44.74$ & $70.02$ \\
EOPD & $\MainTableBest{96.36}$ & $97.40$ & $75.00$ & $51.67$ & $42.50$ & $\MainTableBest{90.24}$ & $75.66$ & $71.82$ & $69.67$ & $87.98$ & $48.33$ & $33.57$ & $76.14$ & $45.31$ & $68.69$ \\
AOPD & $95.68$ & $97.20$ & $75.83$ & $50.83$ & $\MainTableBest{45.42}$ & $86.58$ & $\underline{76.19}$ & $74.20$ & $\underline{70.52}$ & $89.65$ & $\underline{53.33}$ & $61.43$ & $\MainTableBest{83.92}$ & $46.43$ & $71.94$ \\
vOPD & $95.60$ & $96.80$ & $73.75$ & $57.50$ & $\underline{45.00}$ & $88.42$ & $74.87$ & $72.39$ & $68.34$ & $89.46$ & $49.33$ & $\MainTableBest{63.57}$ & $73.58$ & $0.00$ & $67.76$ \\
Latent-MOPD & $95.98$ & $\MainTableBest{98.20}$ & $74.58$ & $57.92$ & $44.17$ & $85.98$ & $75.93$ & $74.20$ & $\MainTableBest{70.90}$ & $\underline{90.39}$ & $52.67$ & $\MainTableBest{63.57}$ & $77.87$ & $46.08$ & $\underline{72.03}$ \\
MOPD-Router & $95.53$ & $96.20$ & $\MainTableBest{78.75}$ & $\MainTableBest{60.42}$ & $43.75$ & $85.37$ & $71.69$ & $71.36$ & $67.11$ & $87.25$ & $35.33$ & $38.57$ & $45.90$ & $43.68$ & $65.78$ \\
TrustMOPD & $95.91$ & $97.00$ & $73.33$ & $55.42$ & $42.08$ & $87.81$ & $\MainTableBest{76.45}$ & $73.41$ & $\underline{70.52}$ & $89.65$ & $50.67$ & $26.43$ & $78.29$ & $46.53$ & $68.82$ \\[1.1pt]
\bottomrule\end{tabular}%
}\arrayrulecolor{black}\endgroup
\caption{Per-benchmark evaluation scores in percent and 14-benchmark equal-weight average at global step 240 across all 30 settings evaluated at $T=0.4$ with 8 seeds on competition math and 1 seed elsewhere, alongside multi-seed \textit{Pretrained} and \textit{Domain Teachers} references.}
\label{tab:app_ckpt_240}
\end{table*}

\begin{table*}[!tp]
\centering
\begingroup
\definecolor{MainTableInk}{HTML}{2A2444}
\definecolor{MainTableAccent}{HTML}{43389B}
\definecolor{MainTableMuted}{HTML}{726C84}
\definecolor{MainTableTopFill}{HTML}{ECEAF6}
\definecolor{MainTableBand}{HTML}{E3DFF2}
\definecolor{MainTableHeader}{HTML}{F5F4F0}
\definecolor{MainTableFocus}{HTML}{F3F1FA}
\definecolor{MainTableBestFill}{HTML}{DDD7F5}

\newcommand{\MainTableValue}[2]{$#1_{\textcolor{MainTableMuted}{\pm #2}}$}
\newcommand{\MainTableBest}[1]{\textcolor{MainTableAccent}{\mathbf{#1}}}
\newcommand{\MainTableModel}[1]{\textcolor{MainTableInk}{\textbf{#1}}}
\footnotesize
\setlength{\tabcolsep}{3.7pt}\setlength{\aboverulesep}{0pt}\setlength{\belowrulesep}{0pt}\setlength{\extrarowheight}{0.55pt}\renewcommand{\arraystretch}{0.94}
\resizebox{\textwidth}{!}{%
\arrayrulecolor{MainTableInk}
\begin{tabular}{lccccc cccc cc ccc >{\columncolor{MainTableFocus}}c}
\toprule
\rowcolor{MainTableTopFill}
\multicolumn{16}{c}{\color{MainTableInk}\bfseries Checkpoint Evaluation at Global Step 260} \\
\midrule
{\color{MainTableInk}\bfseries Method} & {\color{MainTableInk}GSM8K} & {\color{MainTableInk}MATH500} & {\color{MainTableInk}AIME24} & {\color{MainTableInk}AIME25} & {\color{MainTableInk}HMMT25} & {\color{MainTableInk}HumanEval+} & {\color{MainTableInk}MBPP+} & {\color{MainTableInk}LCB-v5} & {\color{MainTableInk}LCB-v6} & {\color{MainTableInk}IFEval} & {\color{MainTableInk}IFBench} & {\color{MainTableInk}ALFWorld} & {\color{MainTableInk}WebShop} & {\color{MainTableInk}Search-QA} & {\color{MainTableInk}\bfseries Overall} \\
\midrule
\rowcolor{MainTableBand}\multicolumn{16}{l}{\MainTableModel{Qwen3.5-2B}} \\
\rowcolor{MainTableHeader}\textit{Pretrained (ref.)} & $79.55$ & $75.35$ & $15.62$ & $15.10$ & $7.08$ & $50.00$ & $40.67$ & $17.73$ & $18.34$ & $67.33$ & $25.25$ & $10.00$ & $5.40$ & $13.74$ & $31.51$ \\
\rowcolor{MainTableHeader}\textit{Domain Teachers (ref.)} & $87.93$ & $90.75$ & $46.35$ & $35.62$ & $22.60$ & $63.87$ & $57.41$ & $28.24$ & $27.49$ & $79.21$ & $47.08$ & $34.11$ & $81.46$ & $32.10$ & $52.44$ \\
OPD (Sampled) & $88.55$ & $90.60$ & $41.25$ & $36.25$ & $21.25$ & $\MainTableBest{66.46}$ & $\underline{55.29}$ & $30.57$ & $28.06$ & $76.53$ & $38.33$ & $\underline{37.14}$ & $\MainTableBest{84.82}$ & $32.06$ & \cellcolor{MainTableBestFill}$\MainTableBest{51.94}$ \\
OPD (Student Top-K) & $87.49$ & $90.80$ & $48.33$ & $32.92$ & $21.67$ & $64.02$ & $52.91$ & $30.45$ & $29.00$ & $\MainTableBest{79.11}$ & $\MainTableBest{47.67}$ & $32.14$ & $44.35$ & $32.10$ & $49.50$ \\
OPD (Teacher Top-K) & $88.02$ & $90.80$ & $47.08$ & $38.33$ & $\MainTableBest{23.33}$ & $62.20$ & $52.91$ & $30.57$ & $29.86$ & $76.53$ & $47.00$ & $30.71$ & $68.84$ & $12.32$ & $49.89$ \\
ExOPD & $\MainTableBest{89.46}$ & $90.00$ & $\underline{48.75}$ & $\MainTableBest{42.92}$ & $22.50$ & $64.02$ & $\underline{55.29}$ & $\MainTableBest{32.16}$ & $\MainTableBest{30.33}$ & $75.23$ & $42.33$ & $34.29$ & $47.59$ & $32.38$ & $50.52$ \\
EOPD & $87.42$ & $\MainTableBest{91.80}$ & $42.08$ & $37.08$ & $21.25$ & $61.59$ & $\MainTableBest{56.09}$ & $30.00$ & $27.68$ & $76.34$ & $\underline{47.33}$ & $32.14$ & $58.76$ & $\MainTableBest{33.12}$ & $50.19$ \\
AOPD & $87.26$ & $\underline{91.20}$ & $\underline{48.75}$ & $38.33$ & $\underline{22.92}$ & $60.37$ & $54.76$ & $28.98$ & $28.63$ & $78.00$ & $45.67$ & $\MainTableBest{37.86}$ & $\underline{70.44}$ & $\underline{32.83}$ & $\underline{51.86}$ \\
vOPD & $\underline{89.23}$ & $90.80$ & $46.67$ & $38.33$ & $22.50$ & $\underline{64.63}$ & $54.50$ & $\MainTableBest{32.16}$ & $29.95$ & $76.89$ & $43.67$ & $34.29$ & $0.00$ & $32.70$ & $46.88$ \\
Latent-MOPD & $87.26$ & $90.80$ & $\MainTableBest{49.58}$ & $35.42$ & $20.42$ & $63.41$ & $54.76$ & $\underline{30.80}$ & $\underline{30.05}$ & $77.26$ & $41.00$ & $34.29$ & $35.56$ & $\underline{32.83}$ & $48.82$ \\
MOPD-Router & $83.17$ & $85.60$ & $40.42$ & $26.67$ & $18.75$ & $61.59$ & $53.70$ & $26.82$ & $26.73$ & $70.06$ & $30.00$ & $12.14$ & $69.94$ & $13.06$ & $44.19$ \\
TrustMOPD & $87.26$ & $90.00$ & $47.50$ & $\underline{40.42}$ & $20.42$ & $63.41$ & $51.32$ & $29.32$ & $29.76$ & $\underline{78.93}$ & $46.00$ & $19.29$ & $69.46$ & $32.06$ & $50.37$ \\[1.1pt]
\midrule
\rowcolor{MainTableBand}\multicolumn{16}{l}{\MainTableModel{Qwen3.5-4B}} \\
\rowcolor{MainTableHeader}\textit{Pretrained (ref.)} & $93.52$ & $93.05$ & $57.29$ & $43.02$ & $35.00$ & $78.05$ & $65.74$ & $55.51$ & $52.32$ & $80.45$ & $29.08$ & $35.54$ & $7.99$ & $23.55$ & $53.58$ \\
\rowcolor{MainTableHeader}\textit{Domain Teachers (ref.)} & $95.19$ & $97.10$ & $76.98$ & $60.52$ & $49.38$ & $87.50$ & $71.49$ & $64.38$ & $60.78$ & $85.07$ & $50.25$ & $72.68$ & $60.19$ & $41.47$ & $69.50$ \\
OPD (Sampled) & $94.54$ & $97.20$ & $\underline{80.42}$ & $58.75$ & $\MainTableBest{52.50}$ & $87.19$ & $70.64$ & $64.55$ & $59.62$ & $\MainTableBest{86.69}$ & $44.00$ & $75.00$ & $62.31$ & $41.38$ & $69.63$ \\
OPD (Student Top-K) & $95.15$ & $96.40$ & $\MainTableBest{80.83}$ & $64.17$ & $49.17$ & $\underline{87.81}$ & $\underline{73.02}$ & $\MainTableBest{65.57}$ & $\MainTableBest{61.14}$ & $\underline{86.14}$ & $\MainTableBest{51.67}$ & $\underline{76.43}$ & $64.08$ & $41.09$ & \cellcolor{MainTableBestFill}$\MainTableBest{70.90}$ \\
OPD (Teacher Top-K) & $95.38$ & $\underline{97.80}$ & $72.92$ & $62.08$ & $48.33$ & $\underline{87.81}$ & $72.75$ & $64.20$ & $60.57$ & $85.21$ & $49.00$ & $\MainTableBest{78.57}$ & $61.38$ & $\MainTableBest{42.21}$ & $69.87$ \\
ExOPD & $95.00$ & $97.60$ & $78.33$ & $64.17$ & $\underline{50.83}$ & $\underline{87.81}$ & $\MainTableBest{73.28}$ & $64.20$ & $60.57$ & $82.62$ & $48.33$ & $75.00$ & $\underline{66.09}$ & $40.96$ & $\underline{70.34}$ \\
EOPD & $95.07$ & $97.40$ & $77.08$ & $62.50$ & $50.42$ & $85.98$ & $\underline{73.02}$ & $62.05$ & $57.63$ & $85.21$ & $50.67$ & $72.14$ & $53.97$ & $41.47$ & $68.90$ \\
AOPD & $\underline{95.53}$ & $\MainTableBest{98.20}$ & $77.92$ & $\underline{65.00}$ & $\underline{50.83}$ & $87.19$ & $70.64$ & $58.86$ & $59.05$ & $85.40$ & $46.00$ & $69.29$ & $64.94$ & $41.22$ & $69.29$ \\
vOPD & $\MainTableBest{95.60}$ & $97.40$ & $74.58$ & $61.67$ & $47.50$ & $\underline{87.81}$ & $71.16$ & $63.64$ & $\underline{60.66}$ & $85.21$ & $\underline{51.33}$ & $67.86$ & $57.16$ & $\underline{41.79}$ & $68.81$ \\
Latent-MOPD & $94.77$ & $97.60$ & $79.58$ & $62.50$ & $48.75$ & $86.58$ & $72.49$ & $62.27$ & $59.72$ & $83.36$ & $50.33$ & $74.29$ & $65.34$ & $41.28$ & $69.92$ \\
MOPD-Router & $94.54$ & $95.00$ & $72.08$ & $49.58$ & $42.50$ & $84.15$ & $69.05$ & $60.23$ & $57.82$ & $83.92$ & $36.00$ & $41.43$ & $54.68$ & $35.17$ & $62.58$ \\
TrustMOPD & $95.00$ & $96.40$ & $76.25$ & $\MainTableBest{66.67}$ & $46.25$ & $\MainTableBest{89.02}$ & $72.22$ & $\underline{65.45}$ & $60.09$ & $81.89$ & $49.67$ & $66.43$ & $\MainTableBest{75.54}$ & $\underline{41.79}$ & $70.19$ \\[1.1pt]
\midrule
\rowcolor{MainTableBand}\multicolumn{16}{l}{\MainTableModel{Qwen3.5-9B}} \\
\rowcolor{MainTableHeader}\textit{Pretrained (ref.)} & $95.38$ & $95.40$ & $68.65$ & $53.75$ & $40.00$ & $85.37$ & $68.78$ & $67.59$ & $63.74$ & $84.10$ & $35.58$ & $35.18$ & $9.57$ & $26.79$ & $59.28$ \\
\rowcolor{MainTableHeader}\textit{Domain Teachers (ref.)} & $96.13$ & $97.55$ & $74.27$ & $54.79$ & $42.81$ & $89.79$ & $76.85$ & $74.23$ & $70.73$ & $90.43$ & $51.33$ & $62.68$ & $80.43$ & $47.46$ & $72.11$ \\
OPD (Sampled) & $96.13$ & $\MainTableBest{98.20}$ & $75.42$ & $\MainTableBest{57.50}$ & $\MainTableBest{48.33}$ & $85.98$ & $74.60$ & $74.20$ & $67.87$ & $89.65$ & $51.33$ & $\underline{61.43}$ & $\underline{80.22}$ & $\underline{46.69}$ & $\underline{71.97}$ \\
OPD (Student Top-K) & $95.98$ & $\underline{97.80}$ & $\MainTableBest{77.92}$ & $\underline{56.25}$ & $39.17$ & $87.81$ & $75.66$ & $\MainTableBest{75.23}$ & $69.95$ & $90.02$ & $53.00$ & $57.86$ & $78.95$ & $46.56$ & $71.58$ \\
OPD (Teacher Top-K) & $\MainTableBest{96.28}$ & $96.40$ & $73.33$ & $54.17$ & $\underline{46.67}$ & $\MainTableBest{90.85}$ & $\underline{76.72}$ & $73.98$ & $69.00$ & $\MainTableBest{91.68}$ & $52.00$ & $58.57$ & $79.25$ & $\MainTableBest{47.30}$ & $71.87$ \\
ExOPD & $96.06$ & $\MainTableBest{98.20}$ & $70.83$ & $\MainTableBest{57.50}$ & $38.33$ & $87.19$ & $75.40$ & $73.30$ & $\MainTableBest{71.19}$ & $88.36$ & $51.00$ & $41.43$ & $78.38$ & $45.89$ & $69.50$ \\
EOPD & $95.98$ & $\underline{97.80}$ & $70.83$ & $50.83$ & $41.25$ & $87.19$ & $74.87$ & $74.43$ & $70.14$ & $90.57$ & $47.00$ & $40.00$ & $\MainTableBest{82.04}$ & $46.34$ & $69.23$ \\
AOPD & $\underline{96.21}$ & $97.00$ & $75.83$ & $53.33$ & $42.08$ & $\underline{90.24}$ & $75.13$ & $72.50$ & $\underline{70.33}$ & $89.65$ & $\MainTableBest{57.00}$ & $57.14$ & $78.84$ & $46.34$ & $71.55$ \\
vOPD & $95.68$ & $97.40$ & $76.25$ & $55.42$ & $41.67$ & $89.02$ & $75.40$ & $72.84$ & $69.76$ & $90.02$ & $51.67$ & $\MainTableBest{64.29}$ & $77.06$ & $0.00$ & $68.32$ \\
Latent-MOPD & $95.98$ & $97.60$ & $\MainTableBest{77.92}$ & $55.00$ & $45.83$ & $87.19$ & $76.19$ & $73.41$ & $70.14$ & $89.28$ & $\underline{56.00}$ & $\MainTableBest{64.29}$ & $79.16$ & $46.66$ & \cellcolor{MainTableBestFill}$\MainTableBest{72.47}$ \\
MOPD-Router & $95.30$ & $95.60$ & $\underline{77.50}$ & $\underline{56.25}$ & $42.08$ & $85.98$ & $73.02$ & $70.91$ & $69.10$ & $88.17$ & $42.33$ & $26.43$ & $63.42$ & $43.81$ & $66.42$ \\
TrustMOPD & $95.91$ & $97.20$ & $72.50$ & $\underline{56.25}$ & $43.75$ & $87.19$ & $\MainTableBest{76.98}$ & $\underline{74.77}$ & $69.67$ & $\underline{91.31}$ & $53.67$ & $25.00$ & $76.32$ & $46.53$ & $69.08$ \\[1.1pt]
\bottomrule\end{tabular}%
}\arrayrulecolor{black}\endgroup
\caption{Per-benchmark evaluation scores in percent and 14-benchmark equal-weight average at global step 260 across all 30 settings evaluated at $T=0.4$ with 8 seeds on competition math and 1 seed elsewhere, alongside multi-seed \textit{Pretrained} and \textit{Domain Teachers} references.}
\label{tab:app_ckpt_260}
\end{table*}

\begin{table*}[!tp]
\centering
\begingroup
\definecolor{MainTableInk}{HTML}{2A2444}
\definecolor{MainTableAccent}{HTML}{43389B}
\definecolor{MainTableMuted}{HTML}{726C84}
\definecolor{MainTableTopFill}{HTML}{ECEAF6}
\definecolor{MainTableBand}{HTML}{E3DFF2}
\definecolor{MainTableHeader}{HTML}{F5F4F0}
\definecolor{MainTableFocus}{HTML}{F3F1FA}
\definecolor{MainTableBestFill}{HTML}{DDD7F5}

\newcommand{\MainTableValue}[2]{$#1_{\textcolor{MainTableMuted}{\pm #2}}$}
\newcommand{\MainTableBest}[1]{\textcolor{MainTableAccent}{\mathbf{#1}}}
\newcommand{\MainTableModel}[1]{\textcolor{MainTableInk}{\textbf{#1}}}
\footnotesize
\setlength{\tabcolsep}{3.7pt}\setlength{\aboverulesep}{0pt}\setlength{\belowrulesep}{0pt}\setlength{\extrarowheight}{0.55pt}\renewcommand{\arraystretch}{0.94}
\resizebox{\textwidth}{!}{%
\arrayrulecolor{MainTableInk}
\begin{tabular}{lccccc cccc cc ccc >{\columncolor{MainTableFocus}}c}
\toprule
\rowcolor{MainTableTopFill}
\multicolumn{16}{c}{\color{MainTableInk}\bfseries Checkpoint Evaluation at Global Step 280} \\
\midrule
{\color{MainTableInk}\bfseries Method} & {\color{MainTableInk}GSM8K} & {\color{MainTableInk}MATH500} & {\color{MainTableInk}AIME24} & {\color{MainTableInk}AIME25} & {\color{MainTableInk}HMMT25} & {\color{MainTableInk}HumanEval+} & {\color{MainTableInk}MBPP+} & {\color{MainTableInk}LCB-v5} & {\color{MainTableInk}LCB-v6} & {\color{MainTableInk}IFEval} & {\color{MainTableInk}IFBench} & {\color{MainTableInk}ALFWorld} & {\color{MainTableInk}WebShop} & {\color{MainTableInk}Search-QA} & {\color{MainTableInk}\bfseries Overall} \\
\midrule
\rowcolor{MainTableBand}\multicolumn{16}{l}{\MainTableModel{Qwen3.5-2B}} \\
\rowcolor{MainTableHeader}\textit{Pretrained (ref.)} & $79.55$ & $75.35$ & $15.62$ & $15.10$ & $7.08$ & $50.00$ & $40.67$ & $17.73$ & $18.34$ & $67.33$ & $25.25$ & $10.00$ & $5.40$ & $13.74$ & $31.51$ \\
\rowcolor{MainTableHeader}\textit{Domain Teachers (ref.)} & $87.93$ & $90.75$ & $46.35$ & $35.62$ & $22.60$ & $63.87$ & $57.41$ & $28.24$ & $27.49$ & $79.21$ & $47.08$ & $34.11$ & $81.46$ & $32.10$ & $52.44$ \\
OPD (Sampled) & $\underline{88.32}$ & $91.20$ & $\underline{47.92}$ & $37.08$ & $22.50$ & $60.98$ & $54.50$ & $30.11$ & $28.82$ & $74.68$ & $40.67$ & $30.71$ & $8.09$ & $32.90$ & $46.32$ \\
OPD (Student Top-K) & $88.10$ & $90.60$ & $46.25$ & $37.08$ & $\underline{22.92}$ & $62.80$ & $52.91$ & $29.66$ & $29.48$ & $\underline{78.37}$ & $\MainTableBest{47.33}$ & $35.71$ & $49.45$ & $32.26$ & $50.21$ \\
OPD (Teacher Top-K) & $87.42$ & $\underline{92.00}$ & $\MainTableBest{48.33}$ & $\underline{37.50}$ & $22.50$ & $60.98$ & $54.76$ & $\underline{31.93}$ & $29.48$ & $\MainTableBest{80.22}$ & $44.33$ & $35.00$ & $79.13$ & $12.61$ & $51.16$ \\
ExOPD & $\MainTableBest{89.23}$ & $\MainTableBest{92.20}$ & $45.83$ & $35.83$ & $\MainTableBest{25.83}$ & $\underline{65.85}$ & $53.97$ & $\MainTableBest{32.84}$ & $\MainTableBest{31.56}$ & $73.38$ & $42.00$ & $\MainTableBest{38.57}$ & $66.75$ & $32.83$ & $\underline{51.91}$ \\
EOPD & $87.72$ & $91.60$ & $46.67$ & $34.58$ & $19.58$ & $55.49$ & $54.23$ & $29.89$ & $\underline{29.67}$ & $74.68$ & $45.33$ & $35.71$ & $59.98$ & $33.44$ & $49.90$ \\
AOPD & $87.94$ & $91.40$ & $45.00$ & $\MainTableBest{39.17}$ & $21.25$ & $62.20$ & $52.91$ & $28.86$ & $28.25$ & $76.53$ & $\underline{46.00}$ & $32.86$ & $76.93$ & $\MainTableBest{33.86}$ & $51.65$ \\
vOPD & $87.72$ & $91.20$ & $45.42$ & $35.83$ & $21.25$ & $61.59$ & $\underline{55.56}$ & $30.68$ & $28.44$ & $77.63$ & $43.67$ & $\underline{37.14}$ & $0.00$ & $\underline{33.57}$ & $46.41$ \\
Latent-MOPD & $87.49$ & $91.20$ & $43.75$ & $\underline{37.50}$ & $21.25$ & $\MainTableBest{68.90}$ & $53.44$ & $31.70$ & $29.38$ & $78.00$ & $37.67$ & $\MainTableBest{38.57}$ & $\underline{81.69}$ & $32.77$ & \cellcolor{MainTableBestFill}$\MainTableBest{52.38}$ \\
MOPD-Router & $84.08$ & $85.20$ & $35.83$ & $27.08$ & $15.83$ & $64.02$ & $51.85$ & $27.50$ & $26.92$ & $74.49$ & $29.00$ & $5.71$ & $52.65$ & $33.18$ & $43.81$ \\
TrustMOPD & $87.64$ & $91.40$ & $47.50$ & $\underline{37.50}$ & $22.08$ & $63.41$ & $\MainTableBest{56.09}$ & $30.57$ & $29.48$ & $77.08$ & $45.67$ & $18.57$ & $\MainTableBest{83.33}$ & $31.78$ & $51.58$ \\[1.1pt]
\midrule
\rowcolor{MainTableBand}\multicolumn{16}{l}{\MainTableModel{Qwen3.5-4B}} \\
\rowcolor{MainTableHeader}\textit{Pretrained (ref.)} & $93.52$ & $93.05$ & $57.29$ & $43.02$ & $35.00$ & $78.05$ & $65.74$ & $55.51$ & $52.32$ & $80.45$ & $29.08$ & $35.54$ & $7.99$ & $23.55$ & $53.58$ \\
\rowcolor{MainTableHeader}\textit{Domain Teachers (ref.)} & $95.19$ & $97.10$ & $76.98$ & $60.52$ & $49.38$ & $87.50$ & $71.49$ & $64.38$ & $60.78$ & $85.07$ & $50.25$ & $72.68$ & $60.19$ & $41.47$ & $69.50$ \\
OPD (Sampled) & $94.54$ & $\underline{97.60}$ & $\MainTableBest{79.17}$ & $63.75$ & $\MainTableBest{51.67}$ & $\MainTableBest{87.81}$ & $71.16$ & $\underline{65.11}$ & $59.43$ & $85.21$ & $49.00$ & $73.57$ & $55.41$ & $41.12$ & $69.61$ \\
OPD (Student Top-K) & $95.15$ & $97.20$ & $77.50$ & $61.25$ & $48.75$ & $86.58$ & $\MainTableBest{73.81}$ & $64.32$ & $60.28$ & $85.77$ & $\underline{50.67}$ & $70.71$ & $64.13$ & $41.89$ & $69.86$ \\
OPD (Teacher Top-K) & $95.22$ & $97.00$ & $\underline{78.75}$ & $62.50$ & $\underline{50.42}$ & $\MainTableBest{87.81}$ & $71.69$ & $62.95$ & $58.10$ & $83.55$ & $49.67$ & $75.00$ & $61.21$ & $41.73$ & $69.69$ \\
ExOPD & $\MainTableBest{95.53}$ & $97.40$ & $77.08$ & $63.75$ & $45.83$ & $86.58$ & $71.69$ & $\MainTableBest{65.91}$ & $\MainTableBest{61.99}$ & $82.81$ & $48.67$ & $75.71$ & $62.42$ & $41.22$ & $69.76$ \\
EOPD & $95.00$ & $97.40$ & $77.50$ & $63.33$ & $45.42$ & $\underline{87.19}$ & $71.96$ & $61.93$ & $57.63$ & $\MainTableBest{86.69}$ & $49.67$ & $73.57$ & $62.15$ & $40.67$ & $69.29$ \\
AOPD & $\underline{95.38}$ & $\MainTableBest{97.80}$ & $75.42$ & $\underline{64.58}$ & $46.67$ & $86.58$ & $71.69$ & $60.11$ & $56.49$ & $85.95$ & $50.33$ & $\MainTableBest{79.29}$ & $57.77$ & $40.70$ & $69.20$ \\
vOPD & $94.77$ & $97.40$ & $77.50$ & $\MainTableBest{65.00}$ & $49.58$ & $\underline{87.19}$ & $70.90$ & $60.80$ & $59.05$ & $85.58$ & $46.00$ & $\underline{77.86}$ & $63.08$ & $41.41$ & $69.72$ \\
Latent-MOPD & $95.07$ & $97.40$ & $75.83$ & $63.75$ & $47.92$ & $\MainTableBest{87.81}$ & $71.69$ & $64.20$ & $\underline{61.42}$ & $\underline{86.32}$ & $49.67$ & $72.86$ & $\underline{66.23}$ & $\MainTableBest{42.43}$ & $\underline{70.19}$ \\
MOPD-Router & $93.33$ & $95.00$ & $68.75$ & $52.08$ & $41.25$ & $84.76$ & $69.31$ & $60.00$ & $57.91$ & $82.99$ & $37.67$ & $40.71$ & $54.24$ & $30.27$ & $62.02$ \\
TrustMOPD & $\MainTableBest{95.53}$ & $97.40$ & $76.67$ & $61.67$ & $48.75$ & $86.58$ & $\underline{72.49}$ & $64.32$ & $58.39$ & $82.62$ & $\MainTableBest{51.00}$ & $67.86$ & $\MainTableBest{77.53}$ & $\underline{42.11}$ & \cellcolor{MainTableBestFill}$\MainTableBest{70.21}$ \\[1.1pt]
\midrule
\rowcolor{MainTableBand}\multicolumn{16}{l}{\MainTableModel{Qwen3.5-9B}} \\
\rowcolor{MainTableHeader}\textit{Pretrained (ref.)} & $95.38$ & $95.40$ & $68.65$ & $53.75$ & $40.00$ & $85.37$ & $68.78$ & $67.59$ & $63.74$ & $84.10$ & $35.58$ & $35.18$ & $9.57$ & $26.79$ & $59.28$ \\
\rowcolor{MainTableHeader}\textit{Domain Teachers (ref.)} & $96.13$ & $97.55$ & $74.27$ & $54.79$ & $42.81$ & $89.79$ & $76.85$ & $74.23$ & $70.73$ & $90.43$ & $51.33$ & $62.68$ & $80.43$ & $47.46$ & $72.11$ \\
OPD (Sampled) & $95.75$ & $\underline{97.20}$ & $75.00$ & $\underline{56.25}$ & $\MainTableBest{47.50}$ & $87.81$ & $74.34$ & $\underline{74.89}$ & $70.71$ & $\MainTableBest{91.31}$ & $52.33$ & $\underline{62.14}$ & $\MainTableBest{82.12}$ & $47.07$ & \cellcolor{MainTableBestFill}$\MainTableBest{72.46}$ \\
OPD (Student Top-K) & $\underline{96.21}$ & $\MainTableBest{97.40}$ & $\MainTableBest{75.83}$ & $50.00$ & $42.92$ & $88.42$ & $76.19$ & $73.07$ & $69.00$ & $89.83$ & $\MainTableBest{55.00}$ & $60.71$ & $76.69$ & $\underline{47.33}$ & $71.33$ \\
OPD (Teacher Top-K) & $95.91$ & $\MainTableBest{97.40}$ & $\underline{75.42}$ & $54.17$ & $43.75$ & $\MainTableBest{90.85}$ & $76.19$ & $\MainTableBest{75.11}$ & $69.86$ & $89.46$ & $\underline{54.67}$ & $58.57$ & $79.49$ & $\MainTableBest{47.90}$ & $72.05$ \\
ExOPD & $96.13$ & $\underline{97.20}$ & $\underline{75.42}$ & $\underline{56.25}$ & $\underline{46.25}$ & $\underline{90.24}$ & $\underline{76.45}$ & $74.55$ & $\underline{71.28}$ & $90.20$ & $48.67$ & $48.57$ & $78.32$ & $46.88$ & $71.17$ \\
EOPD & $96.06$ & $\underline{97.20}$ & $\MainTableBest{75.83}$ & $55.00$ & $42.50$ & $86.58$ & $74.87$ & $74.43$ & $\MainTableBest{71.47}$ & $89.83$ & $53.33$ & $51.43$ & $77.45$ & $46.14$ & $70.87$ \\
AOPD & $95.83$ & $97.00$ & $\underline{75.42}$ & $53.75$ & $42.92$ & $88.42$ & $\MainTableBest{77.25}$ & $73.75$ & $70.33$ & $89.28$ & $52.67$ & $61.43$ & $\underline{81.62}$ & $46.34$ & $71.86$ \\
vOPD & $\MainTableBest{96.44}$ & $97.00$ & $71.25$ & $52.92$ & $43.75$ & $87.81$ & $76.19$ & $72.16$ & $69.19$ & $89.46$ & $54.33$ & $57.14$ & $73.98$ & $45.34$ & $70.50$ \\
Latent-MOPD & $\underline{96.21}$ & $96.80$ & $73.75$ & $53.75$ & $45.00$ & $87.19$ & $75.93$ & $74.43$ & $69.86$ & $89.65$ & $53.67$ & $\MainTableBest{65.00}$ & $80.84$ & $47.26$ & $\underline{72.10}$ \\
MOPD-Router & $95.22$ & $\MainTableBest{97.40}$ & $72.50$ & $\MainTableBest{57.08}$ & $40.83$ & $86.58$ & $74.07$ & $70.80$ & $69.29$ & $87.25$ & $40.33$ & $37.14$ & $52.07$ & $43.78$ & $66.03$ \\
TrustMOPD & $95.83$ & $96.80$ & $75.00$ & $55.83$ & $45.00$ & $87.81$ & $75.13$ & $74.20$ & $69.67$ & $\underline{90.39}$ & $52.67$ & $27.86$ & $77.94$ & $47.17$ & $69.38$ \\[1.1pt]
\bottomrule\end{tabular}%
}\arrayrulecolor{black}\endgroup
\caption{Per-benchmark evaluation scores in percent and 14-benchmark equal-weight average at global step 280 across all 30 settings evaluated at $T=0.4$ with 8 seeds on competition math and 1 seed elsewhere, alongside multi-seed \textit{Pretrained} and \textit{Domain Teachers} references.}
\label{tab:app_ckpt_280}
\end{table*}

\begin{table*}[!tp]
\centering
\begingroup
\definecolor{MainTableInk}{HTML}{2A2444}
\definecolor{MainTableAccent}{HTML}{43389B}
\definecolor{MainTableMuted}{HTML}{726C84}
\definecolor{MainTableTopFill}{HTML}{ECEAF6}
\definecolor{MainTableBand}{HTML}{E3DFF2}
\definecolor{MainTableHeader}{HTML}{F5F4F0}
\definecolor{MainTableFocus}{HTML}{F3F1FA}
\definecolor{MainTableBestFill}{HTML}{DDD7F5}

\newcommand{\MainTableValue}[2]{$#1_{\textcolor{MainTableMuted}{\pm #2}}$}
\newcommand{\MainTableBest}[1]{\textcolor{MainTableAccent}{\mathbf{#1}}}
\newcommand{\MainTableModel}[1]{\textcolor{MainTableInk}{\textbf{#1}}}
\footnotesize
\setlength{\tabcolsep}{3.7pt}\setlength{\aboverulesep}{0pt}\setlength{\belowrulesep}{0pt}\setlength{\extrarowheight}{0.55pt}\renewcommand{\arraystretch}{0.94}
\resizebox{\textwidth}{!}{%
\arrayrulecolor{MainTableInk}
\begin{tabular}{lccccc cccc cc ccc >{\columncolor{MainTableFocus}}c}
\toprule
\rowcolor{MainTableTopFill}
\multicolumn{16}{c}{\color{MainTableInk}\bfseries Checkpoint Evaluation at Global Step 300} \\
\midrule
{\color{MainTableInk}\bfseries Method} & {\color{MainTableInk}GSM8K} & {\color{MainTableInk}MATH500} & {\color{MainTableInk}AIME24} & {\color{MainTableInk}AIME25} & {\color{MainTableInk}HMMT25} & {\color{MainTableInk}HumanEval+} & {\color{MainTableInk}MBPP+} & {\color{MainTableInk}LCB-v5} & {\color{MainTableInk}LCB-v6} & {\color{MainTableInk}IFEval} & {\color{MainTableInk}IFBench} & {\color{MainTableInk}ALFWorld} & {\color{MainTableInk}WebShop} & {\color{MainTableInk}Search-QA} & {\color{MainTableInk}\bfseries Overall} \\
\midrule
\rowcolor{MainTableBand}\multicolumn{16}{l}{\MainTableModel{Qwen3.5-2B}} \\
\rowcolor{MainTableHeader}\textit{Pretrained (ref.)} & $79.55$ & $75.35$ & $15.62$ & $15.10$ & $7.08$ & $50.00$ & $40.67$ & $17.73$ & $18.34$ & $67.33$ & $25.25$ & $10.00$ & $5.40$ & $13.74$ & $31.51$ \\
\rowcolor{MainTableHeader}\textit{Domain Teachers (ref.)} & $87.93$ & $90.75$ & $46.35$ & $35.62$ & $22.60$ & $63.87$ & $57.41$ & $28.24$ & $27.49$ & $79.21$ & $47.08$ & $34.11$ & $81.46$ & $32.10$ & $52.44$ \\
OPD (Sampled) & $87.34$ & $\MainTableBest{92.60}$ & $44.17$ & $33.33$ & $21.67$ & $\underline{64.63}$ & $53.70$ & $29.09$ & $28.63$ & $75.97$ & $42.67$ & $\underline{33.57}$ & $72.85$ & $31.71$ & $50.85$ \\
OPD (Student Top-K) & $87.49$ & $90.40$ & $44.58$ & $35.00$ & $19.17$ & $\underline{64.63}$ & $52.65$ & $30.00$ & $28.82$ & $78.56$ & $\MainTableBest{47.67}$ & $30.71$ & $80.00$ & $32.51$ & $\underline{51.58}$ \\
OPD (Teacher Top-K) & $86.96$ & $90.20$ & $44.58$ & $\underline{37.50}$ & $\MainTableBest{24.58}$ & $62.80$ & $54.23$ & $\MainTableBest{31.70}$ & $28.06$ & $\MainTableBest{80.59}$ & $\underline{46.33}$ & $\underline{33.57}$ & $79.12$ & $12.10$ & $50.88$ \\
ExOPD & $\underline{88.40}$ & $91.00$ & $\MainTableBest{49.58}$ & $\MainTableBest{38.33}$ & $21.67$ & $\MainTableBest{65.85}$ & $\underline{54.50}$ & $\underline{31.59}$ & $\MainTableBest{30.05}$ & $76.71$ & $44.67$ & $\underline{33.57}$ & $\MainTableBest{80.25}$ & $32.10$ & \cellcolor{MainTableBestFill}$\MainTableBest{52.73}$ \\
EOPD & $87.79$ & $90.80$ & $47.08$ & $36.25$ & $\underline{23.33}$ & $62.20$ & $\underline{54.50}$ & $29.89$ & $\underline{29.57}$ & $76.34$ & $44.33$ & $\underline{33.57}$ & $0.00$ & $\MainTableBest{33.50}$ & $46.37$ \\
AOPD & $87.72$ & $\underline{91.80}$ & $46.25$ & $35.83$ & $22.50$ & $62.80$ & $53.44$ & $30.34$ & $28.15$ & $\underline{79.85}$ & $45.00$ & $30.00$ & $57.99$ & $32.45$ & $50.29$ \\
vOPD & $\MainTableBest{88.48}$ & $89.80$ & $44.58$ & $32.92$ & $22.92$ & $63.41$ & $51.06$ & $28.98$ & $29.29$ & $74.12$ & $43.33$ & $32.14$ & $0.00$ & $32.32$ & $45.24$ \\
Latent-MOPD & $87.87$ & $89.80$ & $\underline{48.33}$ & $32.50$ & $20.42$ & $\underline{64.63}$ & $\MainTableBest{54.76}$ & $30.91$ & $28.91$ & $75.97$ & $39.33$ & $\MainTableBest{34.29}$ & $24.37$ & $\underline{33.09}$ & $47.51$ \\
MOPD-Router & $83.70$ & $88.60$ & $36.67$ & $30.83$ & $18.75$ & $64.02$ & $50.53$ & $27.73$ & $26.07$ & $72.09$ & $31.00$ & $15.00$ & $\underline{80.14}$ & $32.13$ & $46.95$ \\
TrustMOPD & $87.26$ & $90.20$ & $42.92$ & $\underline{37.50}$ & $20.42$ & $60.98$ & $52.65$ & $28.98$ & $28.34$ & $77.08$ & $44.00$ & $20.00$ & $63.15$ & $32.13$ & $48.97$ \\[1.1pt]
\midrule
\rowcolor{MainTableBand}\multicolumn{16}{l}{\MainTableModel{Qwen3.5-4B}} \\
\rowcolor{MainTableHeader}\textit{Pretrained (ref.)} & $93.52$ & $93.05$ & $57.29$ & $43.02$ & $35.00$ & $78.05$ & $65.74$ & $55.51$ & $52.32$ & $80.45$ & $29.08$ & $35.54$ & $7.99$ & $23.55$ & $53.58$ \\
\rowcolor{MainTableHeader}\textit{Domain Teachers (ref.)} & $95.19$ & $97.10$ & $76.98$ & $60.52$ & $49.38$ & $87.50$ & $71.49$ & $64.38$ & $60.78$ & $85.07$ & $50.25$ & $72.68$ & $60.19$ & $41.47$ & $69.50$ \\
OPD (Sampled) & $95.22$ & $96.60$ & $77.50$ & $\MainTableBest{66.25}$ & $47.92$ & $87.81$ & $71.43$ & $\MainTableBest{64.32}$ & $\MainTableBest{61.61}$ & $85.95$ & $45.00$ & $73.57$ & $60.14$ & $\underline{41.60}$ & $69.64$ \\
OPD (Student Top-K) & $94.69$ & $\underline{97.20}$ & $\underline{79.17}$ & $62.50$ & $50.42$ & $87.81$ & $70.90$ & $63.52$ & $\underline{61.42}$ & $84.10$ & $\underline{51.00}$ & $\underline{74.29}$ & $59.08$ & $41.41$ & $69.82$ \\
OPD (Teacher Top-K) & $94.77$ & $97.00$ & $76.67$ & $64.17$ & $48.33$ & $84.15$ & $71.96$ & $62.73$ & $58.96$ & $84.84$ & $49.67$ & $73.57$ & $64.27$ & $41.25$ & $69.45$ \\
ExOPD & $95.15$ & $96.80$ & $75.00$ & $64.17$ & $50.83$ & $\underline{88.42}$ & $\MainTableBest{73.55}$ & $63.52$ & $59.24$ & $84.47$ & $50.33$ & $\MainTableBest{77.14}$ & $64.51$ & $40.80$ & $\underline{70.28}$ \\
EOPD & $\MainTableBest{95.60}$ & $96.80$ & $\MainTableBest{80.42}$ & $61.67$ & $\underline{52.08}$ & $84.15$ & $72.22$ & $60.57$ & $59.62$ & $84.10$ & $47.67$ & $\underline{74.29}$ & $\underline{65.95}$ & $\MainTableBest{41.63}$ & $69.77$ \\
AOPD & $94.69$ & $96.80$ & $\MainTableBest{80.42}$ & $62.50$ & $\MainTableBest{52.50}$ & $87.19$ & $71.69$ & $62.61$ & $58.86$ & $83.36$ & $\MainTableBest{51.33}$ & $72.86$ & $62.66$ & $41.28$ & $69.91$ \\
vOPD & $95.00$ & $96.60$ & $74.17$ & $\underline{64.58}$ & $50.00$ & $86.58$ & $\underline{73.02}$ & $61.59$ & $59.43$ & $\MainTableBest{87.62}$ & $46.67$ & $72.14$ & $61.00$ & $41.47$ & $69.28$ \\
Latent-MOPD & $95.22$ & $\MainTableBest{97.40}$ & $\underline{79.17}$ & $63.33$ & $49.17$ & $\underline{88.42}$ & $72.22$ & $63.86$ & $59.43$ & $\underline{86.88}$ & $50.00$ & $71.43$ & $62.47$ & $40.99$ & $70.00$ \\
MOPD-Router & $94.09$ & $95.00$ & $70.00$ & $53.75$ & $42.08$ & $87.81$ & $69.84$ & $61.70$ & $57.73$ & $84.84$ & $37.33$ & $43.57$ & $53.17$ & $29.63$ & $62.90$ \\
TrustMOPD & $\underline{95.38}$ & $\MainTableBest{97.40}$ & $77.50$ & $63.33$ & $46.67$ & $\MainTableBest{89.63}$ & $71.69$ & $\underline{64.09}$ & $58.96$ & $84.10$ & $\underline{51.00}$ & $66.43$ & $\MainTableBest{76.78}$ & $41.41$ & \cellcolor{MainTableBestFill}$\MainTableBest{70.31}$ \\[1.1pt]
\midrule
\rowcolor{MainTableBand}\multicolumn{16}{l}{\MainTableModel{Qwen3.5-9B}} \\
\rowcolor{MainTableHeader}\textit{Pretrained (ref.)} & $95.38$ & $95.40$ & $68.65$ & $53.75$ & $40.00$ & $85.37$ & $68.78$ & $67.59$ & $63.74$ & $84.10$ & $35.58$ & $35.18$ & $9.57$ & $26.79$ & $59.28$ \\
\rowcolor{MainTableHeader}\textit{Domain Teachers (ref.)} & $96.13$ & $97.55$ & $74.27$ & $54.79$ & $42.81$ & $89.79$ & $76.85$ & $74.23$ & $70.73$ & $90.43$ & $51.33$ & $62.68$ & $80.43$ & $47.46$ & $72.11$ \\
OPD (Sampled) & $95.83$ & $\MainTableBest{98.00}$ & $72.50$ & $55.83$ & $\MainTableBest{46.67}$ & $86.58$ & $\MainTableBest{76.98}$ & $\underline{74.32}$ & $68.81$ & $88.91$ & $53.33$ & $57.86$ & $\MainTableBest{85.00}$ & $47.14$ & $\underline{71.98}$ \\
OPD (Student Top-K) & $\underline{96.13}$ & $97.20$ & $73.75$ & $55.00$ & $43.75$ & $85.98$ & $73.28$ & $73.07$ & $70.33$ & $88.72$ & $52.00$ & $\MainTableBest{63.57}$ & $78.03$ & $46.94$ & $71.27$ \\
OPD (Teacher Top-K) & $\MainTableBest{96.21}$ & $\underline{97.80}$ & $75.83$ & $\underline{56.25}$ & $42.50$ & $\underline{88.42}$ & $74.87$ & $\MainTableBest{74.55}$ & $70.14$ & $88.17$ & $51.00$ & $60.00$ & $77.38$ & $\MainTableBest{47.71}$ & $71.49$ \\
ExOPD & $\MainTableBest{96.21}$ & $96.40$ & $74.17$ & $54.17$ & $39.17$ & $\underline{88.42}$ & $\underline{76.72}$ & $\underline{74.32}$ & $\MainTableBest{70.52}$ & $\MainTableBest{90.57}$ & $48.33$ & $46.43$ & $78.06$ & $47.23$ & $70.05$ \\
EOPD & $95.75$ & $97.40$ & $74.17$ & $53.33$ & $41.67$ & $85.98$ & $\underline{76.72}$ & $\underline{74.32}$ & $70.14$ & $90.02$ & $49.00$ & $59.29$ & $\underline{81.36}$ & $46.50$ & $71.12$ \\
AOPD & $\MainTableBest{96.21}$ & $\MainTableBest{98.00}$ & $\underline{77.08}$ & $52.08$ & $43.75$ & $87.81$ & $75.40$ & $74.20$ & $\underline{70.43}$ & $89.09$ & $\MainTableBest{58.00}$ & $\MainTableBest{63.57}$ & $80.95$ & $46.56$ & \cellcolor{MainTableBestFill}$\MainTableBest{72.37}$ \\
vOPD & $95.91$ & $97.60$ & $73.75$ & $54.58$ & $41.67$ & $86.58$ & $75.66$ & $73.07$ & $68.91$ & $89.65$ & $54.33$ & $\underline{62.86}$ & $76.47$ & $\underline{47.30}$ & $71.31$ \\
Latent-MOPD & $95.91$ & $97.40$ & $75.42$ & $55.00$ & $40.83$ & $87.81$ & $75.66$ & $74.09$ & $69.48$ & $\underline{90.20}$ & $56.00$ & $60.00$ & $78.39$ & $47.17$ & $71.67$ \\
MOPD-Router & $95.30$ & $\MainTableBest{98.00}$ & $\MainTableBest{79.17}$ & $\MainTableBest{61.25}$ & $\underline{45.83}$ & $\MainTableBest{89.02}$ & $74.87$ & $72.39$ & $66.44$ & $87.62$ & $41.33$ & $35.71$ & $35.17$ & $43.10$ & $66.09$ \\
TrustMOPD & $95.75$ & $96.40$ & $73.75$ & $53.75$ & $41.67$ & $87.81$ & $75.66$ & $72.84$ & $69.67$ & $89.09$ & $\underline{56.33}$ & $26.43$ & $77.68$ & $46.56$ & $68.81$ \\[1.1pt]
\bottomrule\end{tabular}%
}\arrayrulecolor{black}\endgroup
\caption{Per-benchmark evaluation scores in percent and 14-benchmark equal-weight average at global step 300 across all 30 settings evaluated at $T=0.4$ with 8 seeds on competition math and 1 seed elsewhere, alongside multi-seed \textit{Pretrained} and \textit{Domain Teachers} references.}
\label{tab:app_ckpt_300}
\end{table*}

\makeatletter\clearpage\global\@colht\textheight\global\vsize\@colht\global\@colroom\@colht\pagegoal\@colht\makeatother

\section{Prompt Templates}
\label{app:prompts}

\newsavebox{\PromptSaveBox}
\begingroup
\definecolor{PromptBoxBorder}{HTML}{D8D3EC}
\definecolor{PromptBoxFill}{HTML}{F7F6FC}
\renewenvironment{quote}{%
  \par\nopagebreak\vspace{2.5pt}\noindent
  \setlength{\fboxsep}{4pt}%
  \setlength{\fboxrule}{0.5pt}%
  \begin{lrbox}{\PromptSaveBox}%
  \begin{minipage}{\dimexpr\columnwidth-2\fboxsep-2\fboxrule\relax}%
  \scriptsize\ttfamily\raggedright\setlength{\parskip}{2pt}\setlength{\lineskip}{0.5pt}%
}{%
  \par\end{minipage}%
  \end{lrbox}%
  \fcolorbox{PromptBoxBorder}{PromptBoxFill}{\usebox{\PromptSaveBox}}%
  \par\vspace{4.5pt}\goodbreak
}

All training rollouts and single- and multi-turn evaluations apply the native Qwen3.5 chat template with thinking mode disabled.
Below we reproduce verbatim the exact runtime prompt templates used across the six capability domains, preserving the original phrasing of each upstream benchmark and environment without grammatical edits.

\vspace{4pt}
\noindent \textbf{Mathematics.}
For DAPO-Math-17k, GSM8K, MATH500, AIME24, AIME25, and HMMT25, each problem uses the following single-turn user message without a custom system prompt.
\begin{quote}
\{problem\}\\
Please reason step by step, and put your final answer within \textbackslash boxed\{\}.
\end{quote}

\noindent \textbf{Code generation on HumanEval+ and MBPP+.}
Each task uses the following single-turn user message.
\begin{quote}
Write a complete Python solution to the following task. Return the complete function, with any imports, in a Python code block.\par
\{prompt\}
\end{quote}

\noindent \textbf{Code generation on LiveCodeBench v5 and v6.}
We follow the official chat template of \citet{jain2025livecodebench}, pairing a Python-expert system prompt with a user message formatted for either starter-code problems or standard-input problems.
\begin{quote}
[System]: You are an expert Python programmer. You will be given a question (problem specification) and will generate a correct Python program that matches the specification and passes all tests.\par
[User, Starter-code]: You will use the following starter code to write the solution to the problem and enclose your code within delimiters.\par
[User, Standard-I/O]: Read the inputs from stdin solve the problem and write the answer to stdout (do not directly test on the sample inputs). Enclose your code within delimiters as follows...\par
\textasciigrave\textasciigrave\textasciigrave python\\
\# YOUR CODE HERE\\
\textasciigrave\textasciigrave\textasciigrave\\
\#\#\# Answer: (use the provided format with backticks)
\end{quote}

\noindent \textbf{Verifiable instruction following.}
Across IFBench Multi-Constraint, IFEval, and IFBench, each prompt including its explicit natural-language output constraints is passed verbatim as a single-turn user message without wrapper text so as not to interfere with character-, line-, or format-level constraint verifiers.

\par\vspace{4.5pt}\goodbreak
\noindent \textbf{ALFWorld.}
At each turn $t \ge 1$ retaining the most recent $H_{\mathrm{hist}}=2$ observation and action pairs, the user prompt follows the template below, omitting the prior-step history line at turn 1.
\begin{quote}
You are an expert agent operating in the ALFRED Embodied Environment. Your task is to: \{task\_description\}\par
Prior to this step, you have already taken \{step\_count\} step(s). Below are the most recent \{history\_length\} observations and the corresponding actions you took: \{action\_history\}\\
You are now at step \{current\_step\} and your current observation is: \{current\_observation\}\\
Your admissible actions of the current situation are: [\{admissible\_actions\}].\par
Now it's your turn to take an action.\\
You should first reason step-by-step about the current situation. This reasoning process MUST be enclosed within <think> </think> tags.\\
Once you've finished your reasoning, you should choose an admissible action for current step and present it within <action> </action> tags.
\end{quote}

\noindent \textbf{WebShop.}
At each turn $t \ge 1$ retaining the most recent $H_{\mathrm{hist}}=2$ interaction turns up to 15 turns, the user prompt follows the template below, omitting the prior-step history line at turn 1.
\begin{quote}
You are an expert autonomous agent operating in the WebShop e-commerce environment.\\
Your task is to: \{task\_description\}.\par
Prior to this step, you have already taken \{step\_count\} step(s). Below are the most recent \{history\_length\} observations and the corresponding actions you took: \{action\_history\}\\
You are now at step \{current\_step\} and your current observation is: \{current\_observation\}.\\
Your admissible actions of the current situation are: [ \{available\_actions\} ].\par
Now it's your turn to take one action for the current step.\\
You should first reason step-by-step about the current situation, then think carefully which admissible action best advances the shopping goal. This reasoning process MUST be enclosed within <think> </think> tags.\\
Once you've finished your reasoning, you should choose an admissible action for current step and present it within <action> </action> tags.
\end{quote}

\noindent \textbf{Search-QA.}
At each turn $t \ge 1$ retaining up to $H_{\mathrm{hist}}=4$ turns and stopping generation upon \texttt{</search>} or \texttt{</answer>}, the user prompt follows the template below, omitting the history block at turn 1.
\begin{quote}
You are an expert agent tasked with answering the given question step-by-step.\\
Your question: \{task\_description\}\par
Prior to this step, you have already taken \{step\_count\} step(s). Below is the interaction history where <search> </search> wrapped your past search queries and <information> </information> wrapped the corresponding search results returned by the external search engine. History:\\
\{memory\_context\}\par
Now it's your turn to respond for the current step.\\
You should first conduct reasoning process. This process MUST be enclosed within <think> </think> tags.\\
After completing your reasoning, choose only one of the following actions (do not perform both):\\
You MUST NOT generate both <search> and <answer> in the same response. Once you complete one action, stop generating immediately.\\
(1) If you find you lack some knowledge, you can call a search engine to get more external information using format: <search> your query </search>.\\
(2) If you have enough knowledge to answer the question confidently, provide your final answer within <answer> </answer> tags, without detailed illustrations. For example, <answer>Beijing</answer>.
\end{quote}
\endgroup

\section{Literature Survey}
\label{app:literature-survey}

\subsection{Search Strategy and Selection Criteria}
\label{app:survey-method}

\noindent \textbf{Scope.}
Our survey characterizes recent post-training research on teacher-student on-policy distillation for autoregressive large language models and language agents.
It covers methodological, theoretical, and empirical studies in which one or more separate trained teacher models supervise a student policy along student-generated trajectories, partitioned into single-teacher on-policy distillation and multi-teacher on-policy distillation.
To maintain a clear focus on teacher-to-student language-model post-training, we exclude teacher-free on-policy self-distillation and self-distillation fine-tuning in which a single model supervises itself through training-only privileged hints, rubrics, or reference solutions without separate teacher checkpoints~\citep{zhong2026realitycheck}.
We also exclude pretraining or mid-training distillation, non-text generative models and continuous controllers including image or video diffusion, audio synthesis, discrete diffusion language models, and physical robot policies, as well as non-generative score rerankers and item-ID recommenders.
Finally, we exclude purely off-policy or training-free consolidation methods that do not optimize on student rollouts, together with general foundation-model technical reports and non-distillation studies that apply existing OPD only as an unchanged pipeline stage or evaluation baseline.

\noindent \textbf{Search and coverage.}
We examine first-version arXiv preprints submitted from September 14 to December 12, 2026 in UTC, spanning an exact \SurveyDayCount{}-day period.
Combining complementary arXiv API and advanced search queries pairing distillation terms with on-policy, multi-teacher, policy-distillation, and rollout-related terms yields \SurveySearchPoolCount{} unique first-submission records within the \SurveyDayCount{}-day window, with version updates to earlier preprints excluded.
Filtering for explicit on-policy distillation formulations and language-model post-training records identifies \SurveyCandidateCount{} candidates.
Inspecting the title and full abstract of every candidate against our scope criteria yields \SurveyTotalCount{} preprints forming the final inventory.
As a coverage check, we verify that this inventory captures every source paper among our evaluated methods whose first arXiv submission falls within the \SurveyDayCount{}-day window, namely TrustMOPD~\citep{sun2026trustmopd}, MOPD-Router~\citep{xu2026mopdrouter}, and Latent-MOPD~\citep{fang2026latentmopd}.

\subsection{Publication Statistics}
\label{app:survey-statistics}

Counting each unique arXiv preprint once by its UTC first-submission date gives \SurveyTotalCount{} teacher-student LLM OPD papers over \SurveyDayCount{} days, corresponding to an average publication rate of \SurveyDailyRate{} papers per day.
Within this \SurveyTotalCount{}-paper inventory, \SurveySingleCount{} papers, or \SurveySinglePct{}\%, investigate single-teacher on-policy distillation under Setting S, whereas only \SurveyMultiCount{} papers, or \SurveyMultiPct{}\%, study multi-teacher on-policy distillation under Setting M.
More than five times as many recent preprints therefore focus on single-teacher OPD as examine multi-teacher consolidation, providing quantitative evidence for the academic-industrial gap highlighted in Section~\ref{sec:introduction}.
Tables~\ref{tab:app_arxiv_survey_1}--\ref{tab:app_arxiv_survey_4} report the complete \SurveyTotalCount{}-paper inventory with UTC first-submission dates, arXiv links, titles, and single- versus multi-teacher classifications.


\begin{table*}[!tp]
\centering
\scriptsize
\renewcommand{\arraystretch}{1.08}
\begin{tabular*}{\textwidth}{@{\extracolsep{\fill}}p{0.09\textwidth}p{0.10\textwidth}>{\raggedright\arraybackslash}p{0.66\textwidth}c@{}}
\toprule
\textbf{Submitted} & \textbf{arXiv ID} & \textbf{Title} & \textbf{Setting} \\
\midrule
2026-09-14 & \href{https://arxiv.org/abs/2609.15404}{2609.15404} & Who Teaches Which Token? Verifier-Gated Multi-Expert On-Policy Distillation for Scientific Reasoning & M \\
2026-09-15 & \href{https://arxiv.org/abs/2609.16937}{2609.16937} & Beyond Token-Local Imitation: Reward-Compatible Temporal Credit Assignment for On-Policy Distillation & S \\
2026-09-17 & \href{https://arxiv.org/abs/2609.20511}{2609.20511} & When EOS Tokens Disagree: Understanding Length Inflation in On-Policy Distillation & S \\
2026-09-18 & \href{https://arxiv.org/abs/2609.21432}{2609.21432} & GVPO++: Group Variance Policy Optimization for LLM Post-Training and On-Policy Distillation & S \\
2026-09-18 & \href{https://arxiv.org/abs/2609.21619}{2609.21619} & Calibrating Teacher--Student Discrepancy for On-Policy Distillation & S \\
2026-09-20 & \href{https://arxiv.org/abs/2609.23377}{2609.23377} & One to More, More to One: Category-Aware Iterative Expert Training for Software Engineering Agents & M \\
2026-09-20 & \href{https://arxiv.org/abs/2609.23435}{2609.23435} & Tool-Augmented On-Policy Distillation for LLM Domain Adaptation in Sequence-Based Omics Tasks & S \\
2026-09-20 & \href{https://arxiv.org/abs/2609.23697}{2609.23697} & Distill What You Trust: Reliability-Aware Multi-Teacher On-Policy Distillation & M \\
2026-09-21 & \href{https://arxiv.org/abs/2609.24141}{2609.24141} & SAVOR: Score Once, Learn Deeper in On-Policy Distillation & S \\
2026-09-21 & \href{https://arxiv.org/abs/2609.24432}{2609.24432} & 1\% of Tokens Can Be Enough: On Gradient Estimation in On-Policy Distillation & S \\
2026-09-22 & \href{https://arxiv.org/abs/2609.26708}{2609.26708} & Train Where the Quantized Model Goes: On-Policy Distillation for Low-Bit Reasoning & S \\
2026-09-23 & \href{https://arxiv.org/abs/2609.27421}{2609.27421} & Counterfactual Constraint-Conditioned On-Policy Distillation for Multi-Constraint Instruction Following & S \\
2026-09-23 & \href{https://arxiv.org/abs/2609.28145}{2609.28145} & RL Starts before RL: On Policy Distillation for Better Reinforcement Learning & S \\
2026-09-23 & \href{https://arxiv.org/abs/2609.28385}{2609.28385} & When and Where to Trust the Teacher: Unifying On-Policy Distillation and GRPO through Entropy-Calibrated Credit Assignment & S \\
2026-09-23 & \href{https://arxiv.org/abs/2609.28845}{2609.28845} & LastOPD: Taming Collapse in Latent On-Policy Distillation & S \\
2026-09-24 & \href{https://arxiv.org/abs/2609.29142}{2609.29142} & Not Every Token Is Worth Distilling: Selective Supervision for Direct-OPD & S \\
2026-09-25 & \href{https://arxiv.org/abs/2609.30837}{2609.30837} & MOPD-Router: Rethinking Teacher Routing in Multi-Teacher On-Policy Distillation & M \\
2026-09-25 & \href{https://arxiv.org/abs/2609.30864}{2609.30864} & Persistent Negatives for Adversarial Black-Box On-Policy Distillation & S \\
2026-09-25 & \href{https://arxiv.org/abs/2609.31900}{2609.31900} & Understanding the Synergy between SFT, RLVR, and OPD in LLM Post-Training & S \\
2026-09-26 & \href{https://arxiv.org/abs/2609.32303}{2609.32303} & Train4Merge: RL or SFT -- Which Yields Better Teachers for OPD-Based Model Merging? & M \\
2026-09-26 & \href{https://arxiv.org/abs/2609.32573}{2609.32573} & Trapped by Their Own Rollouts: Understanding Aggregation--Rollout Feedback in Federated On-Policy Distillation & S \\
2026-09-26 & \href{https://arxiv.org/abs/2609.32722}{2609.32722} & Scaling Properties of Same-Family On-Policy Distillation & S \\
2026-09-27 & \href{https://arxiv.org/abs/2609.33136}{2609.33136} & Leaky Students: Membership Inference against On-Policy Distillation & S \\
2026-09-27 & \href{https://arxiv.org/abs/2609.33409}{2609.33409} & Dense Is Not Enough: Hierarchical Supervision Allocation for Long-Horizon On-Policy Distillation & S \\
2026-09-27 & \href{https://arxiv.org/abs/2609.33455}{2609.33455} & What Shared Prefixes Hide: Trajectory Dropout for On-Policy Distillation & S \\
2026-09-27 & \href{https://arxiv.org/abs/2609.33711}{2609.33711} & DuoOPD: Learning from Joint Teacher-Student Outcomes for Multi-Task On-Policy Distillation & S \\
2026-09-27 & \href{https://arxiv.org/abs/2609.33791}{2609.33791} & Do We Really Need KL Divergence for On-Policy Distillation of Large Language Models? & M \\
2026-09-27 & \href{https://arxiv.org/abs/2609.33816}{2609.33816} & Dual-Vocabulary Language Model for Cross-Tokenizer Distillation & S \\
2026-09-27 & \href{https://arxiv.org/abs/2609.33838}{2609.33838} & ChemOPD: Multi-Teacher On-Policy Distillation for Multi-Task Chemical Reasoning & M \\
2026-09-27 & \href{https://arxiv.org/abs/2609.34036}{2609.34036} & UOPD: Uncertainty-Aware Intervention for On-Policy Distillation of Multi-Turn Agents & S \\
2026-09-28 & \href{https://arxiv.org/abs/2609.34225}{2609.34225} & USA: Update-aware SAM for Cross-domain On-Policy Distillation of Language Agents & S \\
2026-09-28 & \href{https://arxiv.org/abs/2609.34234}{2609.34234} & MAS-OPD: On-Policy Distillation for Multi-agent Systems & S \\
2026-09-28 & \href{https://arxiv.org/abs/2609.34386}{2609.34386} & Look Before You Select: Rethinking Vocabulary Sparsification in On-Policy Distillation & S \\
2026-09-28 & \href{https://arxiv.org/abs/2609.34447}{2609.34447} & Unbiased Top-$k$ Estimation for On-Policy Distillation & S \\
2026-09-28 & \href{https://arxiv.org/abs/2609.34605}{2609.34605} & PMOPD: Task Ordering, Cycling, and Parameter-Update Subspace Protection in Multi-Teacher On-Policy Distillation & M \\
2026-09-28 & \href{https://arxiv.org/abs/2609.34738}{2609.34738} & Beyond Token Alignment: Event Completion for Cross-Tokenizer On-Policy Distillation & S \\
2026-09-28 & \href{https://arxiv.org/abs/2609.34745}{2609.34745} & No Pain, More Gain: Iterative Merging for Effective Multi-Teacher On-Policy Distillation & M \\
2026-09-28 & \href{https://arxiv.org/abs/2609.34838}{2609.34838} & DivOPD: Spread Wide, Look Close for Asynchronous On-Policy Distillation of Multi-turn Agents & S \\
2026-09-28 & \href{https://arxiv.org/abs/2609.34849}{2609.34849} & When Sparse Reward Meets Dense Distillation: Training Dynamics of On-Policy Distillation & S \\
2026-09-28 & \href{https://arxiv.org/abs/2609.35058}{2609.35058} & TIDE: Teacher-Student Transition via Informative Distillation and Exploration for Agentic RL & S \\
2026-09-28 & \href{https://arxiv.org/abs/2609.35210}{2609.35210} & Understanding On-Policy Distillation: A Mechanistic Interpretability Perspective via Sparse Crosscoders & S \\
2026-09-28 & \href{https://arxiv.org/abs/2609.35319}{2609.35319} & Teacher-Student Gaps Are Not Enough: Outcome-Guided On-Policy Distillation for Multi-Turn Autonomous Agents & S \\
2026-09-28 & \href{https://arxiv.org/abs/2609.35347}{2609.35347} & Beyond Teacher Assignment: Domain-Normalized Multi-Teacher On-Policy Distillation & M \\
2026-09-28 & \href{https://arxiv.org/abs/2609.35390}{2609.35390} & Inductive Feedback for Mixed-Policy Distillation & S \\
2026-09-28 & \href{https://arxiv.org/abs/2609.35505}{2609.35505} & An RL View of OPD: Least Square Policy Distillation for Sample-Efficient LLM Reasoning & S \\
2026-09-28 & \href{https://arxiv.org/abs/2609.35517}{2609.35517} & Reward-Aligned Reweighting for On-Policy Distillation & S \\
2026-09-28 & \href{https://arxiv.org/abs/2609.36246}{2609.36246} & Learning from Teacher Continuations at Student States & S \\
2026-09-29 & \href{https://arxiv.org/abs/2609.36484}{2609.36484} & The Teacher Is a Direction, Not a Destination: Extrapolating RL-Induced Representation Residuals in On-Policy Distillation & S \\
2026-09-29 & \href{https://arxiv.org/abs/2609.36546}{2609.36546} & Interactive-Policy Distillation with Bidirectional Propose-and-Verify & S \\
2026-09-29 & \href{https://arxiv.org/abs/2609.36601}{2609.36601} & SAKI: Maximal-Coupling-Routed Teacher Supervision for On-Policy Distillation & S \\
2026-09-29 & \href{https://arxiv.org/abs/2609.36608}{2609.36608} & Act First, Reason Later: Accelerating On-Policy Distillation for Multi-Turn Agents via Reference-Conditioned Inverse Dynamics & S \\
\bottomrule
\end{tabular*}
\caption{Preprints included in our 90-day arXiv literature survey from September 14 to December 12, 2026 in UTC, part 1 of 4. Dates denote first-version UTC submissions. Setting S denotes single-teacher on-policy distillation and Setting M denotes multi-teacher on-policy distillation.}
\label{tab:app_arxiv_survey_1}
\end{table*}

\begin{table*}[!tp]
\centering
\scriptsize
\renewcommand{\arraystretch}{1.08}
\begin{tabular*}{\textwidth}{@{\extracolsep{\fill}}p{0.09\textwidth}p{0.10\textwidth}>{\raggedright\arraybackslash}p{0.66\textwidth}c@{}}
\toprule
\textbf{Submitted} & \textbf{arXiv ID} & \textbf{Title} & \textbf{Setting} \\
\midrule
2026-09-29 & \href{https://arxiv.org/abs/2609.37170}{2609.37170} & Interpolated Policy Distillation: A Controllable Continuum Between Off-Policy and On-Policy Distillation & S \\
2026-09-29 & \href{https://arxiv.org/abs/2609.37326}{2609.37326} & Solving Without Stopping: On-Policy Distillation at Small Scale & S \\
2026-09-29 & \href{https://arxiv.org/abs/2609.37377}{2609.37377} & Beyond Prompt Count: How Data Shapes Transfer in On-Policy Distillation & S \\
2026-09-29 & \href{https://arxiv.org/abs/2609.37510}{2609.37510} & From Dissonance to Orchestration: Teacher Intervention in On-Policy Distillation & S \\
2026-09-29 & \href{https://arxiv.org/abs/2609.37522}{2609.37522} & Graph-Conditioned On-Policy Agent Distillation from Off-the-Shelf Teachers & S \\
2026-09-29 & \href{https://arxiv.org/abs/2610.14022}{2610.14022} & OPMD: On-Policy Mechanism Distillation Beyond Output Supervision & S \\
2026-09-29 & \href{https://arxiv.org/abs/2609.37898}{2609.37898} & Guide, Then Let Go: Gap-Adaptive Teacher Scheduling for Sparse-Reward Agentic RL & S \\
2026-09-29 & \href{https://arxiv.org/abs/2609.38025}{2609.38025} & Dr. OPD: Learning What to Follow for Optimal On-Policy Distillation of Large Language Models & S \\
2026-09-29 & \href{https://arxiv.org/abs/2609.38360}{2609.38360} & On the Off-Policy Teacher in On-Policy Distillation & S \\
2026-09-29 & \href{https://arxiv.org/abs/2609.38666}{2609.38666} & Understanding Off- vs On-Policy Distillation: A Tale of Distinct Training Objectives & M \\
2026-09-30 & \href{https://arxiv.org/abs/2609.39275}{2609.39275} & ReTaCo: Residual-Target Control for On-Policy Distillation & S \\
2026-09-30 & \href{https://arxiv.org/abs/2609.39405}{2609.39405} & No Task Vector Is an Island: A Comprehensive Study on the Composability of Task Vectors from On-Policy Distillation & S \\
2026-09-30 & \href{https://arxiv.org/abs/2609.39436}{2609.39436} & From Imitation to Reward Discovery: On-Policy Warmup for Agentic RL & S \\
2026-09-30 & \href{https://arxiv.org/abs/2609.39757}{2609.39757} & Revisiting On-policy Adversarial Black-Box Distillation: Calibrating Groupwise Reward Geometry for Effective Advantage Construction & S \\
2026-09-30 & \href{https://arxiv.org/abs/2609.40285}{2609.40285} & PivotOPD: Learning to Recover from Pivotal Mistakes in Multi-Turn Agents & S \\
2026-10-01 & \href{https://arxiv.org/abs/2610.02179}{2610.02179} & From Gradients to Capabilities: Understanding Multi-Teacher On-Policy Distillation & M \\
2026-10-01 & \href{https://arxiv.org/abs/2610.02359}{2610.02359} & Lexicographic Multi-Objective On-Policy Distillation & M \\
2026-10-01 & \href{https://arxiv.org/abs/2610.02381}{2610.02381} & Latent-MOPD: Latent Multi-Teacher On-Policy Distillation & M \\
2026-10-01 & \href{https://arxiv.org/abs/2610.18883}{2610.18883} & Token Utility for On-Policy Distillation via Local Trust-Region Optimization & S \\
2026-10-02 & \href{https://arxiv.org/abs/2610.02678}{2610.02678} & Spend Teacher Tokens Where They Matter: Success-Referenced On-Policy Distillation & S \\
2026-10-02 & \href{https://arxiv.org/abs/2610.02703}{2610.02703} & Learning to Revise Reasoning with Segment-wise On-Policy Distillation & S \\
2026-10-02 & \href{https://arxiv.org/abs/2610.02858}{2610.02858} & Harness-Aware Distillation for Small Language Model Agents & S \\
2026-10-02 & \href{https://arxiv.org/abs/2610.03185}{2610.03185} & Gains and Collapse in On-Policy Distillation: A Reinforcement Learning Perspective & S \\
2026-10-02 & \href{https://arxiv.org/abs/2610.03372}{2610.03372} & SCAD: Structured Credit Assignment and Distillation for Long-Horizon Agents & S \\
2026-10-02 & \href{https://arxiv.org/abs/2610.03529}{2610.03529} & Divergence controls entropy in distillation & S \\
2026-10-03 & \href{https://arxiv.org/abs/2610.04272}{2610.04272} & Rethinking Self-Distillation for Multi-Teacher Capability Merging & M \\
2026-10-03 & \href{https://arxiv.org/abs/2610.04596}{2610.04596} & DiffGate: Difficulty-Gated Teacher Guidance for On-Policy Distillation & S \\
2026-10-04 & \href{https://arxiv.org/abs/2610.04882}{2610.04882} & ResOPD: Tail Residualization for Sparse On-Policy Distillation & S \\
2026-10-04 & \href{https://arxiv.org/abs/2610.04950}{2610.04950} & How Should Teachers Be Prepared? RL on Student-Induced States for On-Policy Distillation & S \\
2026-10-05 & \href{https://arxiv.org/abs/2610.05974}{2610.05974} & Transfer-Stratified On-Policy Distillation for RL-Improved Reasoning Teachers & S \\
2026-10-05 & \href{https://arxiv.org/abs/2610.06105}{2610.06105} & Flash-OPD: Fast On-Policy Distillation & S \\
2026-10-05 & \href{https://arxiv.org/abs/2610.06671}{2610.06671} & Learning What to Imitate: Entropy-Aware Distribution Mixing & S \\
2026-10-05 & \href{https://arxiv.org/abs/2610.06804}{2610.06804} & Sharpen Without Search: On-Policy Distillation of Sequence-Level Power Distribution & S \\
2026-10-06 & \href{https://arxiv.org/abs/2610.07654}{2610.07654} & Does On-Policy Distillation for Safety Pose Backdoor Risks? & S \\
2026-10-06 & \href{https://arxiv.org/abs/2610.07874}{2610.07874} & On-Policy Distillation with Negative-Policy Rollouts & S \\
2026-10-06 & \href{https://arxiv.org/abs/2610.08398}{2610.08398} & UP-MOPD: Update Projection in Multi-Teacher On-Policy Distillation & M \\
2026-10-06 & \href{https://arxiv.org/abs/2610.08448}{2610.08448} & Rethinking Cross-Tokenizer On-Policy Distillation: From Alignment Coverage to Supervision Reliability & S \\
2026-10-06 & \href{https://arxiv.org/abs/2610.08959}{2610.08959} & GraphOPD: Graph-Augmented On-Policy Distillation for LLM Agents & S \\
2026-10-07 & \href{https://arxiv.org/abs/2610.09346}{2610.09346} & OnlineQAT: On-Policy Distillation for Ultra-Low-Bit Large Language Models & S \\
2026-10-07 & \href{https://arxiv.org/abs/2610.09639}{2610.09639} & On-Policy Distillation Teaches New Skills but Not New Knowledge & S \\
2026-10-07 & \href{https://arxiv.org/abs/2610.10460}{2610.10460} & Composing What Each Teacher Learned: Delta Distillation for Multi-Teacher On-Policy Learning & M \\
2026-10-07 & \href{https://arxiv.org/abs/2610.10878}{2610.10878} & Stochastic Teacher Intervention for Agentic On-Policy Distillation & S \\
2026-10-08 & \href{https://arxiv.org/abs/2610.33011}{2610.33011} & When Agents Collude: Weak-to-Strong On-Policy Distillation for Mitigating Strategic Deception in Multi-Agent Systems & S \\
2026-10-08 & \href{https://arxiv.org/abs/2610.11167}{2610.11167} & PIVOT: Perplexity-Informed KD-to-RL Transition Scheduling for Vertical-Domain Few-Shot Distillation & S \\
2026-10-08 & \href{https://arxiv.org/abs/2610.11247}{2610.11247} & Why On-Policy Distillation Sometimes Fails: Vanishing Learning Signals & S \\
2026-10-08 & \href{https://arxiv.org/abs/2610.11291}{2610.11291} & When Do We Need On-Policy Distillation? Distilling on Offline Student Rollouts Is Often Better & S \\
2026-10-08 & \href{https://arxiv.org/abs/2610.11332}{2610.11332} & ReCal: Calibrating Structured Pruning for On-Policy Distillation Recovery & S \\
2026-10-08 & \href{https://arxiv.org/abs/2610.11423}{2610.11423} & Policy Alignment: New Signals for Membership Auditing in On-Policy Distillation & S \\
2026-10-08 & \href{https://arxiv.org/abs/2610.11519}{2610.11519} & Residual Advantage: Student-Relative Teacher Guidance for RL with Verifiable Rewards & S \\
2026-10-08 & \href{https://arxiv.org/abs/2610.11659}{2610.11659} & DIAL-OPD: Learning More from Fewer Tokens in On-Policy Distillation & S \\
2026-10-08 & \href{https://arxiv.org/abs/2610.11989}{2610.11989} & MetaOPD: Meta-Learned Token Weighting for On-Policy Distillation & S \\
\bottomrule
\end{tabular*}
\caption{Preprints included in our 90-day arXiv literature survey from September 14 to December 12, 2026 in UTC, part 2 of 4. Dates denote first-version UTC submissions. Setting S denotes single-teacher on-policy distillation and Setting M denotes multi-teacher on-policy distillation.}
\label{tab:app_arxiv_survey_2}
\end{table*}

\begin{table*}[!tp]
\centering
\scriptsize
\renewcommand{\arraystretch}{1.08}
\begin{tabular*}{\textwidth}{@{\extracolsep{\fill}}p{0.09\textwidth}p{0.10\textwidth}>{\raggedright\arraybackslash}p{0.66\textwidth}c@{}}
\toprule
\textbf{Submitted} & \textbf{arXiv ID} & \textbf{Title} & \textbf{Setting} \\
\midrule
2026-10-09 & \href{https://arxiv.org/abs/2610.13205}{2610.13205} & Rethinking Relative Policy Differences Transfer of On-Policy Distillation & S \\
2026-10-09 & \href{https://arxiv.org/abs/2610.13238}{2610.13238} & State-OPD: State-Grounded On-Policy Distillation for Multi-Turn Agents & S \\
2026-10-09 & \href{https://arxiv.org/abs/2610.13257}{2610.13257} & CAST: Credit Alignment for Cross-Tokenizer On-Policy Distillation & S \\
2026-10-09 & \href{https://arxiv.org/abs/2610.13481}{2610.13481} & Branching On-Policy Distillation & S \\
2026-10-09 & \href{https://arxiv.org/abs/2610.13521}{2610.13521} & Beyond Domain-Routed Supervision: Cross-Teacher Guarding for Multi-Teacher On-Policy Distillation & M \\
2026-10-10 & \href{https://arxiv.org/abs/2610.14572}{2610.14572} & Reward-Aligned Distillation & S \\
2026-10-13 & \href{https://arxiv.org/abs/2610.18011}{2610.18011} & Correcting or Continuing? What On-Policy Distillation Learns from Student Errors & S \\
2026-10-13 & \href{https://arxiv.org/abs/2610.19145}{2610.19145} & Demystifying On-Policy Distillation: Where Does the Teacher's Advantage Live? & S \\
2026-10-13 & \href{https://arxiv.org/abs/2610.19302}{2610.19302} & DTDD: Divergence-Triggered Dynamic Distillation for Reliable On-Policy Supervision & S \\
2026-10-14 & \href{https://arxiv.org/abs/2610.19572}{2610.19572} & Divergence-Routed On-Policy Distillation for Language Models & S \\
2026-10-14 & \href{https://arxiv.org/abs/2610.20664}{2610.20664} & Information-Gain Calibrated On-Policy Distillation for Deep Search Agents & S \\
2026-10-14 & \href{https://arxiv.org/abs/2610.19820}{2610.19820} & ActionOPD: Distilling Decisions, Not Tokens & S \\
2026-10-14 & \href{https://arxiv.org/abs/2610.20174}{2610.20174} & RM-OPD: On-Policy Distillation for Generative Reward Models & M \\
2026-10-14 & \href{https://arxiv.org/abs/2610.20572}{2610.20572} & Recovering Reliable Supervision via Critique-Guided On-Policy Distillation & S \\
2026-10-15 & \href{https://arxiv.org/abs/2610.21195}{2610.21195} & Condition-Contrastive Extrapolation for On-Policy Distillation of Language Models & S \\
2026-10-15 & \href{https://arxiv.org/abs/2610.21234}{2610.21234} & Compatibility Matters: A Framework for Token-Level Teacher Selection in On-Policy Distillation & M \\
2026-10-15 & \href{https://arxiv.org/abs/2610.21337}{2610.21337} & Does On-Policy Distillation Need to Complete Every Rollout? & S \\
2026-10-15 & \href{https://arxiv.org/abs/2610.21601}{2610.21601} & Waypoint-OPD: Transferring RL-Induced Policy Shifts via Gated On-Policy Distillation & S \\
2026-10-16 & \href{https://arxiv.org/abs/2610.23042}{2610.23042} & GR-OPD: Group-Relative Sequence Credit for On-Policy Distillation & S \\
2026-10-16 & \href{https://arxiv.org/abs/2610.23234}{2610.23234} & MultiAgent-OPD: End-to-End Training of Hierarchical Multi-Agent Systems with On-Policy Distillation & S \\
2026-10-16 & \href{https://arxiv.org/abs/2610.23306}{2610.23306} & SimOPD: Relational Knowledge Transfer for On-Policy Distillation & S \\
2026-10-17 & \href{https://arxiv.org/abs/2611.18656}{2611.18656} & ECOD: Experience-Calibrated On-Policy Distillation for Multi-Turn Agents & S \\
2026-10-18 & \href{https://arxiv.org/abs/2610.25034}{2610.25034} & Beyond the Teacher: Understanding and Preserving Distillation Overshoot in Agentic On-Policy Distillation & S \\
2026-10-18 & \href{https://arxiv.org/abs/2610.26950}{2610.26950} & Beyond Policy Discrepancy: Capability-Aware Multi-Teacher On-Policy Distillation & M \\
2026-10-18 & \href{https://arxiv.org/abs/2610.25359}{2610.25359} & CD-OPD: Contextual Digest for On-Policy Distillation & S \\
2026-10-19 & \href{https://arxiv.org/abs/2610.25651}{2610.25651} & OPDArena: Understanding Learning and Forgetting in On-Policy Distillation & S \\
2026-10-19 & \href{https://arxiv.org/abs/2610.25679}{2610.25679} & LOOP: Recovery-Aligned Iterative Layer Pruning via On-Policy Distillation & S \\
2026-10-19 & \href{https://arxiv.org/abs/2610.25693}{2610.25693} & ToolOPD: Credit-Aware On-Policy Distillation for Tool-Use Agents & S \\
2026-10-19 & \href{https://arxiv.org/abs/2610.26124}{2610.26124} & Nash-MOPD: Optimizing Task Trade-offs in Multi-Teacher On-Policy Distillation & M \\
2026-10-19 & \href{https://arxiv.org/abs/2610.26525}{2610.26525} & A Fisher-Geometric View of Multi-Teacher On-Policy Distillation & M \\
2026-10-20 & \href{https://arxiv.org/abs/2610.27450}{2610.27450} & Ask to Distill: Learning to Synthesize Data for On-Policy Distillation & S \\
2026-10-20 & \href{https://arxiv.org/abs/2610.27467}{2610.27467} & Projected Distillation: On Learning to Solve Hard Problems from Close, Correct Targets & S \\
2026-10-20 & \href{https://arxiv.org/abs/2610.27555}{2610.27555} & Can Native Safety Travel? Reusing Safety Pretraining Across Models via On-Policy Distillation & S \\
2026-10-20 & \href{https://arxiv.org/abs/2610.28048}{2610.28048} & On-Policy Transition Distillation & M \\
2026-10-20 & \href{https://arxiv.org/abs/2610.28194}{2610.28194} & Adaptive Pullback: Reweighting Supervision at Penalty Jumps in On-Policy Distillation & S \\
2026-10-20 & \href{https://arxiv.org/abs/2610.28586}{2610.28586} & Capable Teacher, Myopic Scorer: Reward-Free Teacher Repair for Agentic On-Policy Distillation & S \\
2026-10-21 & \href{https://arxiv.org/abs/2610.29378}{2610.29378} & Right On Q: Recovering Reasoning under Quantization via Self-Generated Trajectories & S \\
2026-10-22 & \href{https://arxiv.org/abs/2610.30884}{2610.30884} & Tracing Subliminal Learning Through Pretraining & S \\
2026-10-22 & \href{https://arxiv.org/abs/2610.31563}{2610.31563} & When to Follow the Teacher: Advantage-Based On-Policy Distillation & S \\
2026-10-23 & \href{https://arxiv.org/abs/2610.32802}{2610.32802} & Frontier-OPD: Discovering the Edge of Agent Capability and Teaching Agents to Go Beyond & S \\
2026-10-27 & \href{https://arxiv.org/abs/2610.36477}{2610.36477} & Proposing Better Rollouts for On-Policy Distillation & S \\
2026-10-28 & \href{https://arxiv.org/abs/2610.38160}{2610.38160} & ATI-OPD: Adaptive Teacher Intervention for Stable Long-Sequence On-Policy Distillation & S \\
2026-10-28 & \href{https://arxiv.org/abs/2610.38383}{2610.38383} & How Much Do Teacher Bridges Matter in Interleaved On-Policy Distillation? & S \\
2026-10-28 & \href{https://arxiv.org/abs/2610.39020}{2610.39020} & Distilling the Shape of Uncertainty: What On-Policy Distillation Learns and How to Predict It & S \\
2026-10-31 & \href{https://arxiv.org/abs/2611.00852}{2611.00852} & Adaptive-Policy Distillation: Knowledge Injection under Information Asymmetry & S \\
2026-11-01 & \href{https://arxiv.org/abs/2611.01965}{2611.01965} & OC-OPD: Observation-coordinated Supervision for On-Policy Distillation & S \\
2026-11-01 & \href{https://arxiv.org/abs/2611.01967}{2611.01967} & Better Answers, Weaker Evidence Control: Evidence Bypass in On-Policy Distillation & S \\
2026-11-01 & \href{https://arxiv.org/abs/2611.02093}{2611.02093} & Bernoulli On-Policy Distillation: Don't Ignore High-Confidence Student Tokens & S \\
2026-11-01 & \href{https://arxiv.org/abs/2611.02112}{2611.02112} & Order-Only On-Policy Distillation & S \\
2026-11-02 & \href{https://arxiv.org/abs/2611.02746}{2611.02746} & Replay for LLM Continual Learning with Multi-Teacher On-Policy Distillation & M \\
2026-11-02 & \href{https://arxiv.org/abs/2611.02846}{2611.02846} & SpecOPD: Branch-Parallel On-Policy Distillation for Speculative Decoding & S \\
\bottomrule
\end{tabular*}
\caption{Preprints included in our 90-day arXiv literature survey from September 14 to December 12, 2026 in UTC, part 3 of 4. Dates denote first-version UTC submissions. Setting S denotes single-teacher on-policy distillation and Setting M denotes multi-teacher on-policy distillation.}
\label{tab:app_arxiv_survey_3}
\end{table*}

\begin{table*}[!tp]
\centering
\scriptsize
\renewcommand{\arraystretch}{1.08}
\begin{tabular*}{\textwidth}{@{\extracolsep{\fill}}p{0.09\textwidth}p{0.10\textwidth}>{\raggedright\arraybackslash}p{0.66\textwidth}c@{}}
\toprule
\textbf{Submitted} & \textbf{arXiv ID} & \textbf{Title} & \textbf{Setting} \\
\midrule
2026-11-02 & \href{https://arxiv.org/abs/2611.03133}{2611.03133} & Meet Students Where They Are: Student-Prefix Teacher Adaptation for On-Policy Distillation & S \\
2026-11-02 & \href{https://arxiv.org/abs/2611.03953}{2611.03953} & P$^2$-MOPD: Accelerating Multi-Teacher On-Policy Distillation via Parameter Priors & M \\
2026-11-03 & \href{https://arxiv.org/abs/2611.05609}{2611.05609} & On the Generalization Limitation of On-Policy Distillation for Post-RL Consolidation & M \\
2026-11-04 & \href{https://arxiv.org/abs/2611.07241}{2611.07241} & $D^2$-OPD: Separating Direction and Distance in Extrapolative On-Policy Distillation & S \\
2026-11-05 & \href{https://arxiv.org/abs/2611.07558}{2611.07558} & SKIM: Pruning Large Language Model Agents via Selective Knowledge Informed Masking & S \\
2026-11-05 & \href{https://arxiv.org/abs/2611.07722}{2611.07722} & Reinforcing What the Student Has Learned: Teacher-Guided On-Policy Distillation & S \\
2026-11-05 & \href{https://arxiv.org/abs/2611.07731}{2611.07731} & O$^2$PD: Overlap-Gated On-Policy Distillation on Reliable Prefix & S \\
2026-11-05 & \href{https://arxiv.org/abs/2611.07959}{2611.07959} & CoRD: Coupled Rollouts Fill the Blind Spot of On-Policy Distillation & S \\
2026-11-05 & \href{https://arxiv.org/abs/2611.08016}{2611.08016} & Learning Dynamics of On-Policy Distillation & S \\
2026-11-05 & \href{https://arxiv.org/abs/2611.08453}{2611.08453} & Unpacking the Compute Efficiency of Strong-to-Weak OPD against GRPO & S \\
2026-11-08 & \href{https://arxiv.org/abs/2611.11450}{2611.11450} & How Much Training-Inference Mismatch Can On-Policy Distillation Tolerate? & S \\
2026-11-09 & \href{https://arxiv.org/abs/2611.12012}{2611.12012} & Robust Domain-Mixture Scheduling for Multi-Teacher On-Policy Distillation & M \\
2026-11-09 & \href{https://arxiv.org/abs/2611.12799}{2611.12799} & Agentic-OPD: Recovering Forgotten Agent Capabilities via On-Policy Distillation for Agentic Tasks & M \\
2026-11-09 & \href{https://arxiv.org/abs/2611.13135}{2611.13135} & Which Successes Make Good References? Action-Sequence Alignment for Multi-Turn On-Policy Distillation & S \\
2026-11-09 & \href{https://arxiv.org/abs/2611.13249}{2611.13249} & Domain-Routed Delta Optimization for Multi-Teacher On-Policy Distillation & M \\
2026-11-10 & \href{https://arxiv.org/abs/2611.13410}{2611.13410} & SteerDistill: Quantizing LLM Agents via Closed-Loop Teacher Steering & S \\
2026-11-11 & \href{https://arxiv.org/abs/2611.15341}{2611.15341} & Janus-MOPD: Tracing the Student Learning Dynamics in Multi-Teacher On-Policy Distillation & M \\
2026-11-14 & \href{https://arxiv.org/abs/2611.19207}{2611.19207} & On-policy distillation as a Backdoor Propagation Channel & S \\
2026-11-14 & \href{https://arxiv.org/abs/2611.19244}{2611.19244} & Agentic On-Policy Distillation Implicitly Reshapes LLMs' ReAct Patterns & S \\
2026-11-16 & \href{https://arxiv.org/abs/2611.20687}{2611.20687} & Rethinking Supervision Scaling in On-Policy Distillation: From Dense Supervision to Stochastic Horizons & S \\
2026-11-16 & \href{https://arxiv.org/abs/2611.21020}{2611.21020} & SWE-OPD: On-Policy Distillation for Agentic Coding & S \\
2026-11-17 & \href{https://arxiv.org/abs/2611.22298}{2611.22298} & Streaming On-Policy Distillation: Decoupling Three Clocks for Stage-Wise Supervision Consumption & S \\
2026-11-17 & \href{https://arxiv.org/abs/2611.23397}{2611.23397} & Which Tokens, in What Order, and How Fast? A Theoretical Analysis of On-Policy Distillation Objectives & S \\
2026-11-20 & \href{https://arxiv.org/abs/2611.27125}{2611.27125} & When Students Fail to Learn from Teachers: Learning Dynamics of On-Policy Distillation & S \\
2026-11-20 & \href{https://arxiv.org/abs/2611.27131}{2611.27131} & Distillation with Errors: Sparse Unbiased Backpropagation for Knowledge Distillation & S \\
2026-11-20 & \href{https://arxiv.org/abs/2611.28359}{2611.28359} & Contrastive On-Policy Distillation via Dual-Branch Supervision & S \\
2026-11-21 & \href{https://arxiv.org/abs/2611.28445}{2611.28445} & Muted Distillation: Sealing Reasoning from Teacher Unlocks Token-Efficient Agents & S \\
2026-11-21 & \href{https://arxiv.org/abs/2611.28603}{2611.28603} & Bridging Teacher-Student Capability Gaps with Recurrent Computation & S \\
2026-11-23 & \href{https://arxiv.org/abs/2611.30325}{2611.30325} & Verifiable On-Policy Distillation & S \\
2026-11-24 & \href{https://arxiv.org/abs/2611.32131}{2611.32131} & Rethinking Reasoning Effort Training in Large Language Models: On-Policy Distillation or Reinforcement Learning? & M \\
2026-11-25 & \href{https://arxiv.org/abs/2611.34756}{2611.34756} & Collect for Coverage, Replay with Evidence: Adaptive and Efficient On-Policy Distillation for Long-Horizon Agents & S \\
2026-11-25 & \href{https://arxiv.org/abs/2611.35245}{2611.35245} & Inference-Time Weak-to-Strong Transfer for Efficient Distillation & S \\
2026-11-27 & \href{https://arxiv.org/abs/2611.37385}{2611.37385} & Reconciling Conflicting Signals in LLM Post-Training & S \\
2026-11-27 & \href{https://arxiv.org/abs/2611.38242}{2611.38242} & LookAheadOPD: Progress-Guided On-Policy Distillation for Agentic Tasks & S \\
2026-11-28 & \href{https://arxiv.org/abs/2611.38593}{2611.38593} & Proximity over Strength in On-Policy Distillation: Evidence from Teacher Swaps in Code and Math & S \\
2026-11-29 & \href{https://arxiv.org/abs/2611.39843}{2611.39843} & Fork Preference Distillation & S \\
2026-11-30 & \href{https://arxiv.org/abs/2612.00078}{2612.00078} & AdaOPD: Multi-Turn Adaptive On-Policy Distillation of LLM Agents with Prefix Replay & S \\
2026-12-01 & \href{https://arxiv.org/abs/2612.01081}{2612.01081} & Student Decisions Also Matter in On-Policy Distillation & S \\
2026-12-03 & \href{https://arxiv.org/abs/2612.06556}{2612.06556} & What Does Cross-Source On-Policy Distillation Transfer? & S \\
2026-12-04 & \href{https://arxiv.org/abs/2612.07534}{2612.07534} & VISTA: Efficient Multi-Teacher On-Policy Distillation for Large Language Models via Routing-Preserving Importance Sampling & M \\
2026-12-04 & \href{https://arxiv.org/abs/2612.07748}{2612.07748} & Distillation Without Completion: Decoupling On-Policy Distillation from Full Vocabularies and Full Rollouts & S \\
2026-12-05 & \href{https://arxiv.org/abs/2612.08461}{2612.08461} & Causally De-duplicated On-Policy Distillation & S \\
2026-12-07 & \href{https://arxiv.org/abs/2612.10449}{2612.10449} & Teaching through Trajectories: Shaping Student Reasoning with On-Policy Distillation & S \\
2026-12-07 & \href{https://arxiv.org/abs/2612.11322}{2612.11322} & Not All Teachers Are Reachable: A Statistical Manifold View of On-Policy Distillation & S \\
2026-12-08 & \href{https://arxiv.org/abs/2612.12553}{2612.12553} & Match While Alive: A Survival View of On-Policy Trajectory Distillation & S \\
2026-12-08 & \href{https://arxiv.org/abs/2612.12969}{2612.12969} & SP-OPD: Safety-Preserving On-Policy Distillation via Gradient-Guided Token Masking & S \\
2026-12-08 & \href{https://arxiv.org/abs/2612.13544}{2612.13544} & Recovery, Transfer and Forgetting with On-Policy Distillation & S \\
2026-12-09 & \href{https://arxiv.org/abs/2612.15491}{2612.15491} & Let's Fail Step by Step: Better Contrastive Distillation with Reliable Worse Teachers & S \\
2026-12-10 & \href{https://arxiv.org/abs/2612.17722}{2612.17722} & The Arithmetic of LLM Post-Training: Merging and Distillation on a Moving Recipient & S \\
2026-12-12 & \href{https://arxiv.org/abs/2612.19665}{2612.19665} & Delay-Aware Online Distillation Scheduling for Continual Adaptation of Edge LLMs & S \\
\bottomrule
\end{tabular*}
\caption{Preprints included in our 90-day arXiv literature survey from September 14 to December 12, 2026 in UTC, part 4 of 4. Dates denote first-version UTC submissions. Setting S denotes single-teacher on-policy distillation and Setting M denotes multi-teacher on-policy distillation.}
\label{tab:app_arxiv_survey_4}
\end{table*}

\end{document}